\documentclass[10pt,twocolumn,letterpaper]{article}

\usepackage[pagenumbers]{cvpr}

\ifdefined\pdfsuppressptexinfo \pdfsuppressptexinfo=-1 \fi

\usepackage[T1]{fontenc}   %
\usepackage{amsthm}
\usepackage{bm}
\usepackage{array}         %
\usepackage{stfloats}      %

\theoremstyle{plain}
\newtheorem{theorem}{Theorem}
\newtheorem{proposition}{Proposition}

\theoremstyle{definition}

\makeatletter
\newcommand*{\namedthm@name}{}
\newcommand*{\namedrem@name}{}
\newtheoremstyle{named@plain}{\topsep}{\topsep}{\itshape}{0pt}{\bfseries}{.}{5pt plus 1pt minus 1pt}%
  {\thmnumber{#2}\thmnote{ {\mdseries\upshape(#3)}}}
\newtheoremstyle{named@upright}{\topsep}{\topsep}{\normalfont}{0pt}{\bfseries}{.}{5pt plus 1pt minus 1pt}%
  {\thmnumber{#2}\thmnote{ {\mdseries\upshape(#3)}}}
\theoremstyle{named@plain}
\newtheorem{namedthm@base}{}
\theoremstyle{named@upright}
\newtheorem{namedrem@base}{}
\renewcommand*{\thenamedthm@base}{\namedthm@name}
\renewcommand*{\thenamedrem@base}{\namedrem@name}
\newcommand*{\theHnamedthm@base}{\arabic{namedthm@base}}
\newcommand*{\theHnamedrem@base}{\arabic{namedrem@base}}
\newenvironment{namedthm}[1]
  {\renewcommand*{\namedthm@name}{#1}\stepcounter{namedthm@base}\begin{namedthm@base}}{\end{namedthm@base}}
\newenvironment{namedrem}[1]
  {\renewcommand*{\namedrem@name}{#1}\stepcounter{namedrem@base}\begin{namedrem@base}}{\end{namedrem@base}}
\newcommand*{\draft@crefsetup}{%
  \crefname{theorem}{Thm.}{Thms.}\Crefname{theorem}{Theorem}{Theorems}%
  \crefname{proposition}{Prop.}{Props.}\Crefname{proposition}{Proposition}{Propositions}%
  \crefname{corollary}{Cor.}{Cors.}\Crefname{corollary}{Corollary}{Corollaries}%
  \crefname{definition}{Def.}{Defs.}\Crefname{definition}{Definition}{Definitions}%
  \crefname{remark}{Remark}{Remarks}\Crefname{remark}{Remark}{Remarks}%
  \crefname{figure}{Fig.}{Figs.}\Crefname{figure}{Figure}{Figures}%
  \crefname{equation}{Eq.}{Eqs.}\Crefname{equation}{Equation}{Equations}%
  \crefname{subsection}{Sec.}{Secs.}\Crefname{subsection}{Section}{Sections}%
  \crefname{subsubsection}{Sec.}{Secs.}\Crefname{subsubsection}{Section}{Sections}%
  \crefname{namedthm@base}{}{}\Crefname{namedthm@base}{}{}%
  \crefformat{namedthm@base}{##2##1##3}\Crefformat{namedthm@base}{##2##1##3}%
  \crefmultiformat{namedthm@base}{##2##1##3}{ and~##2##1##3}{, ##2##1##3}{ and~##2##1##3}%
  \Crefmultiformat{namedthm@base}{##2##1##3}{ and~##2##1##3}{, ##2##1##3}{ and~##2##1##3}%
  \crefname{namedrem@base}{}{}\Crefname{namedrem@base}{}{}%
  \crefformat{namedrem@base}{##2##1##3}\Crefformat{namedrem@base}{##2##1##3}%
  \crefmultiformat{namedrem@base}{##2##1##3}{ and~##2##1##3}{, ##2##1##3}{ and~##2##1##3}%
  \Crefmultiformat{namedrem@base}{##2##1##3}{ and~##2##1##3}{, ##2##1##3}{ and~##2##1##3}%
}
\AtEndPreamble{\draft@crefsetup}
\makeatother

\definecolor{cvprblue}{rgb}{0.21,0.49,0.74}
\usepackage[pagebackref,breaklinks,colorlinks,allcolors=cvprblue]{hyperref}
\hypersetup{pdftitle={Certify or Abstain: Exact Homography Certificates via Constrained Matrix Zonotopes},pdfauthor={Peng Xie, Amr Alanwar}}

\newcommand{\R}{\mathbb{R}}                       %
\newcommand{\Pt}{\mathcal{P}_\tau}                %
\newcommand{\Pone}{\mathcal{P}^{1}}               %
\newcommand{\M}{\mathbf{M}}                       %
\newcommand{\E}{\mathcal{E}}                      %
\newcommand{\cube}{\mathbb{B}}                    %
\newcommand{\G}{\mathbb{G}}                       %
\newcommand{\ceilG}[1]{\lceil #1\rceil_{\mathbb{G}}}  %
\newcommand{\cert}{\mathrm{cert}}                 %
\newcommand{\qb}{\operatorname{qb}}               %

\newcommand{\unvec}{\operatorname{unvec}}

\newcommand{\Pgc}{\ensuremath{\Pi^{\mathrm{c}}_{\mathrm{g}}}}  %
\newcommand{\Pg}{\ensuremath{\Pi_{\mathrm{g}}}}   %
\newcommand{\Sone}{\ensuremath{(\mathrm{S}1)}}    %
\newcommand{\Ucal}{\ensuremath{\mathcal{U}'}}     %

\newcommand{\xt}{\tilde{x}}                       %
\newcommand{\hh}{\hat{h}}                         %
\newcommand{\Hmid}{H_{\mathrm{mid}}}              %
\newcommand{\Hest}{H_{\mathrm{est}}}              %

\newcommand{\Prem}[1]{\Pi(#1)}                    %
\newcommand{\Pset}[1]{\mathcal{P}(#1)}            %
\newcommand{\Psub}[1]{\mathcal{P}_{#1}}           %
\newcommand{\Hstar}{H^{\star}}                    %
\newcommand{\hstar}{h^{\star}}                    %
\newcommand{\Hn}{H_{\mathrm{n}}}                  %
\newcommand{\Ahat}{\hat{A}}                       %
\newcommand{\Fbar}{\bar{F}}                       %
\newcommand{\rthree}{\bar{r}_3}                   %
\newcommand{\den}{\mathrm{den}}                   %
\newcommand{\certmid}{\cert_{\mathrm{mid}}}       %
\newcommand{\BMZ}[1]{B^{\mathrm{MZ}}_{#1}}        %
\newcommand{\Bg}[1]{B^{\mathrm{g}}_{#1}}          %
\newcommand{\kg}{\kappa_g}                        %
\newcommand{\muz}{\mu_0}                          %
\newcommand{\kalpha}{k_{\alpha}}                  %
\newcommand{\norm}[1]{\lVert #1\rVert}            %
\newcommand{\infnorm}[1]{\lVert #1\rVert_{\infty}}  %

\title{Certify or Abstain: Exact Homography Certificates via Constrained Matrix Zonotopes}

\author{Peng Xie \qquad Amr Alanwar\\
Technical University of Munich, Heilbronn, Germany\\
{\tt\small p.xie@tum.de \qquad alanwar@tum.de}
}

\begin{document}
\maketitle
\begin{figure*}[b]
\centering
\includegraphics{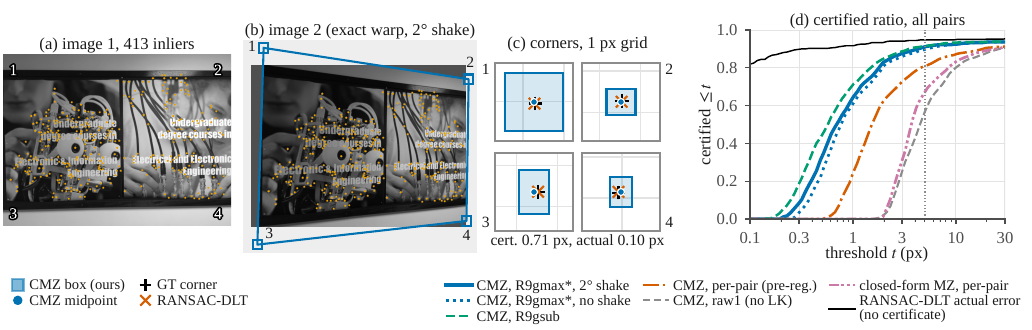}
\caption{%
Our exact certifier, the CMZ, bounds any estimate's corner error: midpoint certificate 0.71\,px, actual error 0.10\,px. (a)~Inliers after LK refinement. (b)~Image-1 frame under the midpoint homography. (c)~True corners at least 0.215\,px inside the CMZ boxes. (d)~Fraction of all pairs certified to within $t$: CMZ under each rule and closed-form MZ certificate; black: actual error within $t$. Medians over 200 splits, abstentions as failures. $^\ast$Main rule. Pair fixed before viewing: median (85th of 169) main-rule v\_ certificate, reference split, $2^\circ$ build.
}
\label{fig:teaser}
\end{figure*}

\begin{abstract}
A homography estimator returns a matrix but no bound on its error for the pair at hand.
We certify any estimate with an exact pixel bound on its corner error, or abstain.
The bound is the largest corner distance between the estimate and any homography that explains the matches within a tolerance $\tau$.
The true homography is one of them under the premise that every match has positive depth and lies within $\tau$ of its true position.
These homographies are the positively oriented null vectors of a constrained matrix zonotope.
Sixteen linear-fractional programs give the bound, an empty set refutes the premise, and an exact expansion of the null vector gives a second certificate in closed form.
Split conformal prediction over whole sequences calibrates $\tau$ from each pair's maximum inlier error minus its fit residual.
On our benchmark HPatches-Exact, real HPatches images with exact warps and references exact to $10^{-11}$\,px, the premise held for 92.5\,\% of all evaluation pairs at $\alpha=0.1$, and we certified 89.7\,\% to within 5\,px at a median certificate of 0.73\,px, with 5.6\,\% abstentions (medians over 200 sequence-level splits).
Exact rational arithmetic verifies all 307{,}165 linear programs of one split.
We also prove that no sound test on the matches alone detects a violation that a homography explains, and give two safeguards: an inflated tolerance and an independent motion sensor.

\end{abstract}

\section{Introduction}\label{sec:intro}
Homography estimators such as RANSAC~\cite{fischler1981random} with the direct linear transform (DLT)~\cite[Ch.~4]{hartley2004multiple} return a matrix $\hat H$ and no bound on its error for the image pair at hand.
Image stitching, augmented reality and robot localisation need such a bound.
Average accuracy is high: RANSAC-DLT reaches a corner-error area-AUC~\cite{detone2018superpoint,sun2021loftr} of 0.936 at 5\,px on our benchmark (\cref{tab:main}, row~a).
An average gives no bound for a single pair, and neither does the covariance of $\hat H$, propagated from an assumed noise model by linearisation~\cite[Ch.~5]{hartley2004multiple}.
We certify each pair or abstain, so that a system can accept the estimate with a known bound or reject the pair: a certificate bounds the corner error of $\hat H$ in pixels under a premise that we calibrate to hold with a stated probability.

Two lines of work each supply half of such a certificate: bounded-error estimation returns every model that explains the data within an assumed tolerance, and pose estimation with statistical guarantees calibrates the tolerance but relaxes or approximates the pose set.
Set-membership estimation returns every parameter consistent with bounded errors~\cite{fogel1982value,walter1990estimation,milanese1991optimal}, a polytope with linear-program ranges for linear models~\cite{milanese1982estimation} and, in $L_\infty$ geometry~\cite{hartley2004linf}, a convex set for homographies~\cite{ke2007quasiconvex,kahl2008multiple}.
Data-driven reachability describes such models by matrix zonotopes~\cite{alanwar2021data,alanwar2023data,xie2026perturbation}.
Yang and Pavone~\cite{yang2023purse} calibrate the image-level maximum keypoint score by conformal prediction~\cite{vovk2022algorithmic,angelopoulos2023gentle}, so their pose set contains the true pose with probability at least $1-\alpha$, but the set is nonconvex: they bound an averaged pose's worst-case error by semidefinite relaxation, and later work approximates the set by ellipsoids or geodesic balls~\cite{tang2024uncertainty,gao2024closure,shaikewitz2026slue}.

For a homography the two halves fit together: the DLT design matrix is linear in the inlier errors, so the set needs no relaxation, and after sub-pixel refinement a pair's own fit residual tracks its largest inlier error, so the calibrated tolerance stays small.
Under the premise that every match has positive depth and lies within $\tau$ of its true position, the noise-free design matrix lies in a matrix zonotope with $2N$ generators, and requiring a null vector gives a constrained matrix zonotope (CMZ) whose positively oriented null vectors are exactly the homographies that explain every match within $\tau$, a polytope in eight unknowns (\cref{thm:exact}).
\Cref{fig:teaser}c shows the exact corner ranges of this set, with the true corners at least 0.215\,px inside.
A pair's own fit residual tracks its largest inlier error (\cref{fig:calib}a): with sub-pixel refinement, the 95th percentile of their difference is 0.038\,px, against 0.95\,px without.
A pooled quantile of inlier errors instead controls only the fraction of inliers above $\tau$: at the 99.5\,\% quantile plus 0.1\,px, the premise holds for 0.810~[0.755] of all pairs even with exact references (median [5th percentile] over 200 sequence-level splits; \cref{tab:main}, row~d).

Our method follows from both observations: it bounds the corner error of any estimate $\hat H$ by its largest corner distance to a homography in this set, and sets each pair's tolerance to its fit residual plus a margin calibrated on held-out sequences.
The CMZ, our exact certifier, computes the exact range of each corner coordinate by sixteen linear-fractional programs~\cite{charnes1962programming} (\cref{prop:ranges}) and issues the homography through the range midpoints.
An empty polytope refutes the premise, and fewer than eight inliers or an undecided program means abstention.
The margin $\hat q$ is a split-conformal quantile~\cite{papadopoulos2002inductive,lei2018distribution} over whole held-out sequences~\cite{dunn2023distribution,lee2023hierarchical} of a pair's largest inlier error minus its fit residual $R$, a per-instance maximum score as in Yang and Pavone~\cite{yang2023purse}.
Calibrated on the sequence maximum of this score, the premise holds for every pair with at least eight inliers of a new exchangeable sequence with probability at least $1-\alpha$ (\cref{thm:calib}); at $\alpha=0.1$ this is our main rule (R9gmax, \cref{tab:main}).
Violations that a homography explains, such as a global shift, escape every sound test on the matches alone (\cref{prop:nodata}), so we add an inflated tolerance (\cref{prop:W}) and a gated hull with an independent motion sensor (\cref{thm:hull}).

On HPatches-Exact, our benchmark of real HPatches images~\cite{balntas2017hpatches} with exact warps, the main rule certifies 89.7\,\% of all pairs to within 5\,px at a median certificate of 0.73\,px, with the 5.6\,\% abstentions counted as failures (\cref{tab:main}, row~h; \cref{fig:teaser}d).
Its premise holds for 0.925~[0.897] of all pairs.
Calibration and evaluation both measure against the reference, and leave-one-out errors of the HPatches reference correspondences have maxima of 1.15 and 6.94\,px~\cite[Tab.~4 and suppl.\ Tab.~1]{ivashechkin2021vsac}, which HPatches-Exact removes (\cref{tab:gtfloor}).
To our knowledge, these are the first exact certificates for homographies estimated from generic matches, with a premise calibrated on held-out sequences.

Our contributions are:
\begin{itemize}[leftmargin=*,topsep=2pt,itemsep=1pt]
\item We show that the homographies that explain every match within $\tau$ are exactly the positively oriented null vectors of a constrained matrix zonotope (\cref{thm:exact}), and we certify any estimate by the exact corner ranges of this set (\cref{prop:ranges}). An exact expansion of each null vector gives a second certificate in closed form, 2.4--2.6$\times$ wider than the exact one (\cref{lem:E,thm:mz}).
\item We calibrate the premise on whole sequences and anchor it on each pair's fit residual, so that with probability at least $1-\alpha$ it holds for every pair with at least eight inliers of a new exchangeable sequence (\cref{thm:calib}); anchoring cuts the median certificate from 2.30 to 0.73\,px at equal premise rate (\cref{fig:calib}c). Two safeguards cover violations that no sound test on the matches alone detects (\cref{prop:nodata,prop:W,thm:hull}).
\item We build HPatches-Exact, 540 pairs of real HPatches images and their exact warps, with references exact to $10^{-11}$\,px (\cref{sec:exp-data}). On one split the CMZ certifies 0.819 of the pairs within 5\,px, against 0.056 with the original pairs, references and matching (\cref{tab:gtfloor}).
\end{itemize}

\section{Related work}\label{sec:related}

\paragraph{Bounded-error estimation.}
For nonlinear models, set-membership estimation uses interval methods~\cite{jaulin1993set} and outlier-tolerant estimators~\cite{lahanier1987omne}.
In $L_\infty$ geometry~\cite{hartley2004linf}, bounded-error sets are sublevel sets of the maximal reprojection error and support globally optimal minimax estimation, outlier removal and consensus maximisation~\cite{sim2006removing,li2009consensus,chin2017maximum}, and interval analysis bounds poses and SLAM states~\cite{kenmogne2017image,mustafa2018guaranteed,voges2021interval,song2025guaranteed}.
These methods aim at estimates or parameter ranges.
Matrix zonotopes describe sets of matrices~\cite{althoff2010reachability,althoff2011analyzing}.
Data-driven reachability describes the models consistent with noisy data by matrix zonotopes~\cite{alanwar2021data}, by constrained matrix zonotopes~\cite{alanwar2023data}, which build on constrained zonotopes~\cite{scott2016constrained}, and by their null-space reduction~\cite{xie2026perturbation}.
Prior work combines zonotopes with conformal coverage outside image geometry~\cite{lutzow2025zono}.
We use the bounded-error set to certify any estimate: exact corner ranges, a minimax corner midpoint, refutation by emptiness and, through its null-vector form (\cref{thm:exact}), a closed-form certificate (\cref{thm:mz}).

\paragraph{Pose sets with statistical guarantees.}
Yang and Pavone~\cite{yang2023purse} bound errors over their nonconvex pose set by semidefinite relaxation, and later work approximates such sets~\cite{tang2024uncertainty,gao2024closure,shaikewitz2026slue}, propagates conformal keypoints to pose regions~\cite{wang2025deterministic,wang2025satellite}, or builds polytopic SLAM uncertainty sets from per-point conformal bounds~\cite{zeng2026polytopic}.
Like Yang and Pavone's, our premise bounds a per-instance maximum score, but our set is an exact polytope, and we calibrate on whole sequences and anchor each pair's score on its own fit residual (\cref{sec:calib}).

\paragraph{Certified perception and abstention.}
Certifiable solvers prove global optimality~\cite{yang2023certifiably}, and correctness certificates and estimation contracts state when an estimate is near the truth~\cite{talak2023certifiable,carlone2023estimation}.
Verification propagates camera-pose or image-transformation sets through rendering and networks~\cite{ji2025abstract,balunovic2019certifying}: Durand et al.~\cite{durand2026lipschitz} verify classifiers under homography perturbations, and Ladner et al.~\cite{ladner2026perception} certify a known target's pose by reachability.
Smoothing over camera motions certifies perception models with high probability~\cite{hu2022robustness}.
Selective prediction trades coverage for risk~\cite{chow1970optimum,geifman2017selective,angelopoulos2025ltt}.
Conformal tests accept or reject place-recognition matches~\cite{sier2026safevpr}, and integrity monitoring bounds pose errors by protection levels~\cite{bruvik2026protection}.
We bound a two-view estimate's pixel error from its own matches, or abstain.

\paragraph{Benchmarks.}
The HPatches~\cite{balntas2017hpatches} reference homographies are themselves estimated~\cite{mikolajczyk2005performance}, pseudo ground truth changes relocalisation rankings~\cite{brachmann2021limits}, and HEB uses structure-from-motion references~\cite{barath2023large}.
Synthetic warps give exact references~\cite{detone2016deep,nguyen2018unsupervised,cao2022iterative}, and HPatches-Exact applies them to the real HPatches images (\cref{sec:exp-data}).

\section{Problem and certificate semantics}\label{sec:problem}
A pair of images yields $N$ inlier matches $(x_{1n},x_{2n})$ and an estimate $\hat H$ of the true homography $\Hstar$.
Under noise semantics~\Sone, the source points $x_{1n}$ are exact and the observed targets are $x_{2n}=\pi(\Hstar\xt_{1n})+\delta_n$,
with $\xt$ in homogeneous coordinates and $\pi$ the perspective division.
Errors in $x_{1n}$ are therefore part of $\delta_n$, whose bound we calibrate (\cref{sec:calib}).
With $\hstar_3$ the third row of $\Hstar$, the premise at tolerance $\tau$ is
\begin{equation}\label{eq:problem-premise}
  \Prem{\tau}:\quad \hstar_3\!\cdot\!\xt_{1n}>0\ \ \text{and}\ \ \infnorm{\delta_n}\le\tau\quad\text{for all } n .
\end{equation}
The bounded-error set $\Pt$ (also $\Pset{\tau}$) contains every homography, up to positive scale, that explains the data,
\begin{equation}\label{eq:problem-set}
  \Pt=\bigl\{H:\ h_3\!\cdot\!\xt_{1n}>0,\ \infnorm{\pi(H\xt_{1n})-x_{2n}}\le\tau\ \ \forall n\bigr\},
\end{equation}
and the certificate of an estimate is its largest error over this set at the four corners $c_m$ of image~1:
\begin{equation}\label{eq:problem-cert}
  \cert(\hat H)=\sup_{H\in\Pt}\ \max_{m,j}\ \bigl|\pi_j(H\tilde c_m)-\pi_j(\hat H\tilde c_m)\bigr| .
\end{equation}
Under $\Prem{\tau}$, $\Hstar\in\Pt$, so every issued certificate bounds its estimate's actual max-corner error.
Every homography in $\Pt$ could be the true one, so no smaller bound is sound.

\paragraph{Certify or abstain.}
We abstain when $N<8$, when a linear program (LP) proves $\Pt$ empty (a refusal, which refutes $\Prem{\tau}$), when a corner
depth is not certified positive (a vacuous corner, \cref{prop:ranges}) or when an LP ends undecided (\cref{sec:exact}).

\paragraph{Metrics.}
The certified ratio cr@$t$ is the fraction of all evaluation pairs certified to at most $t$\,px, with abstentions counted as failures.
We also report the abstention rate and the median issued certificate.
The premise rate is the fraction of pairs whose reference homography satisfies $\Prem{\tau}$; we report it over all pairs ($N<8$
counted as failures), over pairs with $N\ge8$ and over issued certificates.
A secondary metric is the area-AUC@3/5/10~\cite{sun2021loftr} of the certified mean-corner $\ell_2$ bound, which need not be attained.

\paragraph{Coordinates and camera shake.}
We compute in Hartley coordinates~\cite{hartley1997defense}: $X_n=T_1\xt_{1n}$ and $y_n=s_2x_{2n}+t_2$, where $T_1$ centres the
$x_{1n}$ and $T_2$ (scale $s_2$, shift $t_2$) comes from the observed $x_{2n}$.
Neither similarity rotates, so the pixel box of \cref{eq:problem-premise} maps exactly to a box of half-width $\tau'=s_2\tau$.
Camera shake needs no model: it is part of $\Hstar$.

\section{From pixel noise to the certificate}\label{sec:exact}
The noise propagates from the pixel box to the certificate through three set representations of data-driven
reachability~\cite{alanwar2021data,alanwar2023data,xie2026perturbation}.
Proofs are in the supplementary material.

\paragraph{Three set representations.}
A matrix zonotope (MZ) with centre $C$ and generators $G_1,\dots,G_p$ is
$\langle C,\{G_i\}\rangle=\{C+\sum_i\eta_iG_i:\ \eta\in[-1,1]^p\}$~\cite{althoff2010reachability,althoff2011analyzing}.
A constrained matrix zonotope (CMZ) $\langle C,\{G_i\},\Xi\rangle$ keeps only the coefficients in a set $\Xi\subseteq[-1,1]^p$, given by
linear equalities $\sum_i\eta_iA^{(i)}_{\mathcal N}=B_{\mathcal N}$ in Alanwar et al.~\cite{alanwar2023data} and by a rank constraint here.
A null-space matrix zonotope (NMZ)~\cite{xie2026perturbation} over-approximates a CMZ by a zonotope in coordinates of the null space of its
constraint, lifted back to matrices, so that it has as many generators as that null space has dimensions.

\paragraph{Noise to design.}
Let $h\in\R^9$ stack the rows $h_1,h_2,h_3$ of the normalised homography $\Hn=T_2HT_1^{-1}$, written $H$ when applied to $X_n$ or $C_m$.
Under $\Prem{\tau}$ the observed target is $\tilde y_n=\tilde y^\star_n+\tau'(\eta^\star_{n1}e_1+\eta^\star_{n2}e_2)$ with
$\eta^\star\in\cube=[-1,1]^{2N}$, and the block $\Ahat_nh=[\tilde y_n]_\times HX_n$ of the DLT design matrix $\Ahat$ is linear in
$\tilde y_n$, so
\begin{equation}\label{eq:design-mz}
\Ahat=A^\star+\E(\eta^\star),\qquad \E(\eta)=\textstyle\sum_{n,k}\eta_{nk}G_{n,k},
\end{equation}
with the generators $G_{n,k}h=\tau'[e_k]_\times HX_n$.
The noise-free design matrix $A^\star$ therefore lies in the MZ $\langle\Ahat,\{-G_{n,k}\}\rangle$, whose $2N$ generators depend only on $X_n$ and $\tau'$.

\paragraph{Consistency.}
$A^\star$ has the null vector $\hstar$, so $\eta^\star$ lies in $\Xi=\{\eta\in\cube:(\Ahat-\E(\eta))h=0\text{ for some }h\neq0\}$, and the
MZ matrices with a null vector form the CMZ $\langle\Ahat,\{-G_{n,k}\},\Xi\rangle$.
The pixel box of each inlier gives four rows $\pm(h_j\!\cdot\!X_n-y_{nj}\,h_3\!\cdot\!X_n)-\tau'\,h_3\!\cdot\!X_n$, $j=1,2$, of
$\M\in\R^{4N\times9}$.

\begin{theorem}[Exact bounded-error set]
Let the $x_{1n}$ not all be collinear.
(a)~$H\in\Pt$ if and only if $h_3\!\cdot\!X_n>0$ for all $n$ and $\M h\le0$.
(b)~Every $H\in\Pt$ has $h_{33}>0$; in the gauge $h_{33}=1$, $\Pt$ is the polytope $\Pone=\{h:\M h\le0,\ h_{33}=1\}$ in 8 unknowns
without its points of zero depth.
(c)~$\Pt$ is exactly the set of positively oriented null vectors ($h_3\!\cdot\!X_n>0$ for all $n$) of the constrained matrix zonotope
$\{\Ahat-\E(\eta):\eta\in\Xi\}$.\label{thm:exact}
\end{theorem}

That $\Pt$ is polyhedral is classical~\cite{ke2007quasiconvex,milanese1982estimation}, and $\Pone$ is bounded (supplementary material).
Part~(c) links this polytope to matrix zonotopes.
The coefficient set $\eta(\Pt)$ of the CMZ has dimension at most eight, the nullity of the linearised constraint~\cite{xie2026perturbation},
and $h$ is its null-space coordinate, so the LPs below are those of an NMZ in eight unknowns, not in the $2N$ noise coefficients.

A corner coordinate $\pi_j(HC_m)=h_j\!\cdot\!C_m/h_3\!\cdot\!C_m$, with $C_m=T_1\tilde c_m$, is linear-fractional in $h$, so the
transformation of Charnes and Cooper~\cite{charnes1962programming} turns its extremes into LPs.

\begin{proposition}[Exact corner ranges]
Under \cref{thm:exact}, let $\Pone\neq\emptyset$ and $\delta_m=\min_{h\in\Pone}h_3\!\cdot\!C_m$.
(i)~If $\delta_m>0$, the LPs $\max/\min\{h_j\!\cdot\!C_m:\M h\le0,\ h_3\!\cdot\!C_m=1\}$ bound $\sup/\inf_{H\in\Pt}\pi_j(HC_m)$, with
equality if $\Pone$ has a positive Chebyshev radius; if $\delta_m\le0$, corner $m$ is reported vacuous.
(ii)~With $L_{mj},U_{mj}$ the infimum and supremum of $\pi_j(H\tilde c_m)$ over $\Pt$ and $\hat p_{mj}=\pi_j(\hat H\tilde c_m)$, every
estimate has $\cert(\hat H)=\max_{m,j}\max(U_{mj}-\hat p_{mj},\,\hat p_{mj}-L_{mj})\ge\certmid=\max_{m,j}(U_{mj}-L_{mj})/2$, with
equality for the corner-midpoint homography $\Hmid$ when the four box centres are in general position.\label{prop:ranges}
\end{proposition}

For each $\tau$ this takes 21 LPs: one for feasibility and the Chebyshev radius, one positivity LP per corner and the 16 ranges.
We call this exact certifier the CMZ.
Unless stated otherwise, it issues $\Hmid$ with $\certmid$ at the lattice round-up of the calibrated $\hat\tau$ (\cref{sec:calib}).

\begin{namedthm}{Lemma~M}[Sound lattice round-up]
For $0<\tau_1\le\tau_2$, $\Pset{\tau_1}\subseteq\Pset{\tau_2}$.
Hence, with $\ceilG{\tau}$ the round-up of $\tau$ to the data-independent lattice $\G=\{1.02^j:j\in\mathbb{Z}\}$\,px, under
$\Prem{\tau}$ the certificate at $\ceilG{\tau}$ bounds the actual error of every $\hat H$ on its non-vacuous corners, and
$\Pr\big(\Prem{\ceilG{\hat\tau}}\big)\ge\Pr\big(\Prem{\hat\tau}\big)$ for any calibration rule with output $\hat\tau$.\label{lem:M}
\end{namedthm}

\paragraph{Design to null vector.}
Let $\Ahat=U\Sigma V^\top+\sigma_9u_9\hh^\top$ be the singular value decomposition with $\Sigma=\operatorname{diag}(\sigma_1,\dots,\sigma_8)$,
$\hh=v_9$ signed to a positive sum of inlier depths, $\hat H=\unvec(\hh)$ and $V=[v_1,\dots,v_8]$, and for $\eta\in\cube$ write $e=\E(\eta)\hh$, $F=\E(\eta)V$
and $W=U\Sigma-F$.

\begin{namedthm}{Lemma~E}[Exact null-vector expansion]
Let $\eta\in\cube$ with $\sigma_8>\norm{F}$ and let $\Ahat-\E(\eta)$ have a null vector $\bar h\neq0$.
Then $\hh^\top\bar h\neq0$, the null space is one-dimensional and $\bar h/(\hh^\top\bar h)=\hh+Vc(\eta)$ with
$c(\eta)=-W^{+}(\Ahat-\E(\eta))\hh=c_1+S_2+R_3$, where $c_1=\Sigma^{-1}U^\top e$.
The part $c_1+\sigma_9\Sigma^{-2}F^\top u_9$ is linear in $\eta$, so its image under $V$ is the zonotope with $2N$ generators
$d_i=V(\Sigma^{-1}U^\top G_i\hh+\sigma_9\Sigma^{-2}V^\top G_i^\top u_9)$, and the rest of $\ell^\top VS_2$ is a quadratic form
$\eta^\top Q_\ell\eta$ for each $\ell$.
The remainder obeys $\norm{R_3}\le\sigma_m^{-2}\norm F\,\big[(\sigma_m+\norm F)\norm{S_2}+\norm{\Sigma S_2}+\norm F(\norm{S_2}+\norm{c_1})\big]$
with $\sigma_m=\sigma_{\min}(W)\ge\sigma_8-\norm F$ (Weyl's inequality~\cite{weyl1912asymptotische}).\label{lem:E}
\end{namedthm}

The normalised null vector differs from $\hh$ by a part linear in the noise, which ranges over a zonotope, a quadratic part and
a remainder whose bound needs no condition number.
\Cref{lem:E} is the structured counterpart of the singular-subspace perturbation bounds of
Wedin and of Cai and Zhang~\cite{wedin1972perturbation,cai2018rate}.
Over the cube, $\sup_\eta\norm{F}\le\Fbar=\Fbar_1\tau$ and $\max_\eta|\eta^\top Q_\ell\eta|\le\qb(\ell)\propto\tau^2$, so the remainder bound gives $\rthree\propto\tau^3$, and the ratio
$\rho=\sigma_8/\Fbar$ falls as $\tau$ grows.

\paragraph{Null vector to pixel.}
At a corner $c$ with normalised form $C$, the coordinate $\pi_j(HC)=h_j\!\cdot\!C/h_3\!\cdot\!C$ has at $\hh$ the depth
$w_c=\hh_3\!\cdot\!C$, the value $\hat p_{cj}$ and the linearised functional $J_{cj}=(X_j-\hat p_{cj}X_3)/w_c$, where $X_j^\top h=(HC)_j$.
Let $\bar S_q=(\sum_{j\le8}\qb(v_j)^2)^{1/2}$ bound the quadratic part of $c(\eta)$.

\begin{theorem}[Closed-form MZ certificate]
Let $\Fbar\ge\sup_{\eta\in\cube}\norm{\E(\eta)V}$ and $\rho=\sigma_8(\Ahat)/\Fbar>1$, and at every corner let $w_c>0$ and
$\den_c=1-\beta_c/w_c>0$ with $\beta_c=\sum_i|X_3^\top d_i|+\norm{V^\top X_3}\bar S_q+\norm{X_3}\rthree$.
Then under $\Prem{\tau}$, for every corner $c$ and coordinate $j$, $|\pi_j(\Hstar\tilde c)-\pi_j(\hat H\tilde c)|\le r_{cj}(\tau)$ with
\begin{equation}\label{eq:rcj}
r_{cj}(\tau)=\frac{\sum_i|J_{cj}^\top d_i|+\qb(J_{cj})+\norm{J_{cj}}\,\rthree}{s_2\,\den_c},
\end{equation}
$r(\tau)=\max_{c,j}r_{cj}(\tau)$, and any estimate $\hat H'$ has actual max-corner error at most
$\max_{c,j}\big(r_{cj}(\tau)+|\pi_j(\hat H'\tilde c)-\pi_j(\hat H\tilde c)|\big)$.\label{thm:mz}
\end{theorem}

The numerator of \cref{eq:rcj} is the support function of the null-vector zonotope in the corner direction plus the second- and
third-order bounds, and the denominator accounts for the perspective division.
The noise propagates as
$\delta_n\in\tau[-1,1]^2\Rightarrow A^\star\in\langle\Ahat,\{-G_{n,k}\}\rangle\Rightarrow\hstar\propto\hh+V(c_1+S_2+R_3)\Rightarrow
\pi(\Hstar\tilde c)\in\pi(\hat H\tilde c)\pm r_c(\tau)$, with every step explicit in the generators that a reachability analysis propagates.
Everything in \cref{eq:rcj} except the scalings by $\tau$ is fixed by $(x_1,x_2)$: one singular value decomposition of $\Ahat$ gives
$\hh$, $V$ and the $d_i$, block $\ell_2$ bounds give $\Fbar_1$, and eigenvalue bounds of the quadratic forms $Q_\ell$ for
the eight corner functionals and the eight coordinates, the dominant cost, give $\qb$.
Then $r_{cj}(\tau)$ follows for every $\tau$ by scalar arithmetic, while the CMZ solves 21 LPs at each $\tau$.

\begin{namedrem}{Lemma~V}[A vacuous CMZ means abstain]
If $r(\tau)$ is finite, the exact corner box of $\Pt$ lies in the MZ box $\BMZ{c}=\pi(\hat H\tilde c)\pm r(\tau)$, also when the
MZ uses an inlier subset, and the four corners have positive depth on all of $\Pt$, so a vacuous CMZ has an unbounded MZ when $\Pt\neq\emptyset$.\label{rem:V}
\end{namedrem}

The MZ certificate cannot refute the premise: it is finite or abstains.
A refusal refutes the premise and a vacuous CMZ has an unbounded MZ (\cref{rem:V}), so the MZ can replace the CMZ only where an
LP is undecided, which on HPatches-Exact happens only for numerical reasons.

\paragraph{Two exact routes.}
Besides the LPs of \cref{prop:ranges}, the NMZ of~\cite{xie2026perturbation}, applied here, bounds the corner ranges: it takes the interval hull of the polytope in coordinates $x=Tc$, lifts it to the
eight-generator zonotope of homographies $\{\hat H+\unvec(VT^{-1}x)\}$ that contains $\Pt$, and evaluates the corners at its vertices, where
linear-fractional functions take their extreme values.
With the functionals $J_{cj}$ as basis $T$ it reproduces the exact corner box (median 1.003$\times$ the
exact certificate at the main rule's $\tau$ on the reference split), and in the parameter basis or the singular-vector basis of the
residual map it is 3.5--4.4$\times$ wider (supplementary material).

\paragraph{Numerics.}
All LPs run with $O(1)$ row scaling and presolve off.
Only the status optimal yields a value, an infeasible feasibility LP is a refusal, and any other status counts as undecided.
Every HPatches-Exact certificate of \cref{tab:main,tab:gtfloor} includes $3{\times}10^{-6}$\,px, the rounded-up largest gap between
rigorous and floating-point values (\cref{sec:exp-rigour}).

\begin{figure*}[t]
\centering
\includegraphics{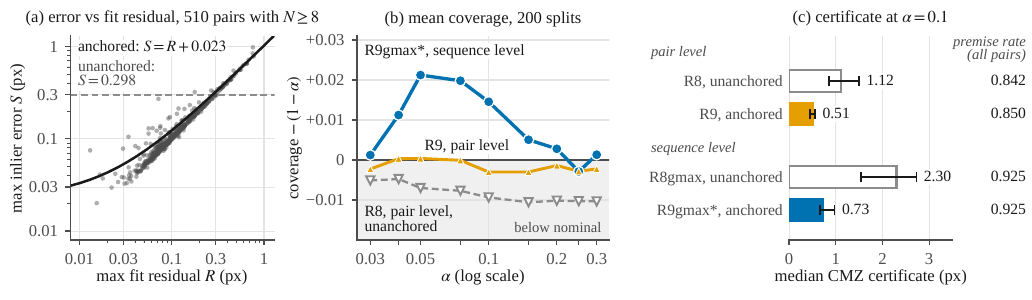}
\caption{%
Sequence-level calibration reaches its nominal level for $\alpha\le0.2$, and anchoring narrows the certificate at similar premise rates. (a)~Lines: 90th percentiles of $S-R$ (R9) and $S$ (R8) over the plotted pairs. (b)~Coverage: sequences whose pairs with $N\ge8$ all satisfy the premise (R9gmax), or such pairs (R9, R8). (c)~Medians, 5th--95th percentiles over splits; $N<8$ pairs count as failures. $^\ast$Main rule.
}
\label{fig:calib}
\end{figure*}
\section{Calibrating the premise}\label{sec:calib}
A certificate needs a $\tau$ under which the premise $\Prem{\tau}$ of a pair holds with a stated probability, and a pooled quantile of inlier errors controls only the fraction of inliers above $\tau$ (\cref{tab:main}, row~d).
As in Yang and Pavone~\cite{yang2023purse}, the score is a per-instance maximum, here a pair's maximum inlier error, calibrated by split conformal prediction~\cite{papadopoulos2002inductive,lei2018distribution}.
Unlike them, we calibrate on whole sequences~\cite{dunn2023distribution,lee2023hierarchical}, since the five pairs of a sequence share image~1, and anchor each pair's threshold on its fit residual.

\begin{theorem}[Premise calibration]
Let the reference have positive depth at the inliers of every pair, $S=\max_n\infnorm{\delta_n}$ be a pair's error \wrt this reference, $R$ its maximal residual to its own final DLT fit and $Z=S-R$, all computed by one fixed procedure for every pair, with ties broken by an independent random permutation.
(a)~If $J$ calibration pairs and a new pair are exchangeable, $\kalpha=\lceil(J+1)(1-\alpha)\rceil$ and $\hat\tau=S_{(\kalpha)}$ ($\hat\tau=+\infty$, no certificate, if $\kalpha>J$), then $\Pr(S_{J+1}\le\hat\tau)\ge\kalpha/(J+1)\ge1-\alpha$ (R8).
The reference then lies in $\Pset{\hat\tau}$ with this probability, and the new pair's certificate bounds its corner error against the reference.
(b)~The same holds for the residual-anchored threshold $\tau_{J+1}=R_{J+1}+Z_{(\kalpha)}$ (R9).
(c)~If instead the calibration sequences and a new sequence are exchangeable as units, with arbitrary dependence within a sequence, $g$ counts the calibration sequences that have a pair with $N\ge8$ and $\kalpha=\lceil(g+1)(1-\alpha)\rceil$, let $\hat q$ be the $\kalpha$-th smallest of their maxima of $Z$ over pairs with $N\ge8$ (R9gmax).
Then, with probability at least $1-\alpha$, every pair with $N\ge8$ of the new sequence satisfies its premise at $\tau=R+\hat q$.
One uniformly drawn pair with $N\ge8$ per sequence (R9gsub, the subsampling rule of~\cite{dunn2023distribution}) gives the same bound for a uniformly drawn pair with $N\ge8$ of the new sequence.
Both give $\hat q=+\infty$ unless $g\ge1/\alpha-1$.
All bounds hold after the round-up to $\G$ (\cref{lem:M}).\label{thm:calib}
\end{theorem}

With $S$ for $Z$ and $\tau=\hat q$, part~(c) gives the unanchored sequence-level rule R8gmax.

\begin{namedrem}{Remark~R}[Residual anchoring never refuses]
If the depths $h^{\mathrm{est}}_3\!\cdot\!\xt_{1n}$ of the pair's final DLT fit $\Hest$ have one sign over the inliers and $q\ge0$, then $\Hest$, signed to positive depths, lies in $\Pset{R}\subseteq\Pset{R+q}\subseteq\Pset{\ceilG{R+q}}$: a certifier at $\tau=R+q$ never refuses and abstains only for $N<8$, a vacuous corner or an undecided LP.\label{rem:R}
\end{namedrem}

With an exact reference and sub-pixel refinement, the 95th percentile of $Z$ is 0.038\,px, against 0.95\,px without refinement. So $\hat q$ is small, and the anchored threshold $\tau=R+\hat q$ follows each pair's noise, while an unanchored rule gives every pair the same quantile of $S$ (\cref{fig:calib}a).

Sequence-level calibration reaches its nominal level for $\alpha\le0.2$ (\cref{fig:calib}b).
At $\alpha=0.1$ (means over splits), R9gmax holds the premise for every $N\ge8$ pair in 0.915 of the sequences, against 0.918 expected for exchangeable sequences ($34/37$ at $g=36$ and $33/36$ at $g=35$), and R9gsub covers 0.917 of the $N\ge8$ pairs per sequence.
Under sequence-level splits, \cref{thm:calib} gives pair-level rules no guarantee: R9 reaches 0.897 over $N\ge8$ pairs, against 0.901 expected for exchangeable pairs, and R8 falls 0.005--0.011 below $1-\alpha$ at every $\alpha$.
At similar median premise rates over all pairs, anchoring cuts the median certificate (\cref{fig:calib}c) from 1.12 (R8, 0.842) to 0.51\,px (R9, 0.850) and from 2.30 (R8gmax) to 0.73\,px (R9gmax, both 0.925).

\section{Silent failures and two safeguards}\label{sec:failure}
A certificate fails silently when it is issued and its box misses the true corners.
No sound test on the data alone detects a violation that a homography explains (\cref{prop:nodata}), the two-view case of undetectable faults in integrity monitoring~\cite{bruvik2026protection}.
An independent sensor can detect it: the gated hull of \cref{thm:hull} is sound if either premise holds.

\begin{proposition}[No sound test on the data alone beats the emptiness test]
(a)~A test that sees only $(x_1,x_2,\tau)$ and never alarms under $\Prem{\tau}$, for any positively oriented truth $\Hstar$ (no motion prior), alarms only if $\Pt=\emptyset$.
(b)~A global shift $x_{2n}\mapsto x_{2n}+s$ moves every corner range by $s$ without changing the refusal decision; if the clean premise held, every shift with $\infnorm{s}>2\,\certmid$ makes the CMZ fail silently.\label{prop:nodata}
\end{proposition}

\begin{namedthm}{Proposition~W}[Inflated tolerance]
If $\Hstar$ has positive depth at the inliers, a violation moves every point by at most $\lambda\tau$ and the base noise is $\muz=\max_n\infnorm{\delta_n}\le(\kappa-\lambda)\tau$, the exact corner box of $\Psub{\kappa\tau}(x_2)$ contains the true corners; under $\Prem{\tau}$ this holds for every $\lambda\le\kappa-1$.\label{prop:W}
\end{namedthm}

\begin{theorem}[Sensor hull, sound if either premise holds]
Let a sensor tube (a gyroscope's rotation bound widened by a parallax allowance) give boxes $\Bg{n}$ at the inliers and $\Bg{c}$ at the corners, $\Pgc$ state that the $\Bg{c}$ contain the true corners at positive depth and $\Pg$ that all its boxes contain the true points.
Let $\Ucal_c$ be the box hull of $\Bg{c}$ and the CMZ box, which is empty if the CMZ refuses; if the CMZ is undecided or vacuous, use $\BMZ{c}$ when the MZ is finite and issue nothing when it is not.
If $\Prem{\tau}$ or $\Pgc$ holds, every issued $\Ucal$ contains the true corners.
Issued only when some $H\in\Pt$ maps the inliers and corners into their boxes (gated hull), $\Ucal$ keeps this guarantee, and an alarm proves $\Prem{\tau}\wedge\Pg$ false.\label{thm:hull}
\end{theorem}

We inject violations V1--V6 of size $\lambda\tau$ into three groups of pairs whose clean premise holds (supplementary material).
Up to $2\tau$, the CMZ alone fails silently in 19--46\,\% of the cases, while the MZ and the CMZ inflated to $\kg\tau$ (2.4--2.9$\tau$, the MZ's width) have no failure.
\Cref{prop:W} proves this for the inflated CMZ when $\lambda\le\kg-1=1.4$--1.9, and the rest is an empirical margin.
Under sensor faults independent of the vision violations, the gated hull fails silently in 0.21\,\% of 91{,}964 evaluations.
A fault common to sensor and image, built to falsify both premises, passes the gate and fails silently in 44 of 48 cases.

We therefore report every CMZ certificate as conditional on its calibrated premise.
We keep the emptiness test for unanchored tolerances and in the sensor gate, since anchored rules never refuse (\cref{rem:R}).
With an independent sensor we add the gated hull.
Without one, the CMZ at $\kappa\tau$ with $\kappa\ge\lambda_{\max}+1$ covers violations up to $\lambda_{\max}\tau$ under $\Prem{\tau}$ (\cref{prop:W}), and the MZ's margin is empirical.

\begin{table*}[t]
\centering\footnotesize\setlength{\tabcolsep}{3.0pt}
\caption{%
The residual-anchored sequence-level rules (g, h) certify more pairs at narrower certificates than the pooled (d) and pre-registered (e) rules, and, as \cref{prop:ranges} requires, no certificate in any row was violated under a true premise. Rows b to i are CMZ certificates and row j is the closed-form MZ certificate. Median [q05] over 200 sequence-level splits; abstentions count as failures. $\tilde\tau$: median calibrated $\tau$. Guar.\ (\cref{thm:calib}): exchangeable pairs (part b), or, by part (c), every (C3(a)) or a random (C3(b)) pair with $N{\ge}8$ of a new exchangeable sequence. $^{\star}$Main rule. $^{\dagger}$Empirical AUC of the uncertified estimate. $^{\ddagger}$At most 400 inliers. Bold: better of g and h. $^{\diamond}$Comparison baseline.
}
\label{tab:main}
\begin{tabular}{@{}cllcccccccccc@{}}
\toprule
 & Calibration rule & Guar. & $\tilde\tau$ & \multicolumn{3}{c}{Premise rate} & Abst. & \multicolumn{3}{c}{Certified ratio @ $t$\,px} & Median & Area-AUC \\
\cmidrule(lr){5-7}\cmidrule(lr){9-11}
 & & & px & all & $N{\ge}8$ & issued & \% & 3 & 5 & 10 & cert.\,px & @5\,/\,@10 \\
\midrule
a & ref1, RANSAC-DLT estimate, uncertified$^{\diamond}$ & -- & -- & -- & -- & -- & -- & -- & -- & -- & -- & 0.936\,/\,0.943$^{\dagger}$ \\
\midrule
\multicolumn{13}{@{}l}{\textit{SIFT, no sub-pixel refinement}} \\
b & RANSAC 3\,px; per-pair q90+0.1 & -- & 3.143 & 0.914\,[0.880] & 0.932 & 0.937 & 2.8 & 0.000 & 0.053\,[0.031] & 0.514 & 9.58 & 0.002\,/\,0.157 \\
c & RANSAC 1\,px; per-pair q90+0.1 & -- & 1.419 & 0.886\,[0.853] & 0.916 & 0.918 & 3.6 & 0.253 & 0.569\,[0.447] & 0.803 & 4.36 & 0.203\,/\,0.495 \\
\midrule
\multicolumn{13}{@{}l}{\textit{SIFT + forward-backward LK refinement, RANSAC 1\,px (ref1)}} \\
d & pooled q99.5+0.1$^{\diamond}$ & -- & 0.241 & 0.810\,[0.755] & 0.858 & 0.925 & 12.2 & 0.758 & 0.808\,[0.775] & 0.839 & 0.92 & 0.652\,/\,0.751 \\
e & per-pair q90+0.1 (pre-registered) & -- & 0.375 & 0.881\,[0.831] & 0.932 & 0.946 & 6.9 & 0.725 & 0.811\,[0.780] & 0.872 & 1.44 & 0.592\,/\,0.733 \\
f & R9, residual-anchored, $\alpha{=}0.1$ & pairs & 0.121 & 0.850\,[0.794] & 0.899 & 0.899 & 5.6 & 0.892 & 0.919\,[0.900] & 0.936 & 0.51 & 0.811\,/\,0.874 \\
g & R9gsub, one pair per seq., $\alpha{=}0.1$ & C3(b) & 0.126 & 0.872\,[0.786] & 0.922 & 0.922 & \textbf{5.6} & \textbf{0.886} & \textbf{0.917}\,[0.897] & \textbf{0.933} & \textbf{0.54} & \textbf{0.799}\,/\,\textbf{0.867} \\
h & R9gmax, seq.\ maximum, $\alpha{=}0.1^{\star}$ & C3(a) & 0.172 & \textbf{0.925}\,[0.897] & \textbf{0.982} & \textbf{0.982} & \textbf{5.6} & 0.861 & 0.897\,[0.875] & 0.925 & 0.73 & 0.752\,/\,0.842 \\
\midrule
\multicolumn{13}{@{}l}{\textit{ref1 under camera shake, $\bar\theta{=}2^\circ$ per axis (re-calibrated)}} \\
i & R9gmax, seq.\ maximum, $\alpha{=}0.1^{\star}$ & C3(a) & 0.154 & 0.922\,[0.894] & 0.985 & 0.985 & 6.1 & 0.875 & 0.911\,[0.892] & 0.925 & 0.64 & 0.774\,/\,0.854 \\
\midrule
\multicolumn{13}{@{}l}{\textit{ref1, closed-form MZ certificate (Thm.~2; no LP)}$^{\ddagger}$} \\
j & MZ of $\hat H_{\mathrm{est}}$ at row e's $\tau$ & -- & 0.375 & 0.881\,[0.831] & 0.932 & 0.932 & 5.8 & 0.306 & 0.674\,[0.561] & 0.833 & 3.58 & 0.268\,/\,0.550 \\
\bottomrule
\end{tabular}

\end{table*}
\begin{table*}[t]
\centering\footnotesize\setlength{\tabcolsep}{2.6pt}
\caption{%
With the original HPatches pairs and references, the CMZ certifies 5.6\,\% of the pairs to within 5\,px, against 60.6\,\% on HPatches-Exact without and 81.9\,\% with sub-pixel refinement. Reference split, 360 pairs (pair-max err.: all pairs with $N{\ge}8$). Reference, second frame and SIFT upsampling ($u$) change together. Bold: best values. $^{\diamond}$Comparison baseline. $^{\star}$Main rule. $^{a}$Per-type $\tau$ (i\_\,/\,v\_).
}
\label{tab:gtfloor}
\begin{tabular}{@{}llccccccc@{}}
\toprule
Reference & Matching; rule & Pair-max err. & $\tau$ & Premise & Certified ratio & Median & Cert.\ AUC & Emp.\ AUC of $\hat H$ \\
 & & q50\,/\,q90 px & px & all\,/\,$N{\ge}8$ & @3\,/\,5\,/\,10 & cert.\,px & @5\,/\,10 & @5\,/\,10 \\
\midrule
HPatches$^{\diamond}$ & SIFT$_{u2}$, 1\,px; per-pair & 1.29\,/\,2.83 & 2.63\,/\,3.85$^{a}$ & 0.914\,/\,0.945 & 0.000\,/\,0.056\,/\,0.353 & 12.33 & 0.007\,/\,0.122 & 0.733\,/\,0.828 \\
HPatches$^{\diamond}$ & SIFT$_{u2}$, 3\,px; per-pair & 2.85\,/\,3.88 & 3.69\,/\,5.20$^{a}$ & 0.928\,/\,0.954 & 0.000\,/\,0.025\,/\,0.283 & 14.41 & 0.000\,/\,0.061 & 0.764\,/\,0.851 \\
\midrule
HPatches-Exact & SIFT$_{u1}$, 3\,px; per-pair & 2.65\,/\,3.04 & 3.250 & 0.936\,/\,0.955 & 0.000\,/\,0.044\,/\,0.525 & 9.56 & 0.001\,/\,0.146 & 0.873\,/\,0.917 \\
HPatches-Exact & SIFT$_{u1}$, 1\,px; per-pair & 0.98\,/\,1.33 & 1.416 & 0.889\,/\,0.920 & 0.261\,/\,0.606\,/\,0.836 & 4.07 & 0.218\,/\,0.516 & 0.866\,/\,0.903 \\
HPatches-Exact & SIFT$_{u1}$+LK, 1\,px; per-pair & 0.10\,/\,0.30 & 0.391 & 0.892\,/\,0.936 & 0.750\,/\,0.819\,/\,0.892 & 1.44 & 0.597\,/\,0.746 & 0.944\,/\,0.948 \\
HPatches-Exact & SIFT$_{u1}$+LK, 1\,px; R9gmax$^{\star}$ & 0.10\,/\,0.30 & $\tilde\tau$ 0.161 & 0.919\,/\,0.965 & \textbf{0.892}\,/\,\textbf{0.928}\,/\,\textbf{0.942} & \textbf{0.64} & \textbf{0.781}\,/\,\textbf{0.863} & 0.944\,/\,0.948 \\
\bottomrule
\end{tabular}

\end{table*}
\section{Experiments on HPatches-Exact}\label{sec:exp}

\subsection{HPatches-Exact and the pipeline}\label{sec:exp-data}
HPatches-Exact has exact references and keeps the real image~1 of each HPatches sequence~\cite{balntas2017hpatches} and its viewpoint distribution.
It contains the 540 pairs $(1,k)$, $k=2,\dots,6$, of the 108 sequences of the LoFTR protocol~\cite{sun2021loftr} (52 illumination i\_, 56 viewpoint v\_).
We resize image~1 to a short side of 480\,px and warp it into image~2 by the resized HPatches homography with gain and gamma changes (v\_) or by a seeded small homography with the warped low-pass ratio field of the real illumination pair (i\_).
A ramp test over 840 exact homographies finds a largest source-position error of $1.03{\times}10^{-11}$\,px.
The supplementary material gives the construction, seeds and scripts.

The certifier receives the inliers of a pipeline that uses no ground truth: SIFT~\cite{lowe2004distinctive} with upsampling~1, mutual nearest neighbours with ratio test 0.8, 4-point normalised-DLT RANSAC~\cite{fischler1981random,hartley1997defense} at 1\,px, Lucas-Kanade (LK) refinement~\cite{lucas1981iterative} with a forward-backward check and a validity rule that uses the RANSAC homography, and a second RANSAC at 1\,px (ref1).
Without refinement we keep the RANSAC inliers at 1\,px (raw1) or 3\,px (raw3).
Each of 200 stratified sequence-level splits calibrates on 36 sequences (17 i\_, 19 v\_) and evaluates on 72 (360 pairs).
We repeat the evaluation on 1000 fresh splits (re-partitions of the same 108 sequences) and use one reference split (seed 7007) for per-pair analyses and the exact verification.

\subsection{Main results}\label{sec:exp-main}
The main rule R9gmax at $\alpha=0.1$ certifies 89.7\,\% of all evaluation pairs to within 5\,px at a median certificate of 0.73\,px (\cref{tab:main}, row~h).
The premise holds for 0.925~[0.897] of all pairs and for at least 0.9 of them in 94.5\,\% of the splits.
The rule never refuses (\cref{rem:R}).
All of its 5.6\,\% abstentions are v\_ pairs with $N<8$ (10.8\,\% of the v\_ pairs), and over the issued certificates the premise rate is 0.982~[0.953].
Viewpoint pairs with few inliers dominate the upper tail of its certificates (mean 2.27\,px, median 0.73\,px).

Among the anchored rules, a stronger guarantee (column Guar.) comes with a wider certificate: R9 (row~f, 0.51\,px) has no sequence-level guarantee, R9gsub (row~g, 0.54\,px) covers a random $N\ge8$ pair of a new exchangeable sequence, and R9gmax (row~h) covers every such pair.

The per-pair rule we pre-registered (row~e: $\tau$ is the 90\,\% quantile of the calibration scores plus 0.1\,px) misses its target of 0.9 over all pairs (0.881) and reaches it over pairs with $N\ge8$ (0.932) and over issued certificates (0.946).
We fixed the main rule after this miss and before the evaluation reported here.
The per-pair rule certifies 0.811~[0.780] within 5\,px at a median of 1.44\,px.

Sub-pixel refinement is necessary.
Without it, the per-pair maximum inlier error $S$ grows from 0.10/0.30\,px to 0.98/1.33\,px (q50/q90, \cref{tab:gtfloor}), and the per-pair rule's cr@5 falls from 0.811 to 0.569 (median 4.36\,px, raw1, row~c).

No certificate was violated under a true premise in any row, rule or split (\cref{prop:ranges}), and exact arithmetic places the reference corners inside the box of all 231{,}637 certificates with a true premise on the $\tau$ lattice.
Under a false premise, certificates failed silently (\cref{sec:failure}): 796 times over the 200 splits with the per-pair rule, 125 with the main rule.

The closed-form MZ certificate (\cref{thm:mz}, row~j, \cref{fig:teaser}d) is 2.4--2.6$\times$ wider than the CMZ certificate and adds certificates to row~e only where the CMZ refuses.
We compute it for the RANSAC-DLT estimate at row~e's $\tau$ on a seeded subsample of at most 400 inliers, sound because the premise holds for every subset.

Camera shake does not degrade the certificate.
We rebuild all 540 pairs with a random camera rotation, uniform in $[-2^\circ,2^\circ]^3$ and unknown to the certifier, and re-calibrate.
The premise holds for 0.922~[0.894] of all pairs under the main rule (row~i), which certifies 0.911 within 5\,px at a median of 0.64\,px.
The refined inlier errors are unchanged (q90 of $S$: 0.298\,px in both builds).

\subsection{The reference is part of the certificate}\label{sec:exp-ref}
With the original HPatches pairs and references (SIFT at upsampling~2, $\tau$ per type), the same certifier certifies 5.6\,\% of the pairs to within 5\,px at a median certificate of 12.33\,px.
On the HPatches-Exact pairs of the same split it certifies 81.9\,\% (1.44\,px) with the per-pair rule and 92.8\,\% (0.64\,px) with the main rule (\cref{tab:gtfloor}).
Our pipeline and main rule certify 0.0\,\% of the original pairs (17.57\,px).
With fitted references on real frames of a calibration board, they certify the board region of every precisely referenced pair within 5\,px, at a median of 0.46\,px (supplementary material).

\subsection{Numerical rigour}\label{sec:exp-rigour}
Exact rational arithmetic confirms the floating-point certificates of all 1{,}201 splits.
We verify all 307{,}165 LPs of the reference split, with 56 refusals proven by Farkas certificates and 14{,}637 strict-feasibility proofs that make the ranges exact (\cref{prop:ranges}).
The largest gap between rigorous and floating-point values of the ref1 per-pair, R9gsub and R9gmax certificates is $2.4{\times}10^{-11}$\,px there, and on the other 1{,}200 splits these gaps are at most $1.5{\times}10^{-10}$\,px.
The largest gap overall, $2.79{\times}10^{-6}$\,px on one raw1 certificate of 350{,}807\,px, sets the margin added in \cref{sec:exact}, which changes no premise, certified-ratio, abstention or violation cell.
Row~j, the original-HPatches rows of \cref{tab:gtfloor} and the experiments of \cref{sec:failure} lie outside this verification.

\section{Limitations and conclusion}\label{sec:concl}

HPatches-Exact warps image~1 into image~2, so its pairs have no parallax, occlusion, real exposure change or motion blur.
Our real frames with fitted references show a planar calibration board (supplementary material), so natural scenes with precise references are the next test.
The guarantee of \cref{thm:calib} is marginal over calibration draws and relative to the calibration reference, and assumes exchangeable sequences, which our type-stratified splits satisfy approximately.
A calibration is specific to its matcher, threshold, sensor and scene.
In the supplementary calibration study, the pair-level rule R8 at $\alpha=0.1$ held the premise for 0.750 of a new EuRoC sequence's pairs~\cite{burri2016euroc} (frames and pairs selected with ground truth) and for 0.066 when calibrated on synthetic pairs and evaluated on the original HPatches pairs.
With learned matchers and LK refinement, the CMZ certifies 0.936--0.953 of the HPatches-Exact pairs within 5\,px (supplementary material).
Calibration under distribution shift, for which Barber et al.~\cite{barber2023beyond} bound the coverage loss of conformal prediction, is open for our premise.
Our sensor results use a simulated gyroscope with one fixed parallax allowance (translation over depth $10^{-3}$), and a fault common to sensor and image passes the gate (\cref{sec:failure}), so the next experiment needs a real gyroscope.
Viewpoint pairs with few inliers, where the fixed $17\times17$ LK window loses points under strong perspective or scale change, cause all abstentions of the main rule (\cref{sec:exp-main}), and scale-adaptive matching is the remedy to test.
Relative pose has a nonconvex bounded-error set, and perturbation theory gives the certificate: \cref{lem:E} applies to the eight-point design, and a Wedin-type bound on the left null vector bounds the translation direction, conditional on an assumed premise and a test-certified chirality branch.
A finite certificate needs $\rho>1$, which holds only if no homography explains the matches within $\tau$.
In simulation it becomes informative from $\rho\approx6$ (supplementary material).

We certify a homography estimated from generic matches with an exact pixel bound, or abstain.
The bound follows from exact corner ranges of the bounded-error set, under a premise calibrated on held-out sequences and anchored on each pair's fit residual.
This set is the set of positively oriented null vectors of a constrained matrix zonotope, and the exact expansion of that null vector gives a second, wider certificate in closed form.
A system can then accept the estimate with a known bound or reject the pair.

\label{endofbody}%

\section*{LLM Usage Statement}
We used the large language model Claude (Anthropic), through the Claude Code assistant, in the research and in the writing of this paper.
The tool edited and refined content produced by the authors in four parts of the work: the text of the paper, the experiments, the figures and the research ideas.
For the text this covers language and structure.
For the experiments it covers design, execution and the analysis of results, and for the ideas it covers hypotheses, claims and conclusions.
The tool generated two parts, the code and the discussion of related work with its citations, and the authors reviewed, edited and approved both.
For the data, the tool carried out multi-step tasks autonomously, with limited step-by-step direction from the authors: it built the HPatches-Exact benchmark and generated the synthetic data used in the experiments.
We also gave the full manuscript to Claude for reviewer-style feedback.
The authors take full responsibility for all submitted content.

{
    \small
    \bibliographystyle{ieeenat_fullname}
    \bibliography{refs}
}

\end{document}


\maketitle
\section*{How to read this supplement}
\addcontentsline{toc}{section}{How to read this supplement}

This supplement collects every theorem, proposition and lemma of the main text with complete proofs, together with the results that the
main text only names: the rigorous verification of the linear programs (Propositions V1--V6), the calibration propositions behind
Theorem~3, the sensor tube behind Theorem~4 (Proposition~G) and the relative-pose certificates (Theorem~5). Everything is written in one
notation (Section~\ref{sec:notation}). Section~\ref{sec:posthoc} reports the studies that were run after the results of the main text
were frozen. Appendix~\ref{app:oracle} lists every use of ground truth or simulator knowledge in the experiments, with its
role and its disclosure in the main text; Appendix~\ref{app:credits} lists which results are cited from prior work;
Appendix~\ref{app:data} gives the construction of HPatches-Exact, the calibration study that the main text quotes and every
calibration rule on both sets of splits.

\textbf{Pointers from the main text.} Where the main text refers to the supplementary material, the content is here:
\begin{itemize}
\item the proofs of its statements: Sections~\ref{sec:exact}, \ref{sec:mz}, \ref{sec:calib} and~\ref{sec:failure};
\item the boundedness of the gauge slice $\Pone$ (its Section~4): Theorem~1(b)(iv);
\item the null-space matrix zonotope and its measured widths (its Section~4): Remark~1.4 in Section~\ref{sec:thm1};
\item the stress tests (its Section~6): Section~\ref{sec:stress-main};
\item the construction, seeds and scripts of HPatches-Exact (its Section~7.1): Appendix~\ref{app:hpx} and the code archive;
\item the 1{,}000 fresh splits (its Section~7.1): Appendix~\ref{app:fulltables}, Tables~\ref{tab:full-orig} and~\ref{tab:full-fresh};
\item the calibration-board frames (its Sections~7.3 and~8): Section~\ref{sec:ph-board};
\item the calibration study and the learned matchers (its Section~8): Appendix~\ref{app:calstudy} and Section~\ref{sec:ph-matchers};
\item the relative-pose certificates and their simulation (its Section~8): Section~\ref{sec:pose}.
\end{itemize}

\textbf{Labels.} Results keep the names of the main text (Theorems~1, 3 and~4, Propositions~1, 2 and~W, Lemmas~M and~V, Remark~R), with
one exception: Theorem~2 of this supplement is the exact null-vector expansion, which the main text states as Lemma~E, and Theorem~2 of
the main text, the corner certificate, is Corollaries~2.1 and~2.5 here. Results that appear only here carry their own labels
(Theorems~5 and~6; Propositions~$1'$, 2.4, 7, C2, E, G, K, T and V1--V5; Lemmas~1.1, 2.2, 2.3, A, C, D, F, $F'$, S and~T;
Corollaries~2.1, 2.5, C2$'$, C4 and~V6; Algorithm~R). Propositions V1--V5 and Corollary~V6 are cited together as Propositions V1--V6
(Section~\ref{sec:rigour}); the violations V1--V6 of the stress tests (Section~\ref{sec:stress-main}) are a different object.
Three letters label two results each: Lemma~T (Section~\ref{sec:prop1}) and Proposition~T (Section~\ref{sec:pose}), Remark~R and
Algorithm~R, and Lemma~E of the main text and Proposition~E of Section~\ref{sec:pose}, which are unrelated.
Figures~S3 and~S4 and Tables~S3 to~S6 continue the numbering of the main text, which has Figures~1 and~2 and Tables~1 and~2; the
tables and figures of Section~\ref{sec:posthoc} are numbered P1, P2 and so on. Status
words: \emph{proven} (proof below), \emph{measured} (counts), \emph{sampled} (searched lower bounds),
\emph{oracle-assisted} (uses ground truth; evaluation only).

\textbf{Markers.}
\begin{itemize}
\item \textcolor{orange!70!black}{\textsf{Verifier correction}} boxes (VC1, VC2, \dots) mark every place where an independent verifier
  corrected a statement or a proof of the original derivation. The superscript \VC{VC$k$} points to the box.
\item \textcolor{red!60!black}{\textsf{Remaining gap}} boxes (G1 to G6) mark what is not proven, not verified in exact arithmetic,
  or holds only under an assumption that the data do not establish. The gaps G7 to G10 are closed or superseded; they have no box and
  are described in Section~\ref{sec:corrections}.
\item \textcolor{blue!50!black}{\textsf{Draft addition}} boxes (DA1, DA2, \dots) mark the statements and proofs added in the latest
  revision of this supplement, after the independent verification rounds: the boundedness of the gauge slice, the two inclusions of
  the null-vector identification, the exactness of the corner ranges whenever the bounded-error set is non-empty, the orientation and
  any-estimate form of the closed-form certificate, the uniform corner depth behind Lemma~V, the sequence convention of Theorem~3, the
  spread of the group rule's coverage, the sensor definitions of Theorem~4, the general-position condition of the corner-midpoint
  homography and the updated statements about row~j of Table~1 and about the gaps. An independent verifier reviewed them after they were written; its corrections
  are applied in the text and listed in Section~\ref{sec:review}. The superscript \DN{DA$k$} points to the box. DA10 has no box: it
  marks status lines and gap boxes that were updated, and Section~\ref{sec:corrections} describes it.
\end{itemize}
Section~\ref{sec:corrections} lists all corrections, gaps and draft additions in one place.

\textbf{Numbers.} Every number is copied from the frozen result files of the experiments, except those of the computations made for
this document: the corner-depth check reported under gap G2 (Section~\ref{sec:mz}), the closed-form Beta laws of Corollary~C2$'$
(Section~\ref{sec:calib}), the post-hoc checks of the independent review of the draft additions (Section~\ref{sec:review}), the
null-space matrix-zonotope comparison on HPatches-Exact in Remark~1.4, a later study of the matrix-zonotope certificate on all
inliers and of the covariance baseline (one ratio in Remark~1.4; the counts with distinct matches, the slope and the factors in
Section~\ref{sec:ph-baselines}; one row of Table~\ref{tab:ph-cost}) and the
post-hoc studies of Section~\ref{sec:posthoc} (baselines, the original HPatches pairs with the deployable pipeline, the ramp test
of the camera-shake builds, risk-coverage, a type-wise calibration, a numerical finding about warm-started LPs, harder synthetic second
frames, learned matchers, the exact verification of every frozen lattice certificate, the cost of the pipeline, image-based
references for the original pairs, real frames of calibration boards with tag references, and the main rule calibrated on fewer
sequences); every table and
figure of Section~\ref{sec:posthoc} carries the note ``post hoc: computed after the freeze''. These
start from the frozen inputs (some of them compute new image pairs, new matches or new references), except the calibration-board
study, which uses the recordings of two public data sets with the frozen pipeline, and the new LPs behind their reported numbers
carry no basis from one lattice point to the next (Section~\ref{sec:ph-numerics}); their uses of ground truth are listed
in Appendix~\ref{app:oracle} (row 45 for the checks of the review, rows 46--56 and 59 for the post-hoc studies, row 57 for the comparison of
Remark~1.4, row 58 for the later study). The CMZ certificates of HPatches-Exact and of the post-hoc studies are reported with the
$+3\times10^{-6}$\,px inflation of the main text (Section~4 there).

\ifauthornotes\fi

\textbf{Not included.} The minimax sandwich and the true-centred spectral certificate of the original-HPatches study (oracle-assisted
analysis quantities), a readout for the DLT solution of the perspective-$n$-point problem (not used), and the earlier results that
Theorem~2 builds on beyond what is restated in
Section~\ref{sec:mz} (the block structure of the quadratic forms is quoted as a computational structure only).

\tableofcontents

\section{Notation, conventions and map of results}\label{sec:notation}

\subsection{Notation}
One image pair is considered at a time. Symbols whose meaning is local to one section are listed with that section.

{\small
\begin{longtable}{@{}p{0.29\textwidth}p{0.66\textwidth}@{}}
\toprule
Symbol & Meaning \\ \midrule \endhead
\multicolumn{2}{@{}l}{\emph{Data, model, premise}}\\
$N$, $n=1,\dots,N$ & number and index of the final inliers of the pair (the certifier abstains for $N<8$) \\
$x_{1n},x_{2n}\in\R^2$ & source point in image~1 and observed target point in image~2 (pixels) \\
$\xt=(x^\top,1)^\top$ & homogeneous coordinates \\
$H\in\R^{3\times3}\setminus\{0\}$, $h_i^\top$ & a homography and its rows; homographies are taken up to positive scale \\
$h=\vect(H)\in\R^9$ & row-major vector $(h_1;h_2;h_3)$; $h_9=h_{33}$ \\
$\pi(y)=(y_1/y_3,\,y_2/y_3)$, $\pi_j$ & perspective division and its coordinates $j\in\{1,2\}$ \\
$H^\star$, $\delta_n$ & true homography; correspondence error $\delta_n=x_{2n}-\pi(H^\star\xt_{1n})$ (noise semantics \Sone: $x_{1n}$ exact) \\
$\Pi(\tau)$ & premise: $h^\star_3\!\cdot\!\xt_{1n}>0$ and $\|\delta_n\|_\infty\le\tau$ for all $n$ \\
$\Pt$ (also $\mathcal P(\tau)$) & bounded-error set $\{H:\ h_3\!\cdot\!\xt_{1n}>0,\ \|\pi(H\xt_{1n})-x_{2n}\|_\infty\le\tau\ \forall n\}$ \\
$S$, $R$, $Z=S-R$ & pair score $S=\max_n\|\delta_n\|_\infty$ (needs the reference); residual $R=\max_n\|x_{2n}-\pi(\Hest\xt_{1n})\|_\infty$ to the pair's own final DLT fit $\Hest$; excess \\
\multicolumn{2}{@{}l}{\emph{Normalised coordinates and the polytope}}\\
$T_1,T_2$ & Hartley similarities from the observed $x_{1n}$, $x_{2n}$: $T_i=\left[\begin{smallmatrix}s_iI_2&t_i\\0&1\end{smallmatrix}\right]$, no rotation \\
$X_n=T_1\xt_{1n}$, $y_n=s_2x_{2n}+t_2$, $\tau'=s_2\tau$ & normalised source points, targets, tolerance; centring: $\frac1N\sum_nX_n=e_3$ \\
$H_{\mathrm n}=T_2HT_1^{-1}$ & normalised homography (the subscript is dropped when no confusion arises); depths are unchanged: $h_{\mathrm n,3}\!\cdot\!X_n=h_3\!\cdot\!\xt_{1n}$ \\
$\M\in\R^{4N\times9}$, $\Kc=\{h:\M h\le0\}$ & the $4N$ cone rows $r_{n,i}$ of Theorem~1(a); polyhedral cone \\
$\Pone=\Kc\cap\{h_9=1\}$ & gauge slice (8 unknowns); a polytope by Theorem~1(b)(iv) \\
$c_m$, $C_m=T_1\tilde c_m$ & image-1 corners $m=1,\dots,4$; pixel convention $(0,0),(w{-}1,0),(0,h{-}1),(w{-}1,h{-}1)$ \\
$\delta_m$ & $\min_{h\in\Pone}h_3\!\cdot\!C_m$, the certified corner depth (Proposition~1) \\
$L_{mj},U_{mj}$ & exact infimum and supremum of $\pi_j(H\tilde c_m)$ over $\Pt$ (pixels) \\
$\hat H$, $\hat p_{mj}$ & an estimate (any $3\times3$ matrix) and its corner predictions $\pi_j(\hat H\tilde c_m)$ \\
$\cert(\hat H)$, $\cert_{\mathrm{mid}}$, $\Hmid$ & $\max_{m,j}\max(U_{mj}-\hat p_{mj},\hat p_{mj}-L_{mj})$; $\max_{m,j}(U_{mj}-L_{mj})/2$; corner-midpoint homography \\
$\G=\{1.02^j:j\in\mathbb Z\}$, $\ceilG{\tau}$ & data-independent lattice; $\min\{g\in\G: g\ge\tau\}$ \\
\multicolumn{2}{@{}l}{\emph{Matrix zonotopes (Section~\ref{sec:mz})}}\\
$\hat A\in\R^{3N\times9}$ & observed DLT design; block $n$: $\hat A_nh=[\tilde y_n]_\times HX_n$ \\
$G_i$, $p=2N$, $\E(\eta)=\sum_i\eta_iG_i$ & generators $G_{n,k}h=\tau'[e_k]_\times HX_n$ ($k=1,2$; one 3-row block each); perturbation \\
$\cube=[-1,1]^p$, $\Xi$, $\Xip$ & coefficient cube; CMZ coefficient set $\{\eta\in\cube:\exists h\ne0,\ (\hat A-\E(\eta))h=0\}$; coefficients of the positively oriented null vectors \\
$\sigma_i,u_i,v_i$; $U,\Sigma,V$; $\hh=v_9$ & SVD of $\hat A$; $U=[u_1..u_8]$, $\Sigma=\mathrm{diag}(\sigma_1..\sigma_8)$, $V=[v_1..v_8]$; unit centre $\hh$, signed to a positive sum of inlier depths \\
$e,F,W,W_0,\sigma_m,\Gamma,\Omega$ & $\E\hh$, $\E V$, $(\hat A-\E)V=U\Sigma-F$, $U\Sigma$, $\sigma_{\min}(W)$, $-W_0^\top F-F^\top W_0+F^\top F$, $(W^\top W)^{-1}$ \\
$\bar F,\bar e,\bar c_1,\bar r_3$, $\rho=\sigma_8/\bar F$ & cube-uniform bounds; readout ratio ($\rho>1$ is one of the validity conditions) \\
$\qb(\ell)$, $r_{cj}(\tau)$, $r(\tau)$ & cube bound of a quadratic form; MZ corner-coordinate radii and their maximum \\
\multicolumn{2}{@{}l}{\emph{Calibration (Section~\ref{sec:calib})}}\\
$J$, $g$, $\mathsf G_j$, $k_\alpha$ & number of calibration pairs; number of certifiable calibration sequences (those with a pair with $N\ge8$); sequence $j$; rank $\lceil(J{+}1)(1{-}\alpha)\rceil$ (pairs) or $\lceil(g{+}1)(1{-}\alpha)\rceil$ (sequences) \\
\multicolumn{2}{@{}l}{\emph{Failure theory (Section~\ref{sec:failure})}}\\
$\Pv$, $\Pgc$, $\Pgp$, $\Pg$ & vision premise ($H^\star\in\Pt$, i.e.\ $\Pi(\tau)$); sensor premise at corner level, at point level; $\Pg=\Pgc\wedge\Pgp$ \\
$B^{\mathrm g}_n$, $B^{\mathrm g}_c$, $B^{\mathrm{MZ}}_c$, $\Ucal$ & sensor boxes of inlier $n$ and corner $c$; MZ corner box $\pi(\hat H\tilde c)\pm r$; corrected hull \\
$\lambda$, $\kappa$, $\mu_0$ & violation size $\lambda\tau$; inflated tolerance $\kappa\tau$ (Prop.~W); maximal base noise $\max_n\|\delta_n\|_\infty$ \\
\multicolumn{2}{@{}l}{\emph{Relative pose (Section~\ref{sec:pose})}}\\
$E$, $\hat E$, $\Delta=\unvec(v)$ & essential matrix (unit Frobenius gauge), estimate, gauge perturbation \\
$\hat D_k$ ($k=0..3$), $\mathcal D^{(k)}$, $\mathcal D_1..\mathcal D_4$ & decompositions of $\hat E$; aligned decompositions of the true $E$ relative to $\hat D_k$; the four candidates of Theorem~5 \\
$\tw_n$, $\dpt^1_n$, $\dpt^2_n$ & twist and depth functions \\
$K$; $\mathsf K$ & number of tolerated \Pplus-violators; camera intrinsics \\
\bottomrule
\end{longtable}}

\textbf{Conventions.} Norms are Euclidean unless marked; $\|\cdot\|$ of a matrix is the spectral norm. A homography and all its
positive multiples are identified. ``LP safety rules'': rows scaled to $O(1)$; MILP presolve off; a value enters a certificate only on
solver status \emph{optimal}; status \emph{infeasible} of the feasibility LP is a refusal; any other status is \emph{undecided} and
yields no certificate; MILP values are dual bounds. Floating-point LP decisions are taken at face value in every statement below except
Section~\ref{sec:rigour}, which makes them rigorous for the frozen headline LPs. ``No certificate'' ($\hat\tau=+\infty$ of a calibration
rule, $N<8$, a vacuous corner, an undecided LP, an inapplicable MZ) is an abstention; a \emph{refusal} is the proof that $\Pt=\emptyset$.

\textbf{Terms of the experiments.} The \emph{frozen pipeline}, also called the \emph{deployable pipeline}, is the pipeline of
Section~7.1 of the main text: SIFT at upsampling~1, RANSAC at 1\,px, LK refinement and a second RANSAC at 1\,px, with no use of a
reference. \emph{Frozen} results, files and certificates are those behind the tables of the main text, and the \emph{deployable cache}
is the set of the pipeline's stored pair files. Its three inlier sets are \emph{ref1} (the inliers after refinement), \emph{raw1} and
\emph{raw3} (the RANSAC inliers at 1 and 3\,px before refinement). The pipeline ran on three \emph{builds} of HPatches-Exact: without
camera shake (the \emph{main build}) and with $1^\circ$ and $2^\circ$ of shake (Appendix~\ref{app:hpx}); Table~1 of the main text
uses the first and the last. The \emph{first HPatches-Exact build} is an earlier build of the same pairs whose validity rule used the
reference; the ramp test of the main text and several verifier corrections refer to it. The \emph{reference split} is the split with
seed 7007, and the \emph{200 splits} and the \emph{1{,}000 fresh splits} are those of Section~7.1 of the main text. The \emph{main
rule} is R9gmax at $\alpha=0.1$. The \emph{per-pair rule} is the pre-registered rule of Table~1 row~e, the 90th percentile of the
calibration scores $S$ plus 0.1\,px, and the \emph{pooled rule} of row~d is the 99.5th percentile of all calibration inlier errors
plus 0.1\,px; Section~\ref{sec:calib} defines R8, R9, R9gsub and R9gmax. A \emph{lattice item} is one pair with one inlier set at one
lattice value of $\tau$, and a \emph{cell} is one configuration that a table reports: a data set with a matcher or inlier set and a
rule.

\subsection{Map of results}\label{sec:map}
{\small
\begin{longtable}{@{}p{0.14\textwidth}p{0.44\textwidth}p{0.37\textwidth}@{}}
\toprule
Label & Statement & Status, checks; corrections (VC), gaps (G), draft additions (DA) \\ \midrule \endhead
Theorem 1 & exact linear description of $\Pt$; gauge, positivity, boundedness and closure of the gauge slice; $\Pt$ = positively oriented null vectors of the CMZ; nullity 8
 & proven; gauge lemma exact on 1,733/1,733 items; independent re-implementation of the polytope (gauge-free cone, second solver) reproduced every value; VC1, VC9, VC23; DA1, DA2, DA3 \\
Prop.~1 & exact corner ranges by Charnes--Cooper LPs; exact certificate of any estimate; minimax midpoint; vacuity; refutation
 & proven; exact rational verification of all 307,165 LPs of the reference split; VC13; DA3 (exactness whenever $\Pt\ne\emptyset$), DA4 (general position of the box centres) \\
Lemma M & monotonicity; sound round-up to $\G$; transfer of Theorem~3; loss bound
 & proven; 243,432 grid steps, 206,204 exact nestings; round-up loss re-run independently; VC8 \\
Remark R & residual-anchored rules never refuse & proven; exact on 2,581 pairs $\times$ 1,201 splits \\
Theorem 2, Cor.~2.1, 2.5 & Lemma~E and Theorem~2 of the main text. Closed-form MZ certificate: exact null-vector expansion, condition-number-free third-order bound, corner readout; main-text form (orientation, per coordinate, any estimate, inlier subsets)
 & proven (floating-point evaluation; identities checked numerically); VC2, G1, G2; DA5 \\
Lemma V & finite MZ $\Rightarrow$ exact box $\subseteq$ MZ box; uniform corner depth; a vacuous CMZ with $\Pt\ne\emptyset$ has an unbounded MZ
 & proven; 56,554/56,554 finite items nested, 47/47 vacuous items with an unbounded MZ; VC17; DA6 \\
Remark ($\rho$) & $\rho\le1$ makes the MZ readout vacuous; planar / pure rotation flagged & proven parts only; VC6 \\
Props.~V1--V6 & rigorous verification of float LP certificates & proven; G3 \\
Theorem 3 & split conformal on the per-pair maximum; residual anchoring; group versions with the certifiable-sequence convention; no-certificate condition
 & proven (verified line by line and numerically); VC10--VC12, G4; DA7 \\
Prop.~C2, Cor.~C2$'$, Cor.~C4 & spread of the coverage; the $k=g$ rule and its PAC reading; k-of-N and two-level premises & proven; DA8 \\
Prop.~2 & no sound data-only gate beats the emptiness test (no motion prior); global-shift equivariance & proven; 819/819 V1 cases; VC14 \\
Prop.~$1'$ & strongest gate with a motion prior; shift thresholds & proven; VC19 \\
Prop.~W & inflated tolerance; $\lambda\le\kappa-\mu_0/\tau$ & proven; VC18 (deployable range) \\
Prop.~G, Theorem 4 & sound gyroscope tube; sensor premises; gate; corrected and gated hull & proven; VC15--VC17, G5; DA9 \\
Theorem 5 & chirality-branch certificate (twist, flip, positivity tests) with Lemmas~D, C, F & proven, conditional on \Sone, \Pplus; VC3--VC5, VC20, G6 \\
Lemma A, Prop.~K, Lemma $F'$, Alg.~R, Prop.~E & four-decomposition consistency rule; k-of-N branch tests & proven; brute force 64/64, 288/288; VC21 \\
Prop.~7, Theorem 6 & k-of-N MILP and its LP relaxation; data floor (oracle analysis) & proven; VC7 \\
\bottomrule
\end{longtable}}

\section{Exact certificates}\label{sec:exact}

\subsection{The bounded-error set (Theorem 1)}\label{sec:thm1}

\begin{LEM}[1.1 (box transfer)\src{}]
For $p,p'\in\R^2$: $\|p-p'\|_\infty\le\tau$ if and only if $\|(s_2p+t_2)-(s_2p'+t_2)\|_\infty\le s_2\tau$.
\end{LEM}
\begin{proof}
$T_2$ acts on pixel coordinates as $p\mapsto s_2p+t_2$, so differences are scaled by $s_2>0$ coordinate-wise. (A rotation in $T_2$
would turn the box into a rotated box; this is why the Hartley transforms have none.)
\end{proof}

\begin{THM}[1 (exact bounded-error set; positively oriented null vectors of a constrained matrix zonotope)]\label{thm:1}
Let the $x_{1n}$ not all be collinear; equivalently, the $X_n$ span $\R^3$.
\begin{enumerate}[(a)]
\item \emph{Exact linear description}\src{}. For every $H$ and $n$, with $H$ in normalised coordinates,
\[
 h_3\!\cdot\!X_n>0\ \text{and}\ \|\pi(HX_n)-y_n\|_\infty\le\tau'
 \iff
 h_3\!\cdot\!X_n>0\ \text{and}\ r_{n,i}(h)\le0,\ i=1,\dots,4,
\]
where $r_{n,1}=h_1\!\cdot\!X_n-(y_{n1}+\tau')\,h_3\!\cdot\!X_n$, $r_{n,2}=-h_1\!\cdot\!X_n+(y_{n1}-\tau')\,h_3\!\cdot\!X_n$, and
$r_{n,3},r_{n,4}$ are the same with $(h_2,y_{n2})$. Moreover $r_{n,1}+r_{n,2}=-2\tau'h_3\!\cdot\!X_n$, so every $h\in\Kc$ has
$h_3\!\cdot\!X_n\ge0$, and $h_3\!\cdot\!X_n=0$ forces $HX_n=0$. Hence, as sets of rays, $\Pt=\Kc\cap\{h_3\!\cdot\!X_n>0\ \forall n\}$,
and by Lemma~1.1 the pixel premise box is exactly the normalised box.
\item \emph{Gauge, positivity, boundedness and closure}\src{}. Suppose
$e_3=\sum_n\lambda_nX_n$ with $\lambda_n\ge0$ (Hartley centring gives $\lambda_n=1/N$). Then
 (i) every $H\in\Pt$ has $h_{33}>0$, and $H/h_{33}\in\Pone$ has the same projections;
 (ii) if the $X_n$ with $\lambda_n>0$ span $\R^3$, every $h\in\Kc\setminus\{0\}$ has $h_{33}>0$;
 (iii) if $\Pone$ has a positive Chebyshev radius, its relative interior lies in $\Pt$ and $\Pone=\overline{\Pt\cap\{h_{33}=1\}}$;
 (iv)\DN{DA1} under the hypothesis of (ii), $\Pone$ is bounded, hence a polytope, and $\Pt\cap\{h_{33}=1\}$ is $\Pone$ without its
 points of zero depth ($h_3\!\cdot\!X_n=0$ for some $n$): this is the form of (b) in the main text;
 (v)\DN{DA3} if $\Pt\ne\emptyset$, then for every $h^0\in\Pt$ with $h^0_{33}=1$ and every $h^1\in\Pone$ the points
 $(1-t)h^1+th^0$, $0<t\le1$, lie in $\Pt$; hence $\Pone=\overline{\Pt\cap\{h_{33}=1\}}$ whenever $\Pt\ne\emptyset$, without the
 Chebyshev hypothesis of (iii).
\item \emph{CMZ identification}\DN{DA2}\src{}. With $\hat A$, $G_{n,k}$,
$\E$, $\cube$ and $\Xi$ as in Section~\ref{sec:notation}, block $n$ of $(\hat A-\E(\eta))h$ equals
$[\tilde y_n-\tau'\tilde\eta_n]_\times HX_n$ with $\tilde\eta_n=(\eta_{n1},\eta_{n2},0)^\top$, and
\[
 \Pt=\bigl\{h\ne0:\ h_3\!\cdot\!X_n>0\ \text{for all }n\ \text{ and }\ (\hat A-\E(\eta))h=0\ \text{for some }\eta\in\Xi\bigr\}:
\]
$\Pt$ is exactly the set of positively oriented null vectors of the constrained matrix zonotope $\{\hat A-\E(\eta):\eta\in\Xi\}$.
For $H\in\Pt$ the coefficient is unique, $\eta=\eta(H)$ with $\eta_n(H):=(y_n-\pi(HX_n))/\tau'$; conversely, every $\eta\in\Xi$ that
has a positively oriented null vector $h$ equals $\eta(H)$.
\item \emph{Nullity 8}\src{}. Let $\hat\eta=\eta(\hat H)$ for the estimate $\hat H$ with $w_n=\hat HX_n$,
$(w_n)_3\neq0$; $A_c:=\hat A-\E(\hat\eta)$ is the design of $(X_n,\pi(w_n))$. If $\operatorname{rank}A_c=8$, let $U_c$ span its range
and $U_{c,\perp}$ the orthogonal complement, and $\tilde A:=U_{c,\perp}^\top[G_1\hh,\dots,G_p\hh]$ (linearisation of the
data-consistency constraint at $(\hat\eta,\hh)$). Then $\operatorname{rank}\tilde A=p-8$ and
$\ker\tilde A=\{-\tau'^{-1}(J_\pi(w_n)\,dH\,X_n)_{n=1}^N:\ dH\in\R^{3\times3}\}$, an 8-dimensional space (the homography degrees of
freedom).
\end{enumerate}
\end{THM}
\status{}{proven}{an independent verifier re-implemented the CMZ polytope
(gauge-free cone, second solver) and reproduced every value; rank $2N-8$ checked; gauge lemma exact on 1,733/1,733 items (exact
verification, Proposition~V1)}

\begin{proof}
(a) Multiplying $|h_1\!\cdot\!X/h_3\!\cdot\!X-y_1|\le\tau'$ by $h_3\!\cdot\!X>0$ gives $|h_1\!\cdot\!X-y_1h_3\!\cdot\!X|\le\tau'h_3\!\cdot\!X$,
and $|a|\le b\iff(a\le b\wedge-a\le b)$; the same for the second coordinate. Summing $r_{n,1}$ and $r_{n,2}$ gives
$-2\tau'h_3\!\cdot\!X_n\le0$. If $h_3\!\cdot\!X_n=0$, $r_{n,1},r_{n,2}$ give $|h_1\!\cdot\!X_n|\le0$ and $r_{n,3},r_{n,4}$ give
$|h_2\!\cdot\!X_n|\le0$, so $HX_n=0$.

(b) (i) $h_{33}=h_3\!\cdot\!e_3=\sum_n\lambda_nh_3\!\cdot\!X_n>0$ on $\Pt$ because every term is positive and the $\lambda_n$ sum to 1
(third coordinates). Positive scaling does not change projections. (ii) On $\Kc$ every $h_3\!\cdot\!X_n\ge0$ by (a), so $h_{33}\ge0$; equality
forces $h_3\!\cdot\!X_n=0$, hence $HX_n=0$, for every $n$ with $\lambda_n>0$, so every row of $H$ is orthogonal to a spanning set of
$\R^3$ and $H=0$. (iii) At a point of the relative interior all rows are strictly negative; then $r_{n,1}+r_{n,2}<0$ gives
$h_3\!\cdot\!X_n>0$. A convex set with non-empty interior is the closure of its interior.\VC{VC1}

(iv) \emph{Boundedness.} $\Pone=\{h:\M h\le0,\ h_{33}=1\}$ is a polyhedron, and its recession cone is
$\{d:\M d\le0,\ d_{33}=0\}=\Kc\cap\{d_{33}=0\}$. By (ii) this cone is $\{0\}$: a $d\in\Kc$ with $d_{33}=0$ has all depths
$d_3\!\cdot\!X_n\ge0$ (by (a)) with mean $\sum_n\lambda_nd_3\!\cdot\!X_n=d_{33}=0$, hence $d_3\!\cdot\!X_n=0$ for every $n$ with
$\lambda_n>0$, hence $DX_n=0$ for those $n$ (by (a)), hence $D=0$ because those $X_n$ span $\R^3$. A non-empty polyhedron is bounded if
and only if its recession cone is trivial (standard; an empty $\Pone$ is trivially bounded), so $\Pone$ is a polytope. The hypothesis is exactly the non-collinearity of the
inliers: $X_n=(s_1x_{1n}+t_1,1)^\top$, and three such vectors are linearly independent if and only if the three points are not
collinear (the determinant is $2s_1^2$ times the signed triangle area), while a similarity preserves collinearity; under Hartley centring
every $\lambda_n=1/N>0$. Finally, a point of $\Pone$ has all depths $\ge0$ by (a) and lies in $\Pt$ if and only if all of them are
positive, which is the last claim.

(v) \emph{Segment argument.} Let $h^0\in\Pt$ with $h^0_{33}=1$ (such a point exists whenever $\Pt\ne\emptyset$, by (i)), $h^1\in\Pone$
and $h^t:=(1-t)h^1+th^0$ for $0<t\le1$. Then $h^t\in\Kc$ and $h^t_{33}=1$ because $\Kc$ is a convex cone and the gauge is affine, and
for every $n$
\[ h^t_3\!\cdot\!X_n=(1-t)\,h^1_3\!\cdot\!X_n+t\,h^0_3\!\cdot\!X_n\ \ge\ t\,h^0_3\!\cdot\!X_n\ >\ 0, \]
since depths are $\ge0$ on $\Kc$ by (a) and positive at $h^0$. By (a), $h^t\in\Pt$. As $t\downarrow0$, $h^t\to h^1$, so
$\Pone\subseteq\overline{\Pt\cap\{h_{33}=1\}}$; the reverse inclusion holds because $\Pone$ is closed and contains
$\Pt\cap\{h_{33}=1\}$. The Chebyshev hypothesis of (iii) implies $\Pt\ne\emptyset$ (a Chebyshev centre of positive radius has all rows
strictly negative, hence all depths positive), but not conversely: $\Pone$ may be lower-dimensional (Chebyshev radius 0 in the
8-dimensional slice) and still contain points with all depths positive.

(c) \emph{Block identity.} $[\cdot]_\times$ is linear and $G_{n,k}h=\tau'[e_k]_\times HX_n$, so block $n$ of $\E(\eta)h$ is
$\tau'[\tilde\eta_n]_\times HX_n$ and block $n$ of $(\hat A-\E(\eta))h$ is $[\tilde y_n-\tau'\tilde\eta_n]_\times HX_n$. Write
$N_+$ for the set on the right-hand side of the display.

($\Pt\subseteq N_+$.) Let $H\in\Pt$ and $w_n:=HX_n$. Then $(w_n)_3=h_3\!\cdot\!X_n>0$ and $\|\pi(w_n)-y_n\|_\infty\le\tau'$, so
$\eta(H)\in\cube$, and $\tilde y_n-\tau'\tilde\eta_n(H)=(\pi(w_n),1)^\top=w_n/(w_n)_3$ is parallel to $w_n$: every block of
$(\hat A-\E(\eta(H)))h$ vanishes. Since $h\ne0$, $\eta(H)\in\Xi$ and $h\in N_+$.

($N_+\subseteq\Pt$.) Let $h\in N_+$ with coefficients $\eta\in\Xi\subseteq\cube$. For each $n$, $(w_n)_3=h_3\!\cdot\!X_n>0$, so
$w_n\ne0$, and the vanishing block gives $(\tilde y_n-\tau'\tilde\eta_n)\times w_n=0$: the two vectors are parallel, and since their
third coordinates are $1$ and $(w_n)_3>0$, $\tilde y_n-\tau'\tilde\eta_n=w_n/(w_n)_3=(\pi(w_n),1)^\top$. Hence
$\pi(w_n)=y_n-\tau'\eta_n$ and $\|\pi(w_n)-y_n\|_\infty=\tau'\|\eta_n\|_\infty\le\tau'$ for all $n$, i.e.\ $H\in\Pt$ (with Lemma~1.1
for the pixel box), and $\eta_n=(y_n-\pi(HX_n))/\tau'=\eta_n(H)$: the coefficient of a positively oriented null vector is determined by
$h$, which is also the uniqueness claim.

(d) The vectors $G_{n,k}\hh=\tau'\,e_k\times w_n$ ($k=1,2$) are orthogonal to $w_n$ and, since $(w_n)_3\ne0$, independent. So the range
of $[G_1\hh,\dots,G_p\hh]$ is $\bigoplus_n w_n^\perp$ (dimension $2N$), and $d\eta\mapsto[G\hh]d\eta$ is injective. Block $n$
of $A_ch$ is $[(\pi(w_n),1)^\top]_\times HX_n$, orthogonal to $w_n$, so $\operatorname{range}(U_c)=\operatorname{range}(A_c)
\subseteq\operatorname{range}[G\hh]$. Hence $\ker\tilde A=\{d\eta:[G\hh]d\eta\in\operatorname{range}(U_c)\}$ is isomorphic to
$\operatorname{range}(U_c)$ and has dimension 8. Solving $\tau'[d\tilde\eta_n]_\times w_n=[(\pi(w_n),1)^\top]_\times dH\,X_n$ blockwise
gives $d\eta_n=-\tau'^{-1}J_\pi(w_n)\,dH\,X_n$, which is also the derivative of the exact map $\eta(H)$ of (c). (Linearising at the
inconsistent point $(0,\hh)$ is ill-posed: the redundant third row of each block then couples only at second order.)
\end{proof}

\begin{REM}[1.2 (credit)]
That the $\tau$-sublevel set of the maximal reprojection error of a homography is convex belongs to $L_\infty$ multiview geometry
\cite{ke2007quasiconvex,kahl2008multiple}, which started from triangulation and motion recovery \cite{hartley2004linf}, and that it is
polyhedral for the $\ell_1$ norm and a fixed sign of $h_3\!\cdot\!X$ is in \cite[Sec.~3.5.1]{ke2007quasiconvex}. The $\ell_\infty$ box used here
gives four half-spaces per inlier in the same way. LP coordinate ranges of a polytopic
feasible parameter set are classical set-membership estimation \cite{milanese1982estimation,walter1990estimation}, which also bounds such
sets by ellipsoids \cite{fogel1982value}. The term matrix zonotope and the definition used here are from \cite[Sect.~3.3.2]{althoff2010reachability},
restated in \cite{althoff2011analyzing}, and constrained matrix zonotopes are those of \cite{alanwar2023data}; the
linearised count in (d) is the vision analogue of the nullity formula $\operatorname{nullity}=\gamma T-(T-\operatorname{rank}D)
\operatorname{rank}G$ of \cite{xie2026perturbation} (here $p-(p-8)=8$).\VC{VC9}
\end{REM}

\begin{vcorr}{VC9 (independent verifier)\src{}}
``The CMZ-exact certificate is the smallest sound certificate that uses only the data and the box'' holds only among
\emph{positively oriented 8-DOF homographies}, and for the fixed estimate $\hat H$. A certifier that knows a smaller model class
(e.g.\ the 3-DOF rotation homographies of the synthetic rotation set) could be smaller.
\end{vcorr}

\begin{REM}[1.3 (the coefficient set of the positively oriented null vectors)\DN{DA2}]\label{rem:1.3}
Let $\Xip:=\eta(\Pt)=\{\eta(H):H\in\Pt\}$. By Theorem~1(c), $\Xip$ is exactly the set of coefficients $\eta\in\Xi$ whose null vector is
positively oriented, and $\Xip\subseteq\Xi\subseteq\cube$; it is the image of $\Pt$ under the scale-invariant map $H\mapsto\eta(H)$ (the pairs
$(H,\eta(H))$, $H\in\Pt$, form its graph), parametrised by the set of rays $\Pt$, of dimension at most 8. Under the premise, $\eta^\star=\eta(H^\star)\in\Xip$. $\Xip$ is in general not convex, because $\eta(H)$ is
linear-fractional in $h$; but the depth-rescaled coefficients
\[ \zeta_n(h):=\tau'(h_3\!\cdot\!X_n)\,\eta_n(H)=(h_3\!\cdot\!X_n)\,y_n-(h_1\!\cdot\!X_n,\ h_2\!\cdot\!X_n)^\top \]
are linear in $h$, and the cube constraint $\|\eta_n(H)\|_\infty\le1$ reads $|\zeta_{nj}(h)|\le\tau'\,h_3\!\cdot\!X_n$, which are
exactly the four rows $r_{n,i}(h)\le0$ of Theorem~1(a). In the gauge $h_{33}=1$ the rescaled coefficient set $\zeta(\Pone)$ is therefore
the image of the polytope $\Pone$ under a linear map, a polytope in $\R^{2N}$ (the same holds in the gauge $\hh^\top h=1$ of
Theorem~2 when $\rho>1$: every $h\in\Kc\setminus\{0\}$ is a null vector of some $\hat A-\E(\eta)$, $\eta\in\cube$, because a block with
$HX_n=0$ vanishes for every $\eta_n$, so Theorem~2(i) gives $\hh^\top h\ne0$ on $\Kc\setminus\{0\}$, a connected (indeed convex) set
because $h_{33}>0$ there by Theorem~1(b)(ii); hence $\hh^\top h$ has one sign on it and the slice $\Kc\cap\{\hh^\top h=1\}$ is
compact). $\Xi$ itself may contain further coefficients, whose null vectors have a non-positive depth at some inlier (mixed
orientation, or $HX_n=0$ for a singular $H$; for inliers in general position the latter needs a line or a point that meets
the remaining boxes, i.e.\ a large $\tau$, but if $N-1$ source points lie on a line, $\ell^\top X_n=0$ for $n<N$, then
$\vect\big((\tilde y_N-\tau'\tilde\eta_N)\ell^\top\big)$ is a null vector of $\hat A-\E(\eta)$ for every $\eta\in\cube$, so $\Xi=\cube$ at
every $\tau$); none of them
enters a certificate, because the certifier reads out over $\Pt$ and the premise puts $\eta^\star$ in $\Xip$. The map $H\mapsto\eta(H)$
is injective modulo scale as soon as four source points and their targets $y_n-\tau'\eta_n$ are in general position (a homography is
fixed by four correspondences in general position).
\end{REM}

\begin{REM}[1.4 (the null-space matrix zonotope on the design)\src{}]\label{rem:1.4}
Write $h=\hh+Vc$, $c\in\R^8$, in the gauge $\hh^\top h=1$ (Theorem~2(i)), and choose null-space coordinates $x=Tc$ with
$T\in\R^{8\times8}$ invertible. By Remark~1.3 the admissible coefficients form a polytope in $x$: the H-representation of the
null-space construction of \cite{xie2026perturbation}, applied to the exact consistency constraint instead of a linear one. Its interval
hull $\mathcal I$ costs 16 LPs, and lifting $\mathcal I$ back gives the null-space matrix zonotope (NMZ)
$\{\hat H+\unvec(VT^{-1}x):x\in\mathcal I\}$, an eight-generator matrix zonotope of homographies that contains $\Pt$ by construction.
Its corner readout is exact by enumerating the 256 vertices, because a linear-fractional function with positive denominator is
quasi-linear. By set inclusion the exact corner box of $\Pt$ lies inside the NMZ box in every basis and inside the MZ box (Lemma~V).
The NMZ and the MZ have no general order, and the basis decides the tightness. On 300 real-texture pairs with synthetic rotation
shake of $0$--$3^\circ$ ($K^{-1}$ and Hartley coordinates, calibrated $\tau$), the NMZ in the parameter basis $T=I$ and in the
orthonormal basis from the singular value decomposition of the linearised residual map is 3.6--5.4$\times$ the exact
certificate and 1.3--1.9$\times$ the MZ certificate (per-pair medians, with a per-pair range of 0.22--2.53, and 0.87--0.91$\times$ the MZ at $\tau=0.3$\,px in
$K^{-1}$ coordinates), whereas in the readout-aligned basis, $T$ the eight linearised corner functionals, it is
1.01$\times$ [max 1.05] the exact certificate at the calibrated $\tau$ and 1.00$\times$ [max 1.02] at $0.3$--$0.5$\,px, with 0
violations in every basis. Each NMZ costs 16 LPs and the vertex readout, the exact certifier 21 LPs, and the MZ certificate needs no
LP (one SVD and the eigenvalue bounds of Lemma~2.2). Hence the exact certifier of the main text is the CMZ read out in NMZ
coordinates, the MZ certificate is the LP-free bound, and the readout-aligned NMZ is the eight-generator representation that a
reachability analysis would propagate.
On HPatches-Exact itself (the deployable pipeline, all 510 pairs with $N\ge8$, all final inliers, the reference split's lattice $\tau$
of the per-pair rule and of the main rule), the readout-aligned NMZ midpoint certificate is 1.003$\times$ [q10 1.002, q90 1.010] the
exact one at the main rule's $\tau$ (within 1\,\% on 90.6\,\% and within 5\,\% on 99.0\,\% of the pairs, largest 1.82$\times$ on an
$N=8$ pair) and 1.006$\times$ [1.004, 1.021] at the per-pair rule's $\tau$ (74.0\,\% and 96.4\,\%, largest 2.27$\times$ at $N=9$). The
loss grows as $N$ falls (median 1.015 for $N\le20$, 1.002 for $N>400$, main rule). The parameter basis and the SVD basis give
4.4$\times$ [2.6, 6.1] and 3.5$\times$ [2.4, 4.7] at the main rule's $\tau$ (4.7$\times$ and 3.7$\times$ at the per-pair rule's), which is
1.7$\times$ and 1.4$\times$ the MZ certificate of the same centre, whereas the readout-aligned NMZ is 0.41$\times$ the MZ. In these
three ratios the MZ uses at most 400 inliers on the 128 pairs with $N>400$, as in Table~1 row~j. On all final inliers the MZ
certificate of that centre is 2.45$\times$ [q10 1.76, q90 3.27] the exact one at the main rule's $\tau$ (510 pairs; a later study
on the same pairs, Appendix~\ref{app:oracle}, row~58). The exact box lies inside every NMZ box (largest excess
$-1.8\times10^{-5}$\,px), the reference corners lie inside every NMZ box of a premise-true pair (495 and 479 pairs, 0 violations), the
six pairs whose polytope is empty at the per-pair $\tau$ are refused in every basis, and one $N=8$ pair with a finite exact box has a
vacuous NMZ in every basis. On one cluster core, as medians per pair and $\tau$ over these pairs, the 16 hull LPs take 0.034\,s and
the 21 LPs of the exact certifier, solved cold in the same LP layer, 0.052\,s (Table~\ref{tab:ph-cost} times them on 50 pairs); the
polytope rows and the 256-vertex readout take less than 1\,ms. The NMZ saves a third of the LP time and returns an outer box, so it
is no shortcut to the exact box. In the paragraph ``Two exact routes'' of the main text, exact refers to the readouts: the LPs of
Proposition~1 give the exact corner ranges of $\Pt$, and the vertex enumeration gives the exact corner ranges of the NMZ, an outer set
of $\Pt$ whose box in the readout-aligned basis exceeds the exact one by the factors above. An
independent re-solve of the hull LPs in the nine homography unknowns, with the gauge as an equality row, agrees to
$3.1\times10^{-6}$ absolute and $1.7\times10^{-4}$ relative, and 2,000 sampled points of every hull lie inside its stored box.
\end{REM}
\status{}{measured, the comparison on the 300 real-texture pairs (floating point; with 60 further
pairs with box-filling noise, two coordinate systems and three values of $\tau$)}{the verifier's per-pair recomputation replaced
ratios of medians by per-pair medians; readout-aligned NMZ over the exact certificate 1.014 [max 1.048] at the calibrated $\tau$,
1.005 [1.017] at 0.5\,px, 1.002 [1.007] at 0.3\,px; 0 violations of the NMZ in the three bases in every cell}
\status{}{measured, the comparison on
HPatches-Exact (floating point; version~1.1 of the certifier's LP layer, described in Section~\ref{sec:ph-numerics}, every LP cold;
69,138 + 32,416 LPs, 27 undecided, all on the six empty polytopes)}{the nine-unknown re-solve, the sampling (largest excess
$-9.3\times10^{-5}$\,px), the corner Jacobians recomputed from their definition ($2.3\times10^{-13}$), and recounts of the nesting
and of the reference corners; a fresh CMZ solve agrees with the box of the frozen pipeline to $5.1\times10^{-5}$\,px on 1,020 items}

\begin{vcorr}{VC1 (independent verifier of the original derivation)\src{}}
The original proof of the gauge lemma (Theorem~1(b)) cited the wrong intermediate result for $h_3\!\cdot\!X_n\ge0$ on $\Kc$; the correct
reference is the linear description, here Theorem~1(a). The proof is otherwise correct. With float Hartley matrices the centroid of the
$X_n$ is not exactly $e_3$; the exact verification (Proposition~V1) therefore checks the hypothesis of (b)(i) exactly, by exhibiting for
every pair a triangle of inliers whose barycentric coordinates of $e_3$ are exactly non-negative; in every stored check they are in fact
positive (smallest $2.6\times10^{-4}$ over 3,209 records)\src{}, so the inliers with positive weight are
the three vertices, which span $\R^3$: this is the hypothesis of (b)(ii), and the boundedness argument of (b)(iv) holds for the float
inputs as well (\emph{review of DA1}: the earlier wording, ``non-negative'' and ``the same triangle spans $\R^3$'', did not secure that
hypothesis).
\end{vcorr}

\begin{vcorr}{VC23 (independent verifier): the noise model\src{}}
Noise semantics \Sone{} treats $x_{1n}$ as exact and absorbs the image-1 localisation error into the calibrated transfer error $\tau$. This
is consistent, because the premise is checked (calibrated) on the same transfer error, but it is a one-sided model, not an
errors-in-variables model; statements about ``noise in both images'' need a different premise.
\end{vcorr}

\begin{draftnote}{DA1 -- boundedness of the gauge slice (Theorem~1(b)(iv))}
The main text calls $\Pone$ a polytope and refers to this supplement for its boundedness. No earlier derivation wrote this out; the
proof of (b)(iv) above does. It uses three facts, all from Theorem~1(a) and Hartley
centring: the depths are $\ge0$ on the cone because two of the four rows of each inlier add to $-2\tau'$ times the depth; $h_{33}$ is
their mean because $e_3=\frac1N\sum_nX_n$; and a zero depth kills the whole column $HX_n$, so a zero mean kills $H$ as soon as the
$X_n$ span $\R^3$, i.e.\ as soon as the inliers are not all collinear. The recession cone of the slice is then trivial, which is
equivalent to boundedness. $\Pt$ itself keeps the strict depth constraints; only $\Pone$ is closed.
\end{draftnote}

\begin{draftnote}{DA2 -- the two inclusions of Theorem~1(c) and Remark~1.3}
The original derivation called $H\mapsto\eta(H)$ ``a bijection from $\Pt$ onto $\Xi$''. The exact statement, now used by the main text,
is that $\Pt$ is the set of \emph{positively oriented} null vectors of $\{\hat A-\E(\eta):\eta\in\Xi\}$ and $\eta(\Pt)=\Xip\subseteq\Xi$.
The proof above derives both inclusions from the definitions of the blocks $[\tilde y_n]_\times HX_n$ and the generators
$\tau'[e_k]_\times HX_n$ alone; Remark~1.3 records that the coefficient set of these null vectors is the image $\eta(\Pt)$
and becomes a polytope after rescaling by $\tau'$ times the depths. Neither point changes any certificate. This closes the former gap G7.
\emph{Review.} The independent review confirmed both inclusions, the block identity and the uniqueness, and corrected four details of
Remark~1.3: the factor $\tau'$ in $\zeta_n$; ``image'' instead of ``graph'', with dimension at most 8; the hypothesis $\rho>1$ for the
gauge $\hh^\top h=1$; and the claim that degenerate null vectors need a large $\tau$, which fails when $N-1$ source points are collinear
(then $\Xi=\cube$ at every $\tau$; checked on a synthetic configuration at $\tau=0.01$\,px)\src{}.
\end{draftnote}

\subsection{Exact corner ranges (Proposition 1)}\label{sec:prop1}

\begin{LEM}[T (the Charnes--Cooper scale is positive)\src{}]
Under Theorem~1(b)(ii), every $g\in\Kc$ with $g_3\!\cdot\!C_m=1$ has $g_{33}>0$, and $g/g_{33}\in\Pone$ has the same projections.
\end{LEM}
\begin{proof}
$g\ne0$ because $g_3\!\cdot\!C_m=1$; Theorem~1(b)(ii) gives $g_{33}>0$, and $g/g_{33}$ satisfies the homogeneous rows and the gauge.
\end{proof}
In the Charnes--Cooper transformation \cite{charnes1962programming} of $\max\{h_j\!\cdot\!C_m/h_3\!\cdot\!C_m:h\in\Pone\}$ the scale is
$t=g_{33}=1/h_3\!\cdot\!C_m$; Lemma~T removes the usual caveat that LP-feasible points with $t=0$ (recession directions) could exist.

\begin{PROP}[1 (exact corner ranges, exact certificate, minimax midpoint, refutation)\src{}]\label{prop:1}
Assume $\Pone\ne\emptyset$ and Theorem~1(b)(ii). For corner $m$ let $\delta_m:=\min_{h\in\Pone}h_3\!\cdot\!C_m$ (one LP).
\begin{enumerate}[(i)]
\item If $\delta_m>0$, let $U^{\mathrm{LP}}_{mj}:=\max\{h_j\!\cdot\!C_m:\ h\in\Kc,\ h_3\!\cdot\!C_m=1\}$ and $L^{\mathrm{LP}}_{mj}$ the
 minimum. Then $\sup_{H\in\Pt}\pi_j(HC_m)\le U^{\mathrm{LP}}_{mj}$ and $\inf_{H\in\Pt}\pi_j(HC_m)\ge L^{\mathrm{LP}}_{mj}$; if $\Pone$
 has a positive Chebyshev radius, both hold with equality. In pixels $U_{mj}=(U^{\mathrm{LP}}_{mj}-t_{2j})/s_2$, likewise $L_{mj}$.
 If $\delta_m\le0$, corner $m$ is reported vacuous.
\item[(i$'$)]\DN{DA3} More generally, both inequalities of (i) hold with equality whenever $\Pt\ne\emptyset$, in particular under
 $\Pi(\tau)$; see the consequences after the proof.
\item For any estimate $\hat H$,
 \[ \max(U_{mj}-\hat p_{mj},\,\hat p_{mj}-L_{mj})=\sup_{H\in\Pt}|\pi_j(H\tilde c_m)-\hat p_{mj}|,\qquad
 \cert(\hat H)=\sup_{H\in\Pt}\max_{m,j}|\pi_j(H\tilde c_m)-\hat p_{mj}| \]
 (a supremum commutes with a finite maximum): the certified max-corner $\ell_\infty$ error is exact. The mean-corner $\ell_2$ quantity
 $\frac14\sum_m\|(\max(U_{mj}-\hat p_{mj},\hat p_{mj}-L_{mj}))_j\|_2$ is an upper bound only (the extremal $H$ differ per corner).
\item Every estimate has worst case $\ge\cert_{\mathrm{mid}}:=\max_{m,j}(U_{mj}-L_{mj})/2$. If the four box centres
 $p_m:=\big((U_{m1}+L_{m1})/2,(U_{m2}+L_{m2})/2\big)$ are in general position (no three collinear)\DN{DA4}, the corner-midpoint
 homography $\Hmid$, the homography mapping the four image corners to the four box centres, exists, is unique up to scale, has
 non-zero depth at every corner, and attains $\cert(\Hmid)=\cert_{\mathrm{mid}}$: it is minimax for the max-corner $\ell_\infty$ error
 over $\Pt$. Without general position no homography has the centres as corner predictions, and $\cert_{\mathrm{mid}}$ is the infimum
 over homographies, approached but not necessarily attained.
\item If $\delta_m\le0$ the corner can in general be sent to infinity within $\overline{\Pt}$; its certificate is reported as vacuous.
\item Under $\Pi(\tau)$, $H^\star\in\Pt$; hence $\Pt=\emptyset$ refutes $\Pi(\tau)$, and under $\Pi(\tau)$ the actual max-corner error of
 every estimate is at most $\cert(\hat H)$ (non-vacuous corners). Everything uses only $(x_1,x_2,\tau)$ and the image shape.
\end{enumerate}
Per $\tau$: 21 LPs (LP~0 feasibility and Chebyshev radius in the gauge $h_{33}=1$ with $r\in[0,1]$; LP~1--4 corner positivity
$\delta_m$; LP~5--20 the 16 Charnes--Cooper ranges).
\end{PROP}
\status{}{proven}{an independent verifier re-implemented the exact ranges; a second verifier compared four
formulations including Dinkelbach's (44 rows, $4.6\times10^{-6}$\,px); exact rational verification of all 307,165 LPs of the reference
split (Section~\ref{sec:rigour})}

\begin{proof}
(i) ($\le$) For $H\in\Pt$, $H/h_{33}\in\Pone$ (Theorem~1(b)(i)), so $h_3\!\cdot\!C_m\ge\delta_mh_{33}>0$; $\tilde H=H/(h_3\!\cdot\!C_m)$ lies in
$\Kc$ with $\tilde h_3\!\cdot\!C_m=1$ and $\pi_j(HC_m)=\tilde h_j\!\cdot\!C_m$. ($\ge$ under the Chebyshev hypothesis) Let $\tilde H$ be
LP-feasible. By Lemma~T, $\tilde H/\tilde h_{33}\in\Pone$ with the same projection. If it is a relative-interior point of $\Pone$ it lies
in $\Pt$ (Theorem~1(b)(iii)); otherwise move along the segment towards the Chebyshev centre: all points except the end point are
relative-interior points, and the projection is continuous on $\Pone$ because $h_3\!\cdot\!C_m\ge\delta_m>0$ there, so the LP value is a
limit of values attained in $\Pt$. The pixel formula is $\pi(H_{\mathrm n}C_m)=s_2\pi(H\tilde c_m)+t_2$.

(i$'$) First, the LP value is the maximum of the projection over $\Pone$: an LP-feasible $g$ gives $g/g_{33}\in\Pone$ with the same
value (Lemma~T), and an $h\in\Pone$ gives the LP-feasible $h/(h_3\!\cdot\!C_m)$ with the same value, because $h_3\!\cdot\!C_m\ge\delta_m>0$.
The projection $h\mapsto h_j\!\cdot\!C_m/h_3\!\cdot\!C_m$ is continuous on $\Pone$ (positive denominator) and $\Pone$ is compact
(Theorem~1(b)(iv)), so the maximum is attained at some $h^1\in\Pone$ and equals $U^{\mathrm{LP}}_{mj}$. Now let $\Pt\ne\emptyset$ and
take $h^0\in\Pt$ with $h^0_{33}=1$. By Theorem~1(b)(v) the points $h^t=(1-t)h^1+th^0$, $0<t\le1$, lie in $\Pt$, and by continuity
$\pi_j(h^tC_m)\to\pi_j(h^1C_m)=U^{\mathrm{LP}}_{mj}$ as $t\downarrow0$. Hence $\sup_{\Pt}\pi_j(HC_m)\ge U^{\mathrm{LP}}_{mj}$, and with
($\le$) equality holds; the same for the minimum. Under $\Pi(\tau)$, $H^\star\in\Pt\ne\emptyset$.

(ii) For any real function $f$ on a non-empty set and any $a$, $\sup|f-a|=\max(\sup f-a,\,a-\inf f)$; then exchange the supremum with the
finite maximum over $(m,j)$.

(iii) $\max(U-\hat p,\hat p-L)\ge(U-L)/2$ for every $\hat p$, with equality at the centre, so every estimate has worst case
$\ge\cert_{\mathrm{mid}}$ and any matrix whose corner predictions are the box centres attains it. The four image corners are in general
position (no three corners of a rectangle are collinear). If no three of the $p_m$ are collinear either, a projective transformation of
the plane mapping $\tilde c_m\mapsto\tilde p_m$, $m=1,\dots,4$, exists and is unique up to scale (four point correspondences in general
position determine a homography \cite{hartley2004multiple}); its matrix $\Hmid$ is invertible and maps the finite points $c_m$ to the
finite points $p_m$, so $(\Hmid\tilde c_m)_3\ne0$ and $\pi(\Hmid\tilde c_m)=p_m$ at every corner. If three centres are collinear and the
corresponding corners are not, no invertible $3\times3$ matrix maps the one triple onto the other, so no homography has the centres as
corner predictions. (A singular matrix maps the plane outside its kernel into a line or a point, so it cannot produce four centres of which
exactly three are collinear; four collinear centres can be its corner predictions,
e.g.\ $\left[\begin{smallmatrix}3&-6&0\\0&0&0\\2&-4&1\end{smallmatrix}\right]$ maps $(0,0),(1,0),(0,1),(1,1)$ to $(0,0),(1,0),(2,0),(3,0)$,
and such a matrix attains $\cert_{\mathrm{mid}}$ as an estimate in the sense of (ii).) Moving the
centres by at most $\varepsilon$ into general position gives a homography with $\cert\le\cert_{\mathrm{mid}}+\varepsilon$, so the
infimum is $\cert_{\mathrm{mid}}$. Under general position the depths $\lambda_m$ in $\Hmid\tilde c_m=\lambda_m\tilde p_m$ satisfy
$\lambda_a\lambda_b\lambda_c\det[\tilde p_a,\tilde p_b,\tilde p_c]=\det\Hmid\,\det[\tilde c_a,\tilde c_b,\tilde c_c]$, so they have one
sign iff all four triples of centres are oriented like the corresponding corners or all oppositely; otherwise the corner depths of $\Hmid$
have mixed signs, which (iii) allows.

(iv) If $\delta_m\le0$, some point of $\Pone$ has non-positive depth at $C_m$; where the depth vanishes the projection is undefined, and
near such points it is in general unbounded; reporting the corner as vacuous is conservative in every case. (v) $\Pi(\tau)$ is the
statement $H^\star\in\Pt$ (Theorem~1(a)); apply (ii).
\end{proof}

\textbf{Consequences of (i$'$)}\DN{DA3}.
\begin{enumerate}[(1)]
\item \emph{Exact ranges whenever the premise holds.} Under $\Pi(\tau)$ the set $\Pt$ contains $H^\star$ and is non-empty, so every
 certificate issued under a true premise is exact: the certified value is the supremum of the corner error over $\Pt$, not only an upper
 bound. The Chebyshev-radius test of LP~0 is a sufficient but not a necessary condition for exactness.
\item \emph{What an LP~0 with Chebyshev radius $0$ means.} If LP~0 reports $\Pone\ne\emptyset$ with $r^\ast=0$, the issued ranges are
 exact when $\Pt\ne\emptyset$ (by (i$'$)) and refer to an empty $\Pt$ otherwise, in which case the premise is false (Proposition~1(v)) and
 the certificate is vacuously sound. Soundness never needs the radius. The label should nevertheless be explicit: an implementation should
 accept LP~0 as ``feasible'' only for $r^\ast>0$ and call anything else undecided or, with an exact Farkas check, a refusal (the former
 gap G8).
\item \emph{Anchored rules are strictly feasible.} Under the hypotheses of Remark~R, $\Hest$ signed to positive depths satisfies
 $|\pi_j(\Hest\xt_{1n})-x_{2nj}|\le R<R+q=\tau$ for every inlier and coordinate when $q>0$, so every one of the $4N$ rows is strictly
 negative at $\Hest/h^{\mathrm{est}}_{33}$: $r_{n,1}=h_3\!\cdot\!X_n\,(\pi_1(HX_n)-y_{n1}-\tau')<0$ and likewise for the other rows.
 $\Hest/h^{\mathrm{est}}_{33}$ is therefore an interior point of $\Pone$ within the gauge slice, the Chebyshev radius is positive,
 $\Pt\ne\emptyset$, and the ranges of every anchored certificate are exact, also after the round-up to $\G$ (Lemma~M(a) only enlarges the
 set). In the experiments the conformal quantile was positive in all 1,201 splits (minimum $0.0066$\,px).
\end{enumerate}

\begin{draftnote}{DA3 -- exactness whenever $\Pt\ne\emptyset$ (Theorem~1(b)(v), Proposition~1(i$'$))}
The main text states exactness under a positive Chebyshev radius, which is what the frozen pipeline tests (LP~0). The segment argument
replaces the Chebyshev centre by an arbitrary point of $\Pt$ with $h_{33}=1$: every point of the slice $\Pone$ is the limit of the
segment towards it, all of whose interior points have positive depths and hence lie in $\Pt$. Together with the compactness of $\Pone$
(DA1) this gives $\Pone=\overline{\Pt\cap\{h_{33}=1\}}$ and the equality of the LP optimum with the supremum over $\Pt$ whenever
$\Pt\ne\emptyset$. The three consequences above follow; the third uses the positive conformal quantile of the anchored rules.
\emph{Review.} Confirmed without change. The hypothesis $\Pt\ne\emptyset$ cannot be dropped: in a synthetic configuration with a
duplicated source point whose two targets are 200\,px apart, $\Pt=\emptyset$, while LP~0 accepts $\Pone$ with Chebyshev radius 0 and
every point of $\Pone$ has zero depth at the duplicated point. The segment argument was also confirmed numerically on 10 pairs at two
tolerances each\src{}.
\end{draftnote}

\begin{draftnote}{DA4 -- general position of the box centres (Proposition~1(iii))}
The main text says ``with equality for the corner-midpoint homography $\Hmid$ when the four box centres are in general position''. The
proof of (iii) shows why the condition is needed and sufficient: four correspondences in general position determine a unique homography,
whose corner predictions are then the centres; three collinear centres admit no homography at all, and the minimax value is then only an
infimum. The soundness of an issued certificate never depends on this: Proposition~1(ii) certifies whatever float matrix the pipeline
issues as $\Hmid$ (Corollary~V6). A post-hoc check of every finite box stored by the frozen pipeline (242,917 lattice items: ref1, raw1 and raw3 without shake, and
ref1 at both shake angles) found the four centres in general position on all of them (no centre closer than 0.64\,px to the line through
two others) and the stored $\cert(\Hmid)$ equal to $\cert_{\mathrm{mid}}$ to $3.3\times10^{-8}$\,px; the corner depths of $\Hmid$ have
mixed signs on 27 of them, all with $\cert_{\mathrm{mid}}>1{,}300$\,px, which the statement allows\src{} (the
former gap G9, closed). \emph{Review.} The proof of (iii) claimed that a singular matrix can never have the centres as corner predictions;
this fails for four collinear centres. The proof now says so and adds the sign rule for the corner depths of $\Hmid$.
\end{draftnote}

\begin{vcorr}{VC13 (independent verifiers): the LP status and scaling rules\src{}}
These are implementation corrections, not proof corrections, but Proposition~1 is only as sound as its LP decisions. An earlier
implementation treated HiGHS status 4 (``unknown'', primal infeasible) as feasible in 6 cases; the corrected rule is: only status
\emph{optimal} certifies, \emph{infeasible} refuses, anything else is re-solved and otherwise undecided. The two-level (MILP) study found
that unscaled McCormick rows~\cite{mccormick1976computability} ($\sim10^{-5}$) with MIP presolve produced too-tight ``optimal'' hulls (107/111 hulls), and that presolve off
alone is not a fix (rows must be scaled). These are the LP safety rules of Section~\ref{sec:notation}.
\end{vcorr}

\subsection{Rounding to a fixed lattice (Lemma M) and Remark R}\label{sec:lemmaM}

For a corner $q$ with positive depth on $\mathcal P(\tau)$ let $L_{qj}(\tau),U_{qj}(\tau)$ be its exact ranges, and for a fixed estimate
$\hat H$ (not depending on $\tau$) $c_{\hat H}(\tau)=\max_{q,j}\max(U_{qj}(\tau)-\pi_j(\hat Hq),\pi_j(\hat Hq)-L_{qj}(\tau))$,
$c_{\mathrm{mid}}(\tau)=\max_{q,j}(U_{qj}(\tau)-L_{qj}(\tau))/2$.

\begin{LEM}[M (monotonicity; sound round-up)\src{}]\label{lem:M}
For $0<\tau_1\le\tau_2$ (two tolerances in pixels):
\begin{enumerate}[(a)]
\item $\mathcal P(\tau_1)\subseteq\mathcal P(\tau_2)$.
\item If $\mathcal P(\tau_1)\ne\emptyset$: $L_{qj}(\tau_2)\le L_{qj}(\tau_1)$ and $U_{qj}(\tau_2)\ge U_{qj}(\tau_1)$; hence $c_{\hat H}(\tau_1)\le
 c_{\hat H}(\tau_2)$ for every fixed $\hat H$ and $c_{\mathrm{mid}}(\tau_1)\le c_{\mathrm{mid}}(\tau_2)$.
\item $\mathcal P(\tau_2)=\emptyset\Rightarrow\mathcal P(\tau_1)=\emptyset$ (a refusal of the rounded certifier is a refusal of the exact one),
 and $\min_{\mathcal P(\tau_2)}h_3\!\cdot\!\tilde q>0\Rightarrow\min_{\mathcal P(\tau_1)}h_3\!\cdot\!\tilde q>0$.
\item If $\Pi(\tau)$ holds, then for $g=\ceilG{\tau}$: $H^\star\in\mathcal P(g)$ and $|\pi_j(H^\star q)-\pi_j(\hat Hq)|\le c_{\hat H}(g)$ for
 every corner with $\min_{\mathcal P(g)}h_3\!\cdot\!\tilde q>0$ and every $\hat H$ (in particular $\Hmid(g)$ and $\Hest$).
\item For any calibration rule with output $\hat\tau$, $\Pr(\text{premise at }\ceilG{\hat\tau})\ge\Pr(\text{premise at }\hat\tau)$; the
 lower bounds of Theorem~3 therefore hold for the rounded certifier.
\item If $g_{j-1}<\tau\le g_j=\ceilG{\tau}$ and $\mathcal P(g_{j-1})\neq\emptyset$, then $c(g_j)/c(\tau)\le c(g_j)/c(g_{j-1})$ for
 $c\in\{c_{\hat H},c_{\mathrm{mid}}\}$: the round-up loss is bounded by the ratio of consecutive lattice certificates.
\item $\G$ does not depend on any data, so the issued certificate is a function of $(x_1,x_2,\hat\tau,\text{image shape},\hat H)$ only; no
 information flows between splits.
\end{enumerate}
\end{LEM}
\status{}{proven}{243,432 consecutive grid steps without a monotonicity violation;
206,204 nesting comparisons of exact optima (exact verification); round-up loss (lattice certificate over the certificate at the exact
calibrated $\tau$), a no-shake ($\theta=0$) statement: median 1.1\,\%, max 6.6\,\% on 300 items with exact boxes nested in 295/295, and
in an independent re-run median 1.15\,\%, max 3.5\,\% on 118 items; at $2^\circ$ shake one item (per-pair rule) loses 15.1\,\%, where the
jump between the two consecutive lattice certificates is 17.7\,\%, so (f) bounds it; one item was refused at the exact $\tau$ but
certified on the lattice, which (c) allows (the lattice certifier runs under the weaker premise $S\le g$)\DN{DA10}}
\begin{proof}
(a) Positive depth is the same condition on both sides and $\|\pi(H\xt_{1n})-x_{2n}\|_\infty\le\tau_1$ implies $\le\tau_2$. (b) An infimum over a
superset is not larger, a supremum not smaller; $c_{\hat H}$ is a maximum of the monotone functions $U-p$ and $p-L$, and $(U-L)/2$ is
monotone. (c) Contrapositive of (a); the minimum of the linear function $h_3\!\cdot\!\tilde q$ over the superset is not larger (in any gauge,
e.g.\ $h_{33}=1$, which is without loss of generality by Theorem~1(b)). (d) $\Pi(\tau)$ gives $H^\star\in\mathcal P(\tau)\subseteq\mathcal
P(g)$; the projection is defined because $h^\star_3\!\cdot\!\tilde q\ge\min_{\mathcal P(g)}h_3\!\cdot\!\tilde q>0$; apply
Proposition~1(ii) to $\mathcal P(g)$. (e) $\{S\le\hat\tau\}\subseteq\{S\le\ceilG{\hat\tau}\}$ pointwise. (f) By (b),
$c(\tau)\ge c(g_{j-1})$. (g) By construction.
\end{proof}

\begin{vcorr}{VC8 (independent verifier of the first HPatches-Exact build)\src{}}
The first build rounded up to a per-variant grid assembled from the calibrated $\tau$ of \emph{all} splits (it proved inclusion and
soundness only). The grid therefore carried information from every split's calibration pairs; harmless for soundness, but not a deployable
certifier. Lemma~M(g) replaces it by the data-independent lattice $\G$; the per-pair lattice range of the frozen pipeline only decides which
lattice points are precomputed.
\end{vcorr}

\begin{REM}[R (residual-anchored rules never refuse)\src{}]\label{rem:R}
If $h^{\mathrm{est}}_3\!\cdot\!\xt_{1n}$ has one sign over the inliers (scale $\Hest$ so that it is positive) and $q\ge0$, then
$\Hest\in\mathcal P(R)$ by the definition of $R$, hence by Lemma~M(a) $\Hest\in\mathcal P(R+q)\subseteq\mathcal P(\ceilG{R+q})$: a
certificate of a residual-anchored rule (R9, R9gsub or R9gmax of Theorem~3) is never a refusal when its conformal quantile is non-negative, and its abstentions are exactly the pairs with
$N<8$ and those with a vacuous corner or an undecided LP. For $q>0$, $\Hest$ is moreover strictly feasible, so the ranges are exact
(consequence (3) of Proposition~1(i$'$)).
\end{REM}
\status{}{proven}{one-signed depths at every inlier of every $N\ge8$ pair (relative minimum 0.41/0.34/0.31 for
ref1/raw1/raw3) and $q>0$ in all 1,201 splits (minimum 0.0066\,px); exact check: $\Hest\in\mathcal P(\tau)$ for every $\tau$ of these rules in
every split on 2,581/2,581 pairs, minimum margin 0.0049\,px (exact verification)}

\section{The closed-form matrix-zonotope certificate (Theorem 2)}\label{sec:mz}

\textbf{Setting.} $\hat A$ is the observed DLT design in Hartley coordinates of the observed points (block $n$:
$\hat A_nh=[\tilde y_n]_\times HX_n$), the generators $G_{n,k}h=\tau'[e_k]_\times HX_n$ depend only on the first-image points, and under
$\Pi(\tau)$ the true design $A^\star:=\hat A-\E(\eta^\star)$, $\eta^\star_n=(y_n-\pi(H^\star X_n))/\tau'\in[-1,1]^2$, has the null
vector $h^\star$ (Theorem~1(c)). The SVD quantities are those of Section~\ref{sec:notation}; $\hh=v_9$ has unit norm and
$\hat A\hh=\sigma_9u_9$, $U^\top u_9=0$. \emph{Orientation}\DN{DA5}: $v_9$ is defined up to sign; the sign is fixed so that
$\sum_n(\hat HX_n)_3>0$, a positive sum of inlier depths, and every statement below refers to this representative. The expansion of
Theorem~2 is sign-invariant (projections are scale- and sign-invariant); only the corner readout of Corollary~2.1 uses the sign, through
the corner depth $w$. For $\eta\in\cube$: $e=\E\hh$, $F=\E V$, $W=U\Sigma-F$, $W_0=U\Sigma$, $\sigma_m=\sigma_{\min}(W)$.
The \emph{earlier true-centred certificate}, which some remarks below mention, is the certificate of the original-HPatches study that
expands the null vector at the true design; it needs the reference, serves analysis only and is not part of this paper.

\begin{THM}[2 (null-vector expansion at the observed design)\src{}]\label{thm:2}
Let $\eta\in\cube$ with $\sigma_8>\|F\|$, and put $c(\eta):=-W^+(\hat A-\E)\hh\in\R^8$.
\begin{enumerate}[(i)]
\item \emph{Exactness at the truth.} If $\hat A-\E(\eta)$ has a null vector $\bar h\ne0$, then $\hh^\top\bar h\ne0$, the null space is
 one-dimensional, and $\bar h/(\hh^\top\bar h)=\hh+Vc(\eta)$.
\item \emph{Exact split.} With $c_1:=\Sigma^{-1}U^\top e$, $e^\star:=\sigma_9u_9-e$, $P_\perp:=I-UU^\top$,
 $S_2:=\Sigma^{-2}(\sigma_9F^\top u_9-F^\top P_\perp e)+\Sigma^{-1}U^\top Fc_1$, $\Gamma:=-W_0^\top F-F^\top W_0+F^\top F$ and
 $\Omega:=(W^\top W)^{-1}$:
 \[ c(\eta)=c_1+S_2+R_3,\qquad R_3=-\Omega\Gamma S_2-\Omega F^\top Fc_1 .\]
\item \emph{Third-order bound without a condition number.}
 \[ \|R_3\|\le\frac{(\sigma_m+\|F\|)\|F\|\,\|S_2\|+\|F\|\,\|\Sigma S_2\|+\|F\|^2(\|S_2\|+\|c_1\|)}{\sigma_m^2},\qquad
 \sigma_m\ge\sigma_8-\|F\|. \]
\item \emph{Structure.} $c_1+\sigma_9\Sigma^{-2}F^\top u_9$ is linear in $\eta$; in $v=Vc$ its generators are
 $d_i=V(\Sigma^{-1}U^\top G_i\hh+\sigma_9\Sigma^{-2}V^\top G_i^\top u_9)$. For every $\ell\in\R^9$,
 $\ell^\top V(S_2-\sigma_9\Sigma^{-2}F^\top u_9)=\eta^\top Q_\ell\eta$ for a symmetric $Q_\ell$ computable from the observed data.
 ($Q_\ell$ is a $2\times2$ block-diagonal matrix plus a matrix of rank at most 17, as the quadratic forms of the earlier
 true-centred certificate are, here at the observed SVD; this structure is quoted for computation only, and no statement below needs it.)
\end{enumerate}
\end{THM}
\status{}{proven (floating-point LAPACK evaluation, no interval arithmetic)}{an independent verifier re-derived
(i)--(iv) line by line and re-implemented the certificate (agreement $2\times10^{-15}$); identities at the true noise:
$A^\star=\hat A-\E(\eta^\star)$ to $1.8\times10^{-15}$, $c(\eta^\star)$ equal to the exact deviation to $1.6\times10^{-10}$,
$\|R_3(\eta^\star)\|\le\bar r_3$ in 16/16 cases}

\begin{proof}
(i) If $\hh^\top\bar h=0$ then $\bar h=Vc'$ with $c'\ne0$ (the columns of $V$ and $\hh$ form an orthonormal basis), and
$Wc'=(\hat A-\E)\bar h=0$, contradicting $\sigma_m\ge\sigma_8-\|F\|>0$ (Weyl's inequality \cite{weyl1912asymptotische}, since
$\sigma_{\min}(U\Sigma)=\sigma_8$). Two independent null vectors would span a plane meeting the 8-dimensional $\operatorname{range}(V)$
non-trivially, again contradicting the injectivity of $W$. With $\tilde h=\bar h/(\hh^\top\bar h)$, $\tilde h-\hh\perp\hh$, so
$\tilde h=\hh+Vc^\ast$, and $(\hat A-\E)\tilde h=0$ reads $Wc^\ast=-(\hat A-\E)\hh$: a consistent overdetermined system with
full-column-rank $W$, whose unique solution is $c^\ast=c(\eta)$.

(ii) From $\hat A\hh=\sigma_9u_9$ and $U^\top u_9=0$: $W^\top(\hat A-\E)\hh=(U\Sigma-F)^\top e^\star=-\Sigma U^\top e-F^\top e^\star$, so the
normal equation is $(\Sigma^2+\Gamma)c=\Sigma U^\top e+F^\top e^\star$ ($W^\top W=\Sigma^2+\Gamma$). Since $\Sigma^2c_1=\Sigma U^\top e$
and, with $\Gamma_1=-W_0^\top F-F^\top W_0$, $\Sigma^2S_2=F^\top e^\star-\Gamma_1c_1$ (expand: $F^\top e^\star+\Sigma U^\top Fc_1+
F^\top UU^\top e=\sigma_9F^\top u_9-F^\top P_\perp e+\Sigma U^\top Fc_1$), we get $(\Sigma^2+\Gamma)(c-c_1)=F^\top e^\star-\Gamma c_1=
\Sigma^2S_2-F^\top Fc_1$. Multiplying by $\Omega$ and using $\Omega\Sigma^2=I-\Omega\Gamma$ gives $c-c_1=S_2-\Omega\Gamma S_2-\Omega F^\top
Fc_1$.

(iii) $\|\Omega\|=\sigma_m^{-2}$; $\Omega W^\top=W^+$ has norm $1/\sigma_m$ and $W_0=W+F$, so $\|\Omega W_0^\top\|\le(\sigma_m+\|F\|)/
\sigma_m^2$; $\|\Omega F^\top\|\le\|F\|/\sigma_m^2$; $\|W_0S_2\|=\|\Sigma S_2\|$. Insert into the three terms of $\Omega\Gamma S_2$ and
into $\Omega F^\top Fc_1$. Weyl gives $\sigma_m\ge\sigma_8-\|F\|$.

(iv) The linear part is immediate. For the quadratic part, $\ell^\top V\Sigma^{-2}F^\top P_\perp e=y^\top\E^\top P_\perp\E\hh$ with
$y=V\Sigma^{-2}V^\top\ell$, and $\ell^\top V\Sigma^{-1}U^\top Fc_1=z^\top\E V\Sigma^{-1}U^\top\E\hh$ with $z=U\Sigma^{-1}V^\top\ell$; both
are sums over pairs of single-block generators, which is the algebra of the earlier true-centred certificate with the true-design SVD
replaced by the observed one. Because $Q(-\eta)=Q(\eta)$, the sign in $A^\star=\hat A-\E$ (instead of $A_0+\E$) does not change the form.
\end{proof}

The cube-uniform quantities use two elementary lemmas.

\begin{LEM}[2.2 (cube bound for a quadratic form)\src{}]
For symmetric $Q\in\R^{p\times p}$ and any positive diagonal $D$:
$\max_{\eta\in\cube}|\eta^\top Q\eta|\le\tr(D)\,\max\big(\lambda_{\max}(D^{-1/2}QD^{-1/2}),\,-\lambda_{\min}(D^{-1/2}QD^{-1/2})\big)=:\qb_D(Q)$.
Likewise $\max_{\eta\in\cube}\|\mathbf D^\top\eta\|\le\sqrt{\tr D}\,\sigma_{\max}(D^{-1/2}\mathbf D)$ for any matrix $\mathbf D$ with $p$ rows.
\end{LEM}
\begin{proof}
$\eta^\top Q\eta=\zeta^\top(D^{-1/2}QD^{-1/2})\zeta$ with $\zeta=D^{1/2}\eta$, $\|\zeta\|^2=\sum_iD_{ii}\eta_i^2\le\tr D$. The second
claim is the same argument for $\|\mathbf D^\top\eta\|=\|(D^{-1/2}\mathbf D)^\top\zeta\|$.
\end{proof}
The implementation takes $\qb(\ell)=\min_D\qb_D(Q_\ell)$ over a few diagonal patterns (identity, row norms, square roots of row norms);
each is sound.

\begin{LEM}[2.3 ($\ell_2$ row-block bounds)\src{}]
If every generator is supported on one 3-row block and block $n$ carries the generators $G_{n,1},\dots,G_{n,k}$, then for any matrix $X$
with 9 rows
\[ \sup_{\eta\in\cube}\|\E(\eta)X\|^2\le\sum_{n=1}^N\max_{s\in\{\pm1\}^k}\Big\|\sum_{l=1}^ks_lG_{n,l}X\Big\|^2 . \]
\end{LEM}
\begin{proof}
The blocks occupy disjoint rows, so $\|\E X\|^2=\max_{\|u\|=1}\sum_n\|\E_nXu\|^2\le\sum_n\|\E_nX\|^2$. Each $\|\E_n(\eta_n)X\|$ is
convex in $\eta_n$, so its maximum over $[-1,1]^k$ is attained at a vertex.
\end{proof}
With $X=V$ and $X=\hh$ this gives $\bar F\ge\sup\|F\|$ and $\bar e\ge\sup\|e\|$; $\|c_1\|\le\|e\|/\sigma_8$ gives a valid $\bar c_1$
(the implementation takes the smaller of this and the first-order radius bound of Lemma~2.2). All first-order bounds scale with $\tau$
and all quadratic ones with $\tau^2$; in particular $\bar F=\bar F_1\tau$, so $\rho=\sigma_8/\bar F$ decreases in $\tau$.
The remainder bound $\bar r_3$ of Corollary~2.1 below is of third order in the following sense. Its numerator has terms that scale as
$\tau^3$ (those with $\bar F\bar S_q$, $\bar F(\sum_j\sigma_j^2\qb(v_j)^2)^{1/2}$ and $\bar F^2\bar c_1$), terms that scale as
$\sigma_9\tau^2$ (those with $\sigma_9\bar F^2$) and terms of higher order, and its divisor is $\bar\sigma_m^2=(\sigma_8-\bar F_1\tau)^2$.
Under $\Pi(\tau)$ the smallest singular value is itself of first order, $\sigma_9\le\|\hat Ah^\star\|/\|h^\star\|=
\|\E(\eta^\star)h^\star\|/\|h^\star\|\le\sup_{\eta\in\cube}\|\E(\eta)\|$, which scales with $\tau$. This is the sense of
$\bar r_3\propto\tau^3$ in Section~4 of the main text; for fixed data $\bar r_3$ is not an exact multiple of $\tau^3$, and it grows
faster as $\bar F$ approaches $\sigma_8$.

\begin{COR}[2.1 (cube-uniform readout and corner certificate)\src{}]\label{cor:2.1}
Let $\rho=\sigma_8/\bar F>1$, $\bar\sigma_m:=\sigma_8-\bar F$, $\bar S_q:=(\sum_{j\le8}\qb(v_j)^2)^{1/2}$,
$\bar S_2:=\bar S_q+\sigma_9\bar F/\sigma_8^2$, $\bar S_2':=(\sum_j\sigma_j^2\qb(v_j)^2)^{1/2}+\sigma_9\bar F/\sigma_8$ and
\[ \bar r_3:=\frac{(\bar\sigma_m+\bar F)\bar F\bar S_2+\bar F\bar S_2'+\bar F^2(\bar S_2+\bar c_1)}{\bar\sigma_m^2}. \]
Then for every $\eta\in\cube$ and every $\ell\in\R^9$, $v=Vc(\eta)$ satisfies
$|\ell^\top v|\le\sum_i|\ell^\top d_i|+\qb(\ell)+\|V^\top\ell\|\,\bar r_3$.
\emph{Corner readout.} For a normalised corner $C$ let $X_j$ be the vector with $(HC)_j=X_j^\top h$, $w:=(\unvec(\hh)\,C)_3$
\textbf{computed at the unit-norm centre} $\hh$\VC{VC2} (with the orientation fixed above), $\hat p_j=\pi_j(\unvec(\hh)C)$ and
$J_j:=(X_j-\hat p_jX_3)/w$ (the corner Jacobian at $\hh$; the earlier true-centred certificate writes it as $X_j/w-y_jX_3/w^2$ with the
unnormalised coordinate $y_j=\hat p_jw$). If $w>0$ and
\[ \mathrm{den}:=1-\frac{\beta}{w}>0,\qquad \beta:=\sum_i|X_3^\top d_i|+\|V^\top X_3\|\bar S_q+\|X_3\|\bar r_3, \]
then under $\Pi(\tau)$, for each coordinate $j$,
\[ |\pi_j(H^\star C)-\hat p_j|\le r^{\mathrm n}_j:=\frac{\sum_i|J_j^\top d_i|+\qb(J_j)+\|J_j\|\,\bar r_3}{\mathrm{den}} . \]
In pixels, the MZ radius of corner $c$ and coordinate $j$ is $r_{cj}(\tau):=r^{\mathrm n}_{cj}/s_2$; the MZ corner certificate is
$r(\tau)=\max_{c,j}r_{cj}(\tau)$. The MZ is \emph{not applicable} (its certificate is $\infty$) if $\rho\le1$ or if some corner has
$w\le0$ or $\mathrm{den}\le0$.
\end{COR}
\begin{proof}
The bound of Theorem~2(iii) is increasing in $\|F\|,\|S_2\|,\|\Sigma S_2\|,\|c_1\|$ and decreasing in $\sigma_m$, so inserting the
cube-uniform bounds and $\sigma_m\ge\bar\sigma_m>0$ gives $\|R_3\|\le\bar r_3$ for every $\eta\in\cube$. The $j$-th coordinate of the
quadratic part of $S_2$ is $v_j^\top V(S_2-\sigma_9\Sigma^{-2}F^\top u_9)=\eta^\top Q_{v_j}\eta$, bounded by $\qb(v_j)$, and
$\|\sigma_9\Sigma^{-2}F^\top u_9\|\le\sigma_9\bar F/\sigma_8^2$; this gives $\bar S_2$ and similarly $\bar S_2'$. Then
$\ell^\top v=\sum_i\eta_i\ell^\top d_i+\eta^\top Q_\ell\eta+\ell^\top VR_3$ (Theorem~2(ii),(iv)) and Lemma~2.2 give the readout bound.
For the corner, $H^\star\propto\unvec(\hh+v)$ by Theorem~2(i) (projections are scale invariant), and with $\delta y_j=X_j^\top v$,
$\delta w=X_3^\top v$ the exact identity
\[ \pi_j(\unvec(\hh+v)C)-\hat p_j=\frac{(\hat p_jw+\delta y_j)}{w+\delta w}-\hat p_j=\frac{J_j^\top v}{1+\delta w/w} \]
holds; $|\delta w|\le\beta$ (the quadratic part of $X_3^\top v$ is bounded by $\|V^\top X_3\|$ times the norm of the vector of quadratic
coordinates), so $1+\delta w/w\ge\mathrm{den}>0$ when $w>0$, and the numerator is bounded by the readout bound with
$\|J_j\|\ge\|V^\top J_j\|$. The pixel conversion is Lemma~1.1.
\end{proof}

\begin{vcorr}{VC2 (found in a later study for the earlier true-centred readout; effect measured by its verifier)\src{}}
In the identity above $v$ lives on the scale of the \emph{unit} centre, so $w$ must be $(\unvec(\hh)C)_3$ with $\|\hh\|=1$. The earlier
true-centred certificate used the corner depth of the unnormalised true homography ($\|H\|_F$ times larger), which made it formally
unsound (correction $+1.08\,\%$ at the median, up to $3.0\,\%$ on its pairs; 12 vertex violations on 6 HPatches v\_ pairs in the first
original-HPatches run). The readout of the closed-form MZ certificate is centred at the observed design, uses $\hh=v_9$ (unit) and is
not affected.
\end{vcorr}

\begin{COR}[2.5 (Theorem~2 of the main text: hypotheses, per-coordinate bound, any estimate, inlier subsets)\DN{DA5}]\label{cor:2.5}
Let $\hh=v_9$ be signed to a positive sum of inlier depths, $\hat H=\unvec(\hh)$, $V=[v_1,\dots,v_8]$ and
$\bar F\ge\sup_{\eta\in\cube}\|\E(\eta)V\|$ (Lemma~2.3). Suppose $\rho=\sigma_8(\hat A)/\bar F>1$ and, at every image corner $c$ with
normalised form $C$, $w_c=(\hat HC)_3>0$ and $\mathrm{den}_c(\tau)>0$. Then under $\Pi(\tau)$:
\begin{enumerate}[(i)]
\item for every corner $c$ and coordinate $j$, $|\pi_j(H^\star\tilde c)-\pi_j(\hat H\tilde c)|\le r_{cj}(\tau)$, hence
 $\max_{c,j}|\pi_j(H^\star\tilde c)-\pi_j(\hat H\tilde c)|\le r(\tau)=\max_{c,j}r_{cj}(\tau)$;
\item for every $3\times3$ matrix $\hat H'$ with finite corner predictions $\hat p'_{cj}=\pi_j(\hat H'\tilde c)$,
 \[ |\pi_j(H^\star\tilde c)-\hat p'_{cj}|\le r_{cj}(\tau)+|\hat p'_{cj}-\hat p_{cj}|, \]
 so the actual max-corner error of $\hat H'$ is at most $\cert^{\mathrm{MZ}}(\hat H'):=\max_{c,j}\big(r_{cj}(\tau)+|\hat p'_{cj}-\hat p_{cj}|\big)$;
 this number is the supremum of $\max_{c,j}|y_{cj}-\hat p'_{cj}|$ over the per-coordinate MZ box $y_{cj}\in[\hat p_{cj}-r_{cj},\hat p_{cj}+r_{cj}]$
 (contained in $\BMZ{c}=\pi(\hat H\tilde c)\pm r(\tau)$), the
 same functional as $\cert(\hat H')$ on the exact box (Proposition~1(ii)); the mean-corner $\ell_2$ version
 $\frac14\sum_c\|(r_{cj}+|\hat p'_{cj}-\hat p_{cj}|)_j\|_2$ is an upper bound of the mean-corner $\ell_2$ error;
\item if the MZ is computed from a subset $Q$ of the inliers, with the Hartley transforms, SVD and bounds of the data
 $(x_{1n},x_{2n})_{n\in Q}$, then (i) and (ii) hold under $\Pi(\tau)$ for all inliers;
\item $\rho$, $w_c$, $\mathrm{den}_c$ and $r_{cj}$ depend only on $(x_1,x_2,\tau)$, the image shape and, in (iii), the choice of $Q$ (a
 seeded subsample chosen without the reference). The MZ has no emptiness test: it
 is finite, or not applicable where $\rho\le1$, $w_c\le0$ or $\mathrm{den}_c\le0$ (an abstention, never a refusal).
\end{enumerate}
\end{COR}
\begin{proof}
(i) is Corollary~2.1 per corner coordinate, converted to pixels. (ii) Triangle inequality applied to (i). For the supremum,
$\sup_{|y-\hat p|\le r}|y-\hat p'|=\max(r+\hat p-\hat p',\,r-\hat p+\hat p')=r+|\hat p'-\hat p|$, and a supremum commutes with a finite
maximum; the $\ell_2$ claim is the per-corner bound inserted into a monotone function. (iii) $\Pi(\tau)$ states $h^\star_3\!\cdot\!\xt_{1n}>0$
and $\|\delta_n\|_\infty\le\tau$ for every inlier $n$, hence for every $n\in Q$: the data of $Q$ satisfy the premise, and Theorem~2 with
Corollary~2.1 applied to them bound the same $H^\star$. (iv) By construction.
\end{proof}

\begin{draftnote}{DA5 -- Theorem~2 as printed in the main text (orientation, per coordinate, any estimate, subsets, floating point)}
(1) \emph{Orientation.} The main text fixes the sign of $v_9$ by a positive sum of inlier depths and requires $w_c>0$ at the four
corners. Mathematically the readout identity needs only $w\ne0$: with $|w|$ in place of $w$ in $\mathrm{den}$ the bound holds for either
sign, because $|1+\delta w/w|\ge1-|\delta w|/|w|$. The implementation divides by the signed $w$, so the hypothesis is stated for the fixed
orientation; with it, $w_c>0$ at the four corners makes the depth of $\hat H$, an affine function of the pixel, positive on the whole
image rectangle and hence at every inlier (gap G2 below records the corner check). (2) The
\emph{per-coordinate} form (i) is Corollary~2.1 read per corner coordinate; the main text prints it with $r_{cj}$ and $r=\max r_{cj}$.
(3) The \emph{any-estimate} clause (ii) is the certificate used for the RANSAC-DLT estimate in Table~1, row j: the MZ box is centred at
the corner predictions of $\hat H=\unvec(\hh)$, and the certificate of another estimate is the exact supremum of its corner error over
that box, by the triangle inequality. (4) \emph{Subsets.} Row j computes the MZ on a seeded subsample of at most 400 inliers; (iii) says
why the certificate stays sound under the premise on all inliers. Lemma~V below gives the nesting of the exact box in the subsample MZ
box. (5) \emph{Floating point.} Theorem~2 and its corollaries are evaluated in floating point (LAPACK eigenvalues and SVD, no interval
arithmetic); row j and the MZ/CMZ ratios are outside the exact verification of Section~\ref{sec:rigour}, and the $+3\times10^{-6}$\,px
inflation applied to row j for consistency with the other rows is not an error bound for the MZ (gap G1). \emph{Review.} Confirmed;
the orientation note (1), the name of the per-coordinate box in (ii) and the dependence on $Q$ in (iv) were made precise.
\end{draftnote}

\begin{gapbox}{G2 (sign of the corner depth in the implementation)}\label{rem:wc}
The corner readout requires $w>0$ (stated in Corollary~2.1). The original implementation of the readout of the closed-form MZ certificate
computed the denominator as $1-(\cdots)/w$ without testing the sign of $w$; for $w<0$ it would exceed 1 and the reported radius would be too small. The
sign was checked on the frozen pairs of the deployable pipeline (3-row DLT centre in Hartley coordinates, oriented as above): every corner
has positive depth on ref1 at $0^\circ/2^\circ/1^\circ$ (510/508/511 pairs, minimum $w$ over mean inlier depth 0.195/0.190/0.160) and on
raw1 (523 pairs, minimum 0.193); on raw3, two pairs (v\_charing\_1\_3, $N=10$; v\_charing\_1\_6, $N=8$) have a corner with $w\le0$. The MZ
is not used with raw3 in the paper. \emph{Update}\DN{DA10}: the rebuild of Table~1 row j on the deployable cache adds the test $w_c>0$ (a
corner with $w_c\le0$ makes the MZ not applicable); it never fires there (minimum $w_c=0.104$ at the unit-norm centre $\hh$ of row j's subsample, over all ref1 pairs; unlike the ratio 0.195 above it is not
divided by the mean inlier depth, and it does not depend on $\tau$).
Not checked: the stress-test pairs of Section~\ref{sec:failure} (the v\_ group uses the MZ). The MZ functions of the code archive
include the test: they report the MZ as not applicable when $w_c\le0$.
\end{gapbox}

\begin{PROP}[2.4 (Cai--Zhang form; cited from \cite{xie2026perturbation}, Thm.~3.1, based on \cite{cai2018rate})]
With reference bases of $\hat A$ and $A^\star$, the quantities of the Cai--Zhang bound satisfy $\alpha\ge\sigma_8-\bar F$,
$\beta\le\sigma_9+\bar e$, $z_{12}\le\bar e$, $z_{21}\le\bar F$, and
$\sin\Theta(\hh,h^\star)\le(\alpha z_{12}+\beta z_{21})/(\alpha^2-\beta^2-\min(z_{12},z_{21})^2)$ whenever the denominator is positive; the
right-hand side is increasing in $z_{12},z_{21},\beta$ and decreasing in $\alpha$, so the bounds may be inserted.
\end{PROP}
This cited bound is used only for the \emph{gauge check}: the polytope of Theorem~1 written in the gauge $\hh^\top h=1$ with positive
orientation contains the positively oriented truth if $\min_n(\unvec(\hh)X_n)_3>\sqrt2\,\sin\Theta_{\mathrm{cert}}\max_n\|X_n\|$
(because $\|\hh-h^\star\|\le\sqrt2\sin\Theta$ for unit vectors at an angle below $90^\circ$; an independent verifier confirmed that a
gauge-free cone formulation reproduces every CMZ value).

\begin{gapbox}{G1 (floating point)}
Theorem~2 and Corollaries~2.1 and 2.5 are evaluated in floating point (LAPACK eigenvalues and SVD, no interval arithmetic). The MZ
certificate (Table~1 row j, the MZ/CMZ ratios) was not verified in exact arithmetic. \emph{Update}\DN{DA10}: row j
now comes from the rebuild on the deployable cache, through the frozen table pipeline (premise 0.881 [0.831] / 0.932 / 0.932 over all pairs
/ $N\ge8$ / issued; abstention 5.8\,\%, of which 5.6\,\% $N<8$ and 0.3\,\% MZ not applicable; cr@3/5/10 0.306 / 0.674 [0.561] / 0.833;
median certificate 3.58\,px over issued certificates; 0 violations under a true premise and 0 silent failures in 1,200 splits); $\rho>1$
held at all 71,323 MZ lattice items (57,803 on row j's subsample, 13,520 with all inliers; minimum 2.28), and the readout divisor failed
on 124 subsample items of 3 pairs with $N=8$--9 (the only non-finite MZ items). Like for like (same estimate, same $\le400$-point
subsample, reference split, per-pair rule's $\tau$), the MZ is $2.39\times$ [q10 1.72,
q90 3.14] the CMZ certificate over the pairs. The per-split median of the per-pair ratio for the same estimate at
the same $\tau$ is $2.41$ [2.35, 2.47] for $\Hest$ at row e's $\tau$ and $2.61$ [2.55, 2.67] for $\Hmid$ at row h's $\tau$ (median
[5th, 95th percentile] over the 200 splits); these two medians are the 2.4--2.6$\times$ of the main text. The MZ certificates are
confirmed by an independent floating-point re-derivation (maximal relative difference $4.1\times10^{-13}$), not by rational or interval
arithmetic. The subsample CMZ denominators of the like-for-like ratio were solved with a warm-started LP engine; a cold re-solve of all
256 such polytopes changes no LP outcome, box sides by at most $9.4\times10^{-6}$\,px and the denominators by at most
$3\times10^{-12}$\,px\src{}. The Cai--Zhang bound is cited, not re-proved here.
\end{gapbox}

\begin{REM}[(Lemma V: a vacuous CMZ means abstain)\DN{DA6}\src{}]\label{rem:V}
Let the MZ be computed from a set $Q$ of inliers ($Q$ may be all inliers) and let $r(\tau)$ be finite, i.e.\ the hypotheses of
Corollary~2.5 hold for the data of $Q$, and let the inliers lie in the image rectangle (as detected keypoints do; used in (ii)).
\begin{enumerate}[(i)]
\item \emph{Nesting.} Every $H\in\Pt$ (the bounded-error set of all inliers) satisfies $|\pi_j(H\tilde c)-\pi_j(\hat H\tilde c)|\le r_{cj}(\tau)$
 for all $c,j$: the exact corner box of $\Pt$ lies inside the MZ box $\BMZ{c}=\pi(\hat H\tilde c)\pm r(\tau)$ (vacuously if $\Pt=\emptyset$),
 also when $Q$ is a proper subset of the inliers.
\item \emph{Uniform corner depth.} There are constants $\mu_m>0$, computable from the data, such that every $h\in\Pt$ with $h_{33}=1$
 has $h_3\!\cdot\!C_m\ge\mu_m$ at each of the four image corners.
\item \emph{No genuine vacuity.} If $\Pt\ne\emptyset$, then $\delta_m=\min_{\Pone}h_3\!\cdot\!C_m\ge\mu_m>0$ for every corner and all
 16 corner ranges are finite: the CMZ is not vacuous. Hence a CMZ that is vacuous although $\Pt\ne\emptyset$ has an unbounded MZ (the
 MZ is not applicable), and a CMZ that is vacuous with $\Pt=\emptyset$ (LP~0 accepting a slice $\Pone$ of Chebyshev radius 0) stands on
 a refuted premise, where the MZ may be finite. The CMZ abstains in both cases; a rule that falls back to a finite MZ on a vacuous
 CMZ (Theorem~4(b)) reaches the MZ only through an undecided LP or through the second case (Theorem~4(d)); when $\Pt\ne\emptyset$, the MZ
 stands in for the CMZ only where an LP is undecided.
\end{enumerate}
\end{REM}
\begin{proof}
(i) Let $H\in\Pt$. Since $\Pt\subseteq\mathcal P_\tau(Q)$ (the premise on all inliers implies the premise on $Q$), $H$ is positively oriented
with $\|x_{2n}-\pi(H\xt_{1n})\|_\infty\le\tau$ for every $n\in Q$: the data of $Q$ are a premise-valid observation of the hypothetical
truth $H$, and by Theorem~1(c) for the data of $Q$, $h$ is a null vector of $\hat A_Q-\E_Q(\eta(H))$ with $\eta(H)\in\cube$. The
hypotheses of Theorem~2 and Corollary~2.1 ($\rho>1$, $w>0$, positive denominators) and the bounds themselves depend only on
$(x_1,x_2,\tau)$ of $Q$, so Corollary~2.5(i) holds for $H$ in the role of $H^\star$.

(ii) Fix $H\in\Pt$ and work in the Hartley coordinates of $Q$. By Theorem~2(i), $\hh^\top h\ne0$ and $\tilde h:=h/(\hh^\top h)=\hh+Vc(\eta(H))$
with $\|c(\eta)\|\le\bar c_1+\bar S_2+\bar r_3=:\bar c$ for every $\eta\in\cube$ (Theorem~2(ii),(iii) with the cube-uniform bounds), so
$\|\tilde h\|\le1+\bar c$. The proof of Corollary~2.1 gives, at each corner $m$, $(\unvec(\tilde h)C^Q_m)_3=w_m+\delta w_m$ with
$|\delta w_m|\le\beta_m<w_m$, hence the depth of $\tilde h$ at the pixel corner $c_m$ is
$d_{\tilde h}(c_m)\ge w_m\,\mathrm{den}_m>0$. (Depths are the same numbers in pixel and in normalised coordinates, because the third row of
$T_2$ is $e_3^\top$.) The depth $x\mapsto d_{\tilde h}(x)=\tilde h_3\!\cdot\!T^Q_1\xt$ is affine in the pixel point $x$ and positive at the
four corners, hence positive on the whole image rectangle, which by hypothesis contains every inlier and hence the centroid $\bar x$
of the inliers. In
particular $\tilde h$ has positive inlier depths; $H\in\Pt$ has positive inlier depths too, and $\tilde h=h/(\hh^\top h)$, so
$\hh^\top h>0$ and the positively oriented representative of $H$ is a positive multiple of $\tilde h$. The gauge $h_{33}=1$ of the CMZ
(Hartley centring of all $N$ inliers) is the depth $1$ at $\bar x$, so the gauged representative is $\tilde h/d_{\tilde h}(\bar x)$ and
its corner depth is $d_{\tilde h}(c_m)/d_{\tilde h}(\bar x)$. The denominator is bounded above by
$\|\tilde h\|\,\|T^Q_1\tilde{\bar x}\|\le(1+\bar c)\max_{m'}\|C^Q_{m'}\|$ (the norm of $T^Q_1\xt$ is convex in $x$, hence maximal at a
corner of the rectangle). Therefore
\[ h_3\!\cdot\!C_m\ \ge\ \mu_m:=\frac{w_m\,\mathrm{den}_m}{(1+\bar c)\max_{m'}\|C^Q_{m'}\|}\ >0 \qquad\text{for every }h\in\Pt\text{ with }h_{33}=1, \]
and $\mu_m$ depends only on the data.

(iii) By Theorem~1(b)(v), $\Pone=\overline{\Pt\cap\{h_{33}=1\}}$ when $\Pt\ne\emptyset$, and $h\mapsto h_3\!\cdot\!C_m$ is continuous, so
the bound of (ii) extends to $\Pone$: $\delta_m\ge\mu_m>0$. With positive depth on the compact $\Pone$ every corner coordinate is
continuous on $\Pone$ and its range is finite (Proposition~1(i)). If $\Pt=\emptyset$ the premise is false by Proposition~1(v); the closure step is then not
available ($\Pone$ may still be non-empty, see the review note of DA3), and the MZ, which has no emptiness test (Corollary~2.5(iv)), may be finite.
The last clause restates Theorem~4(d).
\end{proof}
\status{}{proven}{all 56,554 lattice items with both boxes finite have the exact box
inside the MZ box (largest signed excess $-0.0036$\,px), also with the MZ on all inliers (13,186 items, $-0.074$\,px) and at the rule
$\tau$ of every split (0 violations over 66,697 + 68,045 original and 333,762 + 340,022 fresh pair-split comparisons); all 47
genuinely vacuous CMZ items have an unbounded MZ; earlier, 4,149/4,149 stress-test cases nested (largest excess $-2.70$\,px) and all
2,626 vacuous evaluations of the stress tests had an unbounded MZ (their stored validity flag tested readout validity, not corner
boundedness, and was true for 90 of 99 vacuous subsets); the single ``vacuous CMZ with finite MZ'' item is an LP-0 artefact (Chebyshev
radius $-8.0\times10^{-8}$; the exact verification of Section~\ref{sec:ph-exact} proves $\Pt=\emptyset$: the second case of (iii)); post hoc: the explicit margin $\mu_m$ of
(ii) lies below the certified corner depth $\delta_m$ on all 56,554 items with both boxes finite (smallest ratio $\delta_m/\mu_m=4.86$), and
every inlier of the 4,682 frozen inlier sets with $N\ge8$ lies in the image rectangle\src{}}

\begin{draftnote}{DA6 -- Lemma~V with the hypothesis $\Pt\ne\emptyset$ and the closure step}
The nesting (i) is the earlier Lemma~V, extended to an inlier subset $Q$. The addendum (ii)--(iii) is the statement the main text makes
(``the four corners have positive depth on all of $\Pt$, so a vacuous CMZ has an unbounded MZ when $\Pt\ne\emptyset$''). Its original argument gave
positivity at the corners for every admissible $\tilde h$ and called the margin uniform ``because $\tilde h$ is bounded''; the proof above
makes the margin explicit ($\mu_m$) in the gauge $h_{33}=1$ of the CMZ, which needs the bound $\|\tilde h\|\le1+\bar c$ and the position
of the centroid inside the image rectangle. The CMZ decides vacuity on the closed slice $\Pone$, not on $\Pt$; the step from $\Pt$ to
$\Pone$ is Theorem~1(b)(v) and needs $\Pt\ne\emptyset$, which is why the hypothesis appears in (iii). When $\Pt=\emptyset$ the premise is
refuted, and no guarantee is lost. \emph{Review.} The independent review found the last clause of (iii) too strong: with $\Pt=\emptyset$
a vacuous CMZ can come with a finite MZ, which happened once on the frozen data (the LP-0 artefact of the status line, where the premise
is false; a recipe that falls back to the MZ on a vacuous CMZ issued it there in 5 fresh splits\src{}). (iii) now
says so, and the image-rectangle hypothesis used in (ii) is stated. The main text's ``a vacuous CMZ has an unbounded MZ'' is therefore
(iii) for $\Pt\ne\emptyset$, and its sentence that the MZ stands in for the CMZ only where an LP is undecided holds when
$\Pt\ne\emptyset$; the one exception on HPatches-Exact is this LP-0 artefact, i.e.\ LP numerics, as the main text says.
\end{draftnote}

\begin{vcorr}{VC17 (final verification round)\src{}}
Consequence for Theorem~4: when $\Pt\ne\emptyset$, the MZ branch of its hull can be reached only through an \emph{undecided} CMZ,
never through a vacuous one (qualified after the review of DA6: with $\Pt=\emptyset$ a vacuous CMZ can have a finite MZ,
Lemma~V(iii)). Deployment wording: ``vacuous CMZ: abstain (the MZ is then unbounded too); undecided CMZ: MZ box if finite.''
\end{vcorr}

\begin{REM}[(the readout ratio)]
$\rho\le1$ makes Theorem~2 inapplicable, so $\rho>1$ is necessary for a finite MZ certificate. For the essential matrix the same ratio
predicts vacuity (\hyperref[rem:rho]{Remark on $\rho$} in Section~\ref{sec:pose}).
\end{REM}

\section{Floating-point rigour of the frozen LP certificates (Propositions V1--V6)}\label{sec:rigour}

\textbf{The exact problem}\src{}. Every input of one certificate is a float64 number, i.e.\ an exact dyadic rational: the
final inliers $x_{1n},x_{2n}$, the lattice value $g=1.02^j$ as produced by numpy, the integer corners $c_m$, and the engine's float64
Hartley matrices $T_1,T_2$. The certified object is the pixel-space set $\mathcal P(g)$ of these inputs taken as exact rationals. The
verifier forms $X_n=T_1\xt_{1n}$, $y_n=T_2$-image of $x_{2n}$, $\tau'=s_2g$ and $C_m=T_1\tilde c_m$ exactly. Because the third row of $T_2$
is $e_3^\top$, $H_{\mathrm n}=T_2HT_1^{-1}$ satisfies $h_{\mathrm n,3}\!\cdot\!X_n=h_3\!\cdot\!\xt_{1n}$ and $\pi(H_{\mathrm n}X_n)=
s_2\pi(H\xt_{1n})+t_2$, so
\[ H\in\mathcal P(g)\iff h_{\mathrm n,3}\!\cdot\!X_n>0\ \text{and}\ \M h_{\mathrm n}\le0,\qquad
 \pi_j(H\tilde c_m)=(\pi_j(H_{\mathrm n}C_m)-t_{2j})/s_2\quad\text{(exact).} \]
\emph{Integer form.} All rows are multiplied by one power of two and each $C_m$ by another; neither changes the cone, the sign of
$h_3\!\cdot\!C_m$, or the Charnes--Cooper value (substitute $h'=kh$). Floats are used only to \emph{select} a basis or a triangle; every
selected object is re-checked in exact integer/rational arithmetic, so the selection cannot affect rigour. In V2--V4, $S$ is a set of rows
(the nonbasic rows of the producing HiGHS basis) and $\M_{i,1:8}$, $\M_{i9}$ denote the first eight and the last coefficient of row $i$.

\begin{PROP}[V1 (gauge lemma)]
If $e_3=\sum_n\lambda_nX_n$ with $\lambda_n\ge0$, then $h_{\mathrm n,33}>0$ for every $H\in\mathcal P(g)$.
\end{PROP}
\begin{proof}
$h_{\mathrm n,3}\!\cdot\!X_n>0$ for all $n$ and $\sum_n\lambda_n=1$ (third coordinates), so $h_{\mathrm n,33}=\sum_n\lambda_nh_{\mathrm n,3}
\!\cdot\!X_n>0$. (Theorem~1(b)(i); the hypothesis is checked per pair by exhibiting a triangle of inliers with exact non-negative
barycentric coordinates of $e_3$.)
\end{proof}

\begin{PROP}[V2 (positivity margin)]
Let $y\in\Q^8$, $y\le0$, with $\sum_{i\in S}y_i\M_{i,1:8}=(0,\dots,0,C_{m1},C_{m2})$ exactly. Then every $h\in\Kc$ satisfies
$h_3\!\cdot\!C_m\ge h_9B$ with $B=C_{m3}-\sum_{i\in S}y_i\M_{i9}$. With V1, an exact $B>0$ proves that corner $m$ has positive depth on all of
$\mathcal P(g)$.
\end{PROP}
\begin{proof}
Each $y_i(\M_ih)\ge0$, so $0\le\sum_iy_i\M_ih=h_{31}C_{m1}+h_{32}C_{m2}+h_9\sum_iy_i\M_{i9}$; add $h_9C_{m3}$ to both sides. This is weak
duality for LP~$m$, the positivity LP of corner $m$ (gauge $h_{33}=1$); $y$ comes from the HiGHS basis by an exact $8\times8$ solve.
\end{proof}

\begin{PROP}[V3 (corner bound; Charnes--Cooper accounted for exactly)]
Assume the conclusion of V2 for corner $m$. Let $\sigma\in\{+1,-1\}$ and $(y,y_{\mathrm{eq}})\in\Q^{8}\times\Q$ with $y_i\le0$ ($i\in S$)
and $\sum_{i\in S}y_i\M_i+y_{\mathrm{eq}}\epsilon_m=\sigma\gamma_{jm}$ exactly, where $\epsilon_m=(0_6,C_m)$ and $\gamma_{jm}$ carries $C_m$ in
block $j$. Then $\sigma\pi_j(H_{\mathrm n}C_m)\ge y_{\mathrm{eq}}$ for every $H\in\mathcal P(g)$; in pixels
$L^{\mathrm{rig}}_{mj}=(y_{\mathrm{eq}}-t_{2j})/s_2\le\pi_j(H\tilde c_m)$ for $\sigma=+1$ and $\pi_j(H\tilde c_m)\le U^{\mathrm{rig}}_{mj}=
(-y_{\mathrm{eq}}-t_{2j})/s_2$ for $\sigma=-1$. If moreover the basic point $h_B$ satisfies all $4N$ rows exactly, $y_{\mathrm{eq}}$ is the
exact optimum.
\end{PROP}
\begin{proof}
For $H\in\mathcal P(g)$ put $h'=h_{\mathrm n}/(h_{\mathrm n,3}\!\cdot\!C_m)$, a \emph{positive} rescaling by V2: $\M h'\le0$,
$\epsilon_m\!\cdot\!h'=1$ and $\gamma_{jm}\!\cdot\!h'=\pi_j(H_{\mathrm n}C_m)$. Then $\sigma\gamma_{jm}\!\cdot\!h'=\sum_iy_i(\M_ih')+y_{\mathrm{eq}}
\ge y_{\mathrm{eq}}$. The bound needs only exact dual feasibility; if the basic point is exactly primal feasible, the closure of $\mathcal
P(g)$ attains $y_{\mathrm{eq}}$ (equal primal and dual objectives).
\end{proof}

\begin{PROP}[V4 (refusal = Farkas certificate)]
If $w\in\Q^9$, $w\ge0$, $\sum_{i\in S}w_i\M_{i,1:8}=0$ and $\sum_{i\in S}w_i\M_{i9}>0$ exactly, then $\mathcal P(g)=\emptyset$.
\end{PROP}
\begin{proof}
For $h\in\Kc$, $0\ge w\!\cdot\!\M h=h_9\sum_iw_i\M_{i9}$, so $h_9\le0$, contradicting V1 for any $H\in\mathcal P(g)$. ($w$ is the exact dual
of LP~0 with the bound $r\ge0$ removed, at its HiGHS basis; any positive radius coefficients are allowed.)
\end{proof}

\begin{PROP}[V5 (non-emptiness)]
If $h=(h_{1:8},1)$ satisfies $\M h<0$ in every row, then $H=T_2^{-1}H_{\mathrm n}T_1\in\mathcal P(g)$.
\end{PROP}
\begin{proof}
Rows $r_{n,1}$ and $r_{n,2}$ add to $-2\tau'h_3\!\cdot\!X_n<0$, so every depth is positive, and the rows give the box (Theorem~1(a)).
\end{proof}

\begin{COR}[V6 (rigorous certificate of the issued estimate)]
If V1--V3 hold for all 16 corner LPs, then for the issued float matrix $\hat H$ ($\Hmid$ or $\Hest$) with exact corner projections $\hat
p_{mj}$, $c_{\mathrm{rig}}(\hat H)=\max_{m,j}\max(U^{\mathrm{rig}}_{mj}-\hat p_{mj},\hat p_{mj}-L^{\mathrm{rig}}_{mj})$ satisfies
$|\pi_j(H\tilde c_m)-\hat p_{mj}|\le c_{\mathrm{rig}}$ for every $H\in\mathcal P(g)$, in particular for $H^\star$ whenever the premise holds
at the calibrated $\tau\le g$ (Lemma~M). $c_{\mathrm{rig}}$ is rounded up to float64, $L^{\mathrm{rig}},U^{\mathrm{rig}}$ outward.
\end{COR}

\begin{REM}[(valid but loose bounds)]
V3 holds for \emph{any} exactly dual-feasible basis. At a basis that HiGHS accepts with its default tolerance $10^{-7}$ but whose basic point
violates a row in exact arithmetic, $y_{\mathrm{eq}}$ is valid but possibly loose (up to $1.2\times10^{-5}$\,px observed for cold-start
bases); such LPs are re-solved with tolerance $10^{-10}$ (``polish'') and the better of the two valid bounds is kept. The relaxation fallback
(drop rows with positive multipliers and re-solve) was never needed: every basis met was exactly dual feasible.
\end{REM}
\status{}{proven for all 1,201 splits}{split 7007: 307,165 LPs (14,637 strict-feasibility proofs, 56/56 Farkas refusals,
58,548 positivity and 233,924 corner LPs, all exactly optimal, 262+78 after polish); main-rule gaps $\le2.4\times10^{-11}$\,px; 5.5\,\%
sample of the other splits (92,227 LPs) $\le3.2\times10^{-11}$\,px; post hoc, every frozen lattice certificate of the five builds and
variants (246,531 items, 5,122,591 solved LPs, 242,917 finite certificates; Section~\ref{sec:ph-exact}): all proven, main-rule gaps on the
other 1,200 splits $\le1.5\times10^{-10}$\,px, no inflation failure; independent re-solve of 5.54\,\% of all 5,122,591 solved LPs in other
coordinates, gauge and solver: 0 contradicting decisions}

\begin{vcorr}{VC22 (exact verification, as verifier of the frozen pipeline)\src{}}
(1) One frozen certificate was too small by more than $10^{-6}$\,px: raw1 v\_charing\_1\_5, $j=10$, $+2.79\times10^{-6}$\,px on
350,806.68\,px; hence every certificate is reported $+3\times10^{-6}$\,px\src{}, which changes no premise, certified-ratio,
abstention or violation cell. (2) At tolerance-optimal bases the frozen values were conservative by up to $3.0\times10^{-5}$\,px in
this verification, never optimistic; a later study met $3.8\times10^{-5}$\,px at another frozen lattice point
(Section~\ref{sec:ph-board}). (3) The frozen pipeline's four undecided LP-0 items are exactly empty (Farkas) and may be counted as refusals. (4) Wording: ``5,122,591 LP
optima'' are solved LPs (1,830 infeasible); the pipeline's own re-checker, not the frozen value, was inaccurate on thin polytopes. (5)
Latent hazard: if SciPy \texttt{linprog} is the first HiGHS user in a process, later raw HiGHS objects return \texttt{kError}, which the
status rule maps to ``undecided''; the failure is safe (abstentions) but can silently empty a table.
\end{vcorr}

\begin{gapbox}{G3 (scope of the rigorous verification)}
Proven for all 1,201 splits\src{}: every frozen lattice certificate of the five builds and variants
(every rule and shake angle; 242,917 finite certificates), with no inflation failure and main-rule gaps of at most
$1.5\times10^{-10}$\,px on the other 1,200 splits (Section~\ref{sec:ph-exact}), and every cold-solved point of the original-pair study.
Before the freeze the proof covered the reference split 7007, the 4,390 sampled certificates of the other splits and 38 arbitration
items; the full verification was run post hoc with the same exact machinery. Not rigorously verified: the MZ (row j), the k-of-N certificates of Section~\ref{sec:optional}, the
floating-point original-HPatches rows of Table~2 and the exact-$\tau$ certificates of the original-pair study, the lattice points that
were never solved, every new LP of the pose study and the stress tests (Theorem~4, Theorem~5, Proposition~W rely on floating-point
decisions under the LP safety rules), and the certificates that the later studies solve anew (Sections~\ref{sec:ph-harder},
\ref{sec:ph-matchers}, \ref{sec:ph-reref} and~\ref{sec:ph-board}, and the hull LPs of Remark~1.4). Two numbers of the main text come
from these later certificates: the certified ratios 0.936--0.953 of the learned matchers (its Section~8) and the median certificate of
0.46\,px on the calibration-board frames (its Section~7.3). They are floating-point values with the inflation, checked as
Section~\ref{sec:ph-exact} lists. ``Exact'' certifies the polytope of the float inputs; upstream errors (keypoints, LK) are what the
premise is for, and the premise is calibrated, not proven.
\end{gapbox}

\section{Calibrating the premise (Theorem 3)}\label{sec:calib}

\textbf{Scores.} For a pair with pipeline-selected inliers, $S=\max_n\|\delta_n\|_\infty$ is computed against the calibration reference (on
HPatches-Exact the exact homography); $R=\max_n\|x_{2n}-\pi(\Hest\xt_{1n})\|_\infty$ uses only the pair's own final DLT fit (no reference).
The premise of a pair at $\tau$ is $S\le\tau$ (and $N\ge8$ for an evaluation pair). The \emph{link to the certificate}: if $S\le\tau$ and the
reference has $h_3\!\cdot\!\xt_{1n}>0$ at the inliers, then the reference lies in $\mathcal P(\tau)$ (Theorem~1(a)), so every certificate of
Proposition~1 bounds the actual corner error with respect to the reference. Every probability statement about the premise below is therefore
also a statement about ``reference inside the certified set'' and ``certificate $\ge$ actual error''. A calibrated threshold
$\hat\tau=+\infty$ means that no certificate is issued (an abstention, not a refusal).

\textbf{Assumptions} (all are needed; (A1) and (A3) concern the data and the reference, and the data do not establish them; (A2) and
(A4) describe the procedure):
\begin{enumerate}[label=(A\arabic*)]
\item \emph{Exchangeability} of the calibration units and the new unit: pairs for (a), (b); certifiable sequences for (c) (convention
 below).
\item Each unit's score is one fixed map of its data and its reference (same pipeline, matcher, threshold and resolution for all units).
\item The reference has positive depth $h_3\!\cdot\!\xt_{1n}>0$ at the inliers of every pair (link to Theorem~1).
\item Ties are broken by an independent uniformly random permutation.
\end{enumerate}

\textbf{Convention for sequences}\DN{DA7}. A sequence is \emph{certifiable} if at least one of its pairs has $N\ge8$ (only such pairs can
receive a certificate). $g$ denotes the number of certifiable calibration sequences, $k_\alpha=\lceil(g+1)(1-\alpha)\rceil$, and the
group scores are defined on the pairs with $N\ge8$ of a certifiable sequence: $T_j=\max\{Z_i:i\in\mathsf G_j,\ N_i\ge8\}$ (R9gmax;
with $S$ for $Z$: R8gmax) and $T'_j=Z_{U_j}$, where $U_j$ is drawn uniformly from the pairs with $N\ge8$ of $\mathsf G_j$, independently
of the scores and of the other draws (R9gsub). A calibration sequence without a pair with $N\ge8$ carries no group score and is not
counted in $g$. In the experiments the 36 calibration sequences of a split give $g=36$ in most splits and $g=35$ in the others: for ref1
(at every shake angle) in 59 of the 200 splits, 310 of the 1,000 fresh splits and the reference split, exactly those whose calibration
sequences include v\_colors, the only sequence without a pair with $N\ge8$; raw1 and raw3 always give $g=36$\src{}. Hence $k_{0.1}=34$ or $33$ and $k_{0.05}=g$.

\begin{LEM}[S (selection by a per-unit property keeps exchangeability)\DN{DA7}]
Let $(\mathsf G_1,\dots,\mathsf G_{m+1})$ be exchangeable and $\varphi$ a fixed $\{0,1\}$-valued function of one unit (here
$\varphi=1$ iff the sequence is certifiable). Conditional on the indicator vector $(\varphi(\mathsf G_1),\dots,\varphi(\mathsf G_{m+1}))$,
the sub-family $(\mathsf G_j)_{j:\varphi(\mathsf G_j)=1}$ is exchangeable.
\end{LEM}
\begin{proof}
Fix a pattern $\iota\in\{0,1\}^{m+1}$ with $\Pr(\text{indicator vector}=\iota)>0$ and a permutation $\sigma$ of $\{1,\dots,m+1\}$
that permutes $\{j:\iota_j=1\}$ and fixes the other indices, so that $\iota_{\sigma(j)}=\iota_j$ for all $j$. The joint law of
$(\mathsf G_{\sigma(1)},\dots,\mathsf G_{\sigma(m+1)})$ equals that of $(\mathsf G_1,\dots,\mathsf G_{m+1})$, and the event
``indicator vector $=\iota$'' is the same for both families because $\sigma$ preserves $\iota$. Hence the conditional law given
``indicator vector $=\iota$'' is invariant under every such $\sigma$, which is the claim.
\end{proof}
Consequently, on the event that the new sequence is certifiable, the $g$ certifiable calibration sequences and the new sequence are
exchangeable as units whenever all calibration sequences and the new sequence are, and Theorem~3(c) applies with the random $g$ of the
split; the probability bounds below hold conditionally on $g$ (and therefore also marginally). A new sequence that is not certifiable
receives no certificate at any of its pairs, so no statement is needed for it.

\begin{THM}[3 (premise calibration)\src{}]\label{thm:3}
Let the reference have positive depth at the inliers of every pair (A3)\DN{DA7}, and let $S$, $R$ and $Z=S-R$ be computed by one fixed
procedure for every pair (A2), with ties broken by an independent random permutation (A4).
\begin{enumerate}[(a)]
\item \emph{Split conformal on the per-pair maximum} (C1; rule R8). Let $S_1,\dots,S_J$ be the scores of the calibration pairs and $S_{J+1}$
 that of a new pair, $(S_1,\dots,S_{J+1})$ exchangeable, $k_\alpha=\lceil(J+1)(1-\alpha)\rceil$, and $\hat\tau=S_{(k_\alpha)}$ (the
 $k_\alpha$-th smallest calibration score) if $k_\alpha\le J$, $\hat\tau=+\infty$ (no certificate) otherwise. Then (i)
 $\Pr(S_{J+1}\le\hat\tau)\ge k_\alpha/(J+1)\ge1-\alpha$; (ii) if ties have probability 0, $\Pr(S_{J+1}\le\hat\tau)=k_\alpha/(J+1)<1-\alpha+1/(J+1)$;
 (iii) $\Pr(\text{reference}\in\mathcal P(\hat\tau))\ge1-\alpha$, and the certificate of the new pair is at least its actual corner error
 against the reference with probability $\ge1-\alpha$.\VC{VC10}
\item \emph{Residual anchoring} (C1$'$; rule R9). Let $R_i$ be computed from pair $i$'s observed data alone by the same procedure for every
 pair. Apply (a) to $Z_i=S_i-R_i$: with $\hat q=Z_{(k_\alpha)}$, the threshold $\tau_{J+1}=R_{J+1}+\hat q$ is computable at deployment and
 $\Pr(S_{J+1}\le\tau_{J+1})\ge1-\alpha$. (Same with $Z_i=S_i/R_i$, $R_i>0$, and $\tau=R\hat q$.)
\item \emph{Group versions for dependent pairs} (C3). Let the certifiable calibration sequences $\mathsf G_1,\dots,\mathsf G_g$ and the
 certifiable new sequence $\mathsf G_{g+1}$ be exchangeable as units (Lemma~S), with arbitrary dependence inside a sequence, and
 $k_\alpha=\lceil(g+1)(1-\alpha)\rceil$.
 (c1) \emph{Sequence maximum} (C3(a); R9gmax; R8gmax with $S$): $\hat q=T_{(k_\alpha)}$; then
 $\Pr(\text{every pair with }N\ge8\text{ of the new sequence satisfies its premise at }\tau=R+\hat q)=\Pr(T_{g+1}\le\hat q)\ge1-\alpha$.
 (c2) \emph{One pair with $N\ge8$ per sequence} (C3(b); R9gsub; R8gsub), the subsampling rule of \cite[Sec.~3.3]{dunn2023distribution}: $\hat q'=T'_{(k_\alpha)}$; then a pair drawn uniformly from the pairs
 with $N\ge8$ of the new sequence satisfies its premise at $\tau=R+\hat q'$ with probability $\ge1-\alpha$, i.e.\
 $\mathbb E\big[\,|\mathsf G^{\ge8}_{g+1}|^{-1}\sum_{i\in\mathsf G^{\ge8}_{g+1}}\mathbf 1\{Z_i\le\hat q'\}\big]\ge1-\alpha$, where
 $\mathsf G^{\ge8}_{g+1}$ is the set of pairs with $N\ge8$ of the new sequence.
 (c3) Both give $\hat q=+\infty$ (no certificate) unless $g\ge1/\alpha-1$: $g\ge9$ for $\alpha=0.1$, $g\ge19$ for $\alpha=0.05$,
 $g\ge4$ for $\alpha=0.2$.
\item \emph{Rounding.} The bounds of (a)--(c) hold for the certifier that rounds $\hat\tau$ up to $\G$ (Lemma~M(e)).
\end{enumerate}
\end{THM}
\status{}{proven}{an independent verifier checked C1, C1$'$, C2, C3,
C4 line by line and numerically (Beta law, PAC rank, ties, a clustered model); measured on HPatches-Exact (main rule R9gmax, $\alpha=0.1$;
$g=36$ in 141 and $g=35$ in 59 of the 200 splits): C3(a) event 0.915 of the evaluation sequences (fresh splits 0.918) against
0.918, the split-weighted mean of $k_\alpha/(g+1)=34/37=0.919$ ($g=36$) and $33/36=0.917$ ($g=35$); R9gsub covers 0.917 of
the $N\ge8$ pairs per sequence (fresh 0.919)}

\begin{proof}
(a) Order the $J+1$ scores increasingly, ties broken by the independent random permutation, and let $\varrho$ be the position of
$S_{J+1}$. Exchangeability and the independent tie-breaking make $\varrho$ uniform on $\{1,\dots,J+1\}$, so $\Pr(\varrho\le k_\alpha)=
k_\alpha/(J+1)$. If $\varrho\le k_\alpha$, the first $k_\alpha+1$ positions hold $S_{J+1}$ and exactly $k_\alpha$ calibration scores, so the
$k_\alpha$-th smallest calibration score sits at position $k_\alpha+1$ and $S_{(k_\alpha)}\ge S_{J+1}$. Hence $\{\varrho\le k_\alpha\}
\subseteq\{S_{J+1}\le\hat\tau\}$, which gives (i) because $k_\alpha\ge(J+1)(1-\alpha)$. Without ties, $\varrho\ge k_\alpha+1$ means
positions $1..k_\alpha$ all hold calibration scores and $S_{(k_\alpha)}<S_{J+1}$; so the two events are equal and (ii) follows from
$k_\alpha<(J+1)(1-\alpha)+1$. (iii) is (i) with the link above, which uses (A3). If $k_\alpha>J$, $\hat\tau=+\infty$, no certificate is
issued and (i) holds trivially.
(b) $Z_i=\phi(\text{pair }i)$ for one fixed map $\phi$, so $(Z_1,\dots,Z_{J+1})$ is exchangeable whenever the pairs are, and
$\{Z_{J+1}\le\hat q\}=\{S_{J+1}\le R_{J+1}+\hat q\}$.
(c1) $T_j=\phi(\mathsf G_j)$ for one fixed $\phi$ (the maximum of $Z$ over the pairs with $N\ge8$, which is a function of the sequence's
data and reference), so $(T_1,\dots,T_{g+1})$ is exchangeable; apply (a)(i). The event $T_{g+1}\le\hat q$ is exactly ``$Z_i\le\hat q$ for
every pair $i$ with $N\ge8$ of the new sequence''.
(c2) The joint law of $((\mathsf G_1,U_1),\dots,(\mathsf G_{g+1},U_{g+1}))$ is invariant under permutations of the indices (the sequences are
exchangeable, and the conditional law of $U_j$ given all sequences is the uniform law on the $N\ge8$ pairs of $\mathsf G_j$, the same rule for
every $j$); hence $(T'_1,\dots,T'_{g+1})$ is exchangeable and (a)(i) gives $\Pr(Z_{U_{g+1}}\le\hat q')\ge1-\alpha$. Conditioning on the data
($U_{g+1}$ is uniform on $\mathsf G^{\ge8}_{g+1}$ and independent of $\hat q'$ given the data) turns the left side into the stated
expectation.
(c3) $k_\alpha\le g\iff(g+1)(1-\alpha)\le g\iff g\ge(1-\alpha)/\alpha$. (d) Lemma~M(e).
\end{proof}

\begin{draftnote}{DA7 -- hypotheses and convention of Theorem~3 as printed in the main text}
(1) \emph{Positive depth of the reference} is now a hypothesis of the whole theorem, as in the main text, instead of a side condition
of (a)(iii) (VC10). (2) \emph{The convention for $g$} follows the frozen calibration rules: calibration pairs with $N\ge8$ are grouped by
sequence, $g$ is the number of groups, the R9gmax score is the maximum of $Z$ over the group, and the R9gsub draw picks one index per
group, i.e.\ one pair with $N\ge8$ per certifiable sequence (a seeded uniform draw, the same for both $\alpha$). Lemma~S shows that
restricting an exchangeable family to the certifiable sequences keeps exchangeability, so the guarantee holds conditionally on the
random $g$ (35 or 36 here); $k_\alpha$ is computed from that $g$. (3) \emph{$+\infty$ means no certificate}: a rule whose rank exceeds
its calibration size issues nothing; this is an abstention and never a refusal in the sense of Proposition~1(v). (4) In (c2) the measured
quantity of the main text (``covers 0.917 of the $N\ge8$ pairs per sequence'') is the expectation in (c2), averaged over splits. \emph{Review.} The convention and the theorem were confirmed against the frozen
rules; the proof of Lemma~S now fixes the indicator pattern first, and VC12(2) was aligned with (4).
\end{draftnote}

\begin{vcorr}{VC10 (independent verifier)\src{}}
The original statement of (a)(iii) omitted the positive-depth condition (A3) on the reference; without it the reference need not lie in
$\mathcal P(\hat\tau)$ (Theorem~1 requires positive orientation). The condition is now a hypothesis of the whole theorem.
\end{vcorr}

\begin{vcorr}{VC11 (independent verifier)\src{}}
The guarantee of (a) and (b) assumes \emph{exchangeable pairs}. The deployment protocol calibrates on some sequences and deploys on new ones,
and the five pairs of an HPatches sequence share image~1; pair-level rules therefore carry no proven guarantee there. Measured on the
first HPatches-Exact build: pair-level R8 under sequence splits has mean coverage 0.8965 over 1,000 splits ($z=-2.6$ against 0.9);
pair-level R9 is empirically nominal (0.8996) but not proven. Only the group versions (c) carry a guarantee for new sequences; the paper's
main rule R9gmax ($\alpha=0.1$) uses (c1) together with (b).
\end{vcorr}

\begin{PROP}[C2 (spread of the coverage over calibration draws)\src{}]
Let $\mathcal C(\hat\tau)=\Pr(S_{J+1}\le\hat\tau\mid\text{calibration pairs})$.
(a) If the scores are i.i.d.\ with a continuous CDF $F$, then $\mathcal C(S_{(k)})\sim\mathrm{Beta}(k,J+1-k)$, and the empirical coverage on
$m$ further i.i.d.\ pairs is $\mathrm{BetaBinomial}(m,k,J+1-k)/m$.
(b) Under (a), $\Pr(\mathcal C(S_{(k)})<t)=\Pr(\mathrm{Binomial}(J,t)\ge k)$; the rank $k_{\mathrm{PAC}}=\min\{k\le J:\Pr(\mathrm{Binomial}(J,
1-\alpha)\ge k)\le\delta\}$ gives $\Pr_{\mathrm{cal}}(\mathcal C(\hat\tau)\ge1-\alpha)\ge1-\delta$ (training-conditional version
\cite{vovk2012conditional}).
(c) If $J+m$ distinct exchangeable scores are split uniformly at random into $J$ calibration and $m$ evaluation scores, the number $I$ of
evaluation scores $\le S_{(k)}$ has $\Pr(I=i)=\binom{k-1+i}{i}\binom{J-k+m-i}{m-i}/\binom{J+m}{J}$ (negative hypergeometric) and
$\mathbb E[I/m]=k/(J+1)$.
\end{PROP}
\begin{proof}
(a) $U_i=F(S_i)$ are i.i.d.\ uniform and $F$ is non-decreasing, so $F(S_{(k)})=U_{(k)}\sim\mathrm{Beta}(k,J+1-k)$; given the calibration
pairs each further pair is covered independently with probability $\mathcal C$, and integrating the Binomial over the Beta law gives the
Beta-binomial. (b) $U_{(k)}<t$ iff at least $k$ of the $J$ uniforms are $<t$. (c) The labels of the sorted list form a uniformly random
arrangement of $J$ calibration and $m$ evaluation labels; $I=i$ iff the $k$-th calibration label is at position $k+i$ (count the
arrangements before and after). For the mean, each evaluation score with the $J$ calibration scores forms an exchangeable tie-free
$(J{+}1)$-tuple, so by Theorem~3(a)(ii) it lies below $S_{(k)}$ with probability $k/(J+1)$.
\end{proof}

\begin{COR}[C2$'$ (spread of the group rule's coverage; the $k=g$ rule)\DN{DA8}]\label{cor:C2p}
Let the group scores $T_1,\dots,T_g$ of the certifiable calibration sequences and $T_{g+1}$ of the new sequence be i.i.d.\ with a
continuous law (an idealisation of the exchangeability in Theorem~3(c); exchangeability alone gives only the marginal bound). Then
$\mathcal C:=\Pr(T_{g+1}\le T_{(k)}\mid T_1,\dots,T_g)$, the calibration-conditional probability that every $N\ge8$ pair of the new
sequence satisfies its premise, has $\mathcal C\sim\mathrm{Beta}(k,g+1-k)$ and $\Pr(\mathcal C<t)=\Pr(\mathrm{Binomial}(g,t)\ge k)$.
\begin{enumerate}[(a)]
\item \emph{Main rule} ($\alpha=0.1$). $g=36$, $k=34$: mean $34/37=0.919$, 5th / 50th / 95th percentile $0.835$ / $0.926$ / $0.977$,
 $\Pr(\mathcal C\ge0.9)=0.712$. $g=35$, $k=33$: mean $0.917$, 5th percentile $0.831$, $\Pr(\mathcal C\ge0.9)=0.694$.
\item \emph{The $k=g$ rule.} For $19\le g\le38$ the $\alpha=0.05$ group rules have $k_{0.05}=g$, i.e.\ $\hat q$ is the largest
 calibration group score; then $\mathcal C\sim\mathrm{Beta}(g,1)$, $\Pr(\mathcal C<t)=t^g$, and for $g=36$: mean $36/37=0.973$, 5th
 percentile $0.920$, $\Pr(\mathcal C\ge0.9)=1-0.9^{36}=0.977$, $\Pr(\mathcal C\ge0.95)=0.842$ (for $g=35$: $0.972$, $0.918$, $0.975$,
 $0.834$). The $k=g$ rule is the training-conditional rule of Proposition~C2(b) at $\alpha=\delta=0.1$ for $22\le g\le37$: there
 $k_{\mathrm{PAC}}=g$, while for $g\le21$ no rank satisfies the PAC condition ($0.9^g>0.1$) and for $g\ge38$ $k_{\mathrm{PAC}}<g$.
\item For comparison, the pair-level rule with $J=170$ calibration pairs (the median over splits; range 160--178) and $k=154$ ($\alpha=0.1$) has mean $0.9006$ and 5th / 95th
 percentile $0.861$ / $0.935$ (its exchangeability hypothesis fails under sequence splits, VC11).
\end{enumerate}
\end{COR}
\begin{proof}
Proposition~C2(a),(b) with the $g$ group scores in the role of the $J$ pair scores. For $k=g$ the binomial identity reads
$\Pr(\mathrm{Binomial}(g,t)\ge g)=t^g$. The
rank identity $k_{0.05}=g$ holds iff $g-1<0.95(g+1)\le g$, i.e.\ $19\le g\le38$. For the PAC claim, $\Pr(\mathrm{Binomial}(g,0.9)\ge g)=0.9^g
\le0.1$ iff $g\ge22$, and $\Pr(\mathrm{Binomial}(g,0.9)\ge g-1)=0.9^g+g\,0.9^{g-1}\,0.1>0.1$ for $g\le37$, so $k_{\mathrm{PAC}}=g$
exactly for $22\le g\le37$. The percentiles and probabilities are evaluated from the binomial identity (closed form, no data).
\end{proof}

\begin{draftnote}{DA8 -- the calibration-conditional spread and the $k=g$ reading}
The main text reports marginal guarantees and averages over splits. Corollary~C2$'$ gives, under an i.i.d.\ idealisation of the group
scores, the spread of the coverage \emph{conditional on one calibration draw}: for the main rule the 5th percentile of the
calibration-conditional coverage is about $0.835$, and about $71\,\%$ of calibration draws give a rule with coverage $\ge0.9$. The
$\alpha=0.05$ group rules of the paper use the largest calibration group score ($k=g$, with $g=35$ in some splits); (b) states what
this buys: coverage $\ge0.9$ for $97.7\,\%$ of calibration draws, which is the training-conditional (PAC) guarantee at
$\alpha=\delta=0.1$. The numbers are closed-form evaluations of the Beta law (no experiment); the i.i.d.\ idealisation is stronger than
exchangeability and the stratified splits make it approximate (VC12(3)). \emph{Review.} Every number was reproduced exactly (exact
binomials and Beta quantiles); $J=170$ in (c) is the median over splits.
\end{draftnote}

\begin{vcorr}{VC12 (independent verifier)\src{}}
(1) The law in C2(c) equals the Beta-binomial of C2(a) (the original treated them as two theory columns). (2) C3(b) bounds the
\emph{per-group average} coverage; the original calibration study pooled pairs over groups, which is nearly the same here (about 5 pairs per group), and the frozen
pipeline reports the per-group average itself (DA7(4)). (3) The
split is stratified by type (fixed 17 i\_ + 19 v\_ calibration sequences), so the calibration and new groups are not literally an
exchangeable draw: exchangeability holds within type, exactly for a type-wise rule and approximately for the pooled-type score. (4) The
agreement of pair splits with C2(c) is exact by construction for any pool of distinct scores; it checks the implementation, not
exchangeability. (5) Table~1 reports medians over splits, whereas the theorem bounds the mean; Section~5 and Fig.~2(b) of the main
text give means.
\end{vcorr}

\begin{COR}[C4 (k-of-N and two-level premises)\src{}]
(a) For a $\tau$ fixed independently of the calibration pairs, $V_i=m_i(\tau)/N_i$ (fraction of inliers above $\tau$) is a pair score; with
$\hat c=V_{(k_\alpha)}$, $\Pr(m_{J+1}(\tau)\le\hat cN_{J+1})\ge1-\alpha$, so the exact k-of-N set with $k=\lfloor\hat cN\rfloor$ contains
the reference with probability $\ge1-\alpha$. (b) Two-level: with $\eta$ fixed independently, $\eta_{\max}$ the conformal quantile of $S$ at
level $\alpha_1$ and $\hat c$ that of $V(\eta)$ at level $\alpha_2$ (same calibration pairs): $\Pr(\text{two-level premise})\ge
1-\alpha_1-\alpha_2$.
\end{COR}
\begin{proof}
Theorem~3(a) applied to $V$ (resp.\ $S$ and $V$); $m$ is an integer, so $m\le cN\iff m\le\lfloor cN\rfloor$; union bound for (b). The
k-of-N and two-level rules that the calibration study ran fit $\tau$ and $c$ on the same calibration pairs with plain quantiles and
have no finite-sample guarantee; C4 is the version that has one (not run).
\end{proof}

\begin{REM}[(why pooled quantiles fail)]
A pooled quantile $q$ of the inlier errors controls the fraction of \emph{inliers} above $q$, not the fraction of \emph{pairs} with some
inlier above $q$. A pooled quantile at level $1-1/(10N)$, with $N$ the pair's inlier count, would give a per-pair rate $\ge0.9$ if the
$N$ inlier errors of a pair were independent draws:
$(1-\tfrac1{10N})^N\ge0.9$ (Bernoulli). Within-pair errors are dependent (a reference error or a wrong consensus shifts all of them).
\end{REM}

\begin{gapbox}{G4 (what Theorem 3 does not say)}
(i) The guarantee is marginal over the calibration draw and the new unit, not conditional on a pair or its difficulty
(Corollary~C2$'$ gives the calibration-conditional spread under an idealisation). (ii) It needs (A1) between calibration and deployment;
the stratified split makes it approximate (VC12(3)); a change of sequence type, sensor, tracker, RANSAC threshold, resolution or scene
breaks it (calibration study, Appendix~\ref{app:calstudy}: EuRoC cross-sequence 0.750, cross-dataset 0.066). (iii) It is relative to the calibration reference; a
premise about the true homography follows only from an exact reference. (iv) Pair-level rules have no proof under sequence deployment
(VC11). (v) The premise rates in the paper are measured (oracle-assisted), not proven.
\end{gapbox}

\section{Silent failures and deployment (Propositions 2, \texorpdfstring{$1'$}{1'}, W, G, Theorem 4)}\label{sec:failure}

\textbf{Notation.} For per-point boxes $B_n$ let $\mathcal P(B)=\{H:\ h_3\!\cdot\!\xt_{1n}>0,\ \pi(H\xt_{1n})\in B_n\ \forall n\}$; the CMZ is
$\Pt(x_2)=\mathcal P(\{x_{2n}\pm\tau\})$. A \emph{gate} maps the certifier's information to \{alarm, pass\}; it is \emph{sound} for a premise
if it never alarms when the premise holds. Because the certifier does not know $H^\star$, a sound data-only gate must not alarm for
\emph{any} admissible truth that satisfies the premise.

\begin{PROP}[2 (no data-only test beats emptiness; global shift)\src{}]\label{prop:2}
\begin{enumerate}[(a)]
\item Let $\varphi$ depend only on $(x_1,x_2,\tau)$ and be sound for $\Pv$ over the class of \emph{all} positively oriented homographies (no
 motion prior). Then $\varphi(x_1,x_2)=$ alarm implies $\Pt(x_2)=\emptyset$. Hence the emptiness test is the most powerful sound data-only gate
 (in the sense of alarm-set inclusion), and a violation after which $\Pt$ is non-empty, in particular every violation that some homography
 explains within $\tau$, is undetectable by any sound data-only gate.
\item Let $x'_{2n}=x_{2n}+s$ for all $n$ and $T_s$ the pixel translation by $s$.
 (i) $\Pt(x'_2)=T_s\Pt(x_2)$: the refusal decision is unchanged, $L'=L+s$, $U'=U+s$, the width is unchanged and the midpoint estimate is
 $T_s\Hmid$; the same holds for the k-of-N set.
 (ii) With $T_2$ computed from the observed points, the normalised second-image data are identical; hence the closed-form MZ certificate
 $r$ is identical, the DLT estimate is $T_s\hat H$, and the in-sample residuals are identical.
 (iii) The CMZ excludes the truth iff $s_j>g_{cj}-L_{cj}$ or $-s_j>U_{cj}-g_{cj}$ for some corner coordinate $(c,j)$ ($g$: true corner).
 Since $U_{cj}-L_{cj}\le2\cert_{\mathrm{mid}}$, \emph{every} shift with $\|s\|_\infty>2\cert_{\mathrm{mid}}$ produces a silent CMZ failure
 when the clean premise held; the MZ fails iff $\max_{c,j}|e_{cj}+s_j|>r$ ($e$: clean corner error of $\hat H$), i.e.\ never for
 $\|s\|_\infty\le r-\|e\|_\infty$.
\end{enumerate}
\end{PROP}
\status{}{proven}{two independent verifiers checked the proofs line by line; the closed-form exit and MZ
criteria agree with the stored outcomes in 819/819 V1 cases (MZ change $\le2.1\times10^{-14}$, CMZ shift error $\le2.7\times10^{-12}$\,px)}
\begin{proof}
(a) If $H'\in\Pt(x_2)$, the data are exactly a premise-valid observation of the admissible truth $H'$ (noise $x_{2n}-\pi(H'\xt_{1n})$ inside
the box, $H'$ positively oriented); soundness for that truth forces $\varphi=$ pass. Maximality: the emptiness test itself is sound, because
$H^\star\in\Pt$ under $\Pv$.
(b)(i) $\pi(T_sy)=\pi(y)+s$, so $\|\pi(H\xt_1)-x_2-s\|_\infty=\|\pi(T_{-s}H\xt_1)-x_2\|_\infty$; $T_{-s}$ does not change the third row of $H$
(positivity preserved), and $\pi_j(H\tilde c)=\pi_j(T_{-s}H\tilde c)+s_j$. (ii) The Hartley transform of the shifted points is $T_2'=T_2T_{-s}$
(same scale, centroid moved by $s$), so $T_2'\tilde x'_{2n}=T_2\tilde x_{2n}$; the normalised design, its SVD and the generators (which depend
on $x_1$ and the scale only) are identical, hence so is the certificate; $\hat H'=T_2'^{-1}\hat H_{\mathrm n}T_1=T_s\hat H$.
(iii) By (i), the truth is in $[L+s,U+s]$ iff $s\in[g-U,g-L]$ coordinate-wise; for $j$ with $|s_j|=\|s\|_\infty$ the interval
$[g_{cj}-U_{cj},g_{cj}-L_{cj}]$ contains 0 (clean premise) and has length at most $2\cert_{\mathrm{mid}}$. The MZ statement follows from (ii):
the shifted estimate errs by $e+s$ and $r$ is unchanged.
\end{proof}

\begin{vcorr}{VC14 (independent verifiers)\src{}}
Proposition~2(a) holds for the admissible class of \emph{all} positively oriented homographies, i.e.\ without a motion prior; with a prior on
$H$ it must be relativised (Proposition~$1'$). The correct statement is ``no sound test that sees only the correspondences, and uses no
motion prior, can detect a violation that some homography explains within $\tau$'', the vision instance of the undetectable-fault limit
of integrity monitoring \cite{bruvik2026protection}. Related correction: ``the empty polytope \emph{exactly} flags premise violations'' is
wrong; emptiness is a sound refutation (it never refused a premise-true pair) but caught only 16/96, 181/250 and 267/292 violations at
$\tau_{\mathrm{cal}}$, 0.5 and 0.3\,px on the synthetic rotation set, and none of the homography-consistent ones (in the verifier's
stress test of the readout study, a global shift of 0.3--2$\tau$ on box-filling noise failed silently 24/24 times;
Figure~\ref{fig:failures-supp} gives the rates of the stress tests of Section~\ref{sec:stress-main}). The paper therefore does not say
``only the CMZ is falsifiable''.
\end{vcorr}

\textbf{A real instance.} Without sub-pixel refinement the deployable build of v\_tabletop\_1\_4 (raw1) locks onto a wrong 11-point consensus
that a homography explains ($S=356.99$\,px, $R=0.405$\,px; exact $S$ within $1.7\times10^{-13}$\,px); no data-only check can flag it; after
refinement 7 points remain and the certifier abstains ($N<8$).

\begin{PROP}[$1'$ (with a motion prior)\src{}]
Let $M$ be a set of positively oriented homographies and $\Pi_M$: $H^\star\in M$.
(i) A gate $\varphi(x_1,x_2,\tau,M)$ that is sound for $\Pv\wedge\Pi_M$ alarms only if $\Pt(x_2)\cap M=\emptyset$, and the test
``$\Pt(x_2)\cap M=\emptyset$'' is itself sound for $\Pv\wedge\Pi_M$; replacing $M$ by an outer enclosure $M^+$ keeps soundness and weakens power.
(ii) Global shift: $\Pt(x_2+s)\cap M=(T_s\Pt(x_2))\cap M$. If $|s_j|\le\tau-\max_n|\delta_{nj}|$ for $j=1,2$, no sound gate with any prior
containing $H^\star$ can alarm. If, for some inlier $n$, coordinate $j$ and $[a_{nj},b_{nj}]=M^+_{nj}$ (the point box of the enclosure),
$s_j>\tau+(b_{nj}-\pi_j(H^\star\xt_{1n}))-\delta_{nj}$ (or the mirrored condition), the tube gate alarms; in particular every shift with
$|s_j|>\tau+W_{nj}+|\delta_{nj}|$ ($W_{nj}$ the width of $M^+_{nj}$) is detected.
(iii) If the prior is obtained by a shift-equivariant procedure from data carrying the same shift ($M'=T_sM$), then
$\Pt(x_2+s)\cap T_sM=T_s(\Pt(x_2)\cap M)$: the decision equals the clean one and the violation is undetectable.
\end{PROP}
\begin{proof}
(i) As Proposition~2(a) with the admissible class restricted to $M$; under both premises $H^\star$ lies in the intersection. (ii) The identity
is Proposition~2(b)(i). First claim: $|x_{2nj}+s_j-\pi_j(H^\star\xt_{1n})|=|\delta_{nj}+s_j|\le\tau$ for all $n,j$, so $H^\star\in\Pt(x_2+s)
\cap M$. Second claim: $\pi_j(H^\star\xt_{1n})=x_{2nj}-\delta_{nj}\in[a_{nj},b_{nj}]$; the data interval $[x_{2nj}+s_j-\tau,x_{2nj}+s_j+\tau]$
misses $[a_{nj},b_{nj}]$ when $x_{2nj}+s_j-\tau>b_{nj}$, i.e.\ $s_j>\tau+(b_{nj}-\pi_j(H^\star\xt_{1n}))-\delta_{nj}$, and
$b_{nj}-\pi_j(H^\star\xt_{1n})\le W_{nj}$; then no $H$ satisfies both boxes of point $n$. (iii) Proposition~2(b)(i) and bijectivity of $T_s$.
\end{proof}
\status{}{proven}{final verification round: 276 transient V1 gates in the ``undetectable'' regime gave 0 alarms, 715 in
the ``must detect'' regime gave 0 misses}
\begin{vcorr}{VC19 (final verification round)\src{}}
(iii) needs a \emph{shift-equivariant} prior. The measured rotation-only prior is not equivariant: at a prior half-width of $0.01^\circ$ it detected persistent
shifts of 2/3/5/8$\tau$ in 7.2/18.1/27.7/47.0\,\% of the cases (0\,\% up to $\tau$). The wording of the original derivation,
``none that are shared by the frames the prior was built from'', holds only for shift-equivariant priors. The transient motion prior of the stress tests is centred around the
true rotation by construction (Appendix~\ref{app:oracle}, row 34).
\end{vcorr}

\begin{PROP}[W (inflated tolerance)\src{}]
For $\tau_2\ge\tau$, $\Pt(x_2)\subseteq\mathcal P_{\tau_2}(x_2)$. If the observed points satisfy $\max_n\|x_{2n}-\pi(H^\star\xt_{1n})\|_\infty
\le\tau_2$ and $H^\star$ is positively oriented at the inliers, then $H^\star\in\mathcal P_{\tau_2}(x_2)$ and the exact corner box of
$\mathcal P_{\tau_2}(x_2)$ contains the true corners: CMZ$(\tau_2)$ cannot fail silently. In particular, for a violation that moves every
observed point by at most $\lambda\tau$, on data whose base noise has $\max_n\|\delta_n\|_\infty=\mu_0$, CMZ$(\kappa\tau)$ has no silent
failure whenever $\lambda\le\kappa-\mu_0/\tau$; under $\Pi(\tau)$ ($\mu_0\le\tau$) this covers every $\lambda\le\kappa-1$.
\end{PROP}
\begin{proof}
Triangle inequality: $\|x^{\mathrm{viol}}_{2n}-\pi(H^\star\xt_{1n})\|_\infty\le\|x^{\mathrm{viol}}_{2n}-x_{2n}\|_\infty+\|\delta_n\|_\infty\le
\lambda\tau+\mu_0\le\kappa\tau$; then the premise of the polytope at $\kappa\tau$ holds (Lemma~M(a) for the inclusion), and the ranges are
exact over a set containing $H^\star$ (Proposition~1).
\end{proof}
\status{}{proven}{the violation generators displace every point by at most $\lambda\tau$ (verifier: $\le6.5\times
10^{-13}$ relative)}
\begin{vcorr}{VC18 (final verification round)\src{}}
$\mu_0$ is unknown in deployment and bounded only by the calibrated premise ($\mu_0\le\tau$), so the deployable proven range is
$\lambda\le\kappa-1$; at the MZ-matched factors $\kappa_g=2.36$--$2.86$ this is $\lambda\le1.36$--$1.86$, not 2. Of the 2,808 zero-failure cases
at $\lambda\le2$, 2,721 are covered by Proposition~W and 87 (60 of them V1 at $\lambda=2$) lie outside its hypothesis: their zeros are an
empirical margin. Deployable form: issue CMZ$(\kappa\tau)$ with $\kappa\ge\lambda_{\max}+1$. The MZ has no analogous statement (Theorem~2
covers $\Pi(\tau)$ only); its empirical margin up to $3\tau$ comes from its radius of 7--9$\tau$. $\kappa_g$ is matched in-sample on the
evaluated pairs and is a comparison device, not a deployable rule (Appendix~\ref{app:oracle}).
\end{vcorr}

\subsection{The sensor tube and the corrected hull}

\begin{PROP}[G (sound gyroscope tube)\src{}]\label{prop:G}
Model: the rotation vector of $R^\star$ lies in $\omega_{\mathrm g}+[-\beta,\beta]^3$ ($\omega_{\mathrm g}$: measured increment), and the true
image-2 position of every point deviates from the rotation-only prediction by at most the parallax half-width $p_{\mathrm{par}}=ft/Z$;
$\mathsf K$ has square pixels and no skew. For $X=\mathsf K^{-1}\xt$ write $q(d)=\exp([\omega_{\mathrm g}+d]_\times)X=q_0+[d]_\times X+r$ with
$q_0=\exp([\omega_{\mathrm g}]_\times)X$. Then
(i) $\|r\|\le\rho_r:=\|d\|(\|\omega_{\mathrm g}\|+\|d\|/2)\|X\|$ for $|d_j|\le\beta_j$;
(ii) for $a\in\{1,2\}$, with $c=q_0$, $G_j=\beta_j[e_j]_\times X$, $r_a=\sum_j|(G_j)_a|+\rho_r$, $r_w=\sum_j|(G_j)_3|+\rho_r$,
$|a|_{\max}=|c_a|+r_a$, $w_{\min}=c_3-r_w>0$ and $\bar R=r_ar_w/c_3^2+|a|_{\max}r_w^2/(c_3^2w_{\min})$, the box
\[ \frac{c_a}{c_3}\pm\Big(\sum_j\frac{|(G_j)_a-(c_a/c_3)(G_j)_3|}{c_3}+\frac{\rho_r(1+|c_a/c_3|)}{c_3}+\bar R\Big) \]
(normalised coordinates; multiply by $f$ for pixels) widened by $\pm p_{\mathrm{par}}$ contains $\pi_a(H^\star\xt)$.
\end{PROP}
\begin{proof}
(i) Duhamel: $\exp(A+D)-\exp(A)-D=\int_0^1[\exp((1-s)(A+D))D\exp(sA)-D]\,ds$ with $A=[\omega_{\mathrm g}]_\times$, $D=[d]_\times$; the
integrand equals $(\exp((1-s)(A+D))-I)D\exp(sA)+D(\exp(sA)-I)$, of norm at most $(1-s)\|\omega_{\mathrm g}+d\|\|d\|+s\|\omega_{\mathrm g}\|
\|d\|$ (using $\|\exp([b]_\times)-I\|=2\sin(\|b\|/2)\le\|b\|$), which integrates to $\|d\|(\|\omega_{\mathrm g}\|+\|d\|/2)$.
(ii) With $a=c_a+\delta a$, $w=c_3+\delta w$: $a/w=c_a/c_3+(\delta a-(c_a/c_3)\delta w)/c_3+R$, $R=-\delta a\,\delta w/c_3^2+a\,\delta w^2/
(c_3^2w)$ (exact), $|R|\le\bar R$ since $|\delta a|\le r_a$, $|\delta w|\le r_w$, $w\ge w_{\min}>0$. The linear part is
$\sum_j(d_j/\beta_j)((G_j)_a-(c_a/c_3)(G_j)_3)/c_3+(r_a'-(c_a/c_3)r_w')/c_3$ with $|d_j/\beta_j|\le1$ and $\|(r_a',r_w')\|\le\rho_r$. The
parallax assumption adds $\pm p_{\mathrm{par}}$.
\end{proof}
\status{}{proven}{an independent verifier re-derived the Duhamel and readout bounds term by term; the tube contains the
exact rotation range for 59/59 pairs $\times$ 2 models (max excess $-1.05\times10^{-5}$\,px) and is 2.7--3.0\,\% wider than exact; final
round: tube sound on all sampled rotations including faulty inputs (sampling only)}

\textbf{Sensor tube, boxes, premises and gate}\DN{DA9}. Given the gyroscope increment $\omega_{\mathrm g}$, the bound $\beta$ on the error
of its rotation vector, the intrinsics $\mathsf K$ (square pixels, no skew, focal length $f$) and the parallax half-width
$p_{\mathrm{par}}=ft/Z$, the \emph{sensor tube} is the family of pixel boxes $B^{\mathrm g}(x)\subset\R^2$, $x$ in image~1, given by
Proposition~G: the rotation-only prediction interval widened by $\pm p_{\mathrm{par}}$. \emph{Point boxes} $B^{\mathrm g}_n:=B^{\mathrm g}(x_{1n})$
at the inliers, with width $w_{nj}$ in coordinate $j$; \emph{corner boxes} $B^{\mathrm g}_c:=B^{\mathrm g}(c)$ at the four image corners. The
tube is \emph{boundable} if $w_{\min}>0$ at every point and corner. \emph{Premises}: $\Pgc$: $h^\star_3\!\cdot\!\tilde c>0$ and $\pi(H^\star\tilde c)\in B^{\mathrm g}_c$ for the
four corners (the true corners are imaged in front of the second camera); $\Pgp$: $\pi(H^\star\xt_{1n})\in B^{\mathrm g}_n$ for every inlier; $\Pg=\Pgc\wedge\Pgp$ (``all its boxes contain the true
points'' in the main text). By Proposition~G, $\Pg$ holds whenever the sensor model holds (rotation vector in $\omega_{\mathrm g}+[-\beta,\beta]^3$,
correct intrinsics with square pixels and no skew, parallax at most $p_{\mathrm{par}}$), the tube is boundable and the true corners have
positive depth (automatic for a rotation-only truth $H^\star=\mathsf KR^\star\mathsf K^{-1}$, whose corner depth is the third coordinate
$w\ge w_{\min}>0$ of Proposition~G; for a translating camera an assumption on the scene); the sensor model is thus the source of the sensor
premise. $\Pv$: $H^\star\in\Pt(x_2)$, which by the definitions of $\Pt$ and $\Pi(\tau)$ is the premise $\Pi(\tau)$ of the main text. The MZ is \emph{finite} when
Corollary~2.5 applies; then $B^{\mathrm{MZ}}_c=\pi(\hat H\tilde c)\pm r$. \emph{Gate}: $g_2$ passes iff some $H\in\Pt$ maps every inlier into
its point box and every corner, with positive depth, into its corner box, i.e.\ iff
\[ \begin{aligned}
 Q&:=\{H\in\Pt:\ \pi(H\xt_{1n})\in B^{\mathrm g}_n\ \forall n,\ h_3\!\cdot\!\tilde c>0,\ \pi(H\tilde c)\in B^{\mathrm g}_c\ \forall c\}\\
 &\phantom{:}=\mathcal P(\{(x_{2n}\pm\tau)\cap B^{\mathrm g}_n\})\cap\{H:\ h_3\!\cdot\!\tilde c>0,\ \pi(H\tilde c)\in B^{\mathrm g}_c\ \forall c\}\ \ne\ \emptyset,
\end{aligned} \]
and alarms otherwise (one feasibility LP in the gauge of Theorem~1(b): with positive depths the box constraints at the inliers and the
corners are linear in $h$, as in Theorem~1(a); the two rows of a coordinate add up to minus the box width times the depth, so the LP's
closed rows impose $h_3\!\cdot\!\tilde c\ge0$, and its feasible set contains $Q$ in the gauge $h_{33}=1$. An infeasible LP, the alarm,
proves $Q=\emptyset$; a feasible one with a positive Chebyshev radius proves $Q\ne\emptyset$, because all its rows are then strict and all
depths positive (with radius 0 it proves less, as LP~0 does in Proposition~1, consequence (2)); an undecided LP raises no alarm and
proves nothing, and the gated hull of Theorem~4(c), issued only on a pass, then abstains). Without the depth condition in $Q$ an infeasible LP would not prove
$Q=\emptyset$: a homography with a negative corner depth and $\pi(H\tilde c)\in B^{\mathrm g}_c$ violates the linearised corner rows. The first form of $Q$ is the main text's wording with the corner depth made explicit, the second the
implementation's; they coincide because $H\in\Pt$ and $\pi(H\xt_{1n})\in B^{\mathrm g}_n$ together say $\pi(H\xt_{1n})\in(x_{2n}\pm\tau)\cap
B^{\mathrm g}_n$ with positive depth.

\begin{THM}[4 (disjunction-sound sensor hull; gate; gated hull)\src{}]\label{thm:4}
With the boxes, premises and gate defined above:
\begin{enumerate}[(a)]
\item \emph{Gate.} (i) $\Pi(\tau)\wedge\Pg$ implies that $g_2$ passes; equivalently, an alarm proves $\Pi(\tau)\wedge\Pg$ false.
 (ii) If $\Pg$ holds and the gate passes, then $|x_{2n}-\pi(H^\star\xt_{1n})|_j\le\tau+w_{nj}$ for all $n,j$.
\item \emph{Corrected hull.} Let $\Ucal_c$ be the box hull of $B^{\mathrm g}_c$ and the CMZ box, where the CMZ box is empty if the CMZ
 refuses: $\Ucal_c=\hull([L_c,U_c]\cup B^{\mathrm g}_c)$ when the CMZ returns its exact box; $\Ucal_c=B^{\mathrm g}_c$ when $\Pt=\emptyset$ (a
 sensor-only certificate, on which the deployment recipe abstains); when the CMZ is undecided or vacuous, $\Ucal_c=\hull(B^{\mathrm{MZ}}_c\cup
 B^{\mathrm g}_c)$ if the MZ is finite and nothing is issued if it is not; nothing is issued either when the tube is not boundable.
 If $\Pi(\tau)$ or $\Pgc$ holds, every issued $\Ucal$ contains $\pi(H^\star\tilde c)$ for all four corners; a silent failure requires
 $\neg\Pi(\tau)\wedge\neg\Pgc$.
\item \emph{Gated hull.} Issue $\Ucal$ only when $g_2$ passes; abstain on an alarm. (i) Every issued certificate keeps the guarantee of (b).
 (ii) Under $\Pi(\tau)\wedge\Pg$ the gate passes, so an alarm proves $\Pi(\tau)\wedge\Pg$ false (part (a)(i)). (iii) A silent failure
 requires $\neg\Pi(\tau)$, $\neg\Pgc$ and a passing gate, i.e.\ some homography that agrees with the faulty vision data within $\tau$ and
 with the faulty sensor tube. (iv) A passing gate implies a non-empty polytope, so the gated hull abstains on every refusal; as long as the
 CMZ is neither vacuous nor undecided, it is issued exactly when ``CMZ $+\,g_2$'' is, and its silent failures are a subset of those of
 ``CMZ $+\,g_2$''.
\item \emph{Vacuous CMZ} (Lemma~V). If $\Pt\ne\emptyset$ and the CMZ is vacuous, the MZ is not finite, so (b) issues nothing; the MZ branch
 of (b) is reached only through an undecided CMZ (or through an LP~0 that accepts an empty $\Pt$ as feasible, where the premise is false).
\end{enumerate}
\end{THM}
\status{}{proven (the refusal branch takes LP infeasibility as exact, as the emptiness
test does)}{two independent verifiers checked the proofs and every decision case by case (own LP, own fault generator, own $\Ucal$ rule)}
\begin{proof}
(a)(i) Under $\Pi(\tau)$, $H^\star\in\Pt$ (Theorem~1(a)); under $\Pg$ its inlier and corner images lie in the sensor boxes; so $H^\star\in Q$
and the gate passes. (ii) Take $H_0\in Q$: $|\pi(H_0\xt_{1n})-x_{2n}|_j\le\tau$, and $\pi(H_0\xt_{1n})$, $\pi(H^\star\xt_{1n})$ both lie in
$B^{\mathrm g}_n$, so they differ by at most $w_{nj}$; triangle inequality.
(b) Under $\Pgc$: in every issuing case $\Ucal_c\supseteq B^{\mathrm g}_c\ni\pi(H^\star\tilde c)$. Under $\Pi(\tau)$: $H^\star\in\Pt$, so the
polytope is non-empty and the refusal case cannot occur (a refusal is the LP's infeasibility certificate, taken as exact); in the
certificate case $\pi(H^\star\tilde c)\in[L_c,U_c]$ (exact ranges over a set containing $H^\star$, Proposition~1); in the vacuous/undecided
case Corollary~2.5 gives $\pi(H^\star\tilde c)\in B^{\mathrm{MZ}}_c$.
(c) (i) Issuing less cannot create a failure. (ii) is (a)(i). (iii) combines (i), (b) and the definition of the gate. (iv) A passing gate
exhibits a point of $Q\subseteq\Pt$; $\Ucal\supseteq[L,U]$ in the certificate case.
(d) Lemma~V(iii) (Section~\ref{sec:mz}).
\end{proof}

\begin{draftnote}{DA9 -- the sensor definitions behind Theorem~4}
The main text introduces ``a sensor tube (a gyroscope's rotation bound widened by a parallax allowance)'' with boxes $B^{\mathrm g}_n$, $B^{\mathrm g}_c$,
the premises $\Pgc$ and $\Pg$, the hull ``of $B^{\mathrm g}_c$ and the CMZ box, which is empty if the CMZ refuses'', the gate ``some $H\in\Pt$
maps the inliers and corners into their boxes'' and the conclusion ``an alarm proves $\Pi(\tau)\wedge\Pg$ false''. The paragraph before
Theorem~4 defines each of these objects from Proposition~G, which is the source of the sensor premise (rotation-vector box, correct
intrinsics with square pixels and no skew, parallax half-width $ft/Z$, boundable tube, positive true corner depths), identifies $\Pv$ with
$\Pi(\tau)$ by definition, and shows that the main text's form of the gate, read with positive corner depths, equals the implementation's
feasibility set $Q$. Theorem~4(a)(i) and (c)(ii) are the statement that an alarm proves both premises false; (b) restates the corrected
hull in the main text's case order. Nothing in the proofs changed. \emph{Review.} The independent review found that the implemented gate
LP imposes $h_3\!\cdot\!\tilde c\ge0$ at the corners (its two rows per coordinate add up to minus the box width times the depth), so
(a)(i) holds for the implemented gate only if $\Pgc$ and $Q$ contain positive corner depths; both now do, and the main text states
$\Pgc$ in this form (the $B^{\mathrm g}_c$ ``contain the true corners at positive depth''). The review also added
the correct intrinsics to the sensor model and noted that an undecided gate LP raises no alarm. No experiment is affected: every true
homography of the sensor experiments, the rotations of the 83 pair sets (the 24 synthetic pairs under each of their two noise models
and the 35 i\_ warps, 59 distinct rotations) and their 166 translated variants, has positive depth at all four corners
(smallest corner depth $0.957$ times the mean inlier depth), and every new LP of the second stress-test study was decided (undecided
only under a deliberate fault injection)\src{}.
\end{draftnote}

\begin{vcorr}{VC15 (independent verifier; fixed in the second stress-test study)\src{}}
The first implementation built the hull from the sensor box alone whenever the CMZ status was not ``certificate'', i.e.\ also for vacuous and
undecided CMZs, where the polytope is non-empty but its box is unbounded or unknown; that hull is not sound under $\Pv$ alone. Not triggered in
the first study (0 vacuous or undecided among 5,695 cases); the natural weak polytopes of the second study trigger it (498/498, 225/225,
68/68 silent failures of the old rule; 0 with the corrected rule). The old-rule counts are definitional (the old hull equals
$B^{\mathrm g}_c$, whose exit \emph{is} a sensor-premise violation); the content is that vacuous CMZs occur naturally with a true vision premise.
\end{vcorr}

\begin{vcorr}{VC16 (independent verifier; final verification round): what the counts show\src{}}
``0/3,486 silent failures'' of the first study's hull and ``0 silent failures with exactly one premise violated (53,324 cases)'' of the second study
hold \emph{by construction}: in V1--V6 the simulated gyro reading lies in its own box (sensor premise true), and in the two classes with
exactly one premise violated the zeros follow from Theorem~4(b) and the class definitions. They check the implementation, not robustness. Informative numbers: the hull fails in
17,556/25,636 = 68.5\,\% of the cases with both premises violated; the gated hull fails in 193/91,964 = 0.21\,\% of all sensor-fault evaluations
(0.75\,\% of the both-violated cases) \emph{under independently drawn sensor and vision faults}; a constructed common-cause fault (a V1 shift
plus a gyro error that moves the tube with the image) passed the gate in 72/72 cases and the gated hull then failed in 44/48 cases at
$\lambda=2$--3. ``0 alarms with both premises true'' is guaranteed by (a)(i).
\end{vcorr}

\begin{gapbox}{G5 (sensor results)}
The sensor is simulated (no real IMU); the reading, the time offset, the intrinsics errors and the translation are synthetic perturbations; the
parallax allowance ($t/Z=10^{-3}$, 0.45/0.64\,px of a 0.63/0.82\,px corner half-width) dominates the simulated tube and the spec was not swept
or validated; correlated faults defeat the gate; the gate and hull decisions are floating-point LP decisions (no exact verification); the tube is
proven, but its implementation was checked by sampling only.
\end{gapbox}

\subsection{The stress tests and the deployment table}\label{sec:stress-main}
\begin{figure}[t]\renewcommand{\thefigure}{S3}
\centering
\includegraphics[width=\linewidth]{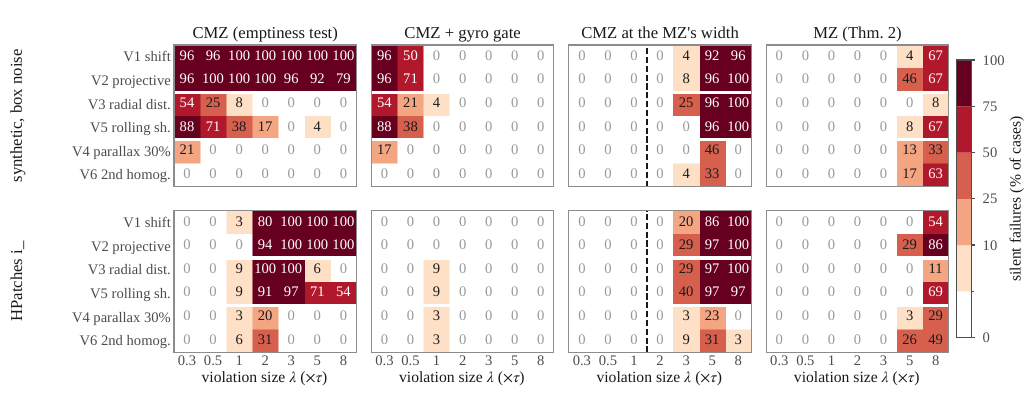}
\caption{The CMZ fails silently from $\lambda=0.3$ on synthetic pairs with box-filling noise (uniform on the $\tau$-box) and from $\lambda=1$ on HPatches i\_ pairs (4.8\,\% of the cases, 69.5\,\% at $\lambda=2$). The MZ has no silent failure up to $3\tau$, and the CMZ at the MZ's width none up to $2\tau$. The gate's gyroscope is fault-free. Dashed: $\lambda=\kappa_g-1$ (Proposition~W, $\kappa_g=2.86$ and 2.36).}
\label{fig:failures-supp}
\end{figure}

Section~6 of the main text summarises the stress tests. This subsection gives them in full, with Figure~\ref{fig:failures-supp} and
Table~\ref{tab:robust-supp}.
We inject violations V1--V6 of size $\lambda\tau$ (Fig.~\ref{fig:failures-supp}), with $\tau$ from each set's own calibration, into
three groups of pairs selected with ground truth so that their clean premise holds: 24 synthetic rotation pairs, each used with
box-filling noise and with real SIFT noise, 35 rotation warps of HPatches i\_ images with a simulated gyroscope, and 34 v\_ pairs.
With the two noise models of the synthetic pairs this gives four result groups. The tests were run in two studies, which the boxes
of this section call the first study and the second stress-test study.
Up to $2\tau$, the CMZ fails silently (an issued box misses a true corner) in 46.2\,\% (synthetic, box-filling noise), 20.3\,\%
(synthetic, real noise), 18.6\,\% (i\_ warps) and 20.6\,\% (v\_ pairs) of all injected cases; Table~\ref{tab:robust-supp} shows the
first three groups.
The MZ (radius 7--9$\tau$) never fails up to $3\tau$, an empirical margin.
Inflated in-sample to the tolerance $\kappa_g\tau$ at which its median width matches the MZ's ($\kappa_g=2.86$, 2.40, 2.36 and 2.82
in the four groups), the CMZ has no silent failure up to $2\tau$ either (0 of 2,808 cases).
Under $\Pi(\tau)$, Proposition~W covers every $\lambda\le\kappa_g-1=1.36$--1.86, and the zeros beyond are an empirical margin.
Under sensor faults independent of the vision violations, the gated hull fails silently in 0.21\,\% of 91{,}964 evaluations (0.75\,\% of
the 25{,}636 with both premises violated) at an availability of 0.790 on clean vision cases, and the sensor box alone fails in 36.0\,\%.
A common-cause fault confirms the analysis: a V1 shift plus a gyroscope error that moves the tube with the image, built to falsify both
premises, passes the gate in 72 of 72 cases, and the gated hull fails silently in 44 of the 48 cases at 2--3$\tau$.

\begin{table}[t]\renewcommand{\thetable}{S3}
\centering\footnotesize\setlength{\tabcolsep}{3.0pt}
\caption{Without an independent sensor, robustness to premise violations costs width. Groups: the synthetic rotation pairs with
box-filling noise (synth.\ box) and with real SIFT noise (synth.\ real), and the rotation warps of HPatches i\_ images (HP i\_); the
text gives the rate of the v\_ pairs. $U'$: hull of the CMZ and sensor corner boxes (Theorem~4). Width: the certified value, the
largest half-width of the corner boxes. Bold: best measured
value. $^{\diamond}$\,Comparison baseline. $^{b}$\,$\kappa_g=2.86$, 2.40, 2.36. $^{c}$\,V1--V6 zeros by construction, as are the sensor
box's. 0.21\,\% assumes independent sensor and vision faults. Not shown: the $k$-of-$N$ baseline, the CMZ with gyro gate (3.83\,\% silent failures over the 91{,}964 sensor-fault evaluations) and the ungated hull (19.1\,\%; VC16 gives its rate with both premises violated).}
\label{tab:robust-supp}
\resizebox{\linewidth}{!}{\begin{tabular}{@{}>{\raggedright\arraybackslash}p{4.3cm}>{\raggedright\arraybackslash}p{3.7cm}ccccccc@{}}
\toprule
Certificate / recipe & Guarantee & \multicolumn{3}{c}{Clean median width (px)} & \multicolumn{3}{c}{Silent failures, V1--V6, $\lambda{\le}2$ (\%)} & Sensor faults \\
\cmidrule(lr){3-5}\cmidrule(lr){6-8}
 & & synth.\ box & synth.\ real & HP i\_ & synth.\ box & synth.\ real & HP i\_ & (\%) \\
\midrule
CMZ (exact polytope; emptiness test)$^{\diamond}$ & conditional on the vision premise & \textbf{0.53} & 3.36 & 3.49 & 46.2 & 20.3 & 18.6 & -- \\
CMZ at $\kappa_g\tau$ (width of the MZ) & proven for $\lambda\le\kappa_g-1$ (Prop.~W)$^{b}$ & 8.33 & 8.30 & 8.88 & \textbf{0.0} & \textbf{0.0} & \textbf{0.0} & -- \\
MZ (closed form, Thm.~2) & empirical margin (radius 7--9$\tau$) & 8.32 & 8.30 & 8.88 & \textbf{0.0} & \textbf{0.0} & \textbf{0.0} & -- \\
Gated hull: $U'$ only if the gate passes & as $U'$; abstains on alarm$^{c}$ & 0.79 & 3.36 & 3.49 & 0.0 & 0.0 & 0.0 & \textbf{0.21} \\
Sensor box alone (gyro) & sensor premise only & 0.63 & \textbf{0.63} & \textbf{0.82} & 0.0 & 0.0 & 0.0 & 36.0 \\
\bottomrule
\end{tabular}
}
\end{table}

\section{Relative pose: chirality-branch certificates (Theorem 5)}\label{sec:pose}

\subsection{Setting}
Points are in normalised camera coordinates ($x_{1n},x_{2n}\in\R^3$, third coordinate 1; $s=1/f$ converts pixels). Premise \Sone: $x_{1n}$
exact and $x_{2n}^{\mathrm{obs}}=x^\star_{2n}+\tau s(\eta_n,0)$ with $\|\eta_n\|_\infty\le1$, where $x^\star_{2n}$ lies on the true epipolar
line of $x_{1n}$. The design has rows $a_n=x_{1n}\otimes x_{2n}$ on $\vect(E)$, in this section the stacked columns of $E$ ($a_n\!\cdot\!\vect(E)=x_2^\top Ex_1$), embedded as 3-row
blocks $[a_n;0;0]$, with generators $G_{n,k}=\tau s\,e_n(x_{1n}\otimes e_k)^\top$; Theorem~2 (Lemma~E of the main text) applies verbatim ($9$ unknowns, rank 8) and gives,
for every $\eta\in\cube$, $v=Vc(\eta)$ with $\|v\|\le r_v:=\min(\text{zonotope radius of the linear part}+\bar S_2+\bar r_3,\ \tan\arcsin\sin
\Theta_{\mathrm{cert}})$. Let $\hat E=\unvec(\hat e)=U\,\mathrm{diag}(s_1,s_2,s_3)V^\top$ (unit Frobenius norm), $U_{12},V_{12},S_{12}=
\mathrm{diag}(s_1,s_2)$, $u_3,v_3$. A decomposition $(\hat R,\hat t)$ of $\hat E$ has $\hat t=s_tu_3$, $\hat r=\hat R^\top\hat t=s_rv_3$,
$\hat E_{\mathrm n}=[\hat t]_\times\hat R=\pm U\mathrm{diag}(1,1,0)V^\top$ with sign $s_{\mathrm n}$, non-essentiality $\Delta_0=s_{\mathrm n}
\sqrt2\hat E-\hat E_{\mathrm n}$, $\delta_{\mathrm{ess}}=\|\Delta_0\|_F$, and $\Delta=\unvec(v)$. \emph{Valid readouts}: $\rho=\sigma_8(\hat A)/
\bar F>1$ and $r_v<s_2$ (both independent of the decomposition).

The truth is $E^\star=[t^\star]_\times R^\star$ ($\|t^\star\|=1$); its gauge representative is $\tilde e^\star=\hat e+v^\star$,
$v^\star\perp\hat e$, $\Delta^\star=\unvec(v^\star)$, $\|v^\star\|\le r_v$. The \emph{aligned decomposition} of $\tilde E^\star=\unvec(\tilde
e^\star)$ relative to $(\hat R,\hat t)$ is
\begin{itemize}
\item $t_a=s_t(u_3+U_{12}a)/\|\cdot\|$ with $(S_{12}+V_{12}^\top\Delta^{\star\top}U_{12})a=-V_{12}^\top\Delta^{\star\top}u_3$ (left null vector);
\item $E_a=s_{\mathrm n}\sqrt2\,\tilde E^\star/\|\tilde E^\star\|_F$, and $R_a$ the unique rotation with $[t_a]_\times R_a=E_a$;
\item the readout uses $r_s=s_r(v_3+V_{12}b)/\|\cdot\|$ with $(S_{12}+U_{12}^\top\Delta^\star V_{12})b=-U_{12}^\top\Delta^\star v_3$ (right null
 vector) and $R_s:=-[t_a]_\times E_a+t_ar_s^\top$.
\end{itemize}
The original branch assumption is ``the physical truth $(R^\star,t^\star)$ equals the aligned decomposition''; Theorem~5 removes it.

\subsection{Readouts}

\begin{PROP}[T (translation and rotation readouts, conditional on the branch)\src{}]
Assume \Sone, valid readouts and that the physical truth is the aligned decomposition. Write $\psi=\angle(t^\star,\hat t)$, $\varphi$ the
rotation angle of $R^\star\hat R^\top$.
\begin{enumerate}[(T)]
\item $\tan\psi=\|a\|$ exactly, and (a) $\tan\psi\le\|\Delta^\top u_3\|/(s_2-\|\Delta\|)\le r_v/(s_2-r_v)$;
 (b) $a_1:=-S_{12}^{-1}V_{12}^\top\Delta^\top u_3=L_av$ is linear in $v$, $\|a-a_1\|\le\|\Delta\|\|a_1\|/(s_2-\|\Delta\|)$, hence
 $\tan\psi\le A_1s_2/(s_2-r_v)$ with $A_1\ge\max_{\eta\in\cube}\|L_av\|$, computed as [exact support of the 2-D first-order zonotope on a
 720-direction net, divided by $\cos(\pi/720)$] $+\sqrt{\qb(L_{a1})^2+\qb(L_{a2})^2}+\|L_aV\|\bar r_3$.
\end{enumerate}
\begin{enumerate}[(R)]
\item $R^\star=-[t^\star]_\times E^\star_{\mathrm n}+t^\star r^{\star\top}$ with $E^\star_{\mathrm n}=s_{\mathrm n}\sqrt2(\hat e+v)/\|\hat e+v\|$
 and $r^\star=R^{\star\top}t^\star$; $\sin\varphi=\|\veeop(\skw((R^\star-\hat R)\hat R^\top))\|$ and $\|R^\star-\hat R\|_F=2\sqrt2\sin(\varphi/2)$.
 (a) Chain: $\|R^\star-\hat R\|_F\le(\sqrt2+1)\,2\sin(\psi_t/2)+2\sin(\psi_r/2)+2\sqrt2\sin(\Theta/2)+\delta_{\mathrm{ess}}$, with $\psi_t,\psi_r$ from
 (T)(a) and its right-null-vector analogue and $\Theta$ from Proposition~2.4.
 (b) Support readout: $\Psi:=(R^\star-\hat R)\hat R^\top=\Psi_{\mathrm{lin}}(v)+\Psi_0+\Psi_{\mathrm{rem}}$ with
 $\Psi_{\mathrm{lin}}(v)=[-[d_t]_\times\hat E_{\mathrm n}-s_{\mathrm n}\sqrt2[\hat t]_\times\Delta+d_t\hat r^\top+\hat td_r^\top]\hat R^\top$,
 $d_t=s_tU_{12}L_av$, $d_r=s_rV_{12}L_bv$, $\Psi_0=-[\hat t]_\times\Delta_0\hat R^\top$, and
 $\|\Psi_{\mathrm{rem}}\|_F\le\mathrm{rem}:=A_1d_{En}+\sqrt2d_{t2}+r_v^2/\sqrt2+A_1d_r+d_{t2}+d_{r2}$, where
 $d_{En}=\sqrt2r_v+\delta_{\mathrm{ess}}$, $d_{t2}=\|a-a_1\|+|a|^2/2+|a|^3/2$, $d_r=2\sin(\psi_r/2)$ and $d_{r2}$ is the analogue of $d_{t2}$ for
 $b$. Then $\sin\varphi\le s_b:=\max_{\eta\in\cube}\|\Phi v+\phi_0\|+\mathrm{rem}/\sqrt2$, where $\Phi v=\veeop\skw\Psi_{\mathrm{lin}}(v)$,
 $\phi_0=\veeop\skw\Psi_0$, and the maximum is bounded by the exact support function of the shifted first-order zonotope on a cube-face
 direction net divided by the proven covering cosine $\ge0.99750$, plus the quadratic-form and $\|\Phi V\|\bar r_3$ terms.
 \emph{Gate}: $\varphi\le\varphi_b:=\arcsin s_b$ is issued only if $\min(\varphi_a,\varphi_F)<180^\circ-\varphi_b$ (Lemma~F gives
 $\varphi_F$); the rotation certificate is $\min(\varphi_b\text{ if issued},\varphi_a,\varphi_F)$.
\end{enumerate}
\end{PROP}
\begin{proof}[Proof (outline)]
(T): $t^\star$ is the left null vector of $\tilde E^\star$; projecting $\tilde E^{\star\top}(u_3+U_{12}a)=0$ on $V_{12}$ gives the $2\times2$
system (its third component holds automatically because $\tilde E^\star$ has rank 2), and $\tan\psi=\|a\|$ because $u_3\perp U_{12}$.
(a) With $K=V_{12}^\top\Delta^\top U_{12}$ the $2\times2$ system is $(S_{12}+K)a=-V_{12}^\top\Delta^\top u_3$, and $\sigma_{\min}(S_{12}+K)\ge
s_2-\|\Delta\|$ (Weyl) gives $\|a\|\le\|\Delta^\top u_3\|/(s_2-\|\Delta\|)$, the tangent counterpart of Wedin's $\sin\Theta$ theorem
\cite{wedin1972perturbation}. (b) $a-a_1=-(S_{12}+K)^{-1}Ka_1$ with $K=V_{12}^\top\Delta^\top U_{12}$,
$\|K\|\le\|\Delta\|$, and $\sigma_{\min}(S_{12}+K)\ge s_2-\|\Delta\|$ (Weyl); $\|a\|\le\|a_1\|+\|a-a_1\|$. The net bound: a convex set's maximal
norm is at most $\max_kh(u_k)/\cos$ of the covering angle of the net. (R): for unit $t$, $-[t]_\times[t]_\times R=R-tt^\top R$; the four-term
decomposition $R^\star-\hat R=-[t^\star-\hat t]_\times E^\star_{\mathrm n}-[\hat t]_\times(E^\star_{\mathrm n}-\hat E_{\mathrm n})+(t^\star-\hat t)
r^{\star\top}+\hat t(r^\star-\hat r)^\top$ with $\|[x]_\times M\|_F\le\|x\|\|M\|_F$ and $\|xy^\top\|_F=\|x\|\|y\|$ gives (a); (b) is the same
expansion carried to first order with the remainder terms $-[d_t]_\times dE-[\varepsilon_t]_\times E_s-[\hat t]_\times\varepsilon_E+d_tdr^\top+
\varepsilon_tr_s^\top+\hat t\varepsilon_r^\top$, bounded using $\|\varepsilon_E\|_F=\sqrt2(\sqrt{1+|v|^2}-1)\le|v|^2/\sqrt2$, $\|E_s\|_F=\sqrt2$,
$2\sin(\theta/2)\le\tan\theta$ and $t^\star=s_t(u_3+U_{12}a)/\sqrt{1+|a|^2}$. All identities were verified numerically
($\tan\psi=|a|$ to $10^{-12}$\,deg, the $R^\star$ formula to $2\times10^{-16}$).
\end{proof}

\begin{vcorr}{VC3 (independent verifier)\src{}}
The original derivation of (R)(b) reported $\varphi\le\arcsin(s_b)$. A bound on $\sin\varphi$ gives only $\varphi\in[0,\varphi_b]\cup[180^\circ-\varphi_b,180^\circ]$;
the step needs $\varphi\le90^\circ$, which (b) does not establish (unsupported in 6/35 finite synthetic rotation certificates and in
5/7 at 1\,px on DAVIS, the frames of the event-camera data set~\cite{mueggler2017event}). Corrected: the (b) value is issued only behind the gate stated above, using the chain (a) or the Frobenius bound of Lemma~F,
which needs no inversion. Nothing was withdrawn after the correction; (F) added loose certificates near $\rho\approx3$.
\end{vcorr}
\begin{vcorr}{VC4 (independent verifier)\src{}}
Every essential-matrix certificate of the original derivation is proven only under the assumption that the chirality-selected branch is the true one,
which was checked only against the ground truth (oracle). Measured: wrong branch of the estimate in 14/110 synthetic cases at $\rho<1$ and 0/70 at
$\rho\ge1$; on DAVIS (1\,px) 4 of 18 translation certificates were issued on a wrong branch and all 4 were exceeded. Theorem~5 and
Proposition~E replace the assumption by tests.
\end{vcorr}

\subsection{Lemma F and Lemma C}

\begin{LEM}[F (Frobenius rotation readout, completed by Lemma C)\src{}]
Under the setting, \Sone{} and valid readouts, for every $\eta\in\cube$
\[ \|R_a-\hat R\|_F\le F_b:=\|\Psi_0\|_F+\zeta(\mathbf D_1M_\Psi^\top)+\|M_\Psi V\|(\bar S_q+\bar r_3)+\mathrm{rem}, \]
where $M_\Psi$ ($9\times9$) is the matrix of $v\mapsto\vect\Psi_{\mathrm{lin}}(v)$, $\mathbf D_1$ ($p\times9$) has the first-order generators
$d_i^\top$ of $v$ as rows, and $\zeta(G)=\min\big(\sqrt p\,\sigma_{\max}(G),\ (\sum_i\|g_i\|)^{1/2}\sigma_{\max}(\mathrm{diag}(\|g_i\|)^{-1/2}G)
\big)$ ($g_i$ the rows of $G$). Hence the rotation angle $\varphi$ of $R_a\hat R^\top$ satisfies $\varphi\le\varphi_F:=2\arcsin(F_b/(2\sqrt2))$
when $F_b<2\sqrt2$; no inversion step is needed. The branch assumption is needed only to identify $R_a$ with the physical rotation.
\end{LEM}

\begin{LEM}[C (properness of the readout rotation)\src{}]
If $\tilde E^\star$ is an exact essential matrix with $\|\Delta^\star\|<s_2$, then $r_s=R_a^\top t_a$, i.e.\ $R_s=R_a\in SO(3)$.
\end{LEM}
\begin{proof}[Proof of Lemma C]
(1) For unit $t$ and $R\in SO(3)$, $\cof([t]_\times R)=\cof([t]_\times)\cof(R)=tt^\top R=t(R^\top t)^\top$; hence $\cof(E_a)=t_ar_a^\top$ with
$r_a:=R_a^\top t_a$. (2) $\cof$ is homogeneous of degree 2, so $\cof(E_a)=(2/\|\tilde E^\star\|_F^2)\cof(\tilde E^\star)$. (3) $\tilde E^\star$
has rank 2 with left and right null vectors $t_a$ and $r_s$, so $\cof(\tilde E^\star)=\kappa\,t_ar_s^\top$ with $\kappa=t_a^\top\cof(\tilde
E^\star)r_s$. (4) With $\tilde E^\star=UXV^\top$, $X=\mathrm{diag}(s_1,s_2,s_3)+U^\top\Delta^\star V$: $\cof(\tilde E^\star)=\det U\det V\,U
\cof(X)V^\top$, $U^\top t_a=s_t(e_3+\tilde a)/n_a$, $V^\top r_s=s_r(e_3+\tilde b)/n_b$ with $\tilde a=(a,0)$, $\tilde b=(b,0)$. (5) $\cof(X)$ has
rank 1 with column space spanned by $e_3+\tilde a$ and row space by $e_3+\tilde b$; its $(3,3)$ entry is $\det(S_{12}+U_{12}^\top\Delta^\star
V_{12})$. (6) Therefore $\kappa=\det U\det V\,s_ts_r\det(S_{12}+U_{12}^\top\Delta^\star V_{12})\,n_an_b$. (7) $\det U\det V=s_ts_r$: apply (1) to
$\hat E_{\mathrm n}=[\hat t]_\times\hat R$ and use $\cof(\hat E_{\mathrm n})=\det U\det V\,u_3v_3^\top=\hat t\hat r^\top=s_ts_ru_3v_3^\top$. (8)
For $\lambda\in[0,1]$, $\sigma_{\min}(S_{12}+\lambda U_{12}^\top\Delta^\star V_{12})\ge s_2-\|\Delta^\star\|>0$ (Weyl), so the determinant keeps
the sign of $\det S_{12}=s_1s_2>0$ and $\kappa>0$. (9) Combining (1)--(3): $t_ar_a^\top=(2\kappa/\|\tilde E^\star\|^2)t_ar_s^\top$, hence
$r_a=r_s$ (positive multiple of a unit vector).
\end{proof}
\begin{proof}[Proof of Lemma F]
(1) $\|\Delta^\star\|_2\le\|v^\star\|\le r_v<s_2$, so Lemma~C gives $R_s=R_a\in SO(3)$, and $Q:=R_a\hat R^\top$ is a rotation by $\varphi\in[0^\circ,180^\circ]$; hence
$\|R_a-\hat R\|_F^2=\|Q-I\|_F^2=6-2\tr Q=4(1-\cos\varphi)=8\sin^2(\varphi/2)$, strictly increasing in $\varphi$.\VC{VC5}
(2) The decomposition $\Psi=\Psi_{\mathrm{lin}}(v)+\Psi_0+\Psi_{\mathrm{rem}}$ of Proposition~T(R)(b) is an exact identity and its remainder
bound is a Frobenius bound, $\|\Psi_{\mathrm{rem}}\|_F\le\mathrm{rem}$.
(3) By Theorem~2(ii),(iv), $v=V(c_{\mathrm{lin}}+q+R_3)$ with $Vc_{\mathrm{lin}}=\mathbf D_1^\top\eta$, $\|q\|\le\bar S_q$, $\|R_3\|\le\bar r_3$;
hence $\|\vect\Psi_{\mathrm{lin}}(v)+\vect\Psi_0\|\le\|\Psi_0\|_F+\|M_\Psi\mathbf D_1^\top\eta\|+\|M_\Psi V\|(\bar S_q+\bar r_3)$, and for
$G=\mathbf D_1M_\Psi^\top$, $\|G^\top\eta\|=\max_{\|u\|=1}\sum_i\eta_i\,g_i\!\cdot\!u\le\max_u\sum_i|g_i\!\cdot\!u|\le\zeta(G)$ (Cauchy--Schwarz with
weights 1 or $\|g_i\|$). (4) Triangle inequality; the arcsine step is monotone on $[0^\circ,180^\circ]$.
\end{proof}
\begin{vcorr}{VC5 (found in the pose study, confirmed by its verifier): ``Lemma C inside Lemma F''\src{}}
The original proof of Lemma~F used in step (1) that the readout matrix $R_s$, built with the aligned right null vector $r_s$, is a rotation; nothing in
the original derivation established this, and with the opposite sign of $r_s$ the formula gives an improper matrix ($R_s=(I-2t_at_a^\top)R_a$, at Frobenius
distance $\ge2$ from every rotation). Lemma~C closes the gap; the statement of Lemma~F was correct. Lemma~C is load-bearing only where both the
Frobenius bound and the chain bound are $\ge2$ (7 synthetic cases with $\varphi_F\ge90^\circ$, and the original F-only certificates of 96.9, 100.1,
124.7 and 122.2\,deg); elsewhere properness already follows. The hypothesis $\|\Delta^\star\|<s_2$ is essentially sharp: just beyond it 28\,\% of
random cases give an improper $R_s$ (verifier).
\end{vcorr}

\subsection{The chirality-branch certificate}

\textbf{Premise \Pplus{} (physical).} Every inlier is the image of a static scene point at finite positive depth in both views:
$\lambda_2x^\star_{2n}=\lambda_1R^\star x_{1n}+t^\star$ with $\lambda_1,\lambda_2>0$.

\textbf{Candidates.} The four decompositions of $E^\star$ written relative to the aligned one are $\mathcal D_1=(R_a,t_a)$, $\mathcal D_2=(R_a,-t_a)$,
$\mathcal D_3=(R_b,t_a)$, $\mathcal D_4=(R_b,-t_a)$ with $R_b=(2t_at_a^\top-I)R_a$, $[t_a]_\times R_b=-E_a$, $[-t_a]_\times R_b=E_a$; the physical
truth is one of them.

\textbf{Twist and depth functions.} For a decomposition $(R,t)$ and $m_n=Rx_{1n}$, evaluated at the true $x^\star_{2n}$:
$\dpt^1_n:=(t\times x^\star_{2n})\!\cdot\!(x^\star_{2n}\times m_n)=\lambda_1\|x^\star_{2n}\times m_n\|^2$,
$\dpt^2_n:=(t\times m_n)\!\cdot\!(x^\star_{2n}\times m_n)=\lambda_2\|x^\star_{2n}\times m_n\|^2$ (for the physical decomposition),
$\tw_n:=(t\times x^\star_{2n})\!\cdot\!(Ex_{1n})$ with $E=[t]_\times R$.

\begin{THM}[5 (chirality-branch certificate)\src{}]\label{thm:5}
Assume \Sone, \Pplus, $\rho>1$ and $r_v<s_2$, and evaluate everything for the aligned decomposition $(R_a,t_a,E_a)$ at the true $x^\star_{2n}$.
\begin{enumerate}[(i)]
\item \emph{Twist test.} If $\tw_n>0$ for some inlier $n$, the truth is $\mathcal D_1$ or $\mathcal D_2$; hence $R^\star=R_a$.
\item \emph{Flip test.} If $\dpt^1_{n'}>0$ or $\dpt^2_{n'}>0$ for some inlier $n'$, the truth is not $\mathcal D_2$.
\item \emph{Positivity test.} If $\dpt^1_n>0$ and $\dpt^2_n>0$ for one $n$, the truth is $\mathcal D_1$.
\end{enumerate}
\emph{Consequence.} Under (i), every rotation certificate of Proposition~T and Lemma~F bounds the physical rotation error; under (i) and (ii), or
under (iii), the translation certificates hold as well, with no branch assumption. The tests are decided with the sound lower bounds of
Lemma~D below, which hold at the unknown true noise. Theorem~5 holds for \emph{any} decomposition $(\hat R,\hat t)$ of $\hat E$ in the role of
the selected one.
\end{THM}
\begin{proof}
(i) For the physical decomposition, crossing $\lambda_2x^\star_2=\lambda_1R^\star x_1+t^\star$ with $t^\star$ gives $\lambda_2(t^\star\times
x^\star_2)=\lambda_1E'x_1$ with $E'=[t^\star]_\times R^\star\in\{\pm E_a\}$; dotting with $t^\star\times x^\star_2$ gives $(t^\star\times x^\star_2)
\!\cdot\!(E'x_1)\ge0$, with equality only if $E'x_1=0$. For $\mathcal D_3$ ($t^\star=t_a$, $E'=-E_a$) this reads $-\tw_n\ge0$; for $\mathcal D_4$
($t^\star=-t_a$, $E'=E_a$) again $-\tw_n\ge0$. Both contradict $\tw_n>0$.
(ii) If the truth were $\mathcal D_2$, then $\mathcal D_1$ would have depths $(\mu_1,\mu_2)=(-\lambda_1,-\lambda_2)<0$ with $\mu_2x^\star_2=\mu_1m+t_a$.
Crossing with $m$ and with $x^\star_2$ gives $\mu_2(x^\star_2\times m)=t_a\times m$ and $\mu_1(x^\star_2\times m)=t_a\times x^\star_2$, so
$\dpt^1=\mu_1\|x^\star_2\times m\|^2\le0$ and $\dpt^2=\mu_2\|x^\star_2\times m\|^2\le0$, a contradiction.
(iii) $\dpt^1,\dpt^2>0$ imply $x^\star_2\times m\ne0$; coplanarity ($x^{\star\top}_2E_ax_1=0$) gives the unique $\mathcal D_1$ depths $\mu_1=\dpt^1/
\|\cdot\|^2>0$ and $\mu_2>0$. As in (i), $\mu_2(t_a\times x^\star_2)=\mu_1E_ax_1$ with $E_ax_1\ne0$ (otherwise $m\parallel t_a\parallel x^\star_2$),
so $\tw_n>0$; (i) excludes $\mathcal D_3,\mathcal D_4$ and (ii) excludes $\mathcal D_2$. The proof never uses that $(\hat R,\hat t)$ was selected
by the chirality vote.
\end{proof}
\status{}{proven (floating-point LAPACK/HiGHS, no interval arithmetic)}{independent verifier: line-by-line check, fresh code
reproduces all 252 branch indices and twist decisions; Lemma~D's bounds hold at the exact truth at every inlier of all 231 synthetic evaluations
(margin $\ge0.0023$); forced-branch test: the twist test passed 0/388 times on a twisted pair, the flip test 0/194 times on a t-flip}

\begin{LEM}[D (sound lower bounds of the depth functions over the certified set)\src{}]
Each of $\tw_n,\dpt^1_n,\dpt^2_n$ is multilinear in slot vectors ($t$; $m$ or $y=E_ax_1$; $x_2$) with $|T(a_1,\dots,a_J)|\le\prod_j\|a_j\|$. Write
each factor as $f=c_f+L_f\eta+r_f$, valid at the true $\eta^\star$, with $\|r_f\|\le\rho_f$ and $\max_{\eta\in\cube}\|L_f\eta\|\le\lambda_f$. Then
\[ \operatorname{fn}(\eta^\star)\ge\operatorname{fn}(c)+l\!\cdot\!\eta^\star-\sum_f\|\nabla_f\|\rho_f-\mathcal H,\qquad l=\sum_fL_f^\top\nabla_f, \]
$\mathcal H=\prod_j(\|c_j\|+\Delta_j)-\prod_j\|c_j\|-\sum_j\Delta_j\prod_{i\ne j}\|c_i\|$, $\Delta_j=\lambda_j+\rho_j$ (repeated slots use the
summed gradient). Factor representations:
$t$: $c=\hat t$, $L=\tau s_tU_{12}L_a\mathbf D_1^\top$, $\rho=\|L_aV\|h_v+d_{t2}$ ($h_v=\bar S_q+\bar r_3$);
$m$ (M2): $c=(I+\Psi_0)\hat m$, $L=\tau N_m\mathbf D_1^\top$ with $N_mv=\Psi_{\mathrm{lin}}(v)\hat m$, $\rho=\|N_mV\|h_v+\|x_1\|(A_1d_{En}+2d_{t2}+
r_v^2/\sqrt2+A_1d_r+d_{r2})$;
$m$ (M3): via $m-\hat m=w\times\hat m+(1-\cos\varphi)k\times(k\times\hat m)$ with $w=\veeop\skw\Psi$, $c=\hat m+\phi_0\times\hat m$,
$\rho=\|N_3V\|h_v+(\mathrm{rem}/\sqrt2+2\sin^2(\varphi_c/2))\|x_1\|$, $\varphi_c$ the rotation certificate (valid by Lemmas~F and C);
$y$: $c=s_{\mathrm n}\sqrt2\hat Ex_1$, $L=\tau s_{\mathrm n}\sqrt2[\unvec(\cdot)x_1]\mathbf D_1^\top$, $\rho=\|N_yV\|h_v+(r_v^2/\sqrt2)\|x_1\|$;
$x_2$: $c=x_2^{\mathrm{obs}}$, $L=-\tau s$ on the two coordinates of $\eta_n$, $\rho=0$.
Tests: (single point) $\max_n[\operatorname{fn}_n(c)-\sum|l_n|-R_n]>0$; (cone, M1) the same expansion with the certified cones
$|dt|\le2\sin(\psi_c/2)$, $|dm|\le2\sin(\varphi_c/2)\|x_1\|$; (joint LP) the flip hypothesis $\mathcal D_2$ implies $\dpt^1_n(\eta^\star)\le0$
and $\dpt^2_n(\eta^\star)\le0$ for \emph{all} $n$, so the polytope $\{\eta\in\cube:l_n\!\cdot\!\eta\le R_n-\operatorname{fn}_n(c)\}$ is
non-empty; it is certified empty only by a Farkas vector $y\ge0$, $\sum y=1$, with $-y^\top b-\|A^\top y\|_1>10^{-9}$ (rows scaled to unit
$\ell_1$ norm, re-evaluated directly). The twist hypothesis is tested the same way.
\end{LEM}
\begin{proof}
The expansion of a multilinear form around $c$ has an exact first-order part; every term with at least two perturbed slots is bounded by
the product of norms, which gives $\mathcal H$; the first-order remainder terms give $\sum_f\|\nabla_f\|\rho_f$. The factor representations
are the vector forms of Proposition~T's identities (M2 uses $\|E_a\|_2=1$ at the truth, which gives $2d_{t2}$; M3 is Rodrigues' formula with
$|\veeop\skw\Psi_{\mathrm{rem}}|\le\mathrm{rem}/\sqrt2$). Joint LP: the affine bound is valid at $\eta^\star$ independently of the hypothesis;
for $y\ge0$, $\sum y=1$, $\min_{\eta\in\cube}y^\top(A\eta-b)=-y^\top b-\|A^\top y\|_1$; row scaling preserves the set; dropping rows enlarges it.
\end{proof}

\begin{vcorr}{VC20 (independent verifier)\src{}}
(1) Wording: ``branch-certified'', not ``unconditional'' (the certificates remain conditional on \Sone{} and \Pplus). (2) Theorem~5 holds for any
decomposition of $\hat E$, not only the selected one; this is what Proposition~E uses. (3) The experiment's own evidence that wrong branches are
rejected was vacuous (all 18 synthetic wrong branches had $\rho\le0.285$); the verifier's forced-branch runs supply it. (4) Single-point
fragility: each test uses the most favourable inlier, so one inlier that violates \Pplus{} can certify a wrong branch; fixed by Proposition~K.
(5) Code hazard: the implementation cached quadratic-form bounds by the \emph{name} of the functional, giving stale bounds when one
object serves several decompositions (192/1,760 runs, max relative error 0.27, 3 flipped decisions in a reproduction); a content-keyed
cache removes the hazard and reproduces every stored number of the pose study exactly (788 of 788 evaluations).
\end{vcorr}

\subsection{Four decompositions, k-of-N tests}

Let $\hat D_0,\dots,\hat D_3$ be the four decompositions of $\hat E$: $(R_1,t),(R_1,-t),(R_2,t),(R_2,-t)$; $\mathrm{FLIP}=\{0\leftrightarrow1,
2\leftrightarrow3\}$; the rotation classes are $\{0,1\}$ and $\{2,3\}$; $\mathcal D^{(k)}$ is the aligned decomposition of the true essential
matrix relative to $\hat D_k$.

\begin{LEM}[A (alignment is a bijection)]
With valid readouts, $\mathcal D^{(0)},\dots,\mathcal D^{(3)}$ are the four decompositions of the true $E$, and $\mathcal D^{(\mathrm{FLIP}\,k)}=
(R_a^{(k)},-t_a^{(k)})$. Thus ``$\mathcal D_2$ relative to $\hat D_k$'' is $\mathcal D^{(\mathrm{FLIP}\,k)}$, and ``$\mathcal D_3,\mathcal D_4$
relative to $\hat D_k$'' are the $\mathcal D^{(\cdot)}$ of the other rotation class.
\end{LEM}
\begin{proof}
$t_a^{(k)}=s_t^{(k)}(u_3+U_{12}a)/\|\cdot\|$, where $a$ depends only on $\Delta^\star$ and the SVD of $\hat E$, and $s_t^{(k)}=\sgn(t_k\!\cdot\!u_3)
=(+,-,+,-)$. $E_a^{(k)}=s_{\mathrm n}^{(k)}\sqrt2\tilde E^\star/\|\tilde E^\star\|$ with $s_{\mathrm n}^{(k)}=\sgn\langle[t_k]_\times R_k,\hat E
\rangle$; since $[e_3]_\times W=-\mathrm{diag}(1,1,0)$ and $[e_3]_\times W^\top=\mathrm{diag}(1,1,0)$, $[t]_\times R_1=-[t]_\times R_2$, which
with $[-t]_\times=-[t]_\times$ gives $s_{\mathrm n}^{(k)}=(\sigma,-\sigma,-\sigma,\sigma)$. $R_a^{(k)}$ is the unique rotation with $[t_a^{(k)}]_
\times R=E_a^{(k)}$: for $k=0,1$ this gives $R_a$, for $k=2,3$ it gives $R_b=(2t_at_a^\top-I)R_a$. Hence $\mathcal D^{(0..3)}=(R_a,t_a),(R_a,-t_a),
(R_b,t_a),(R_b,-t_a)$; $E^\star\propto\tilde E^\star$, so the physical truth is one of them.
\end{proof}

\begin{PROP}[K (k-of-N tests)]
Assume \Sone, valid readouts and \textbf{(P+$_K$)}: at most $K$ inliers violate \Pplus. Let $\mathrm{LB}_n$ be any of the sound per-point lower
bounds of Lemma~D for $\tw_n,\dpt^1_n,\dpt^2_n$ and decomposition $\hat D_k$ (the maximum of valid bounds is valid).
(i) If $\mathrm{LB}_n(\tw)>0$ for $\ge K+1$ inliers, the truth is $\mathcal D^{(k)}$ or $\mathcal D^{(\mathrm{FLIP}\,k)}$.
(ii) If $\max(\mathrm{LB}_n(\dpt^1),\mathrm{LB}_n(\dpt^2))>0$ for $\ge K+1$ inliers, the truth is not $\mathcal D^{(\mathrm{FLIP}\,k)}$.
(iii) If $\mathrm{LB}_n(\dpt^1)>0$ and $\mathrm{LB}_n(\dpt^2)>0$ for $\ge K+1$ inliers, the truth is $\mathcal D^{(k)}$.
(iv) Let $\mathcal P_{\mathcal G}$ be the joint hypothesis polytope of Lemma~D with the rows of the inlier set $\mathcal G$ deleted. If
$\mathcal P_{\mathcal G}=\emptyset$ for every $\mathcal G$ with $|\mathcal G|\le K$, the joint hypothesis is false.
\end{PROP}
\begin{proof}
Lemma~D's bounds hold at $\eta^\star$ under \Sone{} and valid readouts alone and never use \Pplus. The proofs of Theorem~5(i)--(iii) use
\Pplus{} only at the witness inlier; with $K+1$ witnesses and at most $K$ violators some witness satisfies \Pplus. (iv): under the hypothesis,
every \Pplus{} inlier satisfies its rows at $\eta^\star$, so $\eta^\star\in\mathcal P_{\mathcal G}$ for $\mathcal G$ = the violators. $K=0$ is
Theorem~5.
\end{proof}

\begin{LEM}[$F'$ (Farkas reuse)]
Scale the rows so that $\|a_r\|_1+|b_r|=1$. Let $y\ge0$, $\sum y=1$ and $\mathrm{lb}(y)=-y\!\cdot\!b-\|A^\top y\|_1>0$. Then
$\{\eta\in\cube:A\eta\le b\}=\emptyset$. Deleting rows $\mathcal G$ of total weight $w_{\mathcal G}<\mathrm{lb}(y)$ leaves a system certified by
$y_{-\mathcal G}/(1-w_{\mathcal G})$ with bound $\ge(\mathrm{lb}(y)-w_{\mathcal G})/(1-w_{\mathcal G})>0$.
\end{LEM}
\begin{proof}
On the cube $y\!\cdot\!(A\eta-b)\ge\mathrm{lb}(y)>0$. After deletion the numerator is at least $-y\!\cdot\!b-\|A^\top y\|_1-\sum_{r\in\mathcal G}
y_r(|b_r|+\|a_r\|_1)=\mathrm{lb}(y)-w_{\mathcal G}$.
\end{proof}

\begin{PROC}[R (robust emptiness; sound and complete for Proposition K(iv))]
\begin{enumerate}[1.]
\item At a node with a certificate $y$ and remaining depth $d$, take the shortest prefix $\mathcal H$ of the inliers sorted by $y$-weight such
 that $\mathrm{lb}(y)$ minus the $d$ largest weights outside $\mathcal H$ is $>10^{-9}$; then $y$ certifies every deletion set that avoids
 $\mathcal H$ (Lemma~$F'$).
\item For each $g\in\mathcal H$ recurse at depth $d-1$ on the system without $g$, reusing the restricted $y$ if its bound is $>10^{-9}$ and
 solving a new phase-1 LP otherwise.
\item LP rules: presolve off, $O(1)$-scaled rows; emptiness only from status optimal plus the solver-independent Farkas bound $>10^{-9}$; any
 other status, or more than 80 LPs per test, is \emph{undecided} and gives no certificate. No MILP.
\end{enumerate}
\emph{Completeness}: every deletion set of size $\le K$ either avoids all $\mathcal H$ on its path or contains a first element of one (up to the
$10^{-9}$ margin and the 80-LP budget). \emph{Soundness}: every emptiness claim carries a Farkas certificate (Lemma~$F'$).
\end{PROC}

\begin{PROP}[E (four-decomposition consistency rule)]
Assume \Sone, valid readouts and (P+$_K$). Start from $S=\{0,1,2,3\}$; for every $k$ and every test of Proposition~K that passes on $\hat D_k$:
twist$_k$: $S\leftarrow S\cap\{k,\mathrm{FLIP}\,k\}$; flip$_k$: $S\leftarrow S\setminus\{\mathrm{FLIP}\,k\}$; pos$_k$: $S\leftarrow S\cap\{k\}$.
Then the index $k^\star$ of the physical truth stays in $S$. Hence (a) $S=\emptyset$ is a sound refutation of \Sone{} and (P+$_K$) (readout
validity is checked deterministically); (b) if $S$ is a non-empty subset of the rotation class of $k$, the rotation certificate computed with
$\hat D_k$ bounds the physical rotation error; (c) if $S=\{k\}$, the translation and rotation certificates computed with $\hat D_k$ hold.
\end{PROP}
\begin{proof}
Apply Theorem~5 and Proposition~K with $(\hat R,\hat t)=\hat D_k$ and translate with Lemma~A; every elimination step removes only indices that
contradict \Pplus{} at a witness. (b), (c): the Consequence of Theorem~5 with Lemmas~F and C for $\hat D_k$. The verifier's pairwise rule (two
disjoint single-decomposition conclusions) is a special case, so its refusals are a subset of (a).
\end{proof}
\status{}{proven}{final verification round: Lemma~A on 8/8 scenes and 2,400/2,400 random exact essential matrices; per-point bounds of
all four decompositions sampled at the true noise and 300 cube points (903,000 comparisons, 0 violations, smallest margin $7.5\times10^{-3}$);
Algorithm~R vs brute-force Clarabel enumeration 64/64 ($K\le1$) and 288/288 ($K=0..3$, 32,875 deletion sets); 0 inconsistent passing tests in
328 synthetic valid evaluations at $K=0..3$}
\textbf{No branch switching.} Proposition~E would also license issuing the certificate of a surviving decomposition that is not the selected one;
the rule refuses instead. In all 3 real-data switch cases with a reference the premise is false and the switched certificate is exceeded.

\begin{vcorr}{VC21 (final verification round)\src{}}
``$K=1$ survives injected \Pplus{} violators'' holds only for one violator: with $m=2$ violators, $K=1$ was fooled in 35/144 forced runs, and
$K\ge m$ was never fooled (0/1,260). The correct wording is ``$K=1$ tolerates one \Pplus-violating inlier''. For EuRoC the correct statement
is ``inliers are 1.2--3.9\,px from the reference epipolar lines'', not ``the reference is off by 1--4\,px''.
\end{vcorr}

\begin{REM}[(the readout ratio $\rho$, corrected)\src{}]\label{rem:rho}
(i) $\rho\le1$ makes Theorem~2, hence every readout, inapplicable (vacuous certificate); $\rho>1$ is necessary. (ii) For $t=0$ every $s\in\R^3$
gives a null vector $\vect([s]_\times R)$ of the noise-free design (since $x_2\parallel Rx_1$ implies $x_2^\top[s]_\times Rx_1=0$), so its rank is
$\le6$; planar scenes give rank $\le6$ for every $t$ ($x_2^\top Ex_1=0$ for all $x_1$ on the plane iff $H^\top E$ is skew, a 3-dimensional
family). (iii) If the homography polytope of Theorem~1 is non-empty for the essential-matrix data, then $\rho\le1$: the design of the consistent
points $A_H=\hat A-\E(\eta(H))$ has the 3-dimensional null space $\{\vect([a]_\times H)\}$ ($x_2^\top[a]_\times Hx_1=x_2\!\cdot\!(a\times Hx_1)=0$
for $Hx_1\parallel x_2$), which meets the 8-dimensional $\operatorname{range}(V)$ in at least 2 dimensions, so $W_H=A_HV$ is singular and Weyl
gives $\sigma_8(\hat A)\le\|F(\eta(H))\|\le\bar F$. A finite essential-matrix certificate therefore always comes with an empty homography polytope.
\end{REM}
\begin{vcorr}{VC6 (independent verifier)\src{}}
The original derivation stated as part of its readout-ratio proposition that $\sigma_8$ grows like $\sqrt N\,t/Z$ and $\rho\propto(t/Z)/(\tau/f)$ independently of $N$. Only
(i)--(iii) above are proven; the scaling is a first-order heuristic supported by fits (slopes 0.994/1.035/1.010) and is an \emph{empirical law}.
The frontiers (translation non-vacuous iff $\rho\gtrsim2$; rotation from $\rho\approx3$; branch certification of translation from $\rho\approx5$)
are measured for $f=500$\,px and depths 2--8\,m. Also: an empty homography polytope on DAVIS does not imply that the epipolar premise fails (the
homography box premise is strictly stronger).
\end{vcorr}

\subsection{Simulation: branch certification and informativeness against the readout ratio}\label{sec:pose-sim}
\begin{figure}[htbp]\renewcommand{\thefigure}{S4}
\centering
\includegraphics{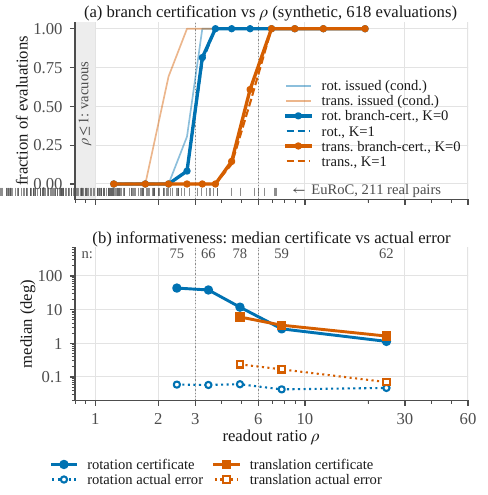}
\caption{Chirality-branch certificates for relative pose (synthetic, $f=500$\,px, depths 2--8\,m, 618 evaluations). (a)~Fraction of
evaluations per bin of the readout ratio $\rho=\sigma_8(\hat A)/\bar F$ with a conditional certificate (thin lines) and with a
branch-certified rotation (twist test) or translation (twist and flip tests), each conditional on \Sone{} and \Pplus{} and using the
four-decomposition consistency rule with $K=0$ (solid) or $K=1$ (dashed) tolerated \Pplus{} violators. $\rho\le1$ is vacuous (proven).
Rotation is branch-certified from $\rho\approx3$ (smallest 2.96) and translation from $\rho\approx5$ (smallest 4.25); these thresholds
are empirical for this scene distribution; 0 certificates were exceeded. The ticks under the axis show $\rho$ for the 211 real EuRoC
pairs~\cite{burri2016euroc} at 1\,px (15 have $\rho\ge3$); the pose premise holds for none of them, because their inliers lie
1.2--3.9\,px from the reference epipolar lines. (b)~Median certificate over the branch-certified evaluations of each bin against the
median actual error ($n$: evaluations per bin). Rotation: 43.7 / 38.3 / 11.8 / 2.7 / $1.1^\circ$ for $\rho$ in $[2,3)$ / $[3,4)$ /
$[4,6)$ / $[6,10)$ / $\ge10$; translation: 6.0 / 3.4 / $1.6^\circ$ from $\rho\ge4$. Certificates of a few degrees need $\rho\ge6$.}
\label{fig:pose-supp}
\end{figure}

A synthetic study with 618 evaluations ($f=500$\,px, depths 2--8\,m) relates the certificates to the readout ratio $\rho$
(Table~\ref{tab:pose-supp}, Figure~\ref{fig:pose-supp}). Under the four-decomposition consistency rule with $K=0$ the rotation is
branch-certified from $\rho\approx3$ (smallest 2.96) and the translation from $\rho\approx5$ (smallest 4.25), and no certificate is
exceeded. The certificates become informative later: the median branch-certified certificate is $11.8^\circ$ for the rotation and
$6.0^\circ$ for the translation direction when $\rho$ lies in $[4,6)$, and $2.7^\circ$ and $3.4^\circ$ when it lies in $[6,10)$. This is
the simulation that Section~8 of the main text quotes. The thresholds are empirical for this scene distribution.

\begin{table}[htbp]\renewcommand{\thetable}{S4}
\centering\footnotesize\setlength{\tabcolsep}{2.2pt}
\caption{Relative pose: chirality-branch certificates against $\rho$ (618 synthetic evaluations, $f=500$\,px, depths 2--8\,m;
four-decomposition consistency rule, $K=0$). Branch-certified: a conditional certificate is issued and the branch is proven by the
twist test (rotation) or the twist and flip tests (translation), conditional on \Sone{} and \Pplus. Smallest branch-certified $\rho$:
rotation 2.96, translation 4.25; 0 exceeded certificates. The tightness ratios use sampled worst cases (lower bounds of the supremum),
so they bound the slack from above. Thresholds are empirical for this scene distribution.}
\label{tab:pose-supp}
\begin{tabular}{@{}lccccccc@{}}
\toprule
$\rho$ bin & $n$ & \multicolumn{2}{c}{Branch-cert.\ (K=0)} & \multicolumn{2}{c}{Median cert.\ (deg)} & \multicolumn{2}{c}{Cert./sampled worst} \\
\cmidrule(lr){3-4}\cmidrule(lr){5-6}\cmidrule(lr){7-8}
 & & rot & trans & rot & trans & rot & trans \\
\midrule
{[0,1)} & 183 & 0.00 & 0.00 & -- & -- & -- & -- \\
{[1,2)} & 95 & 0.00 & 0.00 & -- & -- & -- & -- \\
{[2,3)} & 75 & 0.04 & 0.00 & 43.7 & -- & 194 & -- \\
{[3,4)} & 66 & 0.88 & 0.00 & 38.3 & -- & 104 & -- \\
{[4,6)} & 78 & 1.00 & 0.28 & 11.8 & 6.0 & 26 & 6.6 \\
{[6,10)} & 59 & 1.00 & 1.00 & 2.7 & 3.4 & 8 & 3.1 \\
{$\ge$10} & 62 & 1.00 & 1.00 & 1.1 & 1.6 & 6 & 2.9 \\
\bottomrule
\end{tabular}

\end{table}

\begin{gapbox}{G6 (pose)}
All pose statements are evaluated in floating point (LAPACK, HiGHS, Farkas margin $10^{-9}$), with no exact verification; Algorithm~R is complete
only up to the $10^{-9}$ margin and the 80-LP budget ($K=2$ re-checked by sampling, 8 ``feasible'' decisions unconfirmed; $K=3$ checked only
by the verifier on small systems, $N=14$--16); there is no certified emptiness test of the bounded-error set of essential matrices; the rotation
readout remains loose (2.4--3.3$\times$ an adversarial worst case at $\rho>6$ in an earlier study; in Table~\ref{tab:pose-supp} the rotation
certificate is 6 to 8 times the sampled worst case for $\rho\ge6$, an upper bound on its slack); informative certificates need $\rho\ge6$
(Table~\ref{tab:pose-supp}); no real non-planar data set with a confirmed
premise was available (DAVIS is planar; on EuRoC the premise holds for 0/211 pairs at 1\,px). On DAVIS the tracker tolerance
$\varepsilon$ was calibrated on consecutive frames of the same sequences (in sample), the pairs were selected with motion capture
(baseline 5--12\,cm, rotation at most $30^\circ$) and $f_x$ was used for both axes; this inflated no result: the DAVIS certificates
failed regardless (Appendix~\ref{app:oracle}, rows 22--23), and the main text reports no DAVIS number.
\end{gapbox}

\section{Optional results (Proposition 7, Theorem 6)}\label{sec:optional}
Not used in the main paper.

\begin{PROP}[7 (k-of-N: exact MILP and a sound LP relaxation)\src{}]
Model: all inliers within $\tau_{\mathrm{big}}$ (prior region $B=\mathcal P(\tau_{\mathrm{big}})$) and at most $k_{\mathrm v}$ inliers beyond
$\tau$. With the normalisation $h_3\!\cdot\!C_m=1$ of corner $m$ and bounds $0<lo_n\le h_3\!\cdot\!X_n\le hi_n$ over the box hull of $B$, the
constraints of point $n$ are $a_{n,i}\!\cdot\!g\le\Delta\tau'\,w_n$ ($i=1..4$), $w_n\le hi_nz_n$, $w_n\le h_3\!\cdot\!X_n-lo_n(1-z_n)$,
$\sum_nz_n\le k_{\mathrm v}$, with $\Delta\tau'=\tau'_{\mathrm{big}}-\tau'$ and $a_{n,i}\!\cdot\!g$ the cone rows at tolerance $\tau$.
(i) For binary $z$ this is exactly the two-level constraint of point $n$ ($z_n=0$: $w_n\le0$, tolerance $\tau$; $z_n=1$: $w_n\le h_3\!\cdot\!X_n$,
tolerance $\tau_{\mathrm{big}}$; $w_n=z_nh_3\!\cdot\!X_n$ is feasible in both cases); hence the MILP optimum is the exact corner range over the
k-of-N set within $B$, and a branch-and-bound \emph{dual} bound is a sound bound at every solver status.\VC{VC7}
(ii) Relaxing $z$ to $[0,1]$ enlarges the feasible set: the LP value is a sound outer bound.
(iii) For fixed $g$ the smallest feasible $z_n$ is at most $\varepsilon_n:=(\text{excess of point }n\text{ over }\tau)/(\tau_{\mathrm{big}}-\tau)
\in[0,1]$, so the relaxed set contains every $H\in B$ with $\sum_n\varepsilon_n(H)\le k_{\mathrm v}$ (an $\ell_1$ ``exceedance budget'' model that
contains the k-of-N model). With $lo_n>0$ the rows of $B$ are implied and dropped; they are added when some $lo_n\le0$.
\end{PROP}
\begin{proof}
(i) and (ii) as stated. (iii) Put $z_n=\varepsilon_n$: $w_n=\varepsilon_nh_3\!\cdot\!X_n$ satisfies $w_n\le hi_nz_n$ and $w_n\le h_3\!\cdot\!
X_n-lo_n(1-\varepsilon_n)$ (as $lo_n\le h_3\!\cdot\!X_n$), and $a_{n,i}\!\cdot\!g=h_3\!\cdot\!X_n(p_j-y_{nj}\mp\tau')\le h_3\!\cdot\!X_n\,
\mathrm{excess}_n=\Delta\tau'w_n$.
\end{proof}
\begin{vcorr}{VC7 (independent verifier)\src{}}
The original code used the primal incumbent as the certified MILP value whenever HiGHS reported ``optimal''; HiGHS stops at a relative MIP gap of
$10^{-4}$, so the incumbent can lie inside the true range. Corrected: the certified value is the MILP \emph{dual bound} at every status (vacuous if
none is finite). Effect: $k_{\mathrm v}=1$ certificates unchanged on 7/7 pairs; three $k_{\mathrm v}=3$ certificates widen by at most 0.067\,px.
\end{vcorr}

\begin{THM}[6 (data floor of the polytope; oracle-assisted analysis quantity)\src{}]
Let $r_{\mathrm{act}}:=\max_n\|\delta_n\|_\infty\le\tau$ and $Q_N:=\{H:\ h_3\!\cdot\!\xt_{1n}>0,\ \|\pi(H\xt_{1n})-\pi(H^\star\xt_{1n})\|_\infty\le
\tau-r_{\mathrm{act}}\ \forall n\}$. Then $Q_N\subseteq\Pt$, so every certified error over $\Pt$ is at least the same quantity over $Q_N$, and the
minimax half-range of $\Pt$ is at least the half-range of $Q_N$, which is at least $\tau-r_{\mathrm{act}}$, for every $N$.
\end{THM}
\begin{proof}
Triangle inequality: $\|\pi(H\xt_{1n})-x_{2n}\|_\infty\le\|\pi(H\xt_{1n})-\pi(H^\star\xt_{1n})\|_\infty+\|\delta_n\|_\infty\le\tau$. $Q_N$ contains
$H^\star$ composed with every pixel translation $t$, $\|t\|_\infty\le\tau-r_{\mathrm{act}}$, so every corner coordinate ranges over at least
$[\pi_j(H^\star\tilde c)-(\tau-r_{\mathrm{act}}),\pi_j(H^\star\tilde c)+(\tau-r_{\mathrm{act}})]$ on $Q_N$.
\end{proof}
$Q_N$ is a polytope of the type of Theorem~1 (true positions, tolerance $\tau-r_{\mathrm{act}}$); it needs $H^\star$ and $r_{\mathrm{act}}$, so
it is an oracle-assisted analysis quantity, not a certificate (Appendix~\ref{app:oracle}).

\section{Post-hoc results}\label{sec:posthoc}
\setcounter{table}{0}
\renewcommand{\thetable}{P\arabic{table}}
\renewcommand{\theHtable}{P\arabic{table}}%
\newcommand{\phnote}{\par\smallskip{\footnotesize$^{\dagger}$Post hoc: computed after the freeze.}}

This section reports the studies that were designed and run after the results of the main text were frozen. They answer questions
that the frozen results left open: how standard uncertainty estimates compare with the certificate (Section~\ref{sec:ph-baselines}),
what the deployable pipeline certifies on the original HPatches pairs (Section~\ref{sec:ph-real}), whether the references of the
camera-shake builds are as exact as those of the main build (Section~\ref{sec:ph-ramp}), how well the certificate ranks pairs by
their actual error (Section~\ref{sec:ph-riskcov}), what a type-wise calibration of the main rule changes
(Section~\ref{sec:ph-pertype}), how far harder synthetic second frames move the certificates toward the original-pair result
(Section~\ref{sec:ph-harder}), what learned matchers change (Section~\ref{sec:ph-matchers}), whether every frozen certificate, not
only a sample, survives exact verification (Section~\ref{sec:ph-exact}), how far image-based estimates of the original pairs'
references move their certificates (Section~\ref{sec:ph-reref}) and what the certificates give on real frames whose reference is
fitted to the tags of a calibration board, the calibration recordings of two visual-inertial data sets (Section~\ref{sec:ph-board}). Section~\ref{sec:ph-numerics} reports a numerical finding
about warm-started linear programs, Section~\ref{sec:ph-cost} the cost of the pipeline and the certifiers, and
Section~\ref{sec:ph-calsize} what the main rule gives when it is calibrated on fewer sequences. No frozen
result changes. The main text reports four of these studies: the deployable pipeline on the original pairs and the calibration-board
recordings (its Section~7.3), the exact verification of every frozen lattice certificate (its Section~7.4) and the learned matchers
(its Section~8). An independent verifier checked every study of
Sections~\ref{sec:ph-baselines} to~\ref{sec:ph-board} with its own code, except the timings of Section~\ref{sec:ph-cost}, to the
extent that the status line of each study states, and its corrections are applied below;
Section~\ref{sec:ph-calsize} was re-computed by a second implementation that shares no code with the first. The uses of ground truth
(GT) are rows 46--56 and 59 of Appendix~\ref{app:oracle}. In the tables a star marks the main rule (R9gmax, $\alpha=0.1$), cr@$t$ is
the fraction of all evaluation pairs certified within $t$\,px, and $E$ is the actual max-corner error of the RANSAC-DLT estimate
against the reference.

\subsection{Standard uncertainty baselines on HPatches-Exact}\label{sec:ph-baselines}
\textbf{Setting.} The deployable build without shake (ref1, the 540 pairs of Table~1, 510 with $N\ge8$) and the 200 original
splits. Every bound targets $E$, the actual max-corner error of the RANSAC-DLT estimate $\Hest$ against the exact reference; $E$ has
median 0.019\,px and maximum 163\,px (v\_charing\_1\_5, $N=8$). The protocol is the main rule's: sequence-level splits, fractions over
all evaluation pairs, abstentions ($N<8$, infinite bounds) counted as failures. Five families are compared with the certificate of
$\Hest$ under the main rule: a direct split-conformal bound on $E$ (one constant per split; group maximum as in R9gmax, or pair
level), the first-order covariance of the normalised DLT (a $3\sigma$ box of the largest corner standard deviation, $\sigma$ from the
residuals; no GT), the same covariance with a conformal scale factor, a 200-sample inlier bootstrap (99\,\% quantile of the corner
deviation of the refits; no GT), and the bootstrap with a conformal scale factor.\src{}

\begin{table}[htbp]\centering\footnotesize\setlength{\tabcolsep}{3.2pt}
\caption{The conformalized covariance is 15 times narrower than the certificate at the same nominal level $\alpha=0.1$, and the raw
covariance box is wrong on 12\,\% of the pairs with $N\ge8$ (61 of 510; 35 of 510 when each distinct match counts once, see the
text); every wrong baseline bound lies on a pair where the certificate of $\Hest$ is issued and correct. Medians [5th percentile] over 200 splits; sequence event = all $N\ge8$ pairs of an evaluation sequence covered (mean over
splits; nominal 0.918 at $\alpha=0.1$, 0.973 at 0.05); wrong bounds summed over the 200 splits.$^{\dagger}$}\label{tab:ph-baselines}
\begin{tabularx}{\textwidth}{@{}Xlccccr@{}}
\toprule
Bound on $E$ & \shortstack{GT at\\calibration} & \shortstack{Coverage,\\all pairs} & \shortstack{Seq.\\event} & \shortstack{Bound\\$\le5$\,px} & \shortstack{Median\,/\,mean\\bound (px)} & \shortstack{Wrong\\bounds} \\
\midrule
Certificate of $\Hest$, main rule, $\alpha=0.1$ & yes ($S$) & 0.944 [0.931] & 1.000 & 0.893 & 0.76\,/\,2.43 & 0 \\
Certificate of $\Hest$, main rule, $\alpha=0.05$ & yes ($S$) & 0.944 [0.931] & 1.000 & 0.869 & 1.19\,/\,3.86 & 0 \\
Direct conformal, group maximum, $\alpha=0.1$ & yes ($E$) & 0.922 [0.892] & 0.917 & 0.944 & 1.34\,/\,1.34 & 1,629 \\
Direct conformal, group maximum, $\alpha=0.05$ & yes ($E$) & 0.939 [0.914] & 0.972 & 0.000 & 9.99\,/\,9.99 & 563 \\
Direct conformal, pair level, $\alpha=0.1$ & yes ($E$) & 0.853 [0.800] & 0.668 & 0.944 & 0.15\,/\,0.15 & 6,679 \\
Covariance $3\sigma$ box, raw & no & 0.831 [0.808] & 0.624 & 0.939 & 0.03\,/\,0.52 & 8,190 \\
Covariance, conformal scale, $\alpha=0.1$ & yes ($E$) & 0.922 [0.886] & 0.917 & 0.933 & 0.05\,/\,0.74 & 1,814 \\
Bootstrap 99\,\% quantile, raw & no & 0.858 [0.836] & 0.709 & 0.908 & 0.04\,/\,0.39 & 5,083 \\
Bootstrap, conformal scale, $\alpha=0.1$ & yes ($E$) & 0.908 [0.867] & 0.866 & 0.908 & 0.05\,/\,0.51 & 1,749 \\
\bottomrule
\end{tabularx}
\phnote
\end{table}

\textbf{Reading} (Table~\ref{tab:ph-baselines}). The direct conformal bound covers 0.922 [0.892] of all evaluation pairs, close to the main rule's premise rate (0.925
[0.897]), under the same denominator but for a different event ($E\le q$ instead of $S\le\tau$). It gives every pair the same 1.34\,px
and has no tail; at $\alpha=0.05$ the rank equals the number of calibration groups and the bound becomes the largest calibration error,
9.99\,px. The raw covariance box needs no GT and is wrong on 12\,\% of the pairs with $N\ge8$, at both ends of $N$: on a third of the
pairs with $N=8$--11 and on 15\,\% of those with $N\ge200$, where the standardised error, $E$ divided by the largest corner standard
deviation of the covariance, has a 95th percentile of 3.97. These three rates and the percentile count each copy of a repeated match as a separate match. SIFT reports some matches more
than once (on 505 of the 510 pairs), and counting each distinct match once, the box is wrong on 35 of the 510 pairs instead of 61.
Measured in units of the spread it would have if every match error kept its size and took a random sign, the first-order corner
error of the all-inlier DLT estimate $\hat H$ (the centre of the MZ certificate) shows no trend with $N$ (its logarithm has slope
0.03 on $\log N$, 95\,\% bootstrap interval [$-$0.07, 0.13], pairs with $N\ge20$). With a conformal scale factor (4.48 instead of 3)
the covariance reaches the nominal sequence-level coverage at a median of 0.05\,px. Per pair, the certificate of $\Hest$ is a
geometric mean 12.2 times the conformal covariance bound with the scale factor of the reference split ($q=4.40$) on the 343
evaluation pairs of that split where both bounds are finite, and the ratio of the medians is 13.5 (the 15 of the caption is the ratio
of the table's two median bounds over the 200 splits). The geometric mean is the exact product of seven factors, rounded here:
$\tau/\sigma$ 9.1 (box maximum against standard deviation), the $\ell_1/\ell_2$ norm ratio of the corner generators 13.1 (every error
pattern against independent errors), 1.09 (algebraic against Gauss-Newton covariance), $1/q$ 0.23 (conformal scale), CMZ/MZ 0.41
(consistency), 1.01 (higher-order terms of the MZ) and 0.998 (centre $\Hest$ against $\hat H$). The counts with distinct matches, the
slope and the factors come from a later study on the same pairs (Appendix~\ref{app:oracle}, row~58).
All baselines bound the error of the estimate statistically: none of them can refute a premise, and an ill-conditioned
eight-inlier fit such as v\_charing\_1\_5 ($E=163$\,px) receives a scaled bound and is a miss. The certificate bounds the corner
range of every homography that explains the inliers within $\tau$, which contains the truth when the premise holds; it is wider
(median 0.76\,px for $\Hest$) and wrong on no pair with a true premise. MAGSAC-style uncertainty and learned uncertainty heads need
new image processing and were not run; learned matchers are in Section~\ref{sec:ph-matchers}.
{\sloppy\status{}{measured, post
hoc}{an independent verifier re-computed every headline number with its own code (maximum difference 0.0), the unit corner standard
deviation in 60-digit arithmetic ($9\times10^{-14}$ relative) and the bootstrap quantiles ($3\times10^{-11}$); the frozen Table~1 rows
are reproduced exactly; for the later study, an independent verifier re-computed the per-pair quantities with its own code (design
checks within $10^{-9}$ relative, every failure flag identical)}}

\subsection{The deployable pipeline on the original HPatches pairs}\label{sec:ph-real}
\textbf{Setting.} The 540 original HPatches pairs, resized to a short side of 480\,px, with the resized HPatches homographies as
reference. These references are estimates, so ``premise'' here means that every inlier lies within $\tau$ of the HPatches reference,
and every rate below measures consistency with that reference, not truth. The pipeline is the deployable one of Section~7.1 of the
main text (SIFT at upsampling~1, RANSAC at 1\,px, LK refinement, RANSAC at 1\,px); the configuration of Table~2's first row (SIFT at
upsampling~2, no refinement, a $\tau$ per type) is evaluated as well. The rules, splits and metrics are those of Table~1; certificates
carry the $+3\times10^{-6}$\,px inflation.\src{}

\begin{table}[htbp]\centering\footnotesize\setlength{\tabcolsep}{3pt}
\caption{On the original pairs the deployable pipeline certifies no pair to within 5\,px at the reference split and 0.8\,\% over
200 splits, at a median certificate of 16.6--17.6\,px; the calibrated premise holds for 0.98 of the pairs with $N\ge8$. Premise
against the HPatches reference; fractions over all 360 evaluation pairs; 200 splits: median [5th percentile], sequence event as a mean.
HPatches-Exact rows: Table~1 rows h and e.$^{\dagger}$}\label{tab:ph-real}
\begin{tabularx}{\textwidth}{@{}Xllccccc@{}}
\toprule
Data & Rule & Splits & \shortstack{Premise all\,/\,$N{\ge}8$} & \shortstack{Seq.\\event} & \shortstack{Abstention\\($N{<}8$)} & cr@5\,/\,10 & \shortstack{Median\\cert.\ (px)} \\
\midrule
Original pairs & R9gmax$^{\star}$ & reference & 0.839\,/\,0.990 & -- & 0.164 (0.153) & 0.000\,/\,0.142 & 17.57 \\
Original pairs & R9gmax$^{\star}$ & 200 & 0.831 [0.797]\,/\,0.977 [0.937] & 0.909 & 0.156 (0.147) & 0.008\,/\,0.181 & 16.64 \\
Original pairs & per-pair & reference & 0.794\,/\,0.938 & -- & 0.161 (0.153) & 0.042\,/\,0.303 & 12.84 \\
Original pairs & per-pair & 200 & 0.769 [0.711]\,/\,0.906 [0.839] & 0.745 & 0.154 (0.147) & 0.065\,/\,0.339 & 12.23 \\
\midrule
HPatches-Exact & R9gmax$^{\star}$ & 200 & 0.925 [0.897]\,/\,0.982 [0.953] & 0.915 & 0.056 (0.056) & 0.897\,/\,0.925 & 0.73 \\
HPatches-Exact & per-pair & 200 & 0.881 [0.831]\,/\,0.932 [0.882] & 0.832 & 0.069 (0.056) & 0.811\,/\,0.872 & 1.44 \\
\bottomrule
\end{tabularx}
\phnote
\end{table}

\textbf{Result.} With real second frames the deployable pipeline certifies 0.0\,\% of the pairs to within 5\,px at the reference
split and 0.8\,\% over 200 splits (Table~\ref{tab:ph-real}); the median certificate is 17.57\,px at the reference split (17.33\,px at
the rule's exact $\tau$, against 0.64\,px on HPatches-Exact). The calibration does what Theorem~3 states for its reference: the premise
holds for 0.977 [0.937] of the pairs with $N\ge8$, at least 0.9 in all 200 splits, and the sequence event of Theorem~3(c) has mean
0.909 (nominal 0.918). The reference corners lie inside the certified box for every certificate whose premise holds (0 exceptions in
200 splits). The certificates are wide because the calibrated $\tau$ is large: the per-pair maximum inlier error $S$ has median and
90th percentile 0.874 and 2.018\,px, against 0.105 and 0.298\,px on HPatches-Exact, and the conformal quantile of the main rule is
2.585\,px at the reference split (median $\tau$ 3.19\,px). Abstentions rise to 15.6--16.4\,\%, almost all $N<8$: on real frames the LK
validity window leaves fewer than eight inliers more often. The only refusal of the three original-pair cells is v\_there\_1\_3 in
Table~2's configuration ($N=8$; the fitted homography gives its eight inliers depths of both signs, and $\Pt$ is empty below about
32.5\,px).
The two original-HPatches rows of Table~2 are floating-point certificates at the exact calibrated $\tau$, without the lattice
round-up and without the inflation that the HPatches-Exact rows carry.
Through the same LP layer at the exact $\tau$, Table~2's first row is reproduced exactly (premise 0.914\,/\,0.945, cr@3\,/\,5\,/\,10
0.000\,/\,0.056\,/\,0.353, median 12.33\,px; per-pair certificates within $1.5\times10^{-10}$\,px of the frozen ones). At the lattice
round-up of the same $\tau$ this configuration gives cr@5 0.053 and a median of 12.40\,px, which is step~0 of
Table~\ref{tab:ph-chain}.

\begin{table}[htbp]\centering\footnotesize\setlength{\tabcolsep}{3pt}
\caption{Matcher, refinement and $\tau$ rule move the certified ratio on the original pairs by at most 0.061; the gap to
HPatches-Exact occurs only where the reference and the second frame change together. Reference split: lattice certificates; 200
splits: median of cr@5 and the median over splits of the paired split-by-split difference to the previous row.$^{\dagger}$}\label{tab:ph-chain}
\begin{tabularx}{\textwidth}{@{}cXcccccc@{}}
\toprule
Step & Configuration (factor changed) & \shortstack{$S$ q50\,/\,q90\\(px)} & \shortstack{Premise\\all (ref.)} & \shortstack{Abstention\\(ref.)} & \shortstack{cr@5\,/\,median\\(ref.)} & \shortstack{cr@5\\(200)} & \shortstack{$\Delta$cr@5\\(200)} \\
\midrule
0 & SIFT$_{u2}$, 1\,px; per-type $\tau$ (configuration of Table~2, row 1)$^{b}$ & 1.29\,/\,2.83 & 0.914 & 0.042 & 0.053\,/\,12.40\,px & 0.075 & -- \\
1 & SIFT$_{u1}$, 1\,px; per-type $\tau$ (upsampling) & 1.38\,/\,2.95 & 0.853 & 0.069 & 0.033\,/\,15.14\,px & 0.014 & $-0.061$ \\
2 & SIFT$_{u1}$+LK; per-type $\tau$ (refinement) & 0.87\,/\,2.02 & 0.808 & 0.161 & 0.036\,/\,13.25\,px & 0.072 & $+0.053$ \\
3 & SIFT$_{u1}$+LK; per-pair rule (single $\tau$) & 0.87\,/\,2.02 & 0.794 & 0.161 & 0.042\,/\,12.84\,px & 0.065 & $-0.011$ \\
4 & SIFT$_{u1}$+LK; R9gmax$^{\star}$ (anchored group rule) & 0.87\,/\,2.02 & 0.839 & 0.164 & 0.000\,/\,17.57\,px & 0.008 & $-0.056$ \\
\midrule
5 & HPatches-Exact, per-pair rule (reference and frame) & 0.10\,/\,0.30 & 0.892 & 0.064 & 0.819\,/\,1.44\,px & 0.811 & $+0.746^{a}$ \\
5 & HPatches-Exact, R9gmax$^{\star}$ (reference and frame) & 0.10\,/\,0.30 & 0.919 & 0.047 & 0.928\,/\,0.64\,px & 0.897 & $+0.889^{a}$ \\
\bottomrule
\end{tabularx}
\par\smallskip{\footnotesize $^{a}$Difference of the medians over the 200 splits (from step 3 and step 4, respectively).
$^{b}$Table~2 prints this row at the exact calibrated $\tau$ (cr@5 0.056, median 12.33\,px).}
\phnote
\end{table}

\textbf{Factor chain} (Table~\ref{tab:ph-chain}). Changing the SIFT upsampling, adding LK refinement and changing the $\tau$ rule move
the certified ratio on the original pairs by at most 0.061 (paired medians over 200 splits). No configuration of the chain, and none of
the four alternatives evaluated over the 200 splits (upsampling~2 or upsampling~1 without refinement, each with the per-pair rule and
R9gmax), exceeds a median cr@5 of 0.075. One rule that was evaluated only at the reference split, R9gsub, reaches 0.083 there.
The anchored group rule R9gmax, which narrows the certificate on HPatches-Exact, widens it on the original pairs, because it calibrates
the per-sequence maximum of $Z=S-R$, which is large there (below). The step to HPatches-Exact adds 0.75--0.89 to cr@5. In that step
the reference becomes exact and the second frame becomes a rendered warp at the same time; HPatches offers no way to change one
without the other, so the gap cannot be assigned to either.

\begin{table}[htbp]\centering\footnotesize\setlength{\tabcolsep}{3.5pt}
\caption{The disagreement between the HPatches reference and the homography that the real matches support is about fifty times larger than
the pipeline's own estimation error on HPatches-Exact. SIFT$_{u1}$+LK, all pairs with $N\ge8$; $Z=S-R$; $D_{\max}$ = largest
distance between $\pi(\Hest x)$ and the reference's prediction over the inliers; point level: $\ell_2$ error of every inlier against
the reference, pooled.$^{\dagger}$}\label{tab:ph-Z}
\begin{tabular}{@{}lrcccccc@{}}
\toprule
Data & Pairs & $S$ q50\,/\,q90 & $R$ q50\,/\,q90 & $Z$ q50\,/\,q90\,/\,q95 & $Z>R$ & $D_{\max}$ q50\,/\,max & Point error q50 \\
\midrule
Original pairs & 460 & 0.874\,/\,2.018 & 0.630\,/\,0.959 & 0.185\,/\,1.344\,/\,1.793 & 0.263 & 0.48\,/\,8.41 & 0.228 \\
\quad $N\in[8,20)$ & 51 & 0.82\,/\,2.58 & 0.29\,/\,0.73 & 0.467\,/\,1.805\,/\,3.249 & 0.608 & 0.70\,/\,-- & -- \\
\quad $N\ge300$ & 51 & 0.76\,/\,1.14 & 0.81\,/\,0.97 & 0.003\,/\,0.170\,/\,0.304 & 0.000 & 0.18\,/\,-- & -- \\
HPatches-Exact & 510 & 0.105\,/\,0.298 & 0.097\,/\,0.291 & 0.003\,/\,0.023\,/\,0.038 & 0.020 & 0.01\,/\,0.36 & 0.014 \\
\bottomrule
\end{tabular}
\phnote
\end{table}

\textbf{What the reference error is, and what it is not} (Table~\ref{tab:ph-Z}). At the inlier that attains $S$,
$|x_2-\pi(H_{\mathrm{ref}}x_1)|\le|x_2-\pi(\Hest x_1)|+D_{\max}$, so $Z\le D_{\max}$ on every pair (checked on all of them): a positive
$Z$ is a lower bound, computable from the matches and the reference, on how far the reference and the pair's own fit disagree inside the
inlier set. On the original pairs $Z$ has a 95th percentile of 1.793\,px against 0.038\,px on HPatches-Exact, and exceeds $R$ on
26.3\,\% of the pairs against 2.0\,\%. It falls with $N$ for two reasons: with few inliers the fit absorbs part of the error, and with
many inliers the noise tail sets $R$. The illumination and viewpoint halves show the same $Z$ (95th percentile 1.792 and 1.785\,px).
The pooled point error against the reference, median 0.23\,px and largest pair-level disagreement 8.41\,px, is of the same order as the
leave-one-out errors of the HPatches reference correspondences reported by VSAC~\cite{ivashechkin2021vsac} (medians 0.58--0.63\,px,
maxima 1.15 and 6.94\,px in its Tab.~4 and supplementary Tab.~1); these are different points and statistics, so the comparison is an order of magnitude only. The data cannot divide
$Z$ among reference error, model error (parallax, lens distortion) and real matching error (illumination, viewpoint): that needs real
second frames with an independent, more accurate reference. Section~\ref{sec:ph-reref} replaces the reference by two independent
image-based estimates on the 195 pairs where they agree to 0.5\,px. Correcting the $+0.25$\,px position offset of SIFT at upsampling~2 changes
$S$ only from 1.289\,/\,2.825 to 1.271\,/\,2.764\,px (median\,/\,90th percentile), so the offset does not explain the large $S$.

\textbf{Numerics of these certificates.} The lattice points were solved with version~1.0 of the certifier's LP layer, with no basis
carried from one lattice point to the next (a basis is re-used between the linear programs of one point), plus the
$+3\times10^{-6}$\,px inflation. An earlier run that carried bases across lattice points agrees with them on every decision; exact
rational arithmetic shows its deviations to be conservative (Section~\ref{sec:ph-numerics}). All 646 certificates issued at the
reference split in the two headline cells were verified exactly (10,336 range LPs; float values narrower than exact by at most
$5.7\times10^{-10}$\,px). The certificates on the other splits were not verified exactly within this study; the exact verification
of Section~\ref{sec:ph-exact} later covered the 67,026 cold-solved lattice points of the study (Table~\ref{tab:ph-exact}). As float values the certificates keep
tolerance-level deviations of up to $4.8\times10^{-5}$\,px, conservative in every exactly checked case. Rounding $\tau$ up to the
lattice costs a median factor of 1.011--1.018 (at most 1.12).
{\sloppy\status{}{measured, post hoc, consistency with an
inexact reference}{an independent verifier rebuilt the reference-split and 200-split tables and the decomposition with its own code
(difference 0), re-solved 30 lattice points in another gauge with exact rational verification (stored certificates within
$3.6\times10^{-12}$\,px of the exact optimum), recomputed $S$ from the HPatches files and replayed the pipeline bit for bit; it corrected
four statements of the study, all applied here: the solve regime of these certificates is not the one the exact verification of the
main text covered; the 0.075 bound concerns the evaluated configurations only; the guarantee of Theorem~3(c) is the sequence event
(0.909), not the pair-level rate (0.977); the sign of one warm-start deviation was not recorded (it was determined later,
Section~\ref{sec:ph-numerics})}}

\subsection{Exactness of the references of the camera-shake builds}\label{sec:ph-ramp}
The ramp test of the main text (Section~7.1 there) covered 840 homographies: the 540 of the build without shake and 300 shaken
ones. It was repeated, with the same definition, on every exact homography of the three builds of the frozen pipeline (without
shake and with $1^\circ$ and $2^\circ$ of shake, 540 each; Table~1 uses the first and the last) and of the earlier
set, 1,720 distinct homographies in all, and checked against an exact backward map (an 80-bit adjugate, verified in rational arithmetic, and Python
integers in a second verification).\src{}

\begin{table}[htbp]\centering\footnotesize\setlength{\tabcolsep}{4pt}
\caption{The references of the camera-shake builds are exact to $10^{-11}$\,px, as those of the build without shake; against an exact
backward map the renderer's own error is at most $2.3\times10^{-12}$\,px. Largest source-position error of the ramp test over the
homographies of a build.$^{\dagger}$}\label{tab:ph-ramp}
\begin{tabular}{@{}lrcc@{}}
\toprule
Build & Homographies & Ramp test as in the main text (px) & Renderer against an exact map (px) \\
\midrule
$2^\circ$ shake (Table~1 row i) & 540 & $1.03\times10^{-11}$ & $2.25\times10^{-12}$ \\
$1^\circ$ shake & 540 & $2.94\times10^{-12}$ & $1.98\times10^{-12}$ \\
no shake (Table~1 rows a--h, j) & 540 & $5.55\times10^{-12}$ & $1.72\times10^{-12}$ \\
\bottomrule
\end{tabular}
\phnote
\end{table}

The largest value of Table~\ref{tab:ph-ramp}, $1.03\times10^{-11}$\,px, is the number printed in the main text and is attained by the same $2^\circ$ homography
(v\_birdwoman\_1\_3); the 880 shake homographies that the earlier test did not contain reach $4.66\times10^{-12}$\,px. Most of the
$1.03\times10^{-11}$\,px comes from the float64 reference of the test itself ($8.76\times10^{-12}$\,px on that homography): the
printed number bounds the distance between the renderer and that reference, and the renderer is exact to $2.3\times10^{-12}$\,px on all
1,720 homographies. The pixel-centre convention of the warp agrees with an independent implementation on the shaken homographies
(fitted shifts at most $2.4\times10^{-4}$\,px).
{\sloppy\status{}{measured, post hoc}{two independent verifications reproduce every per-homography record bit for bit}}

\subsection{Risk-coverage of per-pair confidence signals}\label{sec:ph-riskcov}
\textbf{Setting.} HPatches-Exact, build without shake, main rule; in each of the 200 original splits the evaluation pairs with
$N\ge8$ (about 340) are ranked by a confidence signal, and the loss of a kept pair is $E$, the actual corner error of $\Hest$. The
area under the risk-coverage curve (AURC) averages the mean loss of the $k$ most confident pairs over $k$; ties are broken at random
in expectation.\src{}

\begin{table}[htbp]\centering\footnotesize\setlength{\tabcolsep}{3.5pt}
\caption{The covariance ranks pairs best by mean error, while the certificate isolates the pairs with errors above 1\,px best and
is the only signal with its own error-free decision. Medians over 200 splits; gain = share of the gap between a random and the GT
order that a ranking closes; failures kept = pooled fraction of the pairs with $E>1$\,px that the ranking keeps at coverage 0.9;
zero-error coverage = the coverage that the ranking reaches before its first pair with $E>1$\,px.$^{\dagger}$}\label{tab:ph-riskcov}
\begin{tabularx}{\textwidth}{@{}Xccccc@{}}
\toprule
Signal (no GT unless stated) & \shortstack{AURC of\\$E$ (px)} & Gain & \shortstack{AURC of $\mathbf 1[E>1\,\mathrm{px}]$\\($\times10^{-3}$)} & \shortstack{Failures kept\\at coverage 0.9} & \shortstack{Zero-error\\coverage, 1\,px} \\
\midrule
Certificate of $\Hest$ (main rule; GT in $q$) & 0.0198 & 0.991 & 0.57 & 0.000 & 0.959 \\
Covariance standard deviation & 0.0176 & 0.995 & 0.64 & 0.000 & 0.949 \\
Bootstrap 99\,\% quantile & 0.0195 & 0.989 & 0.76 & 0.000 & 0.941 \\
Inlier count $N$ & 0.0225 & 0.985 & 1.33 & 0.089 & 0.862 \\
Inlier ratio & 0.1258 & 0.791 & 30.45 & 0.362 & 0.000 \\
Fit residual $R$ & 0.7286 & $-0.597$ & 70.55 & 0.927 & 0.000 \\
\midrule
GT order (reference) & 0.0152 & 1 & 0.46 & 0.000 & 0.971 \\
Random order (reference) & 0.5589 & 0 & -- & -- & -- \\
\bottomrule
\end{tabularx}
\phnote
\end{table}

\textbf{Reading} (Table~\ref{tab:ph-riskcov}). As a ranking the certificate is close to the classical signals that model the corner geometry (covariance,
bootstrap) and far ahead of the count-type ones: the covariance has the lower mean-error AURC in every split, the certificate the lower AURC than $N$ in 96.5\,\% of the splits.
On the failures the certificate attains the smallest AURC of the six signals in 81.5\,\% of the splits; at coverage 0.8 and 0.9 the
certificate, the covariance and the bootstrap keep none of the pairs with $E$ above 1, 2 or 5\,px. The fit residual ranks worse than
random: with $N=8$--11 the residual has 8--14 degrees of freedom and stays small on the low-$N$ failures (i\_pool\_1\_5, $E=9.99$\,px,
$R=0.013$\,px). What only the certificate has is its own decision. Accepting a pair when its certificate is at most $t$ is error-free in
all 200 original and 1000 fresh splits at $t=1,2,3,5,10$\,px (in the 200 original splits, 0 wrong among 42,730 accepted pair
instances at 1\,px and 66,526 at 10\,px), at coverages 0.636, 0.846, 0.909, 0.947 and 0.977 of the pairs with $N\ge8$. Ranking by $N$ or by the covariance and keeping the
same number of pairs is error-free as well, so against these signals the certificate contributes a stopping point that needs no GT and
carries a guarantee, not a better order. The raw $3\sigma$ box and the raw bootstrap quantile, thresholded at the same $t$, accept
wrong pairs at 1--3\,px; they are uncalibrated, and calibrated versions were not compared at these thresholds. The guarantee costs
coverage: at 1\,px the certificate accepts 65.4\,\% of the pairs whose error is at most 1\,px, while its order alone would reach a
coverage of 0.959 before the first pair above 1\,px (a GT-tuned reference).
{\sloppy\status{}{measured, post hoc,
oracle-assisted (the loss uses GT)}{an independent verifier re-implemented the split, the rule, the lattice round-up and the AURC (a
closed form) and matched every split to $9\times10^{-14}$}}

\subsection{A type-wise calibration of the main rule (diagnostic)}\label{sec:ph-pertype}
The pooled main rule covers illumination sequences above its nominal level and viewpoint sequences below it (sequence events 0.936
and 0.894 against 0.918). Calibrating R9gmax within each type (the i\_ and v\_ calibration sequences separately, $\alpha=0.1$) is the
exact form of Theorem~3(c) under the type-stratified split. It reads the type label of a new pair at test time, which a deployed
certifier does not observe, so it is a diagnostic, not a rule of this paper.\src{}

\begin{table}[htbp]\centering\footnotesize\setlength{\tabcolsep}{3.5pt}
\caption{Type-wise calibration restores each type's nominal level, at a wider and more variable certificate. Means over splits for the
sequence event (standard deviation over splits in parentheses), medians otherwise; Fresh = the mean sequence event over the 1000 fresh
splits; silent = set-level silent failures, summed over the 200 original\,/\,1000 fresh splits.$^{\dagger}$}\label{tab:ph-pertype}
\begin{tabular}{@{}llcccccc@{}}
\toprule
Type & Rule & Nominal & Seq.\ event (SD) & Fresh & Premise all & cr@5\,/\,median cert. & Silent \\
\midrule
i\_ & pooled & 0.918 & 0.936 (0.042) & 0.938 & 0.983 & 0.971\,/\,0.682\,px & 0\,/\,1 \\
i\_ & per type & 0.944 & 0.945 (0.064) & 0.941 & 0.989 & 0.966\,/\,0.715\,px & 10\,/\,53 \\
v\_ & pooled & 0.918 & 0.894 (0.075) & 0.899 & 0.870 & 0.822\,/\,0.797\,px & 125\,/\,650 \\
v\_ & per type & 0.914 & 0.914 (0.081) & 0.914 & 0.876 & 0.811\,/\,0.836\,px & 89\,/\,513 \\
all & pooled & 0.918 & 0.915 (0.056) & 0.918 & 0.925 & 0.897\,/\,0.727\,px & 125\,/\,651 \\
all & per type & -- & 0.929 (0.053) & 0.927 & 0.928 & 0.889\,/\,0.795\,px & 99\,/\,566 \\
\bottomrule
\end{tabular}
\phnote
\end{table}

\textbf{Reading} (Table~\ref{tab:ph-pertype}). With 17 illumination groups the smallest admissible rank is the largest score ($k=g=17$), so the i\_ level is
$17/18=0.944$ and the i\_ quantile jumps to 0.222\,px whenever the sequence i\_leuven calibrates (31.5\,\% of the splits); this widens the
95th percentile of the median certificate from 0.97 to 1.22\,px. The type-wise rule moves silent failures from viewpoint to
illumination pairs: its i\_ quantile can fall below the pooled one, and the 10 silent i\_ failures of the original splits are all
i\_school\_1\_4 in such splits. The v\_ premise over all pairs stays below 0.9 (0.876) under either rule, because 10.8\,\% of the v\_
pairs abstain with $N<8$ before any $\tau$ is used. At $\alpha=0.05$ no type-wise rule exists for the illumination half ($k=18>g=17$),
and the viewpoint rule issues no certificate whenever only 18 viewpoint groups calibrate.
{\sloppy\status{}{measured, post hoc diagnostic}{the pooled rows
reproduce the frozen Table~1 entries exactly; an independent implementation of the type-wise rule matches every split exactly; the
verifier added the fresh-split silent counts, applied here}}

\subsection{Numerics: warm-started linear programs and solver tolerances}\label{sec:ph-numerics}
\begin{REM}[(warm starts and HiGHS tolerances)]
The frozen engine of the main text starts every LP from the basis of the previous lattice value; its values are verified in exact
arithmetic within the scope of gap G3 (Propositions V1--V6). In the original-pair study (Section~\ref{sec:ph-real}), a first run with
version~1.0 of the certifier's LP layer carried bases from one lattice point to the next. When that engine was checked against the
frozen certificates of the main text, at one HPatches-Exact item (i\_brooklyn\_1\_5, $j=-72$) HiGHS accepted the carried basis after 0 iterations although its basic point violates one row by $8.9\times10^{-8}$ in the
layer's scaled units, below the primal feasibility tolerance $10^{-7}$; the returned corner maximum lies $1.29\times10^{-5}$\,px above
the exact maximum, and the certificate is $6.46\times10^{-6}$\,px too wide. The frozen value at this item is exact. The accepted basis
is exactly dual feasible, so the value is a valid bound in the conservative direction. In every exactly checked case (2,528 LPs, and
about 4,240 more checked by an independent verifier) the final basis was exactly dual feasible, so every tolerance-level deviation was
conservative; this is observed, not guaranteed, since a basis that is dual infeasible within the dual tolerance would err on the
unsound side. Solves without a carried basis show the same kind of deviation, about as often and up to at least $2.8\times10^{-5}$\,px
on thin polytopes. In these checks the only values on the unsound side were floating-point evaluations at exactly optimal bases: at
most $6.4\times10^{-9}$\,px ($8.2\times10^{-11}$ relative) on corner ranges and $8.4\times10^{-9}$ relative on depth margins of at
least 0.84. The exact adjudication of the original-pair study found float values up to $1.63\times10^{-7}$\,px narrower than exact,
at raw1 lattice points whose corner ranges reach $10^{5}$\,px. All lie below the $3\times10^{-6}$\,px inflation. Being absolute, the inflation covers a relative error of $8.2\times10^{-11}$ only for
corner values up to about $3.7\times10^{4}$\,px; larger values occur in the raw variants of the original-pair study, so certificates of
that size would need a relative term or exact verification before they are called rigorous; Section~\ref{sec:ph-exact} gives that
exact verification for the 41 such corner values.

Consequences. The like-for-like MZ\,/\,CMZ ratio of gap G1 ($2.39\times$ [1.72, 3.14]) was computed with version~1.0, which
re-uses a basis between the LPs of one polytope; a cold re-solve of all 5,840 LPs of that computation (the 256 polytopes of the
ratio and 24 validation polytopes) changes no decision and moves box sides by at most
$9.4\times10^{-6}$\,px, so the printed ratios are unchanged (Table~1 row j does not use these LPs). The certificates of
Section~\ref{sec:ph-real} were solved without a carried basis but with the basis re-used inside each lattice point; they keep
tolerance-level deviations of up to $4.8\times10^{-5}$\,px, conservative in every exactly checked case. Version~1.1 of the layer clears
the solver state before every solve and re-solves every requested warm start from scratch, returning the cold result; it applies to LPs
solved after this change, which include those of Section~\ref{sec:ph-harder} and of Remark~1.4 (no number of
Sections~\ref{sec:ph-baselines} to~\ref{sec:ph-numerics} was produced with it), and it removes the dependence on the solve order, not
the tolerance effect itself.
\end{REM}
{\sloppy\status{}{measured, post hoc}{the item reproduced bit for bit by
two independent drivers; the seven regression tests written for this item pass on version 1.1 and fail on version 1.0, as intended; the
31 original tests of the layer pass on 1.1}}

\setcounter{figure}{0}
\renewcommand{\thefigure}{P\arabic{figure}}
\renewcommand{\theHfigure}{P\arabic{figure}}%
\subsection{Harder synthetic second frames}\label{sec:ph-harder}
\textbf{Setting.} Image~1 and the exact reference are those of the build without shake; only image~2 is degraded, after the
photometric change of the main build and before its final 8-bit quantisation. The builds are motion blur of 3 or 7\,px (B3, B7; one
random direction per pair), JPEG at quality 90 or 70 (J90, J70), additional sensor noise of standard deviation $3/255$ (N3), barrel
distortion that moves the image corners inwards by 0.5 or 2\,px (D05, D20), a rolling-shutter shear of 1\,px over the image height
(RS10), and 3\,px blur followed by the noise and JPEG~90 (MIX); C0 is the main build. Under blur, JPEG and noise the true map stays
the exact homography. Under D05 and D20 it is not a homography (a model violation). Under RS10 it is the exact homography followed by an
affine shear, so it is still a homography and the stated reference is off by up to 1\,px (a known reference error). Every build runs the
deployable pipeline, is calibrated on its own calibration sequences and is evaluated as in Table~1; the certificates come from
version~1.1 of the LP layer (every LP solved cold) and carry the $+3\times10^{-6}$\,px inflation.\src{}

\begin{table}[htbp]\centering\footnotesize\setlength{\tabcolsep}{2.6pt}
\caption{Only 7\,px motion blur, 2\,px barrel distortion and the 1\,px shear move the certificates toward the original-pair result,
and no build reaches it; the calibrated premise holds in every build. Main rule R9gmax$^{\star}$ and the per-pair rule, each build
calibrated on its own calibration sequences; medians over 200 splits (sequence event: mean); $Z=S-R$ over the pairs with $N\ge8$; last
row: the deployable pipeline on the original HPatches pairs (Section~\ref{sec:ph-real}), with premise and $Z$ measured against the
inexact HPatches reference.$^{\dagger}$}\label{tab:ph-harder}
\begin{tabularx}{\textwidth}{@{}lXccccccccc@{}}
\toprule
 & & \multicolumn{8}{c}{R9gmax$^{\star}$} & Per-pair rule \\ \cmidrule(lr){3-10}\cmidrule(l){11-11}
Build & Second frame & \shortstack{$\tau$\\(px)} & \shortstack{Premise\\$N{\ge}8$} & \shortstack{Seq.\\event} & \shortstack{Absten-\\tion} & cr@1 & cr@5 & \shortstack{Median\\cert.\ (px)} & \shortstack{$Z$ q95\\(px)} & \shortstack{cr@5\,/\,median\\(px)} \\
\midrule
C0 & main build & 0.172 & 0.982 & 0.915 & 0.056 & 0.611 & 0.897 & 0.73 & 0.038 & 0.811\,/\,1.44 \\
B3 & blur 3\,px & 0.404 & 0.982 & 0.927 & 0.075 & 0.206 & 0.831 & 1.57 & 0.047 & 0.706\,/\,2.50 \\
B7 & blur 7\,px & 0.924 & 0.970 & 0.909 & 0.256 & 0.000 & 0.264 & 6.35 & 0.271 & 0.253\,/\,6.78 \\
J90 & JPEG 90 & 0.180 & 0.982 & 0.919 & 0.058 & 0.608 & 0.897 & 0.74 & 0.038 & 0.806\,/\,1.45 \\
J70 & JPEG 70 & 0.237 & 0.980 & 0.917 & 0.056 & 0.508 & 0.883 & 0.94 & 0.045 & 0.806\,/\,1.56 \\
N3 & noise $3/255$ & 0.192 & 0.979 & 0.914 & 0.056 & 0.608 & 0.894 & 0.75 & 0.037 & 0.811\,/\,1.41 \\
D05 & barrel 0.5\,px$^{m}$ & 0.358 & 0.974 & 0.918 & 0.061 & 0.212 & 0.844 & 1.48 & 0.208 & 0.789\,/\,1.87 \\
D20 & barrel 2\,px$^{m}$ & 1.334 & 0.973 & 0.918 & 0.056 & 0.000 & 0.422 & 5.44 & 0.882 & 0.389\,/\,5.81 \\
RS10 & shear 1\,px$^{r}$ & 1.054 & 0.985 & 0.923 & 0.056 & 0.000 & 0.572 & 4.41 & 0.924 & 0.547\,/\,4.40 \\
MIX & blur 3\,px, noise, JPEG 90 & 0.424 & 0.979 & 0.913 & 0.078 & 0.169 & 0.825 & 1.64 & 0.060 & 0.703\,/\,2.48 \\
\midrule
-- & original pairs (real frame) & 2.706 & 0.977 & 0.909 & 0.156 & 0.000 & 0.008 & 16.64 & 1.793 & 0.065\,/\,12.23 \\
\bottomrule
\end{tabularx}
\par\smallskip{\footnotesize $^{m}$Model violation: the true image-2 map is not a homography. $^{r}$Known reference error: the true map
is a homography, the stated reference is off by up to 1\,px.}
\phnote
\end{table}

\begin{figure}[htbp]\centering
\includegraphics[width=\textwidth]{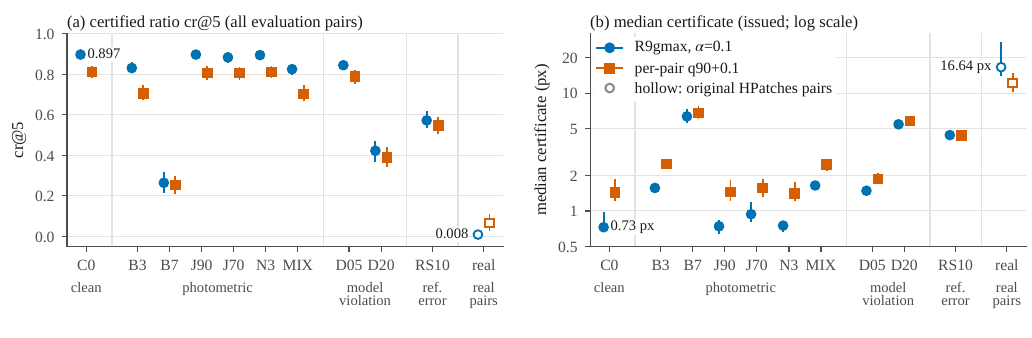}
\caption{Only 7\,px motion blur, 2\,px barrel distortion (D20) and the 1\,px shear (RS10) move the certificates toward the original-pair
result, and no build reaches it. (a) Fraction of all evaluation pairs certified at 5\,px. (b) Median width of the issued certificates
(log scale). Blue circles: main rule R9gmax ($\alpha=0.1$); orange squares: per-pair rule; every build is calibrated on its own
calibration sequences. Marker: median over 200 splits; bar: 5th--95th percentile. Hollow markers: original HPatches pairs (premise
against the inexact HPatches reference). Under the main rule, blur of 3\,px, JPEG 90 and 70, noise, the 0.5\,px barrel distortion (D05,
0.844) and MIX keep cr@5 at 0.825 or higher (main build 0.897); 7\,px blur gives 0.264, D20 0.422, RS10 0.572 and the original pairs
0.008. Build codes as in Table~\ref{tab:ph-harder}.$^{\dagger}$}\label{fig:ph-harder}
\phnote
\end{figure}

\textbf{Reading} (Table~\ref{tab:ph-harder}, Figure~\ref{fig:ph-harder}). No degradation reproduces the original-pair result. The strongest single build, 7\,px blur, closes 71\,\% of the gap
in cr@5 between the main build and the original pairs, 35\,\% of the gap in median width (69\,\% on a log scale) and 13\,\% of the gap
in the 95th percentile of $Z$. Writing $\tau=R+q$ separates two mechanisms. The photometric builds raise the certifier's own residual
$R$: its median grows by 0.224, 0.231 and 0.454\,px under B3, MIX and B7, while the calibrated quantile $q$ grows by 0.013, 0.022 and
0.298\,px; JPEG and noise move $\tau$ by at most 0.065\,px. The geometric builds raise $q$ instead, by 0.149, 0.855 and 0.871\,px under
D05, D20 and RS10. D20 and RS10 push $Z$ most (95th percentile 0.88 and 0.92\,px, about half of the original pairs' 1.79\,px); D05
stays at 0.21\,px, below 7\,px blur (0.27\,px). The ladder lacks the heavy upper tail of $Z$: on the original pairs $Z$ is smaller than
under D20 or RS10 at the median (0.19 against 0.59 and 0.82\,px) but reaches 2.91\,px at the 99th percentile and 8.26\,px at the
maximum, and the group-maximum rule calibrates on that tail ($q=2.585$\,px at the reference split, against 0.95 and 0.94\,px for D20
and RS10). The original-pair median certificate is 22.9 times that of the main build, a 15.7-fold $\tau$ times a 1.46-fold width per
unit of $\tau$; 7\,px blur matches or exceeds the second factor (1.63-fold, because fewer points survive the LK stage), and no build
reproduces the first. Calibration holds in every build: the premise over the pairs with $N\ge8$ is 0.970--0.985, the sequence event
of Theorem~3(c) has a mean of 0.909--0.927 (nominal 0.918), and no reference corner leaves an issued box under a true premise (384
counts over all builds and rules, all zero).

\textbf{Model violations and a known reference error.} A calibration on clean synthetic pairs transfers to the photometric builds
and not to the geometric ones. With $q$ calibrated on the main build and $R$ taken from the build, the premise over all pairs stays
within $-0.031$ to $+0.008$ of the main build's for 3\,px blur, JPEG, noise and MIX, and drops by 0.508 under 7\,px blur and by 0.611,
0.917 and 0.922 under D05, D20 and RS10 (paired medians over 200 splits). Against the true image-2 map (an evaluation-only diagnostic),
only the non-homography truths produce boxes that miss a true corner while the true map satisfies the premise. Theorem~1 assumes that
a homography explains the inliers, so these misses lie outside its scope. With the clean calibration they occur for a median of 6 of
339 issued certificates per split in D05 (median per-split share 1.8\,\%) and 83 of 340 in D20 (24.3\,\%); the clean per-pair rule
reaches 54.6\,\% in D20. RS10, whose true map is a homography, has none, and under each build's own calibration the larger $q$ removes
every such miss. RS10 shows what a reference error of 1\,px costs: the builds' own calibration learns it into $q$ (0.945\,px, 90\,\% of
$\tau$) and widens the median certificate from 0.73 to 4.41\,px, while the clean calibration issues certificates of the main build's
width that hold for the true sheared map and count as 64,310 failures against the misstated reference over the 200 splits.

\textbf{Control and numerics.} The clean build reproduces the frozen pipeline: its 540 pair files are bit-identical, its scores
equal, its lattice grid lies inside the frozen grid, and its certificate decisions agree at 40,744 of 40,747 lattice points. The three
differences are abstentions of two kinds at one pair (refusal against an undecided outcome, in both directions); exact rational
arithmetic shows all three polytopes to be empty, so neither side issues a certificate there. Every refusal of the ten builds (37,449)
and every undecided outcome (24) is exactly empty. Where the cold solves of this study and the frozen warm solves differ by more than
$10^{-9}$\,px (2,187 corner values), the cold value lies outside the exact range by up to $3.2\times10^{-4}$\,px on the conservative
side, at bases that are exactly dual feasible but violate one row within the solver's tolerance (the mechanism of
Section~\ref{sec:ph-numerics}), and inside it by at most $8.9\times10^{-9}$\,px, far below the inflation. An independent re-solve of
5\,\% of the 402,368 lattice points in another formulation agrees on every decision.
{\sloppy\status{}{measured, post hoc; the true-map counts are oracle-assisted}{an independent
verifier recomputed the scores of all ten builds and the split metrics of five builds on all 200 splits with its own code (identical),
re-checked every refusal and undecided outcome in exact arithmetic, and corrected five statements of the study, all applied here}}

\subsection{Learned matchers}\label{sec:ph-matchers}
\textbf{Setting.} Four learned matchers replace the SIFT front end of the deployable pipeline: SuperPoint~\cite{detone2018superpoint}
with LightGlue~\cite{lindenberger2023lightglue} (SP+LG), DISK~\cite{tyszkiewicz2020disk} with LightGlue (DISK+LG),
LoFTR~\cite{sun2021loftr} and the dense matcher RoMa~\cite{edstedt2024roma}, with published weights and at the image resolution of the
main build, on HPatches-Exact and on the original HPatches pairs. Each runs in two variants: native (the matcher's matches filtered by
RANSAC at 1\,px, at most 1,000 inliers kept by a seeded subsample) and +LK (the LK refinement and second RANSAC of the main pipeline).
SIFT, the main pipeline, is rebuilt in the same environment as the control. Every matcher and variant is calibrated separately with
the main rule and evaluated as in Table~1. The pixel-coordinate convention of DISK+LG and LoFTR (an offset of $-0.5$\,px; RoMa
$-0.5$\,px from its documentation, SP+LG 0) was set after a smoke test on three pairs by a test that uses no reference homography
(image~1 matched against a box-filtered copy of itself), and the full run confirmed it on all 108 image-1s. SuperPoint's weights and
inference code are licensed for non-commercial research only; LightGlue, DISK, LoFTR and RoMa's DINOv2 encoder~\cite{oquab2023dinov2}
are under Apache-2.0, RoMa under MIT.\src{}

\begin{table}[htbp]\centering\footnotesize\setlength{\tabcolsep}{2.6pt}
\caption{With LK refinement every learned matcher certifies more pairs than SIFT on HPatches-Exact (cr@5 0.936--0.953 against 0.897),
mostly through fewer abstentions; on the original HPatches pairs every matcher and variant stays at the floor (median cr@5 at most
0.017). Main rule R9gmax$^{\star}$, calibrated per matcher and variant; medians over 200 splits, cr@5 with its 5th percentile;
viewpoint pairs with $N<8$ out of 280 (no illumination pair has $N<8$ on HPatches-Exact); original pairs: premise against the inexact
HPatches reference.$^{\dagger}$}\label{tab:ph-matchers}
\begin{tabularx}{\textwidth}{@{}Xlcccccccccc@{}}
\toprule
 & & \multicolumn{7}{c}{HPatches-Exact} & \multicolumn{3}{c}{Original pairs} \\ \cmidrule(lr){3-9}\cmidrule(l){10-12}
Matcher & Variant & \shortstack{$\tau$\\(px)} & \shortstack{Premise\\$N{\ge}8$} & \shortstack{Absten-\\tion} & \shortstack{v\_ pairs\\$N{<}8$} & cr@1 & cr@5 [q05] & \shortstack{Median\\(px)} & \shortstack{Absten-\\tion} & cr@5 & \shortstack{Median\\(px)} \\
\midrule
SIFT (control) & +LK & 0.172 & 0.982 & 0.056 & 30 & 0.611 & 0.897 [0.875] & 0.73 & 0.156 & 0.008 & 16.64 \\
SP+LG & +LK & 0.185 & 0.986 & 0.025 & 13 & 0.672 & 0.947 [0.936] & 0.59 & 0.056 & 0.008 & 16.94 \\
DISK+LG & +LK & 0.180 & 0.983 & 0.025 & 14 & 0.631 & 0.936 [0.925] & 0.68 & 0.047 & 0.000 & 18.53 \\
LoFTR & +LK & 0.188 & 0.983 & 0.028 & 16 & 0.678 & 0.939 [0.925] & 0.57 & 0.050 & 0.017 & 13.67 \\
RoMa & +LK & 0.239 & 0.980 & 0.008 & 4 & 0.650 & 0.953 [0.939] & 0.70 & 0.017 & 0.000 & 18.36 \\
\midrule
SIFT (control) & native & 2.829 & 0.983 & 0.036 & 17 & 0.000 & 0.061 [0.006] & 10.03 & 0.092 & 0.000 & 34.75 \\
SP+LG & native & 2.654 & 0.980 & 0.017 & 8 & 0.000 & 0.328 [0.122] & 5.98 & 0.019 & 0.000 & 15.93 \\
DISK+LG & native & 1.860 & 0.986 & 0.017 & 10 & 0.000 & 0.421 [0.264] & 5.50 & 0.025 & 0.000 & 20.29 \\
LoFTR & native & 2.164 & 0.978 & 0.019 & 10 & 0.000 & 0.610 [0.000] & 3.98 & 0.029 & 0.000 & 13.25 \\
RoMa & native & 0.664 & 0.972 & 0.000 & 0 & 0.454 & 0.911 [0.881] & 1.06 & 0.006 & 0.000 & 14.44 \\
\bottomrule
\end{tabularx}
\phnote
\end{table}

\begin{figure}[htbp]\centering
\includegraphics[width=\textwidth]{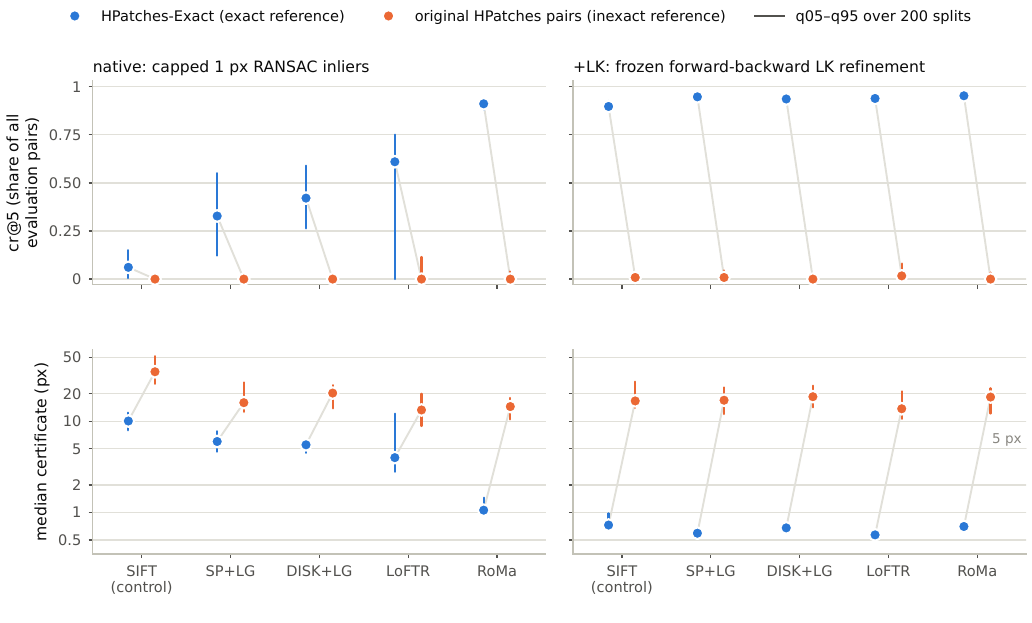}
\caption{Learned matchers raise the certified ratio on HPatches-Exact; on the original pairs every matcher stays at the floor. With LK
refinement (right column) cr@5 rises from 0.90 (SIFT) to 0.94--0.95 and the median certificate is 0.57--0.73\,px; without it (left
column) the dense RoMa reaches cr@5 0.91 with a median certificate of 1.06\,px, SIFT 0.06 with 10.0\,px. On the original HPatches
pairs, measured against the inexact HPatches homographies, the median certified ratio at 5\,px is at most 1.7\,\% for every matcher and
variant (95th percentile at most 11.4\,\%), with median certificates of 13--35\,px. Main rule, $\alpha=0.1$; dots: medians over 200
splits; bars: 5th--95th percentile; abstentions count as failures; SIFT is the main pipeline, rebuilt as the control.$^{\dagger}$}\label{fig:ph-matchers}
\phnote
\end{figure}

\textbf{Reading} (Table~\ref{tab:ph-matchers}, Figure~\ref{fig:ph-matchers}). On HPatches-Exact the gain comes mostly from fewer abstentions, and every abstention there is a viewpoint pair with
$N<8$. SIFT loses 30 of the 280 viewpoint pairs (10.8\,\% of a split's viewpoint pairs), SP+LG, DISK+LG and LoFTR lose 13--16
(4.9--5.4\,\%) and RoMa 4 (1.6\,\%). The LK stage itself removes points on strongly slanted viewpoint pairs: it turns 4--13 pairs per
matcher into $N<8$, and on 17 of these 32 pairs the matcher's own fit disagreed with the exact reference by more than 1\,px, so the
abstention replaces a wrong fit. With LK the median certificate is 0.57--0.70\,px against 0.73\,px and cr@1 0.631--0.678 against
0.611, while $\tau$ does not shrink (0.180--0.239\,px against 0.172\,px): $S$ is a maximum over the inliers, and the learned matchers
keep two to four times as many (median $N$ 393--740 against 195.5). The premise rate and the sequence event stay at the SIFT level.

LK refinement still decides the result for the three matchers whose coordinates are quantised (the integer keypoints of SuperPoint
and DISK, LoFTR's 8\,px grid in image~1): natively their median $\tau$ is 1.86--2.65\,px and cr@5 0.33--0.61, with LK 0.18--0.19\,px
and 0.94--0.95. RoMa's sub-pixel matches certify 91.1\,\% of the pairs at 5\,px without LK, with no abstention; LK still raises its
cr@1 from 0.454 to 0.650. The native variants also contain gross failures that LK removes: the largest native $Z$ is 357\,px (SIFT),
361\,px (LoFTR) and 135\,px (RoMa), and native RoMa has 861 set-level silent failures over 200 splits (issued boxes that exclude the
exact reference under a false premise), against at most 137 in any cell with LK, where every pair has $Z\le0.22$\,px. In 11 of the
200 splits three such pairs calibrate native LoFTR together, its quantile becomes 4.99\,px and no pair is certified at 5\,px. No cell
has a violation under a true premise.

On the original HPatches pairs the learned matchers remove most abstentions (0.017--0.056 with LK against 0.156) and leave the
certified ratio at the floor: the median cr@5 is at most 0.017 in every cell, single splits reach 0.114 at the 95th percentile, and
the median certificates are 13.7--18.5\,px with LK. The calibrated $\tau$ is 3.27--4.49\,px and the 95th percentile of $Z$
1.61--2.09\,px with LK, against 0.014--0.038\,px on HPatches-Exact. The floor is common to five matchers with different error profiles;
it lies in what they share, the HPatches reference and the real second frame, which Section~\ref{sec:ph-real} showed HPatches cannot
separate.

\textbf{Disclosures.} The native variant's cap of 1,000 inliers affects 12 of the 540 SIFT pairs on HPatches-Exact and 2 on the
original pairs, and most learned-matcher pairs: 537 of 540 for RoMa on both datasets, 41 for SP+LG, and about 385 and 479 for DISK+LG
and LoFTR on HPatches-Exact. Per pair the matchers take 14, 19, 31 and 224\,ms on one NVIDIA H200 GPU (SP+LG, DISK+LG, LoFTR, RoMa;
median over 1,080 pairs, both images' features and the matching).
{\sloppy\status{}{measured, post hoc; on the original pairs, consistency with an inexact reference}{the rebuilt SIFT control is
bit-identical to the main pipeline's pairs, and its certificate decisions agree with the frozen ones except at the three exactly empty
items of Section~\ref{sec:ph-harder}; an independent verifier re-solved 13,030 lattice points of four cells in its own LP formulation
(identical decisions), reproduced every per-split value and every table cell, and corrected seven statements of the study, all applied
here}}

\subsection{Exact verification of every frozen lattice certificate}\label{sec:ph-exact}
Before the freeze, the exact verification (Propositions V1--V6) covered every LP of the reference split and a 5.5\,\% sample of the
other splits. After the freeze the same exact machinery was run on every lattice item that carries a frozen certificate (the
verification that Section~7.4 of the main text reports; scope in gap G3): the whole grid of the five builds and variants (246,531 items, 5,122,591 solved LPs) and the 67,026 cold-solved
points of the original-pair study (1,403,938 LPs). On the grid, 227,434 items with 4,723,774 LPs (92.2\,\% of the solved LPs) were
verified exactly for the first time.\src{}

\begin{table}[htbp]\centering\footnotesize\setlength{\tabcolsep}{3.2pt}
\caption{Every frozen lattice certificate is proven: the $+3\times10^{-6}$\,px inflation covers all 309,379 finite certificates, and no
certificate gap exceeds the one that set the inflation ($2.79\times10^{-6}$\,px). Gap = rigorous minus floating-point certificate (positive: the
floating-point value is too small); inflation failures counted over the five certificate types (the max-corner certificate of the
corner midpoint, its half-range form, the certificate of the estimate and the two $\ell_2$ variants), under the exact sum, the
floating-point sum and a proposed relative rule. Deployable pipeline unless marked raw; six cells for the original pairs.$^{\dagger}$}\label{tab:ph-exact}
\begin{tabularx}{\textwidth}{@{}Xrrrrccc@{}}
\toprule
Build, variant & Items & LPs & \shortstack{Exactly verified\\before (items)} & \shortstack{Finite certificates\\proven} & \shortstack{Largest\\gap (px)} & \shortstack{Largest gap,\\cert.\ $\le10$\,px} & \shortstack{Inflation\\failures} \\
\midrule
No shake (Table~1 rows d--h) & 57,803 & 1,191,079 & 5,420 & 56,631 & $3.3\times10^{-10}$ & $5.2\times10^{-11}$ & 0 \\
No shake, raw 1\,px (row c) & 80,522 & 1,675,418 & 4,031 & 79,081 & $2.8\times10^{-6}$ & $2.6\times10^{-10}$ & 0 \\
No shake, raw 3\,px (row b) & 26,972 & 562,616 & 3,857 & 26,593 & $1.9\times10^{-7}$ & $2.6\times10^{-11}$ & 0 \\
$2^\circ$ shake (row i) & 41,574 & 864,534 & 3,011 & 41,148 & $2.9\times10^{-11}$ & $1.3\times10^{-11}$ & 0 \\
$1^\circ$ shake & 39,660 & 828,944 & 2,778 & 39,464 & $3.4\times10^{-11}$ & $2.2\times10^{-11}$ & 0 \\
Original pairs (Sec.~\ref{sec:ph-real}) & 67,026 & 1,403,938 & --$^{a}$ & 66,462 & $1.3\times10^{-6}$ & $5.4\times10^{-10}$ & 0 \\
\midrule
All & 313,557 & 6,526,529 & 19,097 & 309,379 & $2.8\times10^{-6}$ & $5.4\times10^{-10}$ & 0 \\
\bottomrule
\end{tabularx}
\par\smallskip{\footnotesize $^{a}$The original-pair study's own exact check covered the corner LPs of at most 744 of these points.}
\phnote
\end{table}

\textbf{Result} (Table~\ref{tab:ph-exact}). All eleven conditions fixed before the run hold: the re-solves reproduce every frozen point bit for bit (313,557
points, and all 14,693 archived bases of the reference split); every finite certificate has a rigorous counterpart and no inflation
failure; no certified-ratio decision flips at $t=1,2,3,5,10$\,px; and the 19,158 records of the earlier exact verification are
reproduced (19,097 distinct lattice items, 61 of them recorded in two modes). The largest gaps are those found before:
$2.82\times10^{-6}$\,px for a corner LP and $2.79\times10^{-6}$\,px for a
certificate of 350,807\,px (inflation margin $2.1\times10^{-7}$\,px); the latter is the largest gap that Section~7.4 of the main
text reports. On the main rules of the three builds (per-pair, R9gmax
and R9gsub at $\alpha=0.1$ and 0.05) the largest gap on the other 1,200 splits is $1.47\times10^{-10}$\,px without shake,
$3.41\times10^{-11}$\,px at $1^\circ$ and $2.89\times10^{-11}$\,px at $2^\circ$; the 5.5\,\% sample had found at most
$3.2\times10^{-11}$\,px. Every certificate of at most 10\,px has a gap below $5.4\times10^{-10}$\,px. The absolute inflation needs no
relative term: $(\text{gap}-3\times10^{-6}\,\text{px})/V$ is negative for every LP and certificate ($V$ the item's largest corner value;
largest ratio $-2.6\times10^{-13}$), and the 41 corner values above $3.7\times10^{4}$\,px of the original-pair study that
Section~\ref{sec:ph-numerics} flagged are exact optima with gaps of at most $1.34\times10^{-6}$\,px.

\textbf{Special items}, none of which changes a printed number. (i) Two items that the frozen LP~0 accepted as feasible with a
negative Chebyshev radius ($-8.0\times10^{-8}$ and $-7.6\times10^{-8}$; the first is the item of DA6) are exactly empty; their
certificates were vacuous, so both remain abstentions. (ii) The four undecided items of VC22(3) are exactly empty. (iii) On 36 issued
certificates the corner-midpoint homography has a corner of non-positive depth (the four box centres form a non-convex quadrilateral).
This does not affect the max-corner certificate, which is read from the box centres, and all 36 certificates are at least 942\,px; the
27 of them on the frozen grid are the items with mixed corner-depth signs of DA4. (iv) The run bounded two LPs rigorously without
reaching an exact optimum; an independent verifier reached both optima, and both frozen values are conservative. The run took 9.48
core-hours on AMD EPYC 9555 cores (5.2\,ms per LP), because 99.9\,\% of the LPs are exactly optimal at the basis that produced the
frozen value. Outside this verification remain the exact-$\tau$ certificates of the original-pair study, the floating-point
certificates of Table~2's original-HPatches rows, the MZ certificates of row~j, the lattice points that were never solved, and the
certificates that the later studies solve anew (Sections~\ref{sec:ph-harder}, \ref{sec:ph-matchers}, \ref{sec:ph-reref}
and~\ref{sec:ph-board}, and the hull LPs of Remark~1.4). Those are floating-point values with the inflation. Exact arithmetic
checked every refusal and undecided outcome of Section~\ref{sec:ph-harder} and 340 sampled lattice points of
Section~\ref{sec:ph-board}, and the other sections give their own checks.
{\sloppy\status{}{proven (every frozen lattice certificate of the five builds and variants and of the original-pair study's cold points),
post hoc}{an independent verifier recounted the coverage from the frozen files, re-aggregated all 5,091 unit records and re-verified 362
items (7,028 LPs) with its own exact driver: identical to the run except at the two bounded LPs, which it solved exactly}}

\subsection{Cost of the pipeline and the certifiers}\label{sec:ph-cost}
The frozen pipeline and the two certifiers were timed on two shared cluster nodes (one core and one BLAS thread per run, with other
users' jobs on the node), in an environment whose interpreter, C library and numerical kernels are byte-identical to those of the frozen
runs. On both node types the reproduction checks are bit-identical to the frozen files: 10 rebuilt pairs (all compared fields, scores
and SIFT features), the engine certificates and LP archives of 3 pairs (304 lattice points), the certificate of a pair rebuilt on the
cluster, and the MZ certificates of the 3 pairs; the timed pipeline outputs equal the stored outputs of the frozen pipeline on 50 of 50 pairs.\src{}

\begin{table}[htbp]\centering\footnotesize\setlength{\tabcolsep}{4pt}
\caption{Building one pair takes about one second on one core, and the 21 LPs of the certificate at one $\tau$ take 14--31\,ms. Median
[5th, 95th percentile] over 50 HPatches-Exact pairs (25 illumination and 25 viewpoint pairs; median $N=170$), in ms unless stated;
shared nodes, so the times are typical rather than best case.$^{\dagger}$}\label{tab:ph-cost}
\begin{tabular}{@{}lcc@{}}
\toprule
Stage & Intel Xeon Gold 6548N & AMD EPYC 9555 \\
\midrule
Image synthesis & 156 [96, 271] & 111 [59, 153] \\
SIFT, image 1 & 223 [130, 363] & 139 [74, 242] \\
SIFT, image 2 & 183 [106, 309] & 121 [59, 206] \\
Matching (mutual nearest neighbour, ratio 0.8) & 12 [1.2, 51] & 7.9 [0.88, 35] \\
RANSAC at 1 and 3\,px & 32 [20, 58] & 26 [16, 47] \\
LK refinement, including the validity window & 369 [174, 862] & 256 [104, 657] \\
Second RANSAC & 27 [18, 54] & 22 [15, 42] \\
21 LPs at one $\tau$, frozen engine & 21 [7.2, 56] & 14 [5.0, 36] \\
21 LPs at one $\tau$, LP layer 1.1 (cold) & 31 [10, 77] & 19 [7.2, 50] \\
MZ certificate, set-up on at most 400 inliers (independent of $\tau$) & 140 [7.9, 881] & 85 [6.2, 642] \\
MZ certificate, set-up on all inliers, $N>400$ (s)$^{\ddagger}$ & & 1.70 [0.96, 13.6] \\
MZ certificate, per $\tau$ & 0.118 [0.086, 0.156] & 0.077 [0.068, 0.104] \\
\midrule
Pipeline, synthesis to second RANSAC (s) & 1.05 [0.62, 1.85] & 0.70 [0.43, 1.27] \\
Pipeline, image-1 SIFT shared by a sequence's 5 pairs (s) & 0.85 [0.50, 1.60] & 0.58 [0.35, 1.09] \\
\bottomrule
\end{tabular}
\phnote
\par{\footnotesize$^{\ddagger}$Median [10th, 90th percentile] over the 128 pairs with $N>400$, timed in a separate run with parallel
workers, one core and one BLAS thread each, on another AMD EPYC 9555 node.}
\end{table}

Deployment solves one $\tau$ per pair, so the CMZ certificate adds 14--31\,ms to a pipeline of 0.70--1.05\,s; the LK refinement is the
most expensive stage. The learned matchers of Section~\ref{sec:ph-matchers} take 14--224\,ms per pair on one GPU, and the exact
verification of Section~\ref{sec:ph-exact} 5.2\,ms per LP.
{\sloppy\status{}{measured,
post hoc}{the reproduction runs are bit-exact on both node types; with unpinned AVX-512 kernels (not used here) the floating-point values
differ at the $10^{-13}$\,px level and no discrete decision changes}}

\subsection{Image-based references for the original pairs}\label{sec:ph-reref}
\textbf{Setting.} The 540 original pairs $(1,k)$ of Section~\ref{sec:ph-real} at the same resolution, with the eleven match sets of
that section and of Section~\ref{sec:ph-matchers} (SIFT at upsampling~1 with and without LK refinement, SIFT at upsampling~2 without
it, and the four learned matchers, native and with LK). Two estimates of each pair's homography use the images only: (i) a dense
photometric alignment of image~$k$ to image~1 with smooth gain and bias fields, Huber weights and a coarse-to-fine schedule,
initialised from the HPatches homography; (ii) RoMa~\cite{edstedt2024roma} matches, refined by LK at grid points of image~1 and fitted
with Tukey weights. A rule fixed before any certificate of this study was computed selects (i) as the refined reference of a pair when
(i) converged, (ii) is valid and the two agree to $\delta=0.5$\,px at the four image corners; the other pairs are flagged and keep a
fallback reference (i, else ii, else HPatches) in the all-pair rows. On the 195 agreeing pairs a second statistic, the misfit, measures
how far the homography of each half of image~1 departs from the full-image homography inside that half; the 106 agreeing pairs with a
misfit of at most 0.5\,px are called fit-ok. Certifier, lattice certificates, rules and the 200 splits are those of
Section~\ref{sec:ph-real}; only the reference that scores the calibration pairs and evaluates the evaluation pairs changes, and every
refined row is compared with the HPatches reference on exactly the same pairs (its twin). For the pairs $(j,k)$, $j,k\ge2$, a cycle
audit compares the HPatches chain $H_{1k}H_{1j}^{-1}$ and the estimator's own chain through image~1 with a direct estimate of
$H_{jk}$ by method (ii).\src{}

\begin{table}[htbp]\centering\footnotesize\setlength{\tabcolsep}{3pt}
\caption{Two image-based estimates agree to 0.5\,px on 195 of the 540 original pairs, and on these pairs the HPatches reference
differs from the refined one by a median of 0.36\,px at the corners (95th percentile 1.55\,px). Counts per pair type (i\_ illumination, v\_ viewpoint sequences); the
disagreement $d$ of (i) and (ii) and the misfit over the pairs where they are defined; last column: corner difference between the
HPatches reference and the refined reference on the agreeing pairs (maximum over the four corners of the $\infty$-norm, px in
image~$k$).$^{\dagger}$}\label{tab:ph-reref-sel}
\begin{tabularx}{\textwidth}{@{}Xccccccccc@{}}
\toprule
Pairs & \shortstack{(i)\\converged} & \shortstack{(ii)\\valid} & \shortstack{Agree\\(0.5\,px)} & \shortstack{Flagged at\\0.25\,/\,0.5\,/\,1\,px} & \shortstack{$d$ q50\,/\,q95\\(px)} & \shortstack{Misfit q50\\(px)} & \shortstack{Misfit\\$>0.5$\,px} & Fit-ok & \shortstack{HPatches vs refined, agreeing:\\q50\,/\,q95\,/\,max (px)} \\
\midrule
All pairs & 458 & 520 & 195 & 429\,/\,345\,/\,241 & 0.602\,/\,6.731 & 0.775 & 0.657 & 106 & 0.362\,/\,1.545\,/\,3.555 \\
i\_ pairs & 199 & 253 & 129 & 179\,/\,131\,/\,92 & 0.309\,/\,1.633 & 0.347 & 0.378 & 77 & 0.480\,/\,1.709\,/\,3.555 \\
v\_ pairs & 259 & 267 & 66 & 250\,/\,214\,/\,149 & 0.917\,/\,11.12 & 1.159 & 0.849 & 29 & 0.248\,/\,1.002\,/\,2.954 \\
\bottomrule
\end{tabularx}
\phnote
\end{table}

\begin{figure}[htbp]\centering
\includegraphics[width=\textwidth]{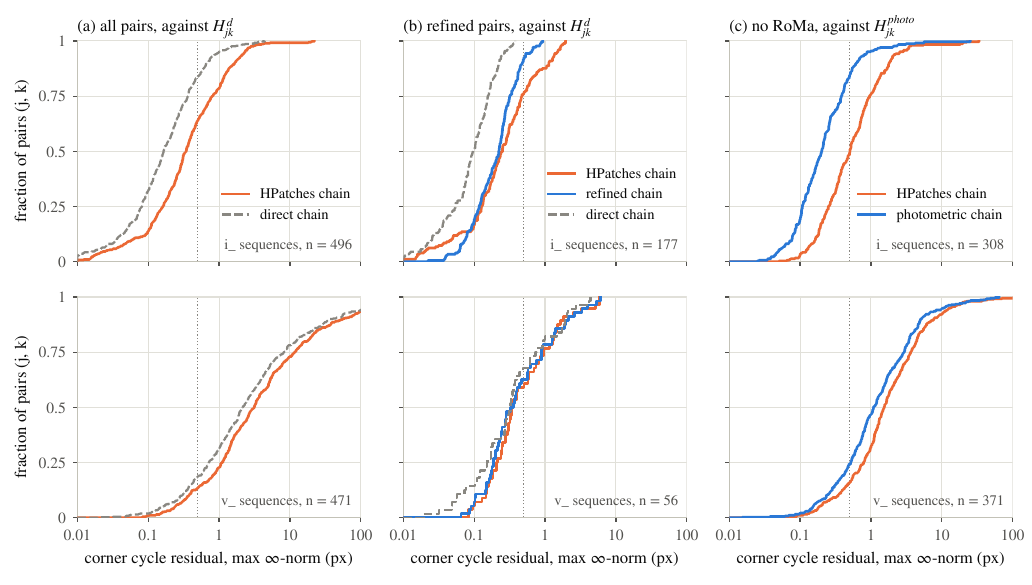}
\caption{On illumination pairs the HPatches chains close about half as well as the estimator's own chains, and the chains of the
photometric references close better than the HPatches chains on both pair types. Empirical distribution of the corner cycle residual
(maximum over the four corners of the $\infty$-norm, px in image~$k$) over the pairs $(j,k)$, $j,k\ge2$; top: illumination (i\_),
bottom: viewpoint (v\_) sequences; each panel uses the pairs on which all its curves are defined ($n$ in the panel). (a) Against the
direct estimate $H^d_{jk}$ (method (ii) on the pair $(j,k)$): the HPatches chain and the estimator's own chain through image~1 (direct
chain). (b) The same on the pairs whose two refined references are both selected, with the chain of the refined references. (c)
Against the photometric estimate $H^{photo}_{jk}$, with no RoMa involved: the HPatches chain and the chain of the photometric
references. Dotted: 0.5\,px. A cycle cannot see an error common to all pairs $(1,k)$.$^{\dagger}$}\label{fig:ph-reref-cycle}
\phnote
\end{figure}

\textbf{The reference audit} (Table~\ref{tab:ph-reref-sel}, Figure~\ref{fig:ph-reref-cycle}). The cycle audit sizes the reference difference on the illumination sequences: over the same 496
pairs $(j,k)$, the HPatches chains miss the direct estimate by a median of 0.342\,px (95th percentile 2.318\,px), the estimator's own
chains by 0.165\,px (0.998\,px), and the own chain is the smaller one on 75.2\,\% of the pairs. On the viewpoint sequences the own
chains already miss by a median of 2.151\,px (HPatches 3.130\,px), because a single-homography cycle does not hold across wide,
non-planar baselines, so the audit leaves the viewpoint reference to the refined estimates. The largest cycle residuals (up to
$7.7\times10^{4}$\,px) are corner extrapolations near or beyond the line at infinity, where the HPatches chain itself can give a corner
negative depth; the medians and the same-pair comparisons carry the audit. All ten largest differences between the direct estimate
and the HPatches reference fall on flagged pairs; on i\_leuven\_1\_6 both estimates lie 22.5 and 25.8\,px from the HPatches reference
at a corner and 3.3\,px from each other. The refined references close their own cycles: against a photometric estimate of $(j,k)$ the
chain of the selected references misses by a median of 0.151\,px against 0.343\,px for the HPatches chain (220 pairs; the refined
chain is the smaller on 83.2\,\%), and against the RoMa estimate both close about equally (0.238 against 0.282\,px, 233 pairs). On the
agreeing pairs the HPatches reference differs from the refined one by a median of 0.36\,px, which lies inside the refined
reference's own tolerance: the two estimates differ there by a median of 0.22\,px (at most 0.49\,px), and the misfit exceeds 0.5\,px on
31.6\,\% of the 155 agreeing pairs where it is defined. The tail lies outside that tolerance: 37\,\% of the agreeing pairs differ by
more than 0.5\,px, the 95th percentile is 1.55\,px and the maximum 3.55\,px. On the flagged pairs the misfit, where defined (247
pairs), exceeds 0.5\,px on 87.0\,\% (96.0\,\% of the viewpoint pairs): one homography misses at least one half of image~1 by more
than 0.5\,px, so these pairs have no single-homography reference at the resolution of the certificate. A shared radial lens
distortion explains the residuals of 2 of the 56 viewpoint sequences (a fitted radial displacement of $2.96\pm0.69$ and
$-1.18\pm0.18$\,px at the image corner, binned radial residuals of 0.06 and 0.10\,px).

\begin{table}[htbp]\centering\footnotesize\setlength{\tabcolsep}{3pt}
\caption{On the 195 original pairs where the two image-based estimates agree to 0.5\,px, replacing the HPatches reference by the
refined one raises cr@5 of every matcher with LK refinement from 0.155--0.477 to 0.769--0.909 and lowers its median certificate by 45--54\,\%; over
all 540 pairs cr@5 stays at the floor. Main rule R9gmax$^{\star}$, re-calibrated on each pair set; cr@5\,/\,median certificate (px),
medians over 200 splits; HPatches = the HPatches reference on the same pairs; all-pair refined rows keep the fallback reference on
flagged pairs.$^{\dagger}$}\label{tab:ph-reref}
\begin{tabularx}{\textwidth}{@{}Xcccccc@{}}
\toprule
 & \multicolumn{2}{c}{All 540 pairs} & \multicolumn{2}{c}{195 agreeing pairs} & \multicolumn{2}{c}{106 fit-ok pairs} \\
\cmidrule(lr){2-3}\cmidrule(lr){4-5}\cmidrule(l){6-7}
Matcher, variant & HPatches & refined & HPatches & refined & HPatches & refined \\
\midrule
SIFT$_{u1}$ + LK (main pipeline) & 0.008\,/\,16.64 & 0.003\,/\,18.84 & 0.277\,/\,6.49 & 0.769\,/\,3.25 & 0.395\,/\,5.76 & 0.877\,/\,2.62 \\
SP+LG + LK & 0.008\,/\,16.94 & 0.000\,/\,19.09 & 0.477\,/\,5.15 & 0.838\,/\,2.83 & 0.619\,/\,4.64 & 0.934\,/\,2.33 \\
DISK+LG + LK & 0.000\,/\,18.53 & 0.003\,/\,16.37 & 0.155\,/\,7.32 & 0.804\,/\,3.44 & 0.324\,/\,6.12 & 0.884\,/\,3.05 \\
LoFTR + LK & 0.017\,/\,13.67 & 0.003\,/\,14.80 & 0.463\,/\,5.11 & 0.883\,/\,2.42 & 0.596\,/\,4.44 & 0.944\,/\,1.99 \\
RoMa + LK & 0.000\,/\,18.36 & 0.000\,/\,17.67 & 0.448\,/\,5.26 & 0.909\,/\,2.44 & 0.727\,/\,3.60 & 0.975\,/\,1.98 \\
\midrule
SIFT$_{u1}$, raw 1\,px & 0.000\,/\,34.75 & 0.000\,/\,36.97 & 0.137\,/\,8.37 & 0.335\,/\,6.54 & 0.278\,/\,7.22 & 0.532\,/\,4.82 \\
SIFT$_{u2}$, raw 1\,px & 0.000\,/\,24.45 & 0.000\,/\,30.25 & 0.422\,/\,5.52 & 0.847\,/\,2.92 & 0.521\,/\,4.85 & 0.936\,/\,2.50 \\
SP+LG native & 0.000\,/\,15.93 & 0.000\,/\,15.56 & 0.375\,/\,5.59 & 0.645\,/\,4.28 & 0.731\,/\,3.72 & 0.758\,/\,3.70 \\
DISK+LG native & 0.000\,/\,20.29 & 0.000\,/\,19.33 & 0.041\,/\,8.17 & 0.228\,/\,6.63 & 0.015\,/\,9.39 & 0.312\,/\,5.87 \\
LoFTR native & 0.000\,/\,13.25 & 0.000\,/\,14.47 & 0.583\,/\,4.63 & 0.829\,/\,3.21 & 0.650\,/\,4.44 & 0.909\,/\,2.60 \\
RoMa native & 0.000\,/\,14.44 & 0.000\,/\,13.38 & 0.756\,/\,3.68 & 0.947\,/\,2.17 & 0.812\,/\,3.44 & 0.985\,/\,1.78 \\
\bottomrule
\end{tabularx}
\phnote
\end{table}

\begin{figure}[htbp]\centering
\includegraphics[width=\textwidth]{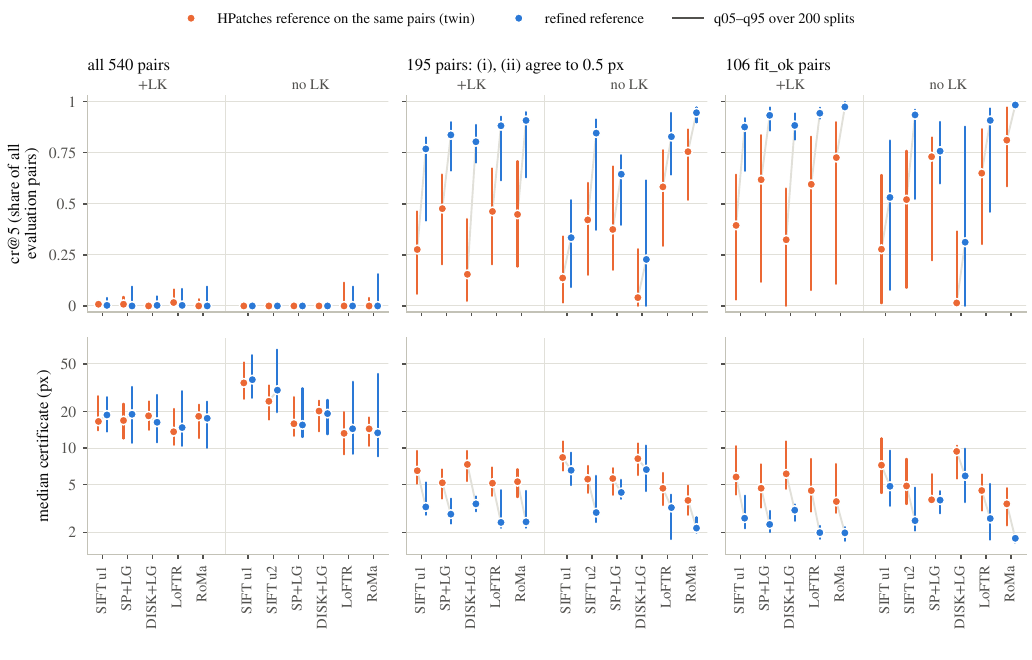}
\caption{Replacing the HPatches reference by the refined one raises cr@5 of the matchers with LK refinement from 0.155--0.477 to
0.769--0.909 on the 195 pairs where the two image-based estimates agree, and leaves the all-pair cr@5 at 0.000--0.003. cr@5 (top) and
median certificate (bottom, log scale) under the main rule R9gmax ($\alpha=0.1$), medians over 200 splits, bars 5th--95th
percentile; per matcher the HPatches reference on the same pairs (orange, ``twin'') and the refined reference (blue). Left: all 540
pairs; middle: the 195 pairs where estimates (i) and (ii) agree to 0.5\,px; right: the 106 fit-ok pairs (``fit\_ok''). SIFT u1\,/\,u2:
SIFT at upsampling 1\,/\,2. Dotted: 5\,px.$^{\dagger}$}\label{fig:ph-reref-certs}
\phnote
\end{figure}

\textbf{Reading} (Table~\ref{tab:ph-reref}, Figure~\ref{fig:ph-reref-certs}). The reference is part of the certificate on real second frames, on the pairs where image-based estimates of it
agree. With the matches, the residual $R$, the lattice certificates and the rules fixed, the refined reference lowers the 95th
percentile of $Z=S-R$ by 77--84\,\%, the calibrated $\tau$ by 40--46\,\% and the median certificate by 45--54\,\% for the five
matchers with LK refinement on the 195 agreeing pairs (paired per-split cr@5 gains $+0.345$ to $+0.646$). For the main pipeline the
certified ratio at 5\,px reads 0.008 over all pairs with the HPatches reference, 0.277 on the agreeing pairs with the HPatches
reference and 0.769 on the same pairs with the refined reference (median certificates 16.64, 6.49 and 3.25\,px). The agreeing pairs
are easier than the rest: with the HPatches reference they already certify 0.155--0.477. The illumination and viewpoint halves show
the same effect (main pipeline 0.250 to 0.747 and 0.326 to 0.790). Over all 540 pairs cr@5 stays at 0.000--0.003 (HPatches
0.000--0.017), while the median certificate moves by $-2.15$ to $+5.80$\,px and $\tau$ by $-0.69$ to $+1.30$\,px: the main rule's
quantile follows the per-sequence maxima of $Z$, and the pair that sets it is a flagged pair in all 200 splits with the refined
references (for the main pipeline and for RoMa with LK). The subsets keep pairs at every viewpoint step $k$, while the flags grow
with $k$ (from 47 at $k=2$ to 81 at $k=6$).

\textbf{What remains on the fit-ok pairs.} With LK refinement the five matchers certify 0.877--0.975 of the fit-ok pairs at median
certificates of 1.98--3.05\,px. There the refined reference brings the 95th percentile of $Z$ to 0.127--0.169\,px (twin
0.999--1.158\,px) and its maximum to at most 0.510\,px, the size of the reference's own tolerance, and the calibrated quantile $q$ to
0.083--0.190\,px at the reference split (medians over the 200 splits 0.142--0.250\,px). What keeps these certificates above the
HPatches-Exact values (0.57--0.73\,px) is the matchers' own residual $R$, which no reference changes: its median is 0.551--0.871\,px
on these pairs against 0.097--0.204\,px on HPatches-Exact, and every certificate of the main rule starts from $\tau=R+q$. The fit-ok
pairs are a selection: their twin already certifies 0.324--0.727, and their selection requires that the RoMa-based estimate agree with
the photometric one, so the RoMa rows (0.985 native, 0.975 with LK) are evaluated where RoMa agrees with a reference it did not
produce.

\textbf{Circularity.} Both refined estimates use the same two images as the evaluated matchers. The selected reference is always the
photometric estimate (i), which shares no matcher, feature or correspondence with any row; it shares the image interpolant and the
gain-and-bias brightness model with the LK refinement. An interleaved hold-out measures how far the reference leans toward the
scored inliers: references fitted to one colour of a $4\times4$ checkerboard of image-1 blocks score the inliers of the other colour.
Measured against the full-image reference, these hold-out references lie a median of 0.013\,px further away where the inliers are
scored than inside their own blocks on the 195 agreeing pairs (90th percentile 0.072\,px, maximum 0.217\,px) and 0.014\,px on the
fit-ok pairs (0.064\,px, 0.127\,px), against a reference effect of 0.76--0.92\,px in the 95th percentile of $Z$. Over all 540 pairs,
re-calibrated on the hold-out scores, the main rule's 95th percentile of $Z$ moves by $-0.04$ to $+0.41$\,px and cr@5 by at most 0.003.
A split into image halves instead extrapolates each reference over half of the image (95th percentile of $Z$ 9.3--13.0\,px) and
carries no information on circularity.

\textbf{Control and soundness.} The RoMa matches reproduce those of the learned-matcher study bit for bit on all 540 pairs $(1,k)$;
with the HPatches reference every row reproduces the earlier tables of Sections~\ref{sec:ph-real} and~\ref{sec:ph-matchers} entry for
entry, and the scores $N$, $S$, $R$ bit for bit. In the 110 tables whose scoring and evaluation use one reference, no certificate
excludes that reference's corner under a true premise in any rule or split. The two hold-out variants score with the hold-out
references and check corners against the full-image references, so their violation counts measure the mixture of two references, not
the certificate. Three LP feasibility solves of one pair stayed undecided and count as not certified. No refined reference of this
study enters a rule, a split or a number of the main text.
{\sloppy\status{}{measured, post hoc; the refined references are image-based estimates, so every rate measures
consistency with them, not truth}{an independent verifier recomputed every cycle row, applied the pre-registered selection to the
unit records (0 mismatches), re-derived the tables of the main pipeline and of RoMa with LK in all 200 splits, rescored the hold-out
variant for all eleven rows, reran the figure script with identical outputs and corrected ten statements of the study, all applied
here}}

\subsection{Real frames with fitted references: calibration-board recordings}\label{sec:ph-board}
\textbf{Setting.} Real image pairs with a precise reference come from the calibration recordings of two public visual-inertial
data sets, in which a stereo camera moves relative to a planar Kalibr AprilGrid ($6\times6$ tag36h11 tags of 88\,mm, gaps of 0.3 tag
widths): EuRoC MAV~\cite{burri2016euroc} (recordings cam\_april and imu\_april; $752\times480$\,px, 8~bit, 20\,Hz; rights statement
InC-NC~1.0, ``In Copyright -- Non-Commercial Use Permitted'') and TUM-VI~\cite{schubert2018tumvi} (calib-cam1 to calib-cam6;
$512\times512$\,px, 16~bit linear, 4\,Hz; CC~BY~4.0), both cameras of each, 9{,}871 frames (the EuRoC bit depth, the TUM-VI
frame rate and the frame count are read from the recordings, not taken from the data-set papers). Every frame is undistorted with the data
set's own camera model into a pinhole image, resampled with the interpolant of the HPatches-Exact renderer, so the board is a plane
and a homography maps it exactly from one frame to another. The reference of a frame is the board-to-image homography fitted to the
refined corners of the verified tags (normalised DLT, then iteratively reweighted Gauss--Newton on the reprojection error with
tag-level outlier removal). The tags carry two-bit borders: OpenCV's ArUco decoder and a dedicated AprilGrid decoder find part of
them, and the remaining tags are predicted through the board homography and kept only if their own 36-bit code reads back (Hamming
distance at most 4). A pair $(1,k)$ gets the reference $H_kH_1^{-1}$, with an uncertainty from a paired bootstrap over the tags (200
replicates). A frame qualifies with at least 30 used tags and a corner-fit RMS of at most 0.25\,px; sequences of six frames per
recording and camera were drawn at random with board displacements of 15--200\,px from frame~1 and at least 0.5\,s between frames,
which gives 146 sequences and 730 pairs $(1,k)$, $k=2,\dots,6$ (2{,}831 of the frames qualify). Image~1 is the board crop of frame~1
(the box around its tags, enlarged by 16\,px), and its four corners are the certificate points; the full frame is reported as a second
geometry. The pipeline, the main rule, its calibration on whole sequences (200 splits, a third of each data set's sequences
calibrating), the lattice certificates with their inflation and the metrics are those of the main text. The one change to the pipeline
keeps only image-1 keypoints on the board, using a mask from the tags. The protocol and a reference-quality gate were registered before
any matching, and three dated amendments made before any matching (a uniform draw of the sequence frames; the jackknife-gated,
re-estimated-intrinsics, decoded-tag and recording-level rows; the domain of a lens-model check) are reported with them.\src{}

\textbf{Reference accuracy.} On TUM-VI the corner residuals of the board fits (median RMS 0.09--0.14\,px per recording and camera)
show no radial pattern (binned radial mean at most 0.017\,px) and a board-fixed pattern of 0.03--0.04\,px (median per board corner),
which both frames of a pair share. With EuRoC's published intrinsics the residuals keep a radial pattern of up to 0.145\,px (binned
mean over all frames with at least 30 used tags). Re-estimating the radial-tangential model with a third radial coefficient $k_3$ from AprilGrid frames
at least 1\,s from every evaluated frame (96 and 72 frames for the two cameras) lowers the largest binned radial mean on the 210
evaluated frames from 0.098 and 0.110\,px to 0.020 and 0.019\,px, and the recording with the fixed board has the larger board-fixed
pattern, so the published lens model, not the board, is the source. Re-detecting the corners on the undistorted
images reproduces the analytic undistortion with a bias of at most 0.0035\,px per coordinate, so neither the pixel convention nor the
model inversion shifts the references. The bootstrap standard deviation (SD) of a pair reference at the crop corners has a median of
0.15\,px on TUM-VI and 0.31\,px on EuRoC with the published intrinsics (0.14\,px with the re-estimated ones). The registered gate keeps
the pairs whose SD is at most 0.10\,px at the four crop corners and at every tag corner of image~1, where $S$ is scored: 112 TUM-VI
pairs in 56 sequences, with median SDs of 0.082\,px at the crop corners and 0.050\,px at the tag corners, no EuRoC pair with the
published intrinsics and 13 with the re-estimated ones. A photometric registration that uses no tags (ECC) agrees with the gated
references to a median of 0.155\,px at the crop corners (1.9~SD) without a mean offset. The gate depends on the SD estimator: a
leave-one-tag-out jackknife SD is 6.5\,\% larger at the median (TUM-VI pairs), and 86 of the 112 pairs pass under both. It also selects smaller viewpoint changes: the median
crop-corner displacement is 103\,px on the gated pairs against 133\,px over all TUM-VI pairs. No pair passes at 0.05\,px, and none
at the full-frame corners, where the board homography extrapolates (median SD 1.23--1.37\,px).

\begin{table}[htbp]\centering\footnotesize\setlength{\tabcolsep}{2.8pt}
\caption{With references fitted to the tags on real frames of a planar calibration board, the deployable pipeline and the main rule certify
every gated pair within 5\,px at a median certificate of 0.46\,px; over all 730 pairs they certify 0.854 within 5\,px at a median
certificate of 1.96\,px at the board-crop corners, and at the full-frame corners the median certificate of the same pairs is 12.97\,px. Main rule R9gmax ($\alpha=0.1$), calibrated on each pair set; image~1 is
the board crop except in the full-frame row; medians [5th percentile] over 200 splits, for the median certificate [5th, 95th
percentile], sequence event as a mean (held-out row: pooled
over the six held-out recordings); fractions over all evaluation pairs; $Z=S-R$ over the pairs with $N\ge8$. Gated: bootstrap SD of the
pair reference at most 0.10\,px at the crop corners and at the tag corners of image~1; jackknife-gated: also under the leave-one-tag-out
jackknife. The EuRoC and TUM-VI rows are groups of the all-pair row, which calibrates over both data sets; the re-estimated row
replaces EuRoC's intrinsics, references and images in that calibration. Decoded-tag references are fitted to the decoded tags only,
with their own bootstrap. HPatches rows: the main text's Table~1 row h and Table~\ref{tab:ph-real}, $Z$ as in
Table~\ref{tab:ph-Z}.$^{\dagger}$}\label{tab:ph-board}
\begin{tabularx}{\textwidth}{@{}Xcccccccc@{}}
\toprule
Pair set and variant & \shortstack{Pairs\\(seq.)} & \shortstack{Premise\\all} & \shortstack{Seq.\\event} & \shortstack{Absten-\\tion} & cr@1 & cr@5 & \shortstack{Median certificate\\(px)} & \shortstack{$Z$ q95\\(px)} \\
\midrule
Board crop, gated pairs & 112 (56) & 0.960 [0.859] & 0.898 & 0.000 & 0.942 & 1.000 & 0.46 [0.40, 0.51] & 0.057 \\
\quad held-out recording, pooled & 112 (56) & 0.946 & 0.911 & 0.000 & 0.946 & 1.000 & 0.45 & 0.057 \\
\quad jackknife-gated pairs & 86 (48) & 0.981 [0.873] & 0.936 & 0.000 & 0.913 & 1.000 & 0.47 [0.41, 0.53] & 0.061 \\
\quad R9gmax at $\alpha=0.05$ & 112 (56) & 0.986 [0.923] & 0.952 & 0.000 & 0.932 & 1.000 & 0.50 [0.43, 0.54] & 0.057 \\
\quad without LK refinement & 112 (56) & 0.959 [0.843] & 0.888 & 0.000 & 0.000 & 0.903 & 2.77 [2.37, 3.44] & 0.134 \\
\quad decoded-tag references & 58 (40) & 0.972 [0.850] & 0.925 & 0.000 & 0.000 & 0.974 & 2.22 [1.41, 3.54] & 0.454 \\
\midrule
Board crop, all pairs & 730 (146) & 0.975 [0.950] & 0.901 & 0.002 & 0.194 & 0.854 & 1.96 [1.67, 2.36] & 0.124 \\
\quad EuRoC, published intrinsics & 175 (35) & 0.983 [0.939] & 0.879 & 0.000 & 0.052 & 0.983 & 2.18 [1.93, 2.56] & 0.136 \\
\quad EuRoC, re-estimated intrinsics & 174 (35) & 1.000 [0.982] & 0.986 & 0.000 & 0.237 & 1.000 & 1.41 [1.18, 1.72] & 0.067 \\
\quad TUM-VI & 555 (111) & 0.973 [0.954] & 0.908 & 0.003 & 0.234 & 0.815 & 1.78 [1.48, 2.20] & 0.106 \\
Full frame, all pairs & 730 (146) & 0.957 [0.930] & 0.901 & 0.076 & 0.000 & 0.113 & 12.97 [11.11, 15.12] & 0.121 \\
\midrule
HPatches-Exact & 540 (108) & 0.925 [0.897] & 0.915 & 0.056 & 0.611 & 0.897 & 0.73 [0.66, 0.97] & 0.038 \\
Original HPatches pairs & 540 (108) & 0.831 [0.797] & 0.909 & 0.156 & 0.000 & 0.008 & 16.64 [14.01, 27.02] & 1.793 \\
\bottomrule
\end{tabularx}
\phnote
\end{table}

\begin{figure}[htbp]\centering
\includegraphics[width=\textwidth]{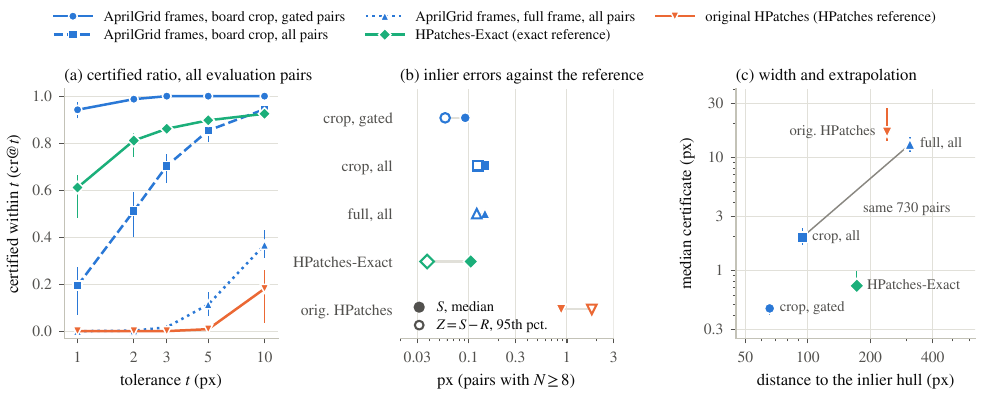}
\caption{On real frames with a precise reference the inlier errors are of the same size as on HPatches-Exact, and the certificate width
follows the distance of the certificate points from the inliers: 0.46\,px at the board-crop corners of the gated pairs, 1.96\,px for
all 730 pairs and 12.97\,px at the full-frame corners of the same pairs. (a) Certified ratio cr@$t$ over all evaluation pairs, main
rule R9gmax, median over 200 splits with 5th--95th percentile bars. (b) Median of the per-pair maximum inlier error $S$ (filled) and
95th percentile of $Z=S-R$ (open), against each row's reference, over the pairs with $N\ge8$. (c) Median certificate (bars:
5th--95th percentile over splits) against the median distance of the farthest certificate point from the convex hull of the image-1
inliers. Board rows: calibration-board frames with tag references (gated pairs, all pairs at the board-crop corners, all pairs at the
full-frame corners); HPatches rows: HPatches-Exact and the original pairs with their HPatches references, deployable
pipeline.$^{\dagger}$}\label{fig:ph-board}
\phnote
\end{figure}

\textbf{Reading} (Table~\ref{tab:ph-board}). On the gated pairs the pipeline and the main rule certify every evaluation pair within 3\,px in all 200 splits and
94.2\,\% within 1\,px, at a median certificate of 0.46\,px. The premise holds for 0.960 of the pairs (5th percentile 0.859), the
sequence event for 0.898 of the evaluation sequences on average, nothing abstains, and no reference corner leaves an issued box under
either premise. The certificate is 5.0 times the actual error of the certified midpoint (13.2 on HPatches-Exact). Calibrated on the
other recordings, the held-out recordings reach premise 0.946 and sequence event 0.911 when pooled; held out on its own, calib-cam5
(43 of the 112 pairs) reaches 0.884 and 0.733, and calib-cam3 0.941 and 0.889. Splits that keep each recording on one side have only
15 distinct partitions of the six recordings, and 22 of their 200 splits calibrate on fewer than nine sequences and certify nothing;
over the 178 splits that certify, the premise holds for 0.966 [0.849] at a median certificate of 0.46\,px. Without the gate the 730
pairs certify at a median of 1.96\,px (cr@5 0.854): their references are noisier, EuRoC's carry the lens-model residual, and the
calibration turns both into a larger $\tau$. The re-estimated EuRoC intrinsics bring EuRoC from 2.18 to 1.41\,px. LK refinement is
needed here as on HPatches-Exact: without it the gated median is 2.77\,px. The reference alone moves the width: references fitted to
the decoded tags only (median SD 0.20\,px at the crop corners against 0.08\,px) certify the same matches with the same LPs at 2.22\,px
instead of 0.46\,px on the 58 gated pairs where they exist.

\textbf{Against HPatches-Exact and the original pairs.} The inlier errors against the reference do not depend on where the
certificate points lie, and they put the gated board pairs next to HPatches-Exact: $S$ has a median of 0.092\,px (HPatches-Exact
0.105\,px) and $Z$ a 95th percentile of 0.057\,px (0.038\,px), against 0.874 and 1.793\,px on the original pairs with their HPatches
references. The widths are not like for like (Figure~\ref{fig:ph-board}c). The board-crop corners lie a median of 65\,px from the
hull of the inliers and HPatches' image corners 172\,px, and on the same 730 board pairs the certificate grows from 1.96\,px at the
crop corners (94\,px from the hull) to 12.97\,px at the full-frame corners (310\,px), while $S$ keeps its median of 0.146\,px and the
95th percentile of $Z$ moves from 0.124 to 0.121\,px. On real frames
of a planar calibration target with a precise reference the pipeline therefore certifies at the HPatches-Exact level: real optics,
sensor noise, exposure and undistortion resampling do not by themselves produce the 16.64\,px certificates of the original pairs. The
original pairs combine an inexact reference with scenes that one homography does not describe (Section~\ref{sec:ph-reref}): on their
195 pairs whose image-based references agree, the refined reference brings the main pipeline to 3.25\,px, and on the fit-ok pairs the
matcher's own residual $R$ has a median of 0.551\,px, against 0.076\,px on the gated board pairs and 0.097\,px on HPatches-Exact. The
texture of every board pair is the black-and-white tag pattern, so these rates describe high-contrast planar texture, and natural
texture enters only through the original pairs.

\textbf{Circularity.} The reference and the matches come from the same pixels. The fold check fits the reference to the tags of one
colour of the board's checkerboard (row plus column even, or odd) and scores only the inliers that lie in the tag squares of the
other colour: $S$ changes by a median of $+0.014$\,px (90th percentile $+0.069$\,px, positive for 73\,\% of the pairs), the noise of a
reference fitted on half of the tags, and the fold rows certify the gated pairs at 0.56--0.64\,px (premise 0.926--0.946) against
0.46\,px. The separation is by position: in 20 sampled pairs 1.4\,\% and 1.1\,\% of the restricted inliers (means per pair) have a
corner of the reference's fold inside their $17\times17$ LK window, and an erosion meant to remove them was specified too small and
removed none. The two folds share a smooth systematic error (their disagreement is 0.48--0.67 of what independent halves give), so a
bias common to the whole board lies outside this check; the tag-free registration (0.155\,px) and the re-detection (bias at most
0.0035\,px) bound it from outside.

\textbf{Scope.} The gated set is one board in six consecutive TUM-VI recordings of one day. Its random splits put stereo twins and
adjacent instants of the 4\,Hz recordings on both sides (70 of the 555 TUM-VI pairs have a near-twin pair), which is why the held-out
and recording-level results above are reported. EuRoC enters a gated row only with the re-estimated intrinsics (13 pairs), whose
lens-model check was restricted, by the third amendment, to the image domain that the undistortion samples. The board crop and the
keypoint mask come from the tags, so a deployed system would need a plane segmentation for both.

\textbf{Control and soundness.} Without the mask the matching code reproduces ten frozen HPatches-Exact pairs bit for bit, and the
certificate path gives the frozen decisions at all 1{,}091 stored lattice points of those pairs. Its largest difference,
$3.8\times10^{-5}$\,px, is the frozen solver's conservative error: in exact rational arithmetic the cold re-solve used here is exact at
that point. An exact rational check of 340 sampled lattice points of this study (5{,}440 corner LPs) found no failure of the
$+3\times10^{-6}$\,px inflation. No certificate excludes its reference corner under a true premise in any row, rule or split; under a
false premise a few secondary rows have silent misses, for example 72 summed over the 200 splits for the gated decoded-tag row under
the main rule at the exact tolerance and none at three bootstrap SDs. No pair of this study enters a rule or a split of the main text. Section~7.3 of the main text quotes the
gated result (every evaluation pair within 5\,px, median certificate 0.46\,px).
{\sloppy\status{}{measured, post hoc; the
references are tag-based estimates with a reported uncertainty, so every rate measures consistency with them}{an independent verifier
recomputed the scores, references, gate, sequence draw, keypoint mask, all aggregates of eight rows under six rules, the held-out and
recording-level splits, 41 lattice points in a second gauge and 340 in exact arithmetic, and corrected nine statements of the study,
all applied here}}

\subsection{Fewer calibration sequences}\label{sec:ph-calsize}
\textbf{Setting.} Calibration needs sequences with exact references. Table~1 of the main text calibrates the main rule on 36 of them
(17 illumination and 19 viewpoint sequences). Here the rule is calibrated on fewer: on the first $s$ of the split's 36 calibration
sequences, in the random order of the split and with both types in proportion, for $s=9$, 10, 12, 18, 24, 27 and 36. The 360
evaluation pairs of
each split stay the same, so all sizes are compared on the same pairs. No image is processed and no LP is solved: the scores, the
lattice and the exact boxes of the frozen pipeline are read again, and the rule and the evaluation are those of Table~1.

\begin{table}[htbp]\centering\footnotesize\setlength{\tabcolsep}{4pt}
\caption{The main rule gives the same typical result with 10 calibration sequences as with 36, and fewer sequences cost stability
from one calibration draw to the next. Main rule (R9gmax, $\alpha=0.1$) on the 200 splits; median [5th percentile] over the splits,
for the median certificate [5th, 95th percentile]. Level: $k/(g+1)$ of Theorem~3(c1), mean over the splits ($g$ is $s$, or $s-1$
when the subset contains the sequence without a pair with $N\ge8$). Sequence event: the fraction of evaluation sequences whose pairs
with $N\ge8$ all satisfy the premise (mean over the splits). Premise $\ge0.9$: the share of splits in which the premise holds for at
least 0.9 of all pairs.$^{\dagger}$}\label{tab:ph-calsize}
\begin{tabular}{@{}lcccccc@{}}
\toprule
Calibration sequences (i\_, v\_) & Level & \shortstack{Sequence\\event} & \shortstack{Premise,\\all pairs} & \shortstack{Premise\\$\ge0.9$ (splits)} & cr@5 & \shortstack{Median certificate\\(px)} \\
\midrule
10 (5, 5) & 0.908 & 0.906 & 0.928 [0.881] & 85.0\,\% & 0.897 [0.855] & 0.73 [0.57, 1.33] \\
12 (6, 6) & 0.923 & 0.918 & 0.931 [0.886] & 88.5\,\% & 0.894 [0.847] & 0.74 [0.59, 1.34] \\
18 (9, 9) & 0.947 & 0.944 & 0.933 [0.906] & 95.5\,\% & 0.886 [0.844] & 0.79 [0.67, 1.34] \\
24 (11, 13) & 0.919 & 0.919 & 0.928 [0.897] & 91.5\,\% & 0.894 [0.869] & 0.73 [0.62, 1.19] \\
27 (13, 14) & 0.928 & 0.925 & 0.931 [0.897] & 92.5\,\% & 0.894 [0.867] & 0.74 [0.64, 1.22] \\
36 (17, 19), Table~1 & 0.918 & 0.915 & 0.925 [0.897] & 94.5\,\% & 0.897 [0.875] & 0.73 [0.66, 0.97] \\
\bottomrule
\end{tabular}
\phnote
\end{table}

\textbf{Reading} (Table~\ref{tab:ph-calsize}). Down to ten calibration sequences the typical result does not change: over the splits the median premise rate
stays between 0.925 and 0.933, the median certified ratio at 5\,px between 0.886 and 0.897 and the median certificate between 0.73
and 0.79\,px. The measured sequence event stays within 0.01 of the level $k/(g+1)$ of Theorem~3(c1) at every size. For $9\le g\le18$
the rank $k$ equals $g$, so the rule takes the largest sequence maximum, and the level rises to $18/19$ at $g=18$, where the
certificates are widest and the premise reaches 0.9 in the largest share of the splits (95.5\,\%). Fewer sequences cost stability from one calibration draw to the next: the 5th to 95th percentile of the per-split median
certificate is 0.57 to 1.33\,px with ten sequences and 0.66 to 0.97\,px with 36, and the premise holds for at least 0.9 of all pairs
in 85.0\,\% of the splits with ten sequences and in 94.5\,\% with 36. Nine sequences are too few in practice: in 16 of the 200 splits
the nine include the one sequence without a pair with $N\ge8$, so $g=8$ and the rule issues no certificate (Theorem~3(c3)). No
certificate is violated under a true premise at any size, and the 1{,}000 fresh splits give the same picture (ten sequences: premise
0.925 [0.872], median certificate 0.73\,px [0.54, 1.33]).
{\sloppy\status{}{measured,
post hoc}{with all 36 calibration sequences the study reproduces the frozen results behind Table~1 bit for bit; a second
implementation that shares no code with the first agrees on every count and rate of all 8,400 split-size items}}

\section{All verifier corrections, remaining gaps and draft additions}\label{sec:corrections}

\subsection{Corrections made by verifiers (marked VC in the text)}
{\small
\begin{longtable}{@{}p{0.06\textwidth}p{0.12\textwidth}p{0.16\textwidth}p{0.58\textwidth}@{}}
\toprule
No. & Where & Found by & What was corrected (effect) \\ \midrule \endhead
VC1 & Thm 1(b) & verifier & cross-reference in the original proof of the gauge lemma (to the linear description, Theorem~1(a)); proof otherwise correct; the float version needs positive barycentric weights, which every stored check has (review of DA1) \\
VC2 & Cor.~2.1 & later study and its verifier & corner depth $w$ must be taken at the unit-norm centre; an earlier true-centred certificate was formally unsound
 ($+1.08\,\%$ median correction); the closed-form MZ certificate, centred at the observed design, is unaffected \\
VC3 & Prop.~T(R)(b) & verifier & $\sin\varphi$ bound inverted without $\varphi\le90^\circ$; fixed by a gate with the chain or Lemma~F; no certificate withdrawn \\
VC4 & Prop.~T & verifier & essential-matrix certificates conditional on an uncertified chirality branch (checked only with GT); replaced by Theorem~5 / Prop.~E \\
VC5 & Lemma F & later study; verifier & proof step (1) needs $R_s\in SO(3)$; Lemma~C added (``Lemma C inside Lemma F''); statement unchanged \\
VC6 & Remark $\rho$ & verifier & $\sigma_8\propto\sqrt N\,t/Z$ scaling is empirical, not proven; only $\rho\le1\Rightarrow$ vacuous, rank $\le6$, part (iii) proven \\
VC7 & Prop.~7 & verifier & MILP certified value must be the dual bound at every status (incumbent was used); $\le0.067$\,px change \\
VC8 & Lemma M & verifier & cross-split $\tau$ grid not deployable; replaced by the data-independent lattice (Lemma~M(g)) \\
VC9 & Thm 1 remark & verifier & ``smallest sound certificate'' only among positively oriented 8-DOF homographies, for fixed $\hat H$ \\
VC10 & Thm 3(a)(iii) & verifier & positive depth of the reference (A3) missing in the statement (now a hypothesis of the whole theorem) \\
VC11 & Thm 3 & verifier & pair-level guarantee needs exchangeable pairs; under sequence deployment only group rules are proven (R8 mean 0.8965, $z=-2.6$) \\
VC12 & Prop.~C2, Thm 3(c) & verifier & C2(c) = C2(a)'s law; C3(b) is a per-group average; stratified split only approximately exchangeable; medians vs means \\
VC13 & Prop.~1 (LPs) & verifiers & LP status rule (an earlier implementation treated a non-optimal status as feasible in 6 cases) and row scaling with presolve off (too-tight hulls in the two-level MILP study) \\
VC14 & Prop.~2 & verifiers & impossibility holds without motion priors only (Prop.~$1'$); emptiness catches only homography-inconsistent violations (17/72/91\,\% on the synthetic rotation set), not ``exactly'' all \\
VC15 & Thm 4(b) & verifier & implementation built the hull from the sensor box alone for vacuous/undecided CMZ; corrected hull \\
VC16 & Thm 4 (evidence) & verifier; final round & zero-failure counts with one premise intact hold by construction / definition; only both-violated rates and the common-cause adversary are informative \\
VC17 & Lemma V, Thm 4(d) & final round (new lemma) & vacuous CMZ implies unbounded MZ; MZ branch only through ``undecided''; qualifier in Thm 4(c)(iv); both when $\Pt\ne\emptyset$ (review of DA6) \\
VC18 & Prop.~W & final round & deployable range $\lambda\le\kappa-1$ (not 2); 87/2,808 zeros empirical \\
VC19 & Prop.~$1'$(iii) & final round & needs a shift-equivariant prior; rotation-only prior detected persistent shifts in 7--47\,\% \\
VC20 & Thm 5 & verifier & ``branch-certified'' wording; Theorem~5 for any decomposition; vacuous wrong-branch evidence; single-point fragility; cache hazard \\
VC21 & Prop.~K & final round & $K$ tolerates at most $K$ violators (``$K=1$ survives violators'' only for one); EuRoC wording \\
VC22 & V1--V6 & exact verification & one certificate $+2.79\times10^{-6}$\,px $\Rightarrow$ $+3\times10^{-6}$\,px inflation; conservative bases; undecided LP-0 exactly empty; SciPy/HiGHS hazard \\
VC23 & premise \Sone & verifier & one-sided noise model ($x_1$ exact, image-1 error absorbed into $\tau$), not errors-in-variables \\
\bottomrule
\end{longtable}}

\subsection{Draft additions of the latest revision (marked DA in the text; independently reviewed)}
{\small
\begin{longtable}{@{}p{0.06\textwidth}p{0.20\textwidth}p{0.66\textwidth}@{}}
\toprule
No. & Where & What was added \\ \midrule \endhead
DA1 & Thm 1(b)(iv) & $\Pone$ is bounded (a polytope): depths $\ge0$ on the cone, $h_{33}$ = mean of the depths under Hartley centring, zero mean kills $H$ for non-collinear inliers, trivial recession cone; $\Pt\cap\{h_{33}=1\}=\Pone$ minus its zero-depth points \\
DA2 & Thm 1(c), Remark 1.3 & both inclusions of ``$\Pt$ = positively oriented null vectors of the CMZ'' from the block and generator definitions; uniqueness of the coefficient; $\Xip=\eta(\Pt)$, a polytope after rescaling by $\tau'$ times the depths \\
DA3 & Thm 1(b)(v), Prop.~1(i$'$) & segment argument: $\Pone=\overline{\Pt\cap\{h_{33}=1\}}$ and exact LP ranges whenever $\Pt\ne\emptyset$; consequences: exact certificates under a true premise, meaning of an LP~0 with radius 0, anchored rules with $q>0$ are strictly feasible \\
DA4 & Prop.~1(iii) & $\Hmid$ exists, is unique and attains the minimax value iff the four box centres are in general position; otherwise the minimax value is an infimum over homographies; the condition held on all stored boxes \\
DA5 & Cor.~2.5, setting of Sec.~\ref{sec:mz} & orientation of $\hh$ (positive sum of inlier depths); per-coordinate bound; certificate of any estimate (triangle inequality = supremum over the MZ box, used for Table~1 row j); soundness on inlier subsets; floating-point status \\
DA6 & Lemma V & nesting for inlier subsets; explicit uniform corner-depth margin $\mu_m$; closure step from $\Pt$ to $\Pone$ under the hypothesis $\Pt\ne\emptyset$; a vacuous CMZ has an unbounded MZ or an empty $\Pt$ \\
DA7 & Thm 3, Lemma S & positive depth of the reference as a hypothesis of the whole theorem; convention for $g$ (certifiable sequences), the R9gsub draw over $N\ge8$ pairs, $+\infty$ = no certificate; Lemma~S (selection by a per-unit property keeps exchangeability) \\
DA8 & Cor.~C2$'$ & calibration-conditional spread of the group rule (Beta law) and the $k=g$ rule as the PAC rule at $\alpha=\delta=0.1$ for $22\le g\le37$; closed-form numbers \\
DA9 & Sec.~\ref{sec:failure} before Thm 4 & definitions of the sensor tube, point and corner boxes, $\Pgc$, $\Pgp$, $\Pg$, boundable tube, the gate in the main text's form (with positive corner depths) and its equivalence with the implementation's set $Q$; Prop.~G as the source of the sensor premise; Thm 4 restated in the main text's form \\
DA10 & status lines and gap boxes & Lemma~M loss figures qualified as $\theta=0$ with the independent re-run and the $2^\circ$ item; G1, G2, G10 and the row-j statements updated to the rebuild on the deployable cache \\
\bottomrule
\end{longtable}}

\subsection{Review of the draft additions}\label{sec:review}
An independent verifier reviewed DA1--DA10 after they were written: it re-derived every proof against the code of the frozen pipeline
and re-computed the supporting numbers post hoc (new LPs solved without warm start; ground truth only as listed in row 45 of
Appendix~\ref{app:oracle}). Two statements of results needed a correction
of substance (Lemma~V(iii) in DA6 and the corner depth in the sensor gate in DA9), two claims inside a remark and a proof were refuted
(DA2, DA4), three additions were confirmed (DA1, DA3, DA8), and the other three needed corrections of precision, proof detail or wording (DA5, DA7,
DA10); no number of the main text changes. Every correction is applied in the text, and each affected draft-addition box ends with a \emph{Review} note.\src{}
{\small
\begin{longtable}{@{}p{0.06\textwidth}>{\raggedright\arraybackslash}p{0.15\textwidth}p{0.71\textwidth}@{}}
\toprule
No. & Verdict & Corrections applied in the text; post-hoc checks \\ \midrule \endhead
DA1 & confirmed & VC1: the float version of (b)(iv) needs positive barycentric weights (the inliers with positive weight must span $\R^3$), which all 3,209 stored checks have (smallest $2.6\times10^{-4}$); an empty $\Pone$ is trivially bounded; gauge identity, non-negative depths and bounded slices re-checked on 20 pairs at two tolerances (8,866 LPs, none undecided) \\
DA2 & corrected & Remark~1.3: factor $\tau'$ in $\zeta_n$; $\Xip=\eta(\Pt)$ is the image, not the graph, of dimension at most 8; the gauge $\hh^\top h=1$ needs $\rho>1$; \emph{refuted}: the claim that degenerate null vectors need a large $\tau$ ($N-1$ collinear source points give $\Xi=\cube$ at every $\tau$); both inclusions, the block identity and the uniqueness confirmed \\
DA3 & confirmed & segment argument re-checked on 10 pairs at two tolerances; a synthetic configuration with $\Pt=\emptyset$ and $\Pone\ne\emptyset$ (Chebyshev radius 0) shows that the hypothesis $\Pt\ne\emptyset$ is needed \\
DA4 & corrected & \emph{refuted}: the claim in the proof of Prop.~1(iii) that a singular matrix cannot have the centres as corner predictions (false for four collinear centres); sign rule for the corner depths of $\Hmid$ added; gap G9 closed: general position on all 242,917 stored finite boxes (closest centre 0.64\,px from the line through two others), mixed corner-depth signs on 27 of them (all with $\cert_{\mathrm{mid}}>1{,}300$\,px) \\
DA5 & corrected (precision) & orientation note derived from $w_c>0$ on the image rectangle; the per-coordinate MZ box of Cor.~2.5(ii) named as such; dependence on the choice of $Q$ in Cor.~2.5(iv) \\
DA6 & corrected & \emph{refuted}: the last clause of Lemma~V(iii) (with $\Pt=\emptyset$ a vacuous CMZ can have a finite MZ; one LP-0 artefact of the frozen data); the image-rectangle hypothesis of (ii) stated (it holds for all 4,682 frozen inlier sets); margin $\mu_m\le\delta_m$ on all 56,554 comparable items (smallest ratio 4.86); VC17 and the map of results qualified \\
DA7 & corrected (proof detail) & Lemma~S: the indicator pattern is fixed first; VC12(2) aligned with DA7(4); $g=35$ exactly in the splits whose calibration sequences include the one sequence without a pair with $N\ge8$ \\
DA8 & confirmed & every number reproduced exactly; $J=170$ is the median over splits (range 160--178) \\
DA9 & corrected & positive true corner depth added to $\Pgc$ and to $Q$ (the implemented gate LP imposes it); correct intrinsics added to the sensor model; $\Pv=\Pi(\tau)$ by definition; an undecided gate LP raises no alarm, a feasible one with positive Chebyshev radius proves $Q\ne\emptyset$; no experiment affected (all 249 true homographies of the sensor experiments have positive corner depths) \\
DA10 & corrected (wording) & G1 and the review status of the draft additions updated; the 71,323 MZ items split as 57,803 (subsample) + 13,520 (all inliers); the two corner-depth minima of G2 use different normalisations; the warm-started subsample CMZ behind the like-for-like ratio disclosed (a cold re-solve of 256 polytopes changes nothing printed) \\
\bottomrule
\end{longtable}}
Every quotation of the main text in this supplement was checked against the main text.\ifauthornotes\fi

\textbf{Main-text wording that the corrections qualify.} The main text states both qualifications. Lemma~V reads ``a vacuous CMZ has
an unbounded MZ when $\Pt\ne\emptyset$'' (Lemma~V(iii)); with $\Pt=\emptyset$ the premise is refuted, and the only item of HPatches-Exact
with a vacuous CMZ and a finite MZ is the LP-0 artefact of Section~\ref{sec:mz}. Theorem~4's premise $\Pgc$ states that the
$B^{\mathrm g}_c$ ``contain the true corners at positive depth''. Neither qualification changes a number. Section~7.4 of the main text
reports the exact verification of all 1,201 splits (gap G3 below; Section~\ref{sec:ph-exact}).

\subsection{Remaining gaps (marked G in the text)}
\textbf{Proof level.}
\begin{itemize}
\item \textbf{G1} Theorem~2 (MZ) is proven but evaluated in floating point (LAPACK; no interval arithmetic); the MZ certificate, Table~1 row j
 and the MZ/CMZ ratios ($2.39\times$ [1.72, 3.14] like for like) are not verified in exact arithmetic; row j is the rebuild on the
 deployable cache\src{}; the Cai--Zhang bound is cited.
\item \textbf{G3} Exact rational verification is proven for all 1,201 splits\src{}: every frozen lattice certificate of the
 five builds and variants (before the freeze: the reference split and a 5.5\,\% seeded sample of the other splits; Section~\ref{sec:ph-exact});
 the MZ of row j, the original-HPatches rows of Table~2, every new LP of the pose study or the stress tests (Theorem~4, Prop.~W,
 Theorem~5) and the certificates that the later studies solve anew (Sections~\ref{sec:ph-harder}, \ref{sec:ph-matchers},
 \ref{sec:ph-reref} and~\ref{sec:ph-board}, Remark~1.4) were not verified exactly.
\item \textbf{G6} Pose: floating point throughout; Algorithm~R completeness limited by the $10^{-9}$ margin and the 80-LP budget; no certified
 emptiness test for the essential-matrix set.
\item \textbf{G7} (closed) Theorem~1(c): the two inclusions are proven (DA2, confirmed by the independent review); $\Xi$ may contain
 degenerate or mixed-orientation coefficients (all of $\cube$ when $N-1$ inliers are collinear), none of which affects a certificate.
\item \textbf{G8} (superseded) Proposition~1(i): exactness holds whenever $\Pt\ne\emptyset$ (DA3), in particular under a true premise; the
 positive Chebyshev radius tested by LP~0 is sufficient, not necessary.
\item \textbf{G9} (closed) Proposition~1(iii): $\Hmid$ exists as a homography iff the four box centres are in general position (DA4);
 the condition held on all 242,917 stored finite boxes (post-hoc check; the issued matrix is certified regardless).
\item The draft additions DA1--DA10 were reviewed by an independent verifier; its corrections are applied in the text
 (Section~\ref{sec:review}).
\end{itemize}
\textbf{Assumption level} (not established by the data).
\begin{itemize}
\item \textbf{G4} Theorem~3: sequence exchangeability (approximate under the stratified split; exact for type-wise rules), marginal over
 calibration draws, relative to the calibration reference; pair-level rules unproven under sequence deployment; no transfer across matcher,
 threshold, sensor or scene.
\item \textbf{G5} Theorem~4: simulated sensor; independent-fault assumption behind 0.21\,\%; parallax spec unvalidated; correlated faults defeat
 the gate; tube implementation checked by sampling only.
\item Premise \Pplus{} and \Sone{} for pose, and $\Pi(\tau)$ for homographies, are premises, calibrated (homographies) or assumed (pose), never
 proven; every ``0 violations under a true premise'' count is an implementation check, not evidence of tightness (tightness evidence: the
 exactly verified interior points of the exact verification reach every certificate to within $1.5\times10^{-11}$\,px).
\end{itemize}
\textbf{Implementation level.}
\begin{itemize}
\item \textbf{G2} The original readout of the closed-form MZ certificate does not test $w>0$; checked: positive on all ref1 and raw1 pairs of the frozen
 cache, non-positive on 2 raw3 pairs; the row-j rebuild adds the test and it never fires (minimum $w_c=0.104$); the stress-test pairs were not
 checked; the MZ functions of the code archive include the test and report the MZ as not applicable for $w\le0$.
\item \textbf{G10} (closed) The three checks of the frozen pipeline that had not been re-run independently before (rebuild versus the first build, round-up loss at the exact calibrated $\tau$, and the ratio of a pair's certificate with
 camera shake to that without at a common $\tau$) were re-run in the
 final verification round with an independent LP engine: the rebuild comparison is confirmed (certificate ratio 1.000 [0.9962, 1.0079]
 over 503 pairs, 0 status mismatches); the round-up loss is confirmed at $\theta=0$ (median 1.15\,\%, max 3.5\,\%, 118 items) with the new
 $2^\circ$ item (15.1\,\% within a 17.7\,\% lattice jump) and one item refused at the exact $\tau$ but certified on the lattice; the
 shake ratios are confirmed ($1.0161$ [0.7661, 1.3800] at $2^\circ$ and $1.0044$ [0.7387, 1.3548] at $1^\circ$, median [5th, 95th
 percentile] over the pairs). Lemma~M(f) remains unavailable for raw1 above 20.3\,px
 (non-contiguous lattice).
\item The LP layer used for the post-hoc LPs (Section~\ref{sec:ph-numerics}): carrying a basis across lattice points let HiGHS accept a
 basis that is optimal only within its tolerance (a conservative $1.29\times10^{-5}$\,px deviation); version~1.1 solves every LP cold and
 re-solves requested warm starts cold. Cold solves keep conservative tolerance deviations (up to at least $2.8\times10^{-5}$\,px), and
 the absolute $3\times10^{-6}$\,px inflation covers relative evaluation errors only up to corner values of about $3.7\times10^{4}$\,px; the 41 larger
 corner values of the original-pair study were verified exactly (Section~\ref{sec:ph-exact}).
\item The SciPy/HiGHS process hazard (VC22(5)) fails safe but needs a guard in any new LP run; the rule for LP~0
 should require a positive Chebyshev radius for ``feasible'' (Proposition~1, consequence (2)).
\end{itemize}

\appendix
\section{Consolidated oracle audit (all experiments and the figure package)}\label{app:oracle}

Every use of ground truth (GT) or simulator knowledge across the experiments behind the paper (the original-HPatches study, the
HPatches-Exact builds, the calibration study, the readout and pose studies, the stress tests, the frozen pipeline, the exact verification,
two early studies, the EuRoC sensor study and the two-level study,
the row-j rebuild, the figure package, the post-hoc checks of this supplement, the comparison of Remark~1.4, the later study of the
matrix-zonotope certificate and the covariance baseline, and the post-hoc studies of Section~\ref{sec:posthoc}), with its role, its measured effect when known, and its disclosure status in the main text as
audited. Roles: \emph{benchmark construction} (builds the data; invisible to the certifier); \emph{evaluation only}; \emph{calibration (by
design)} (reference errors of calibration units, as conformal calibration requires); \emph{data cleaning}; \emph{selection} (of pairs or
frames); \emph{design choice} (metadata or in-sample tuning); \emph{simulated by construction} (a premise holds by construction in a
simulation); \emph{leaked into a certificate} (GT-derived information entered the inputs or parameters of a certificate). Sources: the
records of each study and the reports of the independent verifiers.

\begin{landscape}
{\scriptsize
\setlength{\tabcolsep}{3pt}
\begin{longtable}{@{}p{0.5cm}p{2.6cm}p{6.0cm}p{2.0cm}p{6.4cm}p{5.8cm}@{}}
\toprule
\# & Study & What GT / simulator knowledge & Role & Measured effect & Disclosure in the paper \\ \midrule \endfirsthead
\toprule
\# & Study & What GT / simulator knowledge & Role & Measured effect & Disclosure in the paper \\ \midrule \endhead
1 & the first HPatches-Exact build, the frozen pipeline & H\_exact, photometric parameters (gain, gamma, real illumination ratio field), shake omega and fill value used to synthesise image 2 & benchmark construction & none on the certifier (it sees only the rendered image 2) & Disclosed: main text Sec. 7.1 and Sec. 8 (synthetic second frame without parallax, occlusion, real exposure change or motion blur); the photometric parameters and the fill are given in Appendix~\ref{app:hpx}. \\
2 & the first HPatches-Exact build & GT-derived image-2 keypoint validity mask (keypoints within 4.71 px of pixels without an image-1 source dropped) and GT-derived LK window rule & leaked into a certificate & mask drops a median 2.4 \% (q90 6.2 \%, max 22 \%) of image-2 keypoints; deployable rebuild vs the first HPatches-Exact build: certificate ratio 1.000 [0.996, 1.008] (503 pairs), 3/540 premise flips, same 30 N<8 pairs up to 2 swaps, refusals 6 vs 6, cr@5 0.809 vs 0.809 (confirmed by an independent re-run with its own LP engine, 0 status mismatches); the first HPatches-Exact build verifier, 40 pairs: 1.000 [0.946, 1.026], 0 flips & Removed for Table 1 rows a-i (main text Sec. 7.1: the pipeline uses no ground truth). Table 1 row j now comes from the rebuild on the deployable cache (no mask); the certified-ratio figure and the leverage numbers of the first HPatches-Exact build that carried the mask are not part of the paper or of this supplement.\ifauthornotes\fi \\
3 & the first HPatches-Exact build & tau grid assembled from the calibrated tau of all splits (information from every split's calibration pairs) & design choice & 0 cases with grid tau $<$ tau; grid/exact certificate 1.00-1.14 on 12 LPs; replaced by the data-independent lattice 1.02\^{}j (Lemma M(g)) in the frozen pipeline & Not needed for rows a-i (Lemma M). Row j (rebuild) uses the data-independent lattice as well. \\
4 & the frozen pipeline & S = maximal inlier error with respect to H\_exact & calibration (by design), evaluation only & none beyond the design: taus depend on GT only through calibration pairs, as conformal calibration requires; evaluation pairs use S only for the premise label & Disclosed: main text Sec. 5 and Sec. 8 (the guarantee is relative to the calibration reference; HPatches-Exact makes it exact). \\
5 & the frozen pipeline & sequence identity & design choice & groups calibration pairs for R8gmax / R9gsub / R9gmax and defines the split unit (metadata a deployment has: which pairs share a scene) & Disclosed: main text Sec. 5 (sequences as calibration units). \\
6 & the frozen pipeline, the first HPatches-Exact build & i\_/v\_ type label & design choice & stratifies the split (17 i\_ + 19 v\_ calibration sequences); no rule uses it; exchangeability then holds within type only (group means 0.002-0.010 below k/(g+1) for alpha $\ge$ 0.15) & Disclosed: main text Sec. 7.1 (stratified splits) and Sec. 8 (exchangeable sequences satisfied approximately); Lemma S and VC12 here. \\
7 & the frozen pipeline & per-pair lattice range taken from the rule taus of all 1,201 splits & design choice & decides only which lattice points are precomputed; the issued certificate depends on (x1, x2, tau, shape, estimate) only (Lemma M(g)) & Covered by Lemma M (main text). \\
8 & the frozen pipeline, the exact verification & GT corners pi(H\_exact c) & evaluation only & actual errors, GT-in-box soundness, empirical AUC, premise rates, silent-failure counts; stored next to, never inside, a certificate & Disclosed: the main text calls the premise rate and the zero-violation count measured against the reference (Sec. 3, Sec. 7.2). \\
9 & the first HPatches-Exact build & GT used to measure warp exactness (ramp test, 1.03e-11 px) and the SIFT position convention (u1 -0.0003/+0.004 px, u2 about +0.25 px) & evaluation only & - & Disclosed: main text Sec. 7.1 (ramp test 1.03e-11 px); the test is described in Appendix~\ref{app:hpx} and repeated in Section~\ref{sec:ph-ramp}. \\
10 & the first HPatches-Exact build, the frozen pipeline & benchmark-level: image 2 is an exact synthetic warp (no parallax, occlusion, real exposure / sensor / JPEG chain, blur); i\_ geometry is a synthetic small homography; the constant-plus-noise fill region is seen unmasked by the matcher & benchmark construction & premise rates and widths are those of this benchmark & Disclosed: main text Sec. 8 (first limitation). \\
11 & the original-HPatches study & HPatches GT homographies (estimated, inexact) as the reference for the correspondence errors & calibration (by design), evaluation only & per-pair maximum inlier error q90 2.83 px against its own GT vs 0.30 px on HPatches-Exact ref1 (reference, second frame and SIFT setting confounded) & Disclosed: main text Sec. 7.3 and Table 2 caption (premise and error measured against the original references; reference, second frame and SIFT setting change together). \\
12 & the original-HPatches study & i\_/v\_ dataset label used at test time to pick the per-type tau (2.63 / 3.85 px at 1 px) & design choice & pooled tau changes premise rates by $\le$ 0.008 (1-3 px); type-agnostic per-pair rule at 3 px: same premise 0.928 / 0.954, median certificate over all 360 pairs with abstentions counted as infinite 13.89 vs 14.69 px (Table 2 prints the median over the issued certificates, 14.41 px) & Partly disclosed: main text Sec. 7.3 says 'tau per type' and the note of its Table 2 says 'Per-type tau (i\_ / v\_)'; this supplement adds that the label is read at test time. \\
13 & the original-HPatches study & shaken keypoints within 16 px of the border removed with the simulator's rotation R & data cleaning & not measured (removes padding artefacts only, per the verifier) & Not in the paper (the shake rows come from the frozen pipeline). \\
14 & the original-HPatches study & the true-centred spectral certificate, the minimax sandwich and the data floor of Thm 6 (they need the true configuration) & evaluation only & oracle references and analysis quantities, not certificates & Not in the paper; Thm 6 is labelled oracle-assisted in this supplement. \\
15 & the EuRoC sensor study & IMU bias centres = GT-estimate medians of the evaluated sequence (declared as an oracle use only in a later round) & leaked into a certificate & with calibration-sequence centres and covering boxes the gate of the tube model M2o (a tube with oracle velocity, row 16) at K = 1 goes from 2.0-3.5 to 2.7-4.1 px and stays below the KLT half-window only up to K = 2; with the old 0.01 m/s\^{}2 box this model is unsound (GT-segment containment 0.50-0.91 at K = 5) & Not in the paper (the EuRoC sensor study tubes unused). \\
16 & the EuRoC sensor study & specification boxes (limits on speed, acceleration and rotation), GT attitude for gravity, oracle velocity (the tube models M1o and M2o) & leaked into a certificate & labelled as oracle rows in the EuRoC sensor study; the specification box decides the translation bound on 24-54 \% of the identification pairs & Not in the paper. \\
17 & the EuRoC sensor study & covering bias-box sizes sampled from the GT-estimate biases of all three sequences, including the evaluated one & design choice & a leave-one-out box covers none of the three sequences & Not in the paper. \\
18 & the EuRoC sensor study $\to$ the calibration study & pair acceptance ('support rule') uses the gyro increment with the time-interpolated GT-estimate bias & selection & zero acceptance changes with the calibration-sequence bias, the stationary-start mean or zero bias (the EuRoC sensor study's verifier) & Inherited by the calibration study's EuRoC rows, which the main text cites (EuRoC cross-sequence 0.750, Sec. 8). Disclosed in Sec. 8 ('frames and pairs selected with ground truth'); the acceptance rule is detailed here. \\
19 & the EuRoC sensor study $\to$ the calibration study, the pose study & analysed frames and anchors from the GT airborne interval; rotation 'truth' = the same gyro; GT estimate = Vicon + IMU batch fusion & selection, evaluation only & not measured; containment against the same-sensor truth is close to tautological & Inherited by the calibration study (EuRoC) and the pose study (anchors). Disclosed in Sec. 8 for the EuRoC calibration number; detailed here. \\
20 & the two-level study & spec box = sampling distribution of the truth; two-level eta\_max premise true by construction for SIFT & simulated by construction & prior and premise hold by construction & Not in the paper. \\
21 & the readout study & chirality branch correctness decided with GT; essential-matrix certificates valid only on the true branch & evaluation only & certificate validity was oracle-conditioned: wrong branch 14/110 (rho $<$ 1) and 0/70 (rho $\ge$ 1) on synthetic data; DAVIS 1 px: 4/18 translation certificates on a wrong branch, all exceeded & Resolved by Thm 5 / Prop. E (branch tests from data); the pose section of this supplement calls the certificates branch-certified, conditional on (S1) and (P+). \\
22 & the readout study $\to$ the pose study & DAVIS tracker tolerance eps calibrated in-sample (in an earlier study, on consecutive frames of the same sequences) & leaked into a certificate & certificates failed anyway (results not inflated); not quantified & Disclosed in this supplement, gap G6 of the pose section (in-sample tolerance; the DAVIS certificates failed regardless). \\
23 & the readout study $\to$ the pose study & DAVIS pair selection by mocap (baseline 5-12 cm, rotation $\le$ 30 deg); fx used for both axes & selection & not measured & Disclosed in this supplement, gap G6 of the pose section (motion-capture selection, f\_x for both axes). \\
24 & the readout study & the earlier true-centred certificate as the comparison for the MZ & evaluation only & the MZ is 1.00x this certificate after its readout fix (VC2) & Not in the paper. \\
25 & the calibration study & references of the scores: HPatches GT (inexact), the synthetic-warp set (exact), EuRoC GT-estimate depth segment, DAVIS gyro truth & calibration (by design), evaluation only & premise relative to an inexact reference on HPatches, EuRoC and DAVIS & Main text Sec. 8 names EuRoC and the original HPatches pairs; the references of these two tests are stated in Appendix~\ref{app:calstudy}. \\
26 & the calibration study & the first HPatches-Exact build's GT masks inside the HPatches-Exact rows & leaked into a certificate & negligible (row 2) & Superseded by the frozen pipeline for the paper; the calibration study's HPatches-Exact rows are labelled as the first build. \\
27 & the calibration study, the frozen pipeline & rule choice after seeing the first HPatches-Exact build: R9 alpha = 0.05 on the first HPatches-Exact build (post hoc, acknowledged); R9gmax proposed by the calibration study's verifier & design choice & no GT inside certificates; R9gmax was fixed as the main rule before the frozen pipeline ran (a dated decision record) and confirmed on 1,000 fresh splits (premise 0.928 [0.897]) & Disclosed: main text Sec. 7.2 reports the pre-registered rule (row e), its miss over all pairs, and that the main rule was fixed after this miss and before the reported evaluation.\ifauthornotes\fi \\
28 & the pose study & 'exceeded' and 'wrong branch' labels; adversarial searches (bounded-error set, depth adversary, cube search) started at the truth & evaluation only & searches give sampled lower bounds of the worst case & Disclosed: the caption of Table~\ref{tab:pose-supp} (tightness ratios against sampled worst cases) and VC4 (branch correctness was checked against the ground truth). \\
29 & the pose study & EuRoC reference (state\_groundtruth\_estimate0 + cam0 T\_BS); pairs kept only where GT exists; the EuRoC sensor study anchors & selection, evaluation only & premise holds for 0/211 pairs at 1 px and 8/211 at 2 px: EuRoC cannot validate the pose premise & Disclosed: the caption of Figure~\ref{fig:pose-supp} and VC21 ('inliers 1.2-3.9 px from the reference epipolar lines'); the main text reports no EuRoC pose result. \\
30 & the pose study & injected (P+)-violating inliers (behind both cameras; beyond the epipole) built from the true geometry & evaluation only & stress-test design & This supplement, VC21 (injected violators). \\
31 & the stress tests $\to$ the second stress-test study & pair selection by GT: the synthetic rotation set = first shake whose clean box premise holds; HP = evaluation pairs whose clean premise holds (v\_: 11/37 sequences failed, 8 replaced by k = 2 fallbacks, 3 dropped) & selection & not measured & Partly disclosed: main text Sec. 6 injects the violations 'into three groups of pairs whose clean premise holds'; Section~\ref{sec:stress-main} of this supplement adds that the pairs were selected with ground truth. \\
32 & the stress tests, the second stress-test study & simulated gyro reading synthesised from the true rotation with an error inside the certifier's own box; the certifier uses the generating K; truth is a pure rotation & simulated by construction & sensor premise true by construction in V1-V6: the hull's 0/3,486 is 59 tube-containment checks per gyro model, not a robustness measurement & Disclosed: the caption of Table~\ref{tab:robust-supp} (zeros by construction), the caption of Figure~\ref{fig:failures-supp} (the gate's gyroscope is fault-free), main text Sec. 8 (simulated gyroscope). \\
33 & the second stress-test study & sensor faults (bias, time offset, focal length, principal point, parallax) generated from the true rotation; classes vg / Vg / vG / VG labelled with GT & simulated by construction, evaluation only & zeros in Vg (45,840) and vG (7,484) are definitional; informative: 68.5 \% failures when both premises fail; gated hull 0.21 \% under independent faults & Disclosed: the caption of Table~\ref{tab:robust-supp} (0.21 \% assumes independent faults); main text Sec. 6 (0.21 \% of 91,964 evaluations); Section~\ref{sec:stress-main} (both-violated rate 0.75 \% of 25,636; availability 0.790). \\
34 & the second stress-test study & transient motion-prior centres drawn around the true rotation (uniform within 0.9 b) & simulated by construction & prior premise true by construction; detection 100 / 100 / 52 / 16 \% of transient 2 tau shifts for b = 0.01 / 0.03 / 0.1 / 0.3 deg & The main text does not discuss the transient motion prior; it appears only in this supplement (Prop. 1', VC19), where the by-construction premise is stated. \\
35 & the second stress-test study & kappa\_g matched in-sample on the evaluated pairs' clean widths (no GT, but tuned on the evaluated set) & design choice & 2,721 of the 2,808 zeros at lambda $\le$ 2 proven by Prop. W, 87 empirical & Partly disclosed: main text Sec. 6 says 'the CMZ inflated to kappa\_g tau (2.4-2.9 tau, the MZ's width)'; Section~\ref{sec:stress-main} and VC18 add that kappa\_g is matched in-sample. \\
36 & the final verification round & common-cause fault built from the true shift (V1 shift plus a gyro error that moves the tube with the image) & evaluation only & 0/72 alarms; gated hull failed silently in 44/48 cases at 2-3 tau & Disclosed: main text Sec. 6 (a fault common to sensor and image passes the gate and fails silently in 44 of 48 cases); Section~\ref{sec:stress-main} gives the 72 of 72 passes. \\
37 & the stress tests & the earlier true-centred certificate as a reference & evaluation only & behaves like the MZ & Not in the paper's tables. \\
38 & the exact verification & GT in the exact GT-in-box check and actual errors; adversarial targets selected by largest certificate/actual ratio and smallest GT margin & evaluation only & 231,637/231,637 premise-true issued items with the GT inside the frozen box (minimum margin 0.0089 px); 0 counterexamples in 60 targets & Disclosed: main text Sec. 7.2 (231,637 certificates with a true premise checked in exact arithmetic) and Table 1 caption ('as Prop. 1 requires'). \\
39 & the figure package & teaser pair chosen by a rule fixed before viewing (lower median of the 169 issued v\_ certificates, split 7007, 2 deg build, main rule; uses certificates, not GT); GT corners drawn for illustration & evaluation only & - & Disclosed: Fig. 1 caption. \\
40 & the figure package & Table 2 top rows inherit rows 11-12 & calibration (by design), design choice & as rows 11-12 & As rows 11-12. \\
41 & the figure package, the row-j rebuild & Table 1 row j: rebuilt on the deployable cache, no longer inherits row 2 (GT used for the reference-in-box check and the actual errors only) & evaluation only & row j: 0 violations under a true premise and 0 silent failures in 1,200 splits; rebuild reproduces the first HPatches-Exact build's row j to within 0.01 (cr@5 0.674 vs 0.665; like-for-like MZ/CMZ 2.39x in both) & Table 1 caption (at most 400 inliers)\ifauthornotes\fi. \\
42 & the figure package & Figure~\ref{fig:failures-supp} and Table~\ref{tab:robust-supp} inherit rows 31-36 & selection, simulated by construction, design choice & as rows 31-36 & Selection by GT (row 31) is partly disclosed in main text Sec. 6 (pairs whose clean premise holds) and stated in Section~\ref{sec:stress-main}, as row 31 says; the rest in the captions. \\
43 & the figure package & EuRoC $\rho$ ticks of Figure~\ref{fig:pose-supp}: 211 pairs kept where GT exists (row 29) & selection, evaluation only & premise holds for 0 of them at 1 px & Disclosed: the caption of Figure~\ref{fig:pose-supp}. \\
44 & the row-j rebuild, the final verification round & row-j rebuild and the final verification round: GT corners for the reference-in-box check, its excess and the actual errors; the common-cause fault of row 36; no GT in any input of the MZ, the CMZ re-solves or the re-run calibration rules & evaluation only & evaluation-only fields; the independent re-runs confirm the rebuild comparison, the round-up loss (theta = 0) and the shake ratios of the frozen pipeline & Covered by the Table 1 caption and Sec. 7.2 (zero violations as an implementation check); the corner-depth and Beta-law checks of this supplement use no GT. \\
45 & review of the draft additions & post-hoc checks of this supplement's review: the simulated true homographies of the sensor experiments (positive true corner depth, the premise of Theorem 4's gate); the calibrated threshold of the reference split, used only to pick one of the two test tolerances of the gauge-slice checks & evaluation only, calibration (by design) & evaluation only: all 249 true homographies (the rotations of the 83 pair sets, 59 of them distinct, and 166 translated variants) have positive corner depths (min 0.957 x mean inlier depth); no GT in the other review checks (general position, Lemma V margin, cold re-solve, Beta laws, gauge weights) & This supplement, Section~\ref{sec:review} (review of the draft additions). \\
46 & the baseline study & E = actual max-corner error of the RANSAC-DLT estimate against H\_exact: calibration score of the direct conformal bounds (E, E - R, E / R) and of the conformal scale factors of the covariance and bootstrap baselines (calibration pairs); evaluation of every baseline (evaluation pairs); S through the frozen rules' tau for the certificate rows and the sigma = tau variants; GT corners for the per-coordinate covariance check & calibration (by design), evaluation only & calibration by design for the conformal baselines, as S is for the certificate; the raw covariance and the raw bootstrap use no GT; no selection on results (all variants fixed before the full run; one convention for infinite bootstrap scales fixed after a 5-split code test, disclosed) & This supplement, Section~\ref{sec:ph-baselines} (post hoc). \\
47 & the original-pair study & resized HPatches homographies (estimated, inexact) as the reference of the original pairs: S of calibration pairs (calibration of every rule; lattice ranges from the calibration taus, fixed before any certificate); premise, reference-in-box counts, actual and empirical errors and the Z = S - R decomposition on evaluation pairs; i\_/v\_ label read at test time by the per-type rule of Table 2 row 1 and the per-type chain cells; frozen HPatches-Exact values for comparison & calibration (by design), evaluation only, design choice & every premise rate and reference-in-box count is consistency with the HPatches reference, not truth; the deployable pipeline (no type label, LK window from the RANSAC estimate) certifies 0.0 \% of the pairs to 5 px at the reference split and 0.8 \% over 200 splits & This supplement, Section~\ref{sec:ph-real} (post hoc); the main text's Table 2 caption names the per-type tau of row 1. \\
48 & the ramp re-test & H\_exact of every homography of the three builds of the frozen pipeline (no shake, 1 and 2 degrees) and of the earlier ramp-test set (the object under test of the ramp re-test); H\_exact against the final inliers for the signed-bias check; the drawn shake angles for annotation only & evaluation only & evaluation only: the renderer implements H\_exact to 2.3e-12 px against an exact map on all 1,720 distinct homographies & This supplement, Section~\ref{sec:ph-ramp} (post hoc). \\
49 & the LP warm-start audit & no GT in any LP, basis, exact check or library decision; the cold recomputation of the row-j rebuild's like-for-like table re-runs that rebuild's own evaluation fields (subsample premise against H\_exact, actual error, GT-in-box) & evaluation only & the re-run evaluation fields equal the frozen ones entry for entry; no number changes & This supplement, Section~\ref{sec:ph-numerics} (post hoc). \\
50 & the risk-coverage study & E as the loss of the risk-coverage curves and as the GT-order and zero-error-coverage references; S as the calibration score of the pooled and the per-type rule; S of every sequence for the group-score quantiles of the per-type diagnostic; i\_/v\_ label read at test time by the per-type rule & calibration (by design), evaluation only, design choice & the per-type rule is a diagnostic that reads a label a deployed certifier does not observe; no rule of Table 1 uses it (the original-HPatches rows of Table 2 use a per-type tau, row 12); the GT-order references are not usable rules & This supplement, Sections~\ref{sec:ph-riskcov} and~\ref{sec:ph-pertype} (post hoc). \\
51 & the harder-build study & H\_exact of every build (unchanged): S of the calibration pairs (calibration of every rule, own and clean-calibrated; lattice ranges from the calibration taus, fixed before any certificate); premise, reference-in-box counts and S / Z quantiles on evaluation pairs; the true image-2 map of the distorted and sheared builds for the true-map diagnostic; the clean build's S for the clean-calibrated shift rules; the degradation parameters only to render image 2; i\_/v\_ labels as reporting groups; the original-pair rows against the inexact HPatches reference & calibration (by design), evaluation only & calibration by design; the true-map misses under a clean calibration (2 px barrel build: median 24.3 \% of the issued certificates per split) are evaluation-only diagnostics outside the homography assumption of Theorem 1; no rule, grid or certificate reads the true map or the degradation; the exact arbitration of the clean-build control uses no GT & This supplement, Section~\ref{sec:ph-harder} (post hoc). \\
52 & the learned-matcher study & H\_exact (HPatches-Exact) and the inexact resized HPatches homographies (original pairs): S of the calibration pairs (calibration of every rule, per matcher and variant); premise, reference-in-box and silent counts, Z quantiles and the gross-failure pairs (found through Z) on evaluation pairs; the coordinate-convention test uses no reference (image 1 against its own box-filtered copy); three smoke pairs chosen from frozen SIFT outcomes for code tests only; i\_/v\_ labels as reporting groups & calibration (by design), evaluation only & calibration by design; two native coordinate offsets were set after a three-pair GPU smoke test whose reports showed reference-based diagnostics, by a reference-free rule, and confirmed on all 108 image-1s; on the original pairs every rate is consistency with the HPatches reference & This supplement, Section~\ref{sec:ph-matchers} (post hoc). \\
53 & the full exact verification & no GT in any LP, exact check, rigorous certificate or comparison; the attribution of items to rules (bookkeeping for the per-rule maxima) uses the frozen rules' taus, i.e. S of the calibration pairs against H\_exact or the HPatches reference; the GT-derived evaluation fields of the frozen certificate files are loaded but unused & calibration (by design) & bookkeeping only: no exact check depends on the rule attribution; every lattice item is verified, so there is no selection & This supplement, Section~\ref{sec:ph-exact} (post hoc). \\
54 & the reproduction and timing checks & H\_exact as in the frozen pipeline: synthesis of image 2, the frozen calibration scores S behind the timed pairs' tau at the reference split, and the evaluation fields of the reproduced certificates and MZ certificates & benchmark construction, calibration (by design), evaluation only & reproduction only: every compared value is bit-identical to the frozen files on both node types; no certificate value, decision or tau depends on H\_exact beyond the frozen calibration & This supplement, Section~\ref{sec:ph-cost} (post hoc). \\
55 & the reference-refinement study & the inexact resized HPatches homographies of the original pairs: calibration score and evaluation reference of the control rows and of the twin rows on the same pairs (pair sets from the image-based selection only, never from S, R, tau or a certificate); initialisation of the photometric alignment (the converged alignment is the result); fallback reference of the 9 pairs where neither image-based estimate is usable (all-pair refined rows and both hold-out variants); comparisons in the cycle audit and the reference-difference table (evaluation only); the refined reference plays the role of H\_exact in the re-calibration (S of the calibration pairs fixes tau; premise, violation and silent counts, actual errors and AUCs are evaluation only); HPatches-Exact values of the learned-matcher study quoted for context; i\_/v\_ labels as reporting groups; two smoke sequences chosen from the original-pair study's Z for code tests only & calibration (by design), evaluation only & calibration by design against an image-based reference; the selection reads only the images, the HPatches homography as initialisation and the RoMa / LK correspondences, never the evaluated inlier sets, S, R, tau or a certificate; an interleaved hold-out moves the reference toward the scored inliers by a median of 0.013-0.014 px on the agreeing pairs (q90 0.06-0.07 px), against a reference effect of 0.76-0.92 px in the 95th percentile of Z; every rate measures consistency with an estimated reference & This supplement, Section~\ref{sec:ph-reref} (post hoc). \\
56 & the calibration-board study & the tag-based board homographies of the calibration-board frames (EuRoC MAV and TUM-VI calibration recordings) play the role of H\_exact: S of the calibration pairs fixes tau; premise, violation and silent counts, actual errors, the RANSAC-DLT baseline and the circularity statistic are evaluation only; the frame rule, the sequence rule (displacements through the tag homographies), the reference-quality gate (bootstrap SD of the pair reference), its jackknife variant and the decoded-tag variant read tag-derived quantities only; the board mask of image 1 (tag detections and the frame's board homography) keeps image-1 keypoints on the board, and the board crop (from the same) defines image 1 and the certificate points; the corner order of the printed tags was fixed by comparing the fit residuals of four orders; guided decoding predicts missed tags through the homography of verified tags (an accepted tag reads back its own code); the re-estimated EuRoC intrinsics use tag detections of frames outside every sequence; data-set, recording and timestamp labels only for split stratification, held-out recordings, grouped units and reporting & calibration (by design), evaluation only, selection, leaked into a certificate & calibration by design against a tag-based reference (bootstrap SD of the gated pair references 0.082 px at the crop corners, median; a tag-free ECC registration agrees to 0.155 px); the gate keeps 112 of the 730 pairs and prefers smaller viewpoint changes (median displacement 103 vs 133 px); the board mask and crop tell the pipeline where the plane is, which a deployed system would take from a plane segmentation (no run without them); neither uses the mapping between the two frames; the interleaved fold check moves S by a median of +0.014 px; every rate measures consistency with a tag-based estimate & Main text Sec. 7.3 and Sec. 8 (fitted references; the board region); this supplement, Section~\ref{sec:ph-board} (post hoc). \\
57 & the null-space zonotope study & H\_exact: the premise of every pair at the lattice tau on all inliers and the reference-corner check of every NMZ and CMZ box; tau from the frozen rules of the reference split (S of its calibration pairs) & calibration (by design), evaluation only & 0 violations under a true premise in every basis (495 premise-true pairs at the main rule's tau, 479 at the per-pair rule's) & This supplement, Remark 1.4. \\
58 & the matrix-zonotope and covariance study & H\_exact: the match errors behind the first-order error of the all-inlier DLT estimate and its spread under random signs, the corner errors behind the wrong-box counts of the covariance box with each distinct match counted once, and the corner errors on the calibration sequences of the reference split for the conformal scale factor of the covariance bound; tau from the frozen main rule of that split (S of its calibration pairs) & calibration (by design), evaluation only & the conformal scale factor of the reference split equals the baseline study's value bit for bit; the exact boxes are those of the frozen pipeline, and no certificate input changes & This supplement, Remark~1.4, Section~\ref{sec:ph-baselines} and Table~\ref{tab:ph-cost} (post hoc). \\
59 & the calibration-size study & S of the calibration pairs of each nested calibration subset fits q of the main rule, as in Table 1; S, the reference corners and the actual errors of the evaluation pairs: evaluation only (the frozen fields of the frozen pipeline) & calibration (by design), evaluation only & the subsets follow the split's permutation and no score; with all 36 calibration sequences the study reproduces the frozen values behind Table 1 bit for bit; 0 violations under a true premise at every size & This supplement, Section~\ref{sec:ph-calsize} (post hoc). \\
\bottomrule
\end{longtable}}

\end{landscape}

\subsection*{Findings of the audit}
\begin{enumerate}
\item \textbf{Nothing derived from the GT enters a certificate of Table~1 rows a--j, Table~2 bottom rows, Fig.~1 or Fig.~2, or a
 rigorous certificate of Section~\ref{sec:rigour}.} This
 rests on the oracle records of the frozen pipeline, of the exact verification (the rigorous certificates use only
 certifier-side data), of the row-j rebuild (row 44), and on the code reading of the verifiers. The GT enters the calibration only through
 the calibration pairs' scores (row 4), as split-conformal calibration requires.
\item \textbf{Leaks into certificates.} The GT-derived validity masks of the first HPatches-Exact build entered the certificates of
 that build (row 2); their effect on the exact certificates is negligible (certificate ratio 1.000 [0.996, 1.008] between the two
 builds). No certificate of the main text inherits them: Table~1 rows a--i come from the deployable pipeline, and row j was rebuilt on
 its cache (rows 41, 44). In this supplement the numbers of the first build are labelled as such (VC11). The DAVIS in-sample
 $\varepsilon$ (row 22) affects only the pose material of this supplement. The same role marks rows 15 and 16 (tubes of the EuRoC
 sensor study, which are not in the paper), row 26 (the masks of row 2 inside the first-build rows of the calibration study) and
 row 56 (the board mask and the board crop of the calibration-board study, item 6 below).
\item \textbf{Disclosures.} The main text states the order of decisions behind the main rule (row 27, Sec.~7.2) and the GT-based frame
 and pair selection behind the EuRoC calibration number (rows 18--19, Sec.~8). For three items the main text states the fact and this
 supplement adds a detail. The main text
 injects the violations of the stress tests ``into three groups of pairs whose clean premise holds'' (row 31, Sec.~6), and the
 stress-test subsection of this supplement (Section~\ref{sec:stress-main}) adds that these pairs were selected with ground truth. The
 per-type $\tau$ of Table~2's original-HPatches rows uses the dataset's i\_/v\_ label at test time (row 12); Sec.~7.3 of the main
 text says ``$\tau$ per type'' and the note of its Table~2 says ``Per-type $\tau$ (i\_ / v\_)''. The main text gives the inflation factor $\kappa_g$ of the stress tests as the MZ's width (row 35,
 Sec.~6), and Section~\ref{sec:stress-main} and VC18 add that it is matched in-sample on the evaluated pairs. The transient motion
 prior (row 34) is discussed only in this supplement, where its by-construction premise is stated.
\item \textbf{Counts that hold by construction} (rows 32--33): the zero failures of the hull with one premise intact; stated as such in the
 caption of Table~\ref{tab:robust-supp} and in VC16.
\item \textbf{Post-freeze tasks} (row 44): the row-j rebuild and the independent re-runs of the final verification round use the GT for
 evaluation fields only. The computations made for this supplement (the corner-depth check of gap G2, the Beta laws and the post-hoc
 checks of the review of the draft additions, Section~\ref{sec:review}) use the GT only as listed in row 45: the simulated true
 homographies of the sensor experiments, whose corner depths the review of DA9 checked (evaluation only; the corner-depth check of
 gap G2 uses no GT), and the calibrated threshold of the reference split as one test tolerance (calibration by design).
\item \textbf{Post-hoc studies} (rows 46--56 and 59, Section~\ref{sec:posthoc}): the GT is the calibration score where conformal
 calibration requires it (the conformal baselines, the rules on the original pairs, the type-wise diagnostic, the harder builds, the
 learned matchers and the smaller calibration sets of row 59) and is otherwise used for evaluation; on the original pairs every rate is measured against the inexact HPatches
 references; the type-wise rule and the per-type cells read the i\_/v\_ label at test time and are diagnostics, not rules of the paper.
 The harder-build study evaluates its distorted and sheared builds against their true image-2 maps (evaluation only); the
 learned-matcher study fixed two coordinate offsets with a test that uses no reference; the full exact verification and the
 reproduction and timing checks use no GT beyond the frozen calibration. The reference-refinement study initialises its photometric
 estimate from the HPatches homography, uses the HPatches reference as the fallback of 9 pairs, as the reference of its control and
 twin rows and in comparisons; its refined references are image-based estimates, and the HPatches-Exact values it quotes are context.
 The calibration-board study (row 56) derives its references from the tags of the board: they set $\tau$ through the calibration
 pairs' scores and evaluate the rest; the reference-quality gate, the frame and sequence rules and the decoded-tag variant read only
 tag-derived quantities, and the gate selects pairs with smaller viewpoint changes. Tag-derived information also enters the certificate
 inputs: the board mask restricts the image-1 keypoints and the board crop fixes the certificate points (where the plane is, which a
 deployed system would take from a plane segmentation); neither uses the mapping between the two frames.
\item \textbf{The comparison of Remark~1.4} (row 57) uses the GT for the premise of each pair and for the reference-corner check of
 its boxes (evaluation only); its tolerances are those of the frozen rules at the reference split.
\item \textbf{The later study of the matrix-zonotope certificate and the covariance baseline} (row 58; one ratio in Remark~1.4, the
 counts with distinct matches, the slope and the factors in Section~\ref{sec:ph-baselines}, one row of Table~\ref{tab:ph-cost}) uses
 the GT for the match errors and the corner errors behind its counts and its slope (evaluation only) and, on the calibration
 sequences of the reference split, for the conformal scale factor of the covariance bound (calibration by design). Its certificate
 inputs are those of the frozen pipeline.
\end{enumerate}

\subsection*{Related selection items that do not use GT}
\begin{itemize}
\item The reference split (Table~2, Fig.~1 and the exact verification) was fixed in the original-HPatches study; for the held-out
 premise rate of that study's pooled rule it lies at the 99.5th percentile of 200 splits. On HPatches-Exact it is mildly favourable for the main rule's certified ratio (cr@5 0.928
 on the reference split, Table~2, against a median of 0.897 over 200 splits; premise 0.919 / 0.965 against 0.925 / 0.982). Table~2's caption
 names the split. Table~1 reports medians over the 200 splits and does not depend on it.
\item After the pre-registered rule missed the all-pairs criterion on the first HPatches-Exact build, that study named a per-type rule
 and a sequence-conformal rule as alternatives and a fallback certifier, which it labelled post hoc. The paper uses none of
 these three; its main rule was fixed as row 27 states.
\item The pose study uses fixed $\tau\in\{1,2\}$\,px on EuRoC (not calibrated: no exact reference); the two-level study selected its 48
 pairs by processing order (time), not by outcome.
\end{itemize}

\section{Results cited from prior work}\label{app:credits}

Keys refer to the bibliography of this supplement; every cited entry was checked against the publisher's or the preprint server's
record. ``Credit'' says how much of the cited result the paper relies on (high, medium, low); \emph{lineage} marks the work that a
construction descends from and \emph{backbone} the standard method behind a proof.

{\small
\begin{longtable}{@{}p{0.16\textwidth}p{0.42\textwidth}p{0.35\textwidth}@{}}
\toprule
Where used & Cited result & Keys; credit \\ \midrule \endhead
Thm 1(a), Remark 1.2 & sublevel sets of the maximal reprojection error are convex; homography estimation is quasiconvex; with $\ell_1$ residuals and fixed depth sign the constraints are linear (the $\ell_\infty$ box used here is analogous)
 & \cite{kahl2008multiple,ke2007quasiconvex} (convexity), \cite{ke2007quasiconvex} (linear constraints, $\ell_1$, Sec.~3.5.1), \cite{hartley2004linf} (origin of $L_\infty$ reconstruction); medium \\
Thm 1, Prop.~1 & polytopic feasible parameter sets of linear models; LP uncertainty intervals; central estimates
 & \cite{milanese1982estimation,walter1990estimation,milanese1991optimal}; ellipsoidal bounding \cite{fogel1982value}; medium \\
Prop.~1 & linear-fractional programs reduce to LPs (Charnes--Cooper) & \cite{charnes1962programming} \\
Prop.~1(iii) & four point correspondences in general position determine a unique homography & \cite{hartley2004multiple} \\
Thm 1(c) & constrained matrix zonotopes from noisy data; matrix zonotopes (term and definition); data-driven reachability with matrix zonotopes; constrained zonotopes
 & \cite{alanwar2023data,althoff2010reachability,althoff2011analyzing,alanwar2021data,scott2016constrained}; lineage \\
Thm 1(d), Thm 2 & nullity formula, NMZ, Cai--Zhang bounds for MZ and CMZ in data-driven reachability
 & \cite{xie2026perturbation}; low \\
Thm 2 & Weyl's inequality; Cai--Zhang singular-subspace perturbation bound
 & \cite{weyl1912asymptotische,cai2018rate} \\
Prop.~T(T)(a) & tangent counterpart of Wedin's $\sin\Theta$ theorem (the proof uses Weyl's inequality) & \cite{wedin1972perturbation,weyl1912asymptotische} \\
Thm 5 & four decompositions of an essential matrix; twisted pair; chirality & \cite{hartley2004multiple} \\
Thm 3(a),(b) & split (inductive) conformal prediction; rank argument; locally weighted / normalised scores
 & \cite{vovk2022algorithmic,papadopoulos2002inductive,lei2018distribution,angelopoulos2023gentle}; backbone \\
Thm 3, C2 & per-instance maximum score with joint coverage of all keypoints; set of poses consistent with calibrated regions; worst-case error of a central estimate
 & \cite{yang2023purse} (all three), \cite{wang2025deterministic} (the maximum score); high \\
Thm 3(c) & conformal prediction for grouped / hierarchical data; new-group guarantees; R9gsub is the subsampling rule of \cite{dunn2023distribution} (Sec.~3.3, Thm.~5) applied to the anchored score
 & \cite{dunn2023distribution,lee2023hierarchical}; high \\
Prop.~C2(b), Cor.~C2$'$ & training-conditional (PAC) validity & \cite{vovk2012conditional} \\
Thm 3 limits & what fails beyond exchangeability & \cite{barber2023beyond} \\
Prop.~2 & undetectable faults and protection levels in integrity monitoring
 & \cite{bruvik2026protection} (Sec.~III-B2 and IV-A); medium \\
Prop.~7 & robust (k-of-N) membership sets; McCormick envelopes & \cite{lahanier1987omne}; \cite{mccormick1976computability} \\
V1--V6 & weak LP duality and Farkas' lemma & classical, textbook material \\
Prop.~G & Duhamel's formula; rotation readout & classical; the readout identity is derived in this work \\
\bottomrule
\end{longtable}}

\textbf{Not prior work} (proven in this work, with the verifier credits of Section~\ref{sec:corrections}): the identification of the
bounded-error set with the positively oriented null vectors of the CMZ, with nullity 8 (Thm~1(c),(d)); the boundedness and closure
properties of the gauge slice (Thm~1(b)(iv),(v)); the exact corner certificate, minimax midpoint and refutation semantics (Prop.~1);
Lemma~M; Remark~R; the closed-form MZ certificate with the condition-number-free third-order bound (Thm~2, Cor.~2.1, 2.5); Lemma~V;
the residual-anchored score and the group-maximum rule R9gmax (Thm~3 is an application of standard split-conformal and
group-exchangeability arguments, R9gsub is the subsampling rule of \cite{dunn2023distribution}, and Lemma~S is elementary); Props.~2, $1'$, W, G; Theorem~4; Theorem~5 with Lemmas~C, D, F; Lemma~A,
Prop.~K, Lemma~$F'$, Algorithm~R, Prop.~E; Props.~V1--V6.

\section{HPatches-Exact and the calibration study}\label{app:data}

This appendix gives the construction of HPatches-Exact with its seeds and scripts (Section~7.1 of the main text), the calibration
study that Section~8 of the main text quotes, and every calibration rule on the 200 splits and on the 1{,}000 fresh splits of
Section~7.1 of the main text.

\subsection{HPatches-Exact: construction, seeds and scripts}\label{app:hpx}
\textbf{Pairs.} HPatches-Exact uses the 108 sequences of the LoFTR protocol~\cite{sun2021loftr}, which are the 116 sequences of the
HPatches release~\cite{balntas2017hpatches} without i\_contruction, i\_crownnight, i\_dc, i\_pencils, i\_whitebuilding, v\_artisans,
v\_astronautis and v\_talent (52 illumination sequences i\_ and 56 viewpoint sequences v\_), and the five pairs $(1,k)$, $k=2,\dots,6$,
of each sequence: 540 pairs. Pixel centres lie at integer coordinates; $x$ is the column and $y$ the row.

\textbf{Image 1} is the real image~1 of the sequence, converted to grey levels in $[0,1]$ and resized with bilinear interpolation and
anti-aliasing so that its shorter side is 480\,px. With $z_x$ and $z_y$ the ratios of the new to the old width and height, the resize
maps pixel coordinates exactly by
\[
S=\begin{bmatrix}z_x&0&(z_x-1)/2\\0&z_y&(z_y-1)/2\\0&0&1\end{bmatrix}.
\]

\textbf{Image 2} is rendered from the resized image~1, $I_1$, through an exact homography $H$, the reference of the pair:
\[
I_2(x)=\phi\bigl(\tilde I_1(x)\bigr)+n(x),\qquad \tilde I_1(x)=I_1\bigl(\pi(H^{-1}\xt)\bigr),
\]
so the true position in image~2 of an image-1 point $x_1$ is $\pi(H\xt_1)$.
\begin{itemize}
\item \emph{Viewpoint pairs.} $H=S_kH_{1k}S_1^{-1}$ is the HPatches homography of the pair carried to the resized images, image~2
 has the size of the resized real image~$k$, and $\phi(v)=\min\{1,\,g\,v^{\gamma}\}$ after clipping $v$ to $[0,1]$, with a gain $g$
 uniform in $[0.85,1.15]$ and $\gamma$ log-uniform in $[0.85,1/0.85]$.
\item \emph{Illumination pairs.} Image~2 has the size of image~1, and
 \[
 H=T(c+t)\begin{bmatrix}sR_\varphi&0\\p^\top&1\end{bmatrix}T(-c)
 \]
 is a small homography about the image centre $c$, where $T(\cdot)$ is a translation, $R_\varphi$ a rotation of the image plane, $t$
 is uniform in $[-3,3]^2$\,px, $\varphi$ in $[-1^\circ,1^\circ]$, $s$ in $[0.98,1.02]$ and $p$ in
 $[-2\times10^{-5},2\times10^{-5}]^2$\,px$^{-1}$. The illumination change is that of the real pair: with $G_{20}$ a Gaussian low-pass
 filter of standard deviation 20\,px and $J_k$ the real image~$k$, resized to the size of image~1, the ratio field
 $r=G_{20}(J_k)/\max\{G_{20}(I_1),0.02\}$, clipped to $[1/8,8]$, moves with the scene, $\tilde r(x)=r\bigl(\pi(H^{-1}\xt)\bigr)$ with
 bilinear interpolation, and $\phi(v)=\bigl(\tilde r(x)\,v\bigr)^{\gamma}$ after clipping $\tilde r(x)\,v$ to $[0,1]$, with $\gamma$
 log-uniform in $[0.85,1/0.85]$.
\item \emph{Camera shake.} A shaken build replaces $H$ by $KR(\omega)K^{-1}H$, where $K$ has the focal length $w$ and the principal
 point $((w-1)/2,(h-1)/2)$ of the $w\times h$ image~2, $R(\omega)$ is the rotation with rotation vector $\omega$, and $\omega$ is
 uniform in $[-\bar\theta,\bar\theta]^3$. Builds of all 540 pairs exist for $\bar\theta=1^\circ$ and $2^\circ$, and Table~1 row~i of
 the main text uses $2^\circ$.
\end{itemize}
All builds render image~2 in this way, with the seeds given below.

\textbf{Rendering.} $\tilde I_1$ is the cubic B-spline interpolant of $I_1$ at the source position $\pi(H^{-1}\xt)$ of every pixel.
Where image~2 shrinks image~1, a Gaussian blur prevents aliasing: its standard deviation is $\min\{6,\max\{0,(m-1)/2\}\}$ image-1
pixels, where $m$ is the largest singular value of the Jacobian of $x\mapsto\pi(H^{-1}\xt)$, and it is interpolated linearly between
nine blurred copies of $I_1$ (standard deviations 0 to 6\,px). Pixels whose source lies outside image~1 receive the mean of
$\phi(\tilde I_1)$ over the pixels whose source lies inside. Then Gaussian noise $n$ of standard deviation $1/255$ is added, and the
image is clipped to $[0,1]$ and quantised to 8 bits.

\textbf{Exactness.} Cubic B-splines reproduce linear functions and a Gaussian blur leaves them unchanged, so rendering the ramps $ax+c$
and $ay+c$ must return $ax_s+c$ and $ay_s+c$, where $(x_s,y_s)$ is the source position of the pixel. The ramp test computes
$(x_s,y_s)$ independently, by solving $H\tilde s=\xt$ at every pixel, and reports, away from the image borders, the difference between
the source coordinate that the rendered value implies and $(x_s,y_s)$. Over 840 homographies, the 540 without shake and 300 shaken ones
of the first HPatches-Exact build (50 i\_ and 50 v\_ pairs, drawn once with seed 1111, at $\bar\theta=0.5^\circ$, $1^\circ$ and
$2^\circ$), the largest difference is $1.03\times10^{-11}$\,px, the value of Section~7.1 of the main text.
Section~\ref{sec:ph-ramp} repeats the test on the three builds of the frozen pipeline (without shake and with $1^\circ$ and
$2^\circ$ of shake) and against an exact backward map.

\textbf{Seeds.} Every random draw uses NumPy's \texttt{default\_rng}. The photometric parameters and the illumination homography of a
pair come from one generator, which depends only on the sequence and $k$, so a shaken build keeps the photometric change of the build
without shake; the shake rotation and the noise come from two further generators, which depend on the sequence, $k$ and
$\bar\theta$. Each of these seeds is the CRC-32 checksum, modulo $2^{31}$, of a fixed string that names the pair and the draw. The pipeline seeds in the same way its RANSAC before refinement, the
random subset of at most 1{,}000 inliers that LK refines, its RANSAC after refinement and the subsample of at most 400 inliers of
Table~1 row~j. The splits use \texttt{default\_rng} with the seeds 1000 to 1199 (the 200 splits), 10000 to 10999 (the 1{,}000 fresh
splits) and 7007 (the reference split): the $n$ sequences of each type, sorted by name, are permuted with the split's generator
(i\_ before v\_), and the permutation's leading $\mathrm{round}(n/3)$ sequences calibrate, 17 i\_ and 19 v\_ sequences. R9gsub draws the
pair of each calibration sequence, among its pairs with $N\ge8$ and in the order of the sequence names, with
\texttt{default\_rng([31337, seed])}. The scripts give the strings and the order of the draws.\src{}

\textbf{Scripts.} The code archive of the supplementary material contains the scripts of the construction (reading, grey conversion
and resizing of the HPatches images, the two photometric models, the shake, the renderer and the seeds), the build of all pairs with
the pipeline of Section~7.1 of the main text, the calibration rules of Table~1, the linear programs of the exact certificate with
the scripts that compute rows a to i of Table~1 from them, the functions of the closed-form MZ certificate with the subsample of
row~j, and the ramp test. They rebuild every pair from the public HPatches release. Run in a clean copy of the archive, they
reproduced bit for bit every stored value, the recorded run times excepted, of the pair files of the three builds and of the first
build, of the record of the ramp test, of the scores $N$, $S$ and $R$ of every pair, of every exact certificate on the lattice of
tolerances (about five million LPs) and of the results file of the table script. Called on the rebuilt pairs, the functions of the
MZ certificate reproduced the stored centres and radii of the 510 pairs with $N\ge8$; no script of the archive evaluates row~j on
the splits. The results file holds the certificates before the $+3\times10^{-6}$\,px inflation. Its printed digits equal those of
rows a to i of Table~1 and of every compared cell of Tables~\ref{tab:full-orig} and~\ref{tab:full-fresh} but one: the mean
certificate of the main rule on the $2^\circ$ build is 1.58\,px before the inflation and 1.59\,px in Table~\ref{tab:full-orig}. The
script does not compute the $\tilde\tau$ column of Table~\ref{tab:full-fresh}, which the evaluation behind the
two tables (with the inflation) computes, so that column was not compared.\src{}
{\sloppy\status{}{construction; the reference of every pair is exact by
construction}{ramp test over 840 homographies, $1.03\times10^{-11}$\,px; repeated on the three builds of the frozen pipeline
(Section~\ref{sec:ph-ramp})}}

\subsection{The calibration study quoted in the main text}\label{app:calstudy}
The calibration study compared rules for $\tau$ on several data sets before the experiments of the main text. Section~8 of the main
text quotes two of its transfer tests. Both use the pair-level rule R8 at $\alpha=0.1$ (Theorem~3(a)): $\tau$ is the $k$-th smallest
score $S$ of the $n$ calibration pairs, $k=\lceil(n+1)(1-\alpha)\rceil$, and the premise of a new pair is $S\le\tau$. Both tests
change the data between calibration and evaluation, which assumption (A1) of Theorem~3 excludes, so their premise rates measure the
effect of the change. Each of the two tests measures $S$ against the reference described below (Appendix~\ref{app:oracle}, row~25,
lists the references of the whole study).

\textbf{A new EuRoC sequence (0.750).} Calibration uses the sequence V1\_02\_medium of EuRoC MAV~\cite{burri2016euroc} and evaluation
the sequence V1\_01\_easy. Each sequence gives 180 pairs of consecutive frames of the left camera, from 30 runs of seven frames spread
over the airborne part of the flight, which the ground-truth height determines. SIFT features (upsampling~1) are matched between the
two frames (mutual nearest neighbours, ratio test 0.8). A feature with a stereo match in the right camera carries an inverse-depth
interval, from its disparity and a disparity error bound calibrated on the epipolar residuals of a sequence. A six-degree-of-freedom
RANSAC at 1\,px on these features selects the inliers, with the distance of a match to the image of its depth interval as residual. A
pair is kept if it has at least 30 inliers and its RANSAC rotation lies within $1^\circ$ per axis of the gyroscope increment, which is
integrated with the ground-truth estimate of the gyroscope bias. Both selections use ground truth (Appendix~\ref{app:oracle}, rows 18
and 19), and in this test the acceptance rule keeps all 180 pairs of each sequence. The scene is not planar, so $S$ is measured against a
motion: it is the largest $\ell_\infty$ distance of an inlier to the image of its depth interval under the reference motion, whose
rotation is integrated from the gyroscope with the ground-truth bias estimate and whose translation comes from the ground truth. The
180 calibration pairs, with the disparity bound of V1\_02\_medium, give $k=163$ of $n=180$ and $\tau=1.54$\,px. The 180 evaluation
pairs use the disparity bound of V1\_02\_medium as well, also in their RANSAC, and the premise holds for 0.750 of them.

\textbf{From synthetic pairs to the original HPatches pairs (0.066).} Calibration uses 200 synthetic pairs with exact references:
11 images of the scikit-image data module, each warped by random camera rotations ($H=KRK^{-1}$ with the focal length equal to the
image width and the rotation vector uniform in a box of half-width $0.1^\circ$, $0.25^\circ$, $0.5^\circ$, $1^\circ$ or $2^\circ$ per
axis, cubic interpolation and Gaussian noise of standard deviation $1/255$), matched with SIFT (mutual nearest neighbours, ratio test
0.8) and filtered by a RANSAC of the rotation at 1\,px. Every pair has $N\ge8$. With $S$ measured against the exact rotation, R8 gives
$k=181$ of $n=200$ and $\tau=0.96$\,px. Evaluation uses the 517 original HPatches pairs with $N\ge8$ (resized to a short side of
480\,px, SIFT at upsampling~2, mutual nearest neighbours with ratio test 0.8, 4-point RANSAC at 1\,px) and measures $S$ against the
resized HPatches homographies: the premise holds for 0.066 of them. These homographies are estimates
(Section~\ref{sec:ph-reref}), so this rate also contains their error.
{\sloppy\status{}{measured, oracle-assisted}{the cells of the study's two transfer tables, which
hold the two rates quoted here, were re-derived from the frozen result files (128 cells, 0 differences)}}

\subsection{Every calibration rule on the 200 splits and on the 1{,}000 fresh splits}\label{app:fulltables}
Section~7.1 of the main text evaluates on 200 sequence-level splits and repeats the evaluation on 1{,}000 fresh splits, which
partition the same 108 sequences anew. Table~\ref{tab:full-orig} gives every calibration rule on the 200 splits, for the three inlier
sets and the two camera-shake builds, and Table~\ref{tab:full-fresh} gives the same on the fresh splits. The fresh splits confirm
Table~1 of the main text. Under the main rule the premise holds for 0.928 [0.897] of all pairs and for 0.982 [0.954] of the pairs with
$N\ge8$ (median [5th percentile] over the splits), 0.897 of all pairs are certified within 5\,px, and the median certificate is
0.73\,px. Under the pre-registered per-pair rule the premise holds for 0.886 of all pairs, 0.938 of the pairs with $N\ge8$ and 0.950
of the issued certificates, and 0.808 of all pairs are certified within 5\,px. Theorem~3 gives the pair-level rules R8 and R9 no
guarantee under sequence-level splits, and their distance to the nominal level differs between the two sets of splits: at
$\alpha=0.1$ the median premise rate over the pairs with $N\ge8$ is 0.892 for R8 and 0.899 for R9 on the 200 splits and 0.901 and
0.907 on the fresh splits. Section~5 of the main text reports the shortfall of these rules as means over the 200 splits.
The main rule is sequence-level, and its premise rate over all pairs agrees on the two sets of splits (0.925 [0.897] in Table~1 of the
main text, 0.928 [0.897] here).
{\sloppy\status{}{measured}{both tables
come from the results file of Table~1 of the main text; rows b to i of Table~1 equal the corresponding rows of
Table~\ref{tab:full-orig} in every shared column}}

\begin{table}[p]\centering\footnotesize\renewcommand{\thetable}{S5}\renewcommand{\theHtable}{S5}
\caption{\textbf{Every calibration rule on the 200 splits of Table~1.} Median [5th percentile] over the splits. The columns are those
of Table~1 of the main text (AUC@$t$ is its area column), with the certified ratio also at 1 and 2\,px, the mean certificate, the area
at 3\,px and SF, the number of silent failures (certificate issued, premise false, a reference corner outside the box) summed over
the splits. Variants: ref1, raw1 and raw3 are the inlier sets of Section~7.1 of the main text, and $1^\circ$ and $2^\circ$ are the
camera-shake builds, calibrated on their own calibration sequences and evaluated under five of the twelve rules. $\tilde\tau$ is the median over the splits of the per-split median
calibrated $\tau$ of the evaluation pairs with $N\ge8$. Guarantees: R8 and R9 assume exchangeable pairs (Theorem~3(a) and~(b)),
R8gmax and R9gmax cover every pair with $N\ge8$ of a new sequence (Theorem~3(c1)), R9gsub covers a random one (Theorem~3(c2)), and the
pooled and the per-pair rule have none. The certificates carry the $+3\times10^{-6}$\,px inflation of the main text. $^{\star}$The
main rule, in every variant.}\label{tab:full-orig}
\scriptsize\setlength{\tabcolsep}{2.4pt}
\resizebox{\linewidth}{!}{\begin{tabular}{@{}llcccccccccccc@{}}
\toprule
Var. & Rule & $\tilde\tau$ & Premise all & $N{\ge}8$ & issued & Abst.\,\% & cr@1\,/\,2\,/\,3 & cr@5 & cr@10 & Med.\ cert & Mean cert & AUC@3\,/\,5\,/\,10 & SF \\
\midrule
ref1 & pooled q99.5+0.1 & 0.241 & 0.810\,[0.755] & 0.858 & 0.925 & 12.2 & 0.481\,/\,0.689\,/\,0.758 & 0.808\,[0.775] & 0.839 & 0.92\,[0.80] & 4.32 & 0.541\,/\,0.652\,/\,0.751 & 564 \\
ref1 & per-pair q90+0.1 & 0.375 & 0.881\,[0.831] & 0.932 & 0.946 & 6.9 & 0.242\,/\,0.625\,/\,0.725 & 0.811\,[0.780] & 0.872 & 1.44\,[1.20] & 7.35 & 0.438\,/\,0.592\,/\,0.733 & 796 \\
ref1 & R8, $\alpha$=0.1 & 0.298 & 0.842\,[0.772] & 0.892 & 0.937 & 9.4 & 0.388\,/\,0.664\,/\,0.744 & 0.810\,[0.775] & 0.856 & 1.12\,[0.86] & 5.24 & 0.507\,/\,0.629\,/\,0.745 & 792 \\
ref1 & R8, $\alpha$=0.05 & 0.429 & 0.897\,[0.830] & 0.948 & 0.956 & 6.4 & 0.179\,/\,0.589\,/\,0.707 & 0.804\,[0.767] & 0.869 & 1.63\,[1.20] & 8.20 & 0.398\,/\,0.569\,/\,0.723 & 707 \\
ref1 & R8gmax, $\alpha$=0.1 & 0.611 & 0.925\,[0.875] & 0.982 & 0.982 & 5.8 & 0.019\,/\,0.388\,/\,0.618 & 0.756\,[0.700] & 0.853 & 2.30\,[1.54] & 12.68 & 0.260\,/\,0.461\,/\,0.663 & 125 \\
ref1 & R8gmax, $\alpha$=0.05 & 0.779 & 0.939\,[0.919] & 0.994 & 0.994 & 5.8 & 0.000\,/\,0.212\,/\,0.460 & 0.692\,[0.600] & 0.819 & 3.04\,[2.40] & 13.71 & 0.144\,/\,0.362\,/\,0.598 & 1 \\
ref1 & R9, $\alpha$=0.1 & 0.121 & 0.850\,[0.794] & 0.899 & 0.899 & 5.6 & 0.728\,/\,0.858\,/\,0.892 & 0.919\,[0.900] & 0.936 & 0.51\,[0.46] & 1.37 & 0.730\,/\,0.811\,/\,0.874 & 370 \\
ref1 & R9, $\alpha$=0.05 & 0.139 & 0.900\,[0.861] & 0.953 & 0.953 & 5.6 & 0.675\,/\,0.840\,/\,0.875 & 0.911\,[0.894] & 0.933 & 0.60\,[0.54] & 1.72 & 0.693\,/\,0.783\,/\,0.860 & 153 \\
ref1 & R9gsub, $\alpha$=0.1 & 0.126 & 0.872\,[0.786] & 0.922 & 0.922 & 5.6 & 0.711\,/\,0.850\,/\,0.886 & 0.917\,[0.897] & 0.933 & 0.54\,[0.45] & 1.47 & 0.716\,/\,0.799\,/\,0.867 & 288 \\
ref1 & R9gsub, $\alpha$=0.05 & 0.172 & 0.925\,[0.867] & 0.982 & 0.982 & 5.6 & 0.611\,/\,0.811\,/\,0.861 & 0.897\,[0.855] & 0.922 & 0.73\,[0.53] & 2.34 & 0.647\,/\,0.752\,/\,0.842 & 120 \\
ref1 & R9gmax, $\alpha$=0.1$^{\star}$ & 0.172 & 0.925\,[0.897] & 0.982 & 0.982 & 5.6 & 0.611\,/\,0.811\,/\,0.861 & 0.897\,[0.875] & 0.925 & 0.73\,[0.66] & 2.27 & 0.647\,/\,0.752\,/\,0.842 & 125 \\
ref1 & R9gmax, $\alpha$=0.05 & 0.293 & 0.939\,[0.917] & 0.997 & 0.997 & 5.6 & 0.372\,/\,0.694\,/\,0.800 & 0.872\,[0.842] & 0.911 & 1.16\,[0.73] & 3.53 & 0.512\,/\,0.662\,/\,0.792 & 41 \\
\midrule
raw1 & pooled q99.5+0.1 & 1.095 & 0.758\,[0.722] & 0.786 & 0.785 & 3.3 & 0.000\,/\,0.244\,/\,0.508 & 0.728\,[0.694] & 0.853 & 2.89\,[2.70] & 34.45 & 0.158\,/\,0.379\,/\,0.616 & 3566 \\
raw1 & per-pair q90+0.1 & 1.419 & 0.886\,[0.853] & 0.916 & 0.918 & 3.6 & 0.000\,/\,0.022\,/\,0.253 & 0.569\,[0.447] & 0.803 & 4.36\,[3.91] & 19.88 & 0.026\,/\,0.203\,/\,0.495 & 1222 \\
raw1 & R8, $\alpha$=0.1 & 1.365 & 0.875\,[0.830] & 0.906 & 0.907 & 3.6 & 0.000\,/\,0.033\,/\,0.290 & 0.603\,[0.453] & 0.814 & 4.16\,[3.56] & 18.36 & 0.035\,/\,0.226\,/\,0.516 & 1586 \\
raw1 & R8, $\alpha$=0.05 & 2.010 & 0.928\,[0.892] & 0.957 & 0.957 & 3.6 & 0.000\,/\,0.000\,/\,0.017 & 0.303\,[0.131] & 0.679 & 6.88\,[5.04] & 18.12 & 0.000\,/\,0.039\,/\,0.314 & 485 \\
raw1 & R8gmax, $\alpha$=0.1 & 2.583 & 0.953\,[0.928] & 0.980 & 0.980 & 3.7 & 0.000\,/\,0.000\,/\,0.000 & 0.111\,[0.008] & 0.536 & 9.09\,[7.80] & 21.39 & 0.000\,/\,0.003\,/\,0.193 & 255 \\
raw1 & R8gmax, $\alpha$=0.05 & 5.843 & 0.964\,[0.944] & 0.997 & 0.994 & 4.7 & 0.000\,/\,0.000\,/\,0.000 & 0.000\,[0.000] & 0.031 & 12.50\,[8.90] & 40.93 & 0.000\,/\,0.000\,/\,0.000 & 100 \\
raw1 & R9, $\alpha$=0.1 & 1.350 & 0.878\,[0.822] & 0.905 & 0.905 & 3.3 & 0.000\,/\,0.036\,/\,0.289 & 0.600\,[0.416] & 0.812 & 4.13\,[3.54] & 24.99 & 0.038\,/\,0.230\,/\,0.517 & 2130 \\
raw1 & R9, $\alpha$=0.05 & 2.005 & 0.925\,[0.889] & 0.957 & 0.957 & 3.6 & 0.000\,/\,0.000\,/\,0.014 & 0.294\,[0.106] & 0.671 & 6.83\,[5.16] & 20.67 & 0.000\,/\,0.044\,/\,0.316 & 530 \\
raw1 & R9gsub, $\alpha$=0.1 & 1.616 & 0.903\,[0.819] & 0.931 & 0.932 & 3.3 & 0.000\,/\,0.000\,/\,0.108 & 0.435\,[0.072] & 0.749 & 5.36\,[3.25] & 20.42 & 0.004\,/\,0.126\,/\,0.422 & 1401 \\
raw1 & R9gsub, $\alpha$=0.05 & 2.864 & 0.951\,[0.892] & 0.983 & 0.983 & 3.9 & 0.000\,/\,0.000\,/\,0.000 & 0.056\,[0.000] & 0.486 & 9.85\,[4.95] & 23.53 & 0.000\,/\,0.001\,/\,0.148 & 381 \\
raw1 & R9gmax, $\alpha$=0.1$^{\star}$ & 2.829 & 0.953\,[0.928] & 0.983 & 0.983 & 3.6 & 0.000\,/\,0.000\,/\,0.000 & 0.061\,[0.006] & 0.481 & 10.03\,[7.96] & 21.59 & 0.000\,/\,0.002\,/\,0.150 & 251 \\
raw1 & R9gmax, $\alpha$=0.05 & 6.130 & 0.964\,[0.942] & 0.997 & 0.994 & 4.7 & 0.000\,/\,0.000\,/\,0.000 & 0.000\,[0.000] & 0.026 & 12.56\,[9.66] & 29.52 & 0.000\,/\,0.000\,/\,0.000 & 100 \\
\midrule
raw3 & pooled q99.5+0.1 & 2.608 & 0.442\,[0.383] & 0.451 & 0.461 & 4.4 & 0.000\,/\,0.003\,/\,0.008 & 0.235\,[0.183] & 0.696 & 7.04\,[6.38] & 23.25 & 0.004\,/\,0.031\,/\,0.297 & 4264 \\
raw3 & per-pair q90+0.1 & 3.143 & 0.914\,[0.880] & 0.932 & 0.937 & 2.8 & 0.000\,/\,0.000\,/\,0.000 & 0.053\,[0.031] & 0.514 & 9.58\,[9.03] & 44.69 & 0.000\,/\,0.002\,/\,0.157 & 132 \\
raw3 & R8, $\alpha$=0.1 & 3.071 & 0.892\,[0.842] & 0.909 & 0.911 & 2.8 & 0.000\,/\,0.000\,/\,0.000 & 0.067\,[0.039] & 0.544 & 9.21\,[8.64] & 38.97 & 0.000\,/\,0.003\,/\,0.175 & 132 \\
raw3 & R8, $\alpha$=0.05 & 3.340 & 0.933\,[0.892] & 0.955 & 0.960 & 2.8 & 0.000\,/\,0.000\,/\,0.000 & 0.031\,[0.006] & 0.456 & 10.52\,[9.38] & 56.70 & 0.000\,/\,0.000\,/\,0.124 & 132 \\
raw3 & R8gmax, $\alpha$=0.1 & 4.228 & 0.964\,[0.933] & 0.983 & 0.988 & 3.2 & 0.000\,/\,0.000\,/\,0.000 & 0.000\,[0.000] & 0.263 & 13.87\,[11.01] & 28.99 & 0.000\,/\,0.000\,/\,0.030 & 66 \\
raw3 & R8gmax, $\alpha$=0.05 & 5.116 & 0.975\,[0.958] & 0.997 & 0.997 & 3.3 & 0.000\,/\,0.000\,/\,0.000 & 0.000\,[0.000] & 0.122 & 17.34\,[14.81] & 32.24 & 0.000\,/\,0.000\,/\,0.004 & 8 \\
raw3 & R9, $\alpha$=0.1 & 2.927 & 0.892\,[0.836] & 0.908 & 0.912 & 2.5 & 0.000\,/\,0.000\,/\,0.003 & 0.142\,[0.105] & 0.608 & 8.40\,[7.61] & 26.67 & 0.002\,/\,0.012\,/\,0.221 & 700 \\
raw3 & R9, $\alpha$=0.05 & 3.236 & 0.936\,[0.894] & 0.958 & 0.963 & 2.5 & 0.000\,/\,0.000\,/\,0.000 & 0.067\,[0.008] & 0.508 & 9.75\,[8.71] & 38.86 & 0.000\,/\,0.004\,/\,0.156 & 178 \\
raw3 & R9gsub, $\alpha$=0.1 & 3.010 & 0.911\,[0.825] & 0.930 & 0.934 & 2.5 & 0.000\,/\,0.000\,/\,0.000 & 0.119\,[0.014] & 0.578 & 8.78\,[7.43] & 28.95 & 0.001\,/\,0.008\,/\,0.197 & 499 \\
raw3 & R9gsub, $\alpha$=0.05 & 4.267 & 0.961\,[0.900] & 0.980 & 0.986 & 2.8 & 0.000\,/\,0.000\,/\,0.000 & 0.000\,[0.000] & 0.275 & 13.27\,[8.77] & 36.13 & 0.000\,/\,0.000\,/\,0.035 & 83 \\
raw3 & R9gmax, $\alpha$=0.1$^{\star}$ & 4.475 & 0.964\,[0.931] & 0.983 & 0.988 & 2.8 & 0.000\,/\,0.000\,/\,0.000 & 0.000\,[0.000] & 0.212 & 14.80\,[9.99] & 30.90 & 0.000\,/\,0.000\,/\,0.022 & 15 \\
raw3 & R9gmax, $\alpha$=0.05 & 5.793 & 0.975\,[0.953] & 0.997 & 1.000 & 3.1 & 0.000\,/\,0.000\,/\,0.000 & 0.000\,[0.000] & 0.060 & 19.61\,[15.08] & 39.65 & 0.000\,/\,0.000\,/\,0.000 & 1 \\
\midrule
ref1, 2$^\circ$ & per-pair q90+0.1 & 0.372 & 0.867\,[0.817] & 0.919 & 0.937 & 7.8 & 0.229\,/\,0.615\,/\,0.719 & 0.806\,[0.769] & 0.875 & 1.49\,[1.15] & 3.97 & 0.431\,/\,0.591\,/\,0.732 & 584 \\
ref1, 2$^\circ$ & R9gsub, $\alpha$=0.1 & 0.126 & 0.882\,[0.797] & 0.938 & 0.938 & 6.1 & 0.717\,/\,0.856\,/\,0.892 & 0.919\,[0.906] & 0.933 & 0.51\,[0.43] & 1.26 & 0.723\,/\,0.804\,/\,0.869 & 116 \\
ref1, 2$^\circ$ & R9gsub, $\alpha$=0.05 & 0.155 & 0.922\,[0.861] & 0.985 & 0.985 & 6.1 & 0.637\,/\,0.825\,/\,0.872 & 0.908\,[0.869] & 0.925 & 0.64\,[0.49] & 1.62 & 0.673\,/\,0.772\,/\,0.851 & 19 \\
ref1, 2$^\circ$ & R9gmax, $\alpha$=0.1$^{\star}$ & 0.154 & 0.922\,[0.894] & 0.985 & 0.985 & 6.1 & 0.642\,/\,0.831\,/\,0.875 & 0.911\,[0.892] & 0.925 & 0.64\,[0.54] & 1.59 & 0.677\,/\,0.774\,/\,0.854 & 0 \\
ref1, 2$^\circ$ & R9gmax, $\alpha$=0.05 & 0.223 & 0.933\,[0.917] & 0.997 & 0.997 & 6.1 & 0.503\,/\,0.754\,/\,0.842 & 0.892\,[0.836] & 0.917 & 0.95\,[0.65] & 2.19 & 0.583\,/\,0.713\,/\,0.824 & 0 \\
\midrule
ref1, 1$^\circ$ & per-pair q90+0.1 & 0.386 & 0.892\,[0.833] & 0.944 & 0.950 & 6.4 & 0.222\,/\,0.625\,/\,0.728 & 0.822\,[0.792] & 0.874 & 1.51\,[1.20] & 4.96 & 0.431\,/\,0.597\,/\,0.738 & 705 \\
ref1, 1$^\circ$ & R9gsub, $\alpha$=0.1 & 0.124 & 0.889\,[0.802] & 0.938 & 0.938 & 5.3 & 0.719\,/\,0.864\,/\,0.892 & 0.914\,[0.897] & 0.936 & 0.50\,[0.44] & 1.24 & 0.725\,/\,0.806\,/\,0.873 & 151 \\
ref1, 1$^\circ$ & R9gsub, $\alpha$=0.05 & 0.155 & 0.931\,[0.878] & 0.985 & 0.985 & 5.3 & 0.633\,/\,0.828\,/\,0.872 & 0.903\,[0.875] & 0.928 & 0.64\,[0.49] & 1.63 & 0.674\,/\,0.772\,/\,0.852 & 9 \\
ref1, 1$^\circ$ & R9gmax, $\alpha$=0.1$^{\star}$ & 0.155 & 0.931\,[0.908] & 0.985 & 0.985 & 5.3 & 0.631\,/\,0.828\,/\,0.872 & 0.903\,[0.881] & 0.928 & 0.64\,[0.56] & 1.69 & 0.672\,/\,0.771\,/\,0.853 & 0 \\
ref1, 1$^\circ$ & R9gmax, $\alpha$=0.05 & 0.193 & 0.942\,[0.922] & 0.997 & 0.997 & 5.3 & 0.567\,/\,0.778\,/\,0.854 & 0.889\,[0.864] & 0.919 & 0.80\,[0.66] & 2.18 & 0.617\,/\,0.730\,/\,0.829 & 0 \\
\bottomrule
\end{tabular}
}
\end{table}

\begin{table}[p]\centering\footnotesize\renewcommand{\thetable}{S6}\renewcommand{\theHtable}{S6}
\caption{\textbf{Every calibration rule on the 1{,}000 fresh splits.} Columns, variants and marks as in
Table~\ref{tab:full-orig}.}\label{tab:full-fresh}
\scriptsize\setlength{\tabcolsep}{2.4pt}
\resizebox{\linewidth}{!}{\begin{tabular}{@{}llcccccccccccc@{}}
\toprule
Var. & Rule & $\tilde\tau$ & Premise all & $N{\ge}8$ & issued & Abst.\,\% & cr@1\,/\,2\,/\,3 & cr@5 & cr@10 & Med.\ cert & Mean cert & AUC@3\,/\,5\,/\,10 & SF \\
\midrule
ref1 & pooled q99.5+0.1 & 0.244 & 0.814\,[0.758] & 0.862 & 0.926 & 11.9 & 0.478\,/\,0.689\,/\,0.758 & 0.811\,[0.778] & 0.842 & 0.93\,[0.80] & 4.27 & 0.541\,/\,0.653\,/\,0.754 & 2831 \\
ref1 & per-pair q90+0.1 & 0.394 & 0.886\,[0.836] & 0.938 & 0.950 & 6.9 & 0.219\,/\,0.617\,/\,0.722 & 0.808\,[0.778] & 0.872 & 1.50\,[1.21] & 7.59 & 0.426\,/\,0.585\,/\,0.731 & 3659 \\
ref1 & R8, $\alpha$=0.1 & 0.304 & 0.853\,[0.775] & 0.901 & 0.937 & 9.2 & 0.369\,/\,0.661\,/\,0.744 & 0.811\,[0.778] & 0.858 & 1.16\,[0.86] & 5.40 & 0.498\,/\,0.627\,/\,0.745 & 4122 \\
ref1 & R8, $\alpha$=0.05 & 0.436 & 0.900\,[0.842] & 0.954 & 0.959 & 6.4 & 0.164\,/\,0.581\,/\,0.703 & 0.803\,[0.764] & 0.872 & 1.68\,[1.23] & 8.81 & 0.390\,/\,0.562\,/\,0.720 & 3333 \\
ref1 & R8gmax, $\alpha$=0.1 & 0.611 & 0.925\,[0.883] & 0.982 & 0.982 & 5.8 & 0.017\,/\,0.372\,/\,0.613 & 0.750\,[0.700] & 0.850 & 2.37\,[1.56] & 12.65 & 0.245\,/\,0.452\,/\,0.655 & 576 \\
ref1 & R8gmax, $\alpha$=0.05 & 0.779 & 0.936\,[0.917] & 0.994 & 0.994 & 5.8 & 0.000\,/\,0.218\,/\,0.464 & 0.686\,[0.606] & 0.819 & 3.03\,[2.41] & 14.56 & 0.148\,/\,0.363\,/\,0.597 & 16 \\
ref1 & R9, $\alpha$=0.1 & 0.122 & 0.856\,[0.789] & 0.907 & 0.907 & 5.6 & 0.728\,/\,0.856\,/\,0.892 & 0.919\,[0.900] & 0.936 & 0.51\,[0.46] & 1.36 & 0.728\,/\,0.809\,/\,0.873 & 1758 \\
ref1 & R9, $\alpha$=0.05 & 0.142 & 0.903\,[0.861] & 0.956 & 0.956 & 5.6 & 0.675\,/\,0.839\,/\,0.878 & 0.911\,[0.892] & 0.931 & 0.61\,[0.52] & 1.73 & 0.690\,/\,0.782\,/\,0.860 & 765 \\
ref1 & R9gsub, $\alpha$=0.1 & 0.127 & 0.878\,[0.775] & 0.929 & 0.929 & 5.6 & 0.708\,/\,0.850\,/\,0.886 & 0.917\,[0.894] & 0.933 & 0.54\,[0.45] & 1.47 & 0.717\,/\,0.800\,/\,0.868 & 1472 \\
ref1 & R9gsub, $\alpha$=0.05 & 0.171 & 0.925\,[0.869] & 0.982 & 0.982 & 5.6 & 0.617\,/\,0.811\,/\,0.861 & 0.897\,[0.853] & 0.925 & 0.72\,[0.53] & 2.27 & 0.648\,/\,0.753\,/\,0.843 & 591 \\
ref1 & R9gmax, $\alpha$=0.1$^{\star}$ & 0.172 & 0.928\,[0.897] & 0.982 & 0.982 & 5.6 & 0.614\,/\,0.814\,/\,0.864 & 0.897\,[0.875] & 0.925 & 0.73\,[0.65] & 2.30 & 0.647\,/\,0.753\,/\,0.843 & 651 \\
ref1 & R9gmax, $\alpha$=0.05 & 0.295 & 0.939\,[0.914] & 0.997 & 0.997 & 5.6 & 0.347\,/\,0.689\,/\,0.800 & 0.869\,[0.839] & 0.911 & 1.20\,[0.72] & 3.49 & 0.503\,/\,0.656\,/\,0.790 & 209 \\
\midrule
raw1 & pooled q99.5+0.1 & 1.095 & 0.764\,[0.725] & 0.788 & 0.788 & 3.3 & 0.000\,/\,0.242\,/\,0.508 & 0.725\,[0.689] & 0.853 & 2.90\,[2.71] & 34.45 & 0.157\,/\,0.379\,/\,0.616 & 17643 \\
raw1 & per-pair q90+0.1 & 1.423 & 0.886\,[0.853] & 0.917 & 0.918 & 3.6 & 0.000\,/\,0.022\,/\,0.244 & 0.567\,[0.456] & 0.800 & 4.40\,[3.94] & 20.09 & 0.022\,/\,0.201\,/\,0.492 & 5863 \\
raw1 & R8, $\alpha$=0.1 & 1.373 & 0.878\,[0.828] & 0.907 & 0.908 & 3.6 & 0.000\,/\,0.033\,/\,0.292 & 0.600\,[0.461] & 0.811 & 4.17\,[3.55] & 18.61 & 0.034\,/\,0.224\,/\,0.512 & 7595 \\
raw1 & R8, $\alpha$=0.05 & 2.010 & 0.928\,[0.889] & 0.957 & 0.957 & 3.6 & 0.000\,/\,0.000\,/\,0.014 & 0.292\,[0.136] & 0.672 & 6.98\,[5.17] & 18.23 & 0.000\,/\,0.039\,/\,0.311 & 2406 \\
raw1 & R8gmax, $\alpha$=0.1 & 2.583 & 0.953\,[0.925] & 0.983 & 0.982 & 3.6 & 0.000\,/\,0.000\,/\,0.000 & 0.108\,[0.014] & 0.531 & 9.21\,[7.77] & 21.70 & 0.000\,/\,0.003\,/\,0.191 & 1278 \\
raw1 & R8gmax, $\alpha$=0.05 & 5.843 & 0.964\,[0.944] & 0.997 & 0.994 & 4.4 & 0.000\,/\,0.000\,/\,0.000 & 0.000\,[0.000] & 0.039 & 12.32\,[8.97] & 34.94 & 0.000\,/\,0.000\,/\,0.000 & 551 \\
raw1 & R9, $\alpha$=0.1 & 1.350 & 0.878\,[0.822] & 0.906 & 0.906 & 3.3 & 0.000\,/\,0.033\,/\,0.294 & 0.597\,[0.450] & 0.811 & 4.13\,[3.59] & 24.73 & 0.038\,/\,0.230\,/\,0.516 & 10475 \\
raw1 & R9, $\alpha$=0.05 & 2.006 & 0.928\,[0.886] & 0.957 & 0.957 & 3.6 & 0.000\,/\,0.000\,/\,0.011 & 0.281\,[0.111] & 0.667 & 6.96\,[5.31] & 25.03 & 0.000\,/\,0.041\,/\,0.310 & 2590 \\
raw1 & R9gsub, $\alpha$=0.1 & 1.633 & 0.906\,[0.822] & 0.936 & 0.937 & 3.3 & 0.000\,/\,0.000\,/\,0.099 & 0.439\,[0.092] & 0.750 & 5.35\,[3.41] & 21.18 & 0.003\,/\,0.124\,/\,0.419 & 6801 \\
raw1 & R9gsub, $\alpha$=0.05 & 2.896 & 0.953\,[0.889] & 0.983 & 0.983 & 3.9 & 0.000\,/\,0.000\,/\,0.000 & 0.056\,[0.000] & 0.483 & 9.86\,[4.87] & 23.03 & 0.000\,/\,0.001\,/\,0.147 & 1823 \\
raw1 & R9gmax, $\alpha$=0.1$^{\star}$ & 2.829 & 0.953\,[0.928] & 0.983 & 0.983 & 3.6 & 0.000\,/\,0.000\,/\,0.000 & 0.058\,[0.011] & 0.479 & 10.06\,[8.02] & 21.73 & 0.000\,/\,0.001\,/\,0.149 & 1264 \\
raw1 & R9gmax, $\alpha$=0.05 & 6.129 & 0.964\,[0.944] & 0.997 & 0.994 & 4.4 & 0.000\,/\,0.000\,/\,0.000 & 0.000\,[0.000] & 0.031 & 12.43\,[9.89] & 28.48 & 0.000\,/\,0.000\,/\,0.000 & 551 \\
\midrule
raw3 & pooled q99.5+0.1 & 2.609 & 0.447\,[0.381] & 0.456 & 0.466 & 4.4 & 0.000\,/\,0.003\,/\,0.008 & 0.233\,[0.181] & 0.694 & 7.02\,[6.48] & 23.30 & 0.004\,/\,0.030\,/\,0.296 & 21065 \\
raw3 & per-pair q90+0.1 & 3.141 & 0.914\,[0.881] & 0.932 & 0.935 & 2.8 & 0.000\,/\,0.000\,/\,0.000 & 0.053\,[0.028] & 0.514 & 9.58\,[8.98] & 45.39 & 0.000\,/\,0.002\,/\,0.158 & 647 \\
raw3 & R8, $\alpha$=0.1 & 3.057 & 0.886\,[0.836] & 0.906 & 0.909 & 2.8 & 0.000\,/\,0.000\,/\,0.000 & 0.067\,[0.042] & 0.544 & 9.19\,[8.66] & 38.96 & 0.000\,/\,0.002\,/\,0.175 & 657 \\
raw3 & R8, $\alpha$=0.05 & 3.347 & 0.936\,[0.894] & 0.957 & 0.960 & 2.8 & 0.000\,/\,0.000\,/\,0.000 & 0.028\,[0.006] & 0.458 & 10.45\,[9.42] & 58.02 & 0.000\,/\,0.000\,/\,0.125 & 647 \\
raw3 & R8gmax, $\alpha$=0.1 & 4.228 & 0.964\,[0.933] & 0.983 & 0.988 & 3.3 & 0.000\,/\,0.000\,/\,0.000 & 0.000\,[0.000] & 0.272 & 13.72\,[11.11] & 28.91 & 0.000\,/\,0.000\,/\,0.032 & 368 \\
raw3 & R8gmax, $\alpha$=0.05 & 5.116 & 0.975\,[0.958] & 0.997 & 0.997 & 3.3 & 0.000\,/\,0.000\,/\,0.000 & 0.000\,[0.000] & 0.122 & 17.41\,[14.13] & 32.50 & 0.000\,/\,0.000\,/\,0.004 & 33 \\
raw3 & R9, $\alpha$=0.1 & 2.919 & 0.886\,[0.828] & 0.906 & 0.909 & 2.5 & 0.000\,/\,0.000\,/\,0.003 & 0.144\,[0.108] & 0.611 & 8.30\,[7.64] & 26.58 & 0.002\,/\,0.012\,/\,0.222 & 3624 \\
raw3 & R9, $\alpha$=0.05 & 3.222 & 0.936\,[0.894] & 0.955 & 0.960 & 2.5 & 0.000\,/\,0.000\,/\,0.000 & 0.067\,[0.008] & 0.514 & 9.63\,[8.69] & 37.46 & 0.000\,/\,0.004\,/\,0.158 & 883 \\
raw3 & R9gsub, $\alpha$=0.1 & 3.024 & 0.911\,[0.817] & 0.932 & 0.935 & 2.5 & 0.000\,/\,0.000\,/\,0.000 & 0.117\,[0.008] & 0.578 & 8.77\,[7.44] & 28.25 & 0.001\,/\,0.008\,/\,0.198 & 2395 \\
raw3 & R9gsub, $\alpha$=0.05 & 4.266 & 0.961\,[0.900] & 0.983 & 0.986 & 2.8 & 0.000\,/\,0.000\,/\,0.000 & 0.000\,[0.000] & 0.268 & 13.66\,[8.64] & 36.39 & 0.000\,/\,0.000\,/\,0.035 & 425 \\
raw3 & R9gmax, $\alpha$=0.1$^{\star}$ & 4.468 & 0.961\,[0.936] & 0.983 & 0.988 & 2.8 & 0.000\,/\,0.000\,/\,0.000 & 0.000\,[0.000] & 0.226 & 14.46\,[10.71] & 30.78 & 0.000\,/\,0.000\,/\,0.024 & 67 \\
raw3 & R9gmax, $\alpha$=0.05 & 5.793 & 0.975\,[0.958] & 0.997 & 1.000 & 3.1 & 0.000\,/\,0.000\,/\,0.000 & 0.000\,[0.000] & 0.064 & 19.42\,[15.10] & 39.67 & 0.000\,/\,0.000\,/\,0.000 & 0 \\
\midrule
ref1, 2$^\circ$ & per-pair q90+0.1 & 0.387 & 0.875\,[0.822] & 0.931 & 0.943 & 7.5 & 0.215\,/\,0.608\,/\,0.714 & 0.806\,[0.769] & 0.878 & 1.52\,[1.17] & 4.17 & 0.422\,/\,0.582\,/\,0.731 & 2962 \\
ref1, 2$^\circ$ & R9gsub, $\alpha$=0.1 & 0.124 & 0.878\,[0.789] & 0.934 & 0.934 & 5.8 & 0.722\,/\,0.856\,/\,0.894 & 0.922\,[0.903] & 0.933 & 0.50\,[0.43] & 1.26 & 0.725\,/\,0.806\,/\,0.871 & 681 \\
ref1, 2$^\circ$ & R9gsub, $\alpha$=0.05 & 0.158 & 0.925\,[0.867] & 0.985 & 0.985 & 5.8 & 0.633\,/\,0.825\,/\,0.872 & 0.908\,[0.858] & 0.925 & 0.66\,[0.49] & 1.63 & 0.670\,/\,0.770\,/\,0.851 & 78 \\
ref1, 2$^\circ$ & R9gmax, $\alpha$=0.1$^{\star}$ & 0.151 & 0.922\,[0.894] & 0.982 & 0.982 & 5.8 & 0.653\,/\,0.833\,/\,0.878 & 0.914\,[0.892] & 0.928 & 0.62\,[0.53] & 1.56 & 0.681\,/\,0.777\,/\,0.855 & 2 \\
ref1, 2$^\circ$ & R9gmax, $\alpha$=0.05 & 0.223 & 0.936\,[0.911] & 0.997 & 0.997 & 5.8 & 0.508\,/\,0.753\,/\,0.842 & 0.889\,[0.839] & 0.917 & 0.93\,[0.64] & 2.24 & 0.585\,/\,0.713\,/\,0.820 & 0 \\
\midrule
ref1, 1$^\circ$ & per-pair q90+0.1 & 0.390 & 0.894\,[0.844] & 0.947 & 0.953 & 6.1 & 0.215\,/\,0.619\,/\,0.725 & 0.822\,[0.792] & 0.875 & 1.52\,[1.21] & 5.17 & 0.428\,/\,0.592\,/\,0.737 & 3342 \\
ref1, 1$^\circ$ & R9gsub, $\alpha$=0.1 & 0.124 & 0.886\,[0.789] & 0.938 & 0.938 & 5.3 & 0.722\,/\,0.861\,/\,0.892 & 0.914\,[0.892] & 0.936 & 0.49\,[0.44] & 1.25 & 0.725\,/\,0.807\,/\,0.873 & 768 \\
ref1, 1$^\circ$ & R9gsub, $\alpha$=0.05 & 0.152 & 0.928\,[0.869] & 0.985 & 0.985 & 5.3 & 0.642\,/\,0.831\,/\,0.875 & 0.903\,[0.872] & 0.928 & 0.63\,[0.48] & 1.62 & 0.676\,/\,0.773\,/\,0.853 & 96 \\
ref1, 1$^\circ$ & R9gmax, $\alpha$=0.1$^{\star}$ & 0.155 & 0.931\,[0.903] & 0.985 & 0.985 & 5.3 & 0.633\,/\,0.828\,/\,0.875 & 0.903\,[0.880] & 0.928 & 0.64\,[0.55] & 1.67 & 0.672\,/\,0.770\,/\,0.852 & 1 \\
ref1, 1$^\circ$ & R9gmax, $\alpha$=0.05 & 0.191 & 0.942\,[0.922] & 0.997 & 0.997 & 5.3 & 0.567\,/\,0.782\,/\,0.853 & 0.889\,[0.867] & 0.919 & 0.79\,[0.64] & 2.17 & 0.622\,/\,0.734\,/\,0.831 & 0 \\
\bottomrule
\end{tabular}
}
\end{table}
\clearpage %

\bibliographystyle{plain}
\bibliography{supp}